\ifx\XeTeXrevision\undefined\pdfoutput=1\fi
\documentclass{article}

\PassOptionsToPackage{table}{xcolor}

\usepackage{microtype}
\usepackage{graphicx}
\usepackage{subcaption}
\usepackage{booktabs}
\usepackage{xurl}
\usepackage{balance}
\usepackage{hyperref}

\usepackage[preprint]{icml2027}
\usepackage[T1]{fontenc}

\hypersetup{
  pdfauthor={Hao Wang, Jiayi Ding},
  pdfsubject={Preprint}
}
\makeatletter
\renewcommand{\printAffiliationsAndNotice}[1]{\global\icml@noticeprintedtrue%
  \stepcounter{@affiliationcounter}%
  {\let\thefootnote\relax\footnotetext{\hspace*{-\footnotesep}\ificmlshowauthors #1\fi%
      \forloop{@affilnum}{1}{\value{@affilnum} < \value{@affiliationcounter}}{%
        \textsuperscript{\arabic{@affilnum}}\ifcsname @affilname\the@affilnum\endcsname%
          \csname @affilname\the@affilnum\endcsname%
        \else
          {\bf AUTHORERR: Missing \textbackslash{}icmlaffiliation.}%
        \fi
      }.%
      \ifdefined\icmlcorrespondingauthor@text
         { }Correspondence to: \icmlcorrespondingauthor@text.%
      \fi

      \ \\
      \Notice@String
    }%
  }%
}
\makeatother

\usepackage{colortbl}
\usepackage{amsmath}
\usepackage{amssymb}
\usepackage{mathtools}
\usepackage{amsthm}
\usepackage{bm}
\usepackage{multirow}
\usepackage{tabularx}
\usepackage{array}
\usepackage{placeins}

\definecolor{flbg}{HTML}{EEF4FF}
\definecolor{flsub}{HTML}{F5F8FF}
\definecolor{flblue}{HTML}{1D4ED8}

\newcolumntype{Y}{>{\centering\arraybackslash}X}
\newcolumntype{L}{>{\raggedright\arraybackslash}X}

\theoremstyle{plain}
\newtheorem{theorem}{Theorem}
\newtheorem{proposition}{Proposition}
\newtheorem{lemma}{Lemma}
\newtheorem{corollary}{Corollary}
\theoremstyle{definition}
\newtheorem{assumption}{Assumption}
\theoremstyle{remark}
\newtheorem{remark}{Remark}

\icmltitlerunning{Deconstructing Selective Full-Parameter LLM Post-Training}

\begin{document}

\twocolumn[
  \icmltitle{Deconstructing Selective Full-Parameter LLM Post-Training:\texorpdfstring{\\}{ }%
ZeRO-2 State Integrity, Prefix Cost Laws, and When Static Masks Suffice}

  \begin{icmlauthorlist}
    \icmlauthor{Hao Wang}{ind}
    \icmlauthor{Jiayi Ding}{ind}
  \end{icmlauthorlist}

  \icmlaffiliation{ind}{Independent Researcher}
  \icmlkeywords{Efficient Training, Efficient Post-Training, Machine Learning Systems, Selective Layer Training, DeepSpeed ZeRO-2, Large Language Models, Reinforcement Learning}

  \vskip 0.3in
]

\printAffiliationsAndNotice{}

\begin{abstract}
Freezing transformer blocks accelerates full-parameter LLM post-training without altering architectures or inference, yet frozen weights can hide optimizer-state corruption and equally wide masks can incur very different backward costs. We deconstruct selective post-training atop stock DeepSpeed ZeRO-2 and vLLM via a controlled harness (\textsc{FreeLunch}). First, we diagnose a multi-group AdamW recovery bug where frozen weights stay exact while no-decay moments drift; fail-closed flat-partition inversion cuts reactivation error $18{,}884\times$ ($+8.60\text{ GiB}$ peak $14\text{B}$ memory), complementing lighter view repair. Second, $14\text{B}$ profiling ($K{=}25/40$) shows backward time drops $42.92\text{ ms}$ per frozen prefix block ($R^2{=}0.9993$) independent of contiguity, forced input gradients erase $94.0\%$ of the inter-mask gap, and scoring hooks add $+457.8\text{ ms}$/step. Third, across five matched $14\text{B}$ SFT schedules ($n{=}5$), one-shot selection saves $18.7\%$ active time, while periodic updates and scoring already cause $98.4\%$ of adaptive selection's runtime tax with swaps disabled. Finally, we largely attribute an equal-wall SFT reversal to unmatched LiveCodeBench fences, cut forked $14\text{B}$ GRPO tail backward time $27.3\%$ ($6.25\%$ full step, n.s.) via cooldown, and show RL spikes hijack post-EMA scores (mitigated offline by pre-EMA L1).
\end{abstract}

\section{Introduction}
\label{sec:intro}

Full-parameter post-training---spanning SFT~\cite{ouyang2022training} and verifiable-reward RL such as GRPO~\cite{shao2024deepseekmath,guo2025deepseekr1}---remains central to code and reasoning, yet end-to-end training (E2E) updates all $L$ blocks despite sharply concentrated gradient energy. While intuition often credits dynamic layer selection for speedups, real distributed stacks (ZeRO-2 + vLLM) intertwine three mechanisms: \emph{(1)~state integrity:} can sharded multi-group AdamW freeze and reactivate blocks without silent corruption or excessive VRAM; \emph{(2)~backward geometry:} at fixed width $K$, what governs real backward latency; and \emph{(3)~mask reallocation:} when is periodically revisiting the active mask worth its runtime cost?

Prior work explores low-rank adapters~\cite{hu2022lora,dettmers2023qlora}, optimizer sharding and compression~\cite{rajbhandari2020zero,luo2024badam,zhao2024galore,lv2024lomo}, and selective layer training~\cite{huang2024greentrainer,pan2024lisa,li-etal-2025-outlier,gu-etal-2025-semantic,tian-etal-2026-grass}. Under distributed ZeRO-2, however, these three axes remain entangled: random resampling (LISA, OWS) exhibits high cross-seed variance, shallow prefix freezing (SALF-prefix) runs fast while dropping high-energy shallow blocks such as layer~6 (cf.\ massive activations~\cite{sun2024massive}), and gradient-only probing (GRASS) lags E2E without custom async offload. Meanwhile, naive GPU state snapshots OOM, CPU snapshots stall steps by ${>}7\text{ s}$, and lazy optimizer-view guards silently drop no-decay parameter groups.

\begin{figure*}[t]
    \centering
    \includegraphics[width=0.88\textwidth]{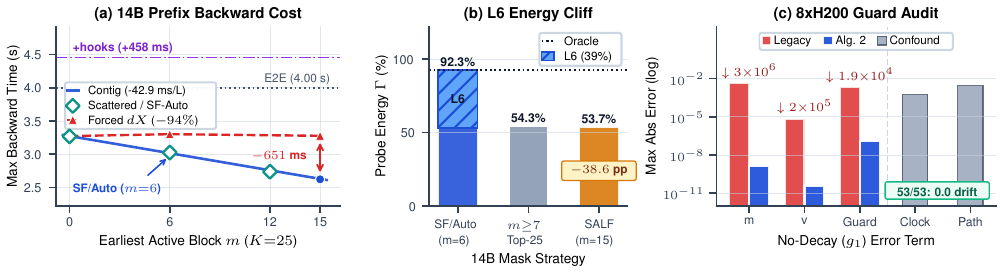}
    \caption{
        \textbf{Systems foundations of selective post-training (Table~\ref{tab:systems-s1-s2}).}
        \textbf{(a)}~At fixed $K{=}25/40$, $14\text{B}$ backward latency drops $42.92\text{ ms}$/frozen prefix block ($R^2{=}0.9993$); scattered masks match contiguous masks at equal $m$; forced $dX$ collapses $94.0\%$ of the SF/Auto vs.\ SALF-prefix gap; hooks add $+457.8\text{ ms}$.
        \textbf{(b)}~Layer~6 carries $39.0\%$ of $14\text{B}$ probe energy; skipping it drops retention by $38.04\text{ pp}$ ($m{=}7$--$13$) and $38.61\text{ pp}$ (SALF-prefix).
        \textbf{(c)}~On $8{\times}$H200 ($8$-layer stress test), Alg.~\ref{alg:guard} cuts no-decay ($g_1$) guard error $18{,}884\times$ below legacy (to $1.19{\times}10^{-7}$), separating clock and path drift.
    }
    \label{fig:systems-causal}
\end{figure*}

\begin{figure*}[t]
    \centering
    \includegraphics[width=0.95\textwidth]{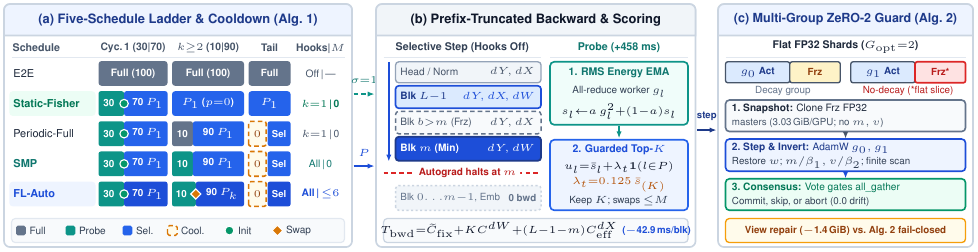}
    \caption{
        \textbf{Architecture of the \textsc{FreeLunch} selective post-training harness.}
        \textbf{(a)}~Five-schedule ladder (Alg.~\ref{alg:freelunch}) alternating full probes with hook-free selective windows ($P_1$ or bounded swaps $P_k$) plus orthogonal \textbf{Terminal Cooldown}.
        \textbf{(b)}~Prefix-truncated backward pass (Eq.~\ref{eq:prefix-law}) halting at the earliest active block $m$ alongside scored probes.
        \textbf{(c)}~Multi-group ZeRO-2 guard (Alg.~\ref{alg:guard}) over flattened decay ($g_0$) and no-decay ($g_1$) FP32 shards with cross-rank consensus.
    }
    \label{fig:overview}
\end{figure*}

To isolate these axes without modifying architectures, objectives, or vLLM~\cite{kwon2023vllm} inference, we build a drop-in runtime harness and controlled five-schedule testbed (\textsc{FreeLunch}; Figs.~\ref{fig:systems-causal}--\ref{fig:overview}) atop stock DeepSpeed ZeRO-2. Three findings anchor our deconstruction: \emph{frozen weights can hide optimizer-state errors}; \emph{at fixed width $K$, the earliest active block largely determines backward cost}; and \emph{nearly all additional time spent on adaptive selection is incurred before the mask changes at all}. We test when static masks suffice operationally---when an initial mask retains most gradient energy with little measurable gain from reselection---without claiming universal quality equivalence. Our contributions are:

\noindent\textbf{(1)~Optimizer-state integrity and safety--memory frontier (Alg.~\ref{alg:guard}).} We diagnose how frozen weights mask silent no-decay AdamW moment drift under multi-group ZeRO-2 and contrast lightweight view repair with fail-closed flat-partition inversion across precision, fault tolerance, and $4\text{B}$--$14\text{B}$ VRAM (Secs.~\ref{sec:method}, \ref{sec:systems-causal}).

\noindent\textbf{(2)~Prefix-truncated backward cost and architectural ceilings.} We derive the selective gradient support, verify its linear prefix cost and scoring-hook tax on $14\text{B}$ ZeRO-2 via placement and forced-$dX$ controls, and map shallow-block and cross-family boundaries (Secs.~\ref{sec:method}, \ref{sec:systems-causal}, \ref{sec:scaling-systems}).

\noindent\textbf{(3)~Controlled schedule deconstruction and reallocation regimes.} Five matched schedules isolate full updates, scoring hooks, and bounded swaps, alongside orthogonal terminal cooldown. Across stationary SFT, domain shifts, LiveCodeBench audits, and $44$ paired GRPO runs, we map when static masks suffice and how RL spikes distort scoring (Secs.~\ref{sec:equal-wall}, \ref{sec:mechanism}).

\section{Related Work}
\label{sec:related}

\paragraph{Efficient Post-Training and Local Learning.}
Beyond low-rank adapters~\cite{hu2022lora,dettmers2023qlora} and memory-saving optimizers~\cite{rajbhandari2020zero,luo2024badam,zhao2024galore,lv2024lomo}, local learning decouples backpropagation via auxiliary losses in vision~\cite{su2024momentum,su2024hpff,su2026manpp} and LLMs~\cite{shi2026rethinkinglocallearning}. Selective full-parameter post-training instead preserves standard end-to-end activation gradients down to the earliest active block and leaves SFT/GRPO objectives untouched atop stock PyTorch~\cite{ansel2024pytorch2}, AdamW~\cite{loshchilov2019decoupled}, DeepSpeed ZeRO-2~\cite{rasley2020deepspeed}, and vLLM~\cite{kwon2023vllm}.

\paragraph{Selective Layer Training and Backprop Cost Modeling.}
Dynamic sparsity~\cite{evci2020rigging}, adaptive PEFT~\cite{zhang2023adalora,yao2024layerwiseimportance}, and massive activations~\cite{sun2024massive} document sharp inter-layer non-uniformity. Existing selective methods include random resampling (\textbf{LISA}~\cite{pan2024lisa}), outlier selection (\textbf{OWS}~\cite{li-etal-2025-outlier}), shallow prefix freezing (\textbf{SALF}~\cite{gu-etal-2025-semantic}), gradient-only probing (\textbf{GRASS}~\cite{tian-etal-2026-grass}), bandit gradient-norm selection (\textbf{AdaGradSelect}~\cite{kumar2025adagradselect}), and single-layer RL~\cite{zhang2026isonelayerenough}. Closest to our cost analysis, \textbf{GreenTrainer}~\cite{huang2024greentrainer} separates weight- and activation-gradient FLOPs for single-node tuning. Moving beyond FLOPs decomposition, we derive the exact selective gradient support, measure distributed ZeRO-2 prefix slopes and scoring-hook overhead under contiguity and forced-$dX$ controls, diagnose multi-group optimizer-state recovery, and test directly whether periodically revisiting a mask justifies its cost.

\section{Selective Execution Substrate and Schedule Ladder}
\label{sec:method}

\subsection{Multi-Group ZeRO-2 State Protection}
For a decoder with $L$ blocks $\Theta = \{\theta_1, \ldots, \theta_L\}$ ($1$-based $l$ for utility; $0$-based $b = l - 1$ for placement) under objective $\mathcal{L}_t$, selective execution alternates full-layer probes with top-$K$ selective windows ($K = \max(1, \lfloor \rho L \rfloor)$ unless matched; Fig.~\ref{fig:overview}). With active set $\mathcal{A}^{(t)}$ and $m_l^{(t)} = 1$ on probes or $\mathbf{1}(l \in \mathcal{A}^{(t)})$ on selective steps:
\begin{equation}
\theta_l^{(t+1)} =
\begin{cases}
\operatorname{Opt}\!\left(\theta_l^{(t)}, \nabla_{\theta_l}\mathcal{L}_t\right), & m_l^{(t)} = 1,\\
\theta_l^{(t)}, & m_l^{(t)} = 0,
\end{cases}
\end{equation}
where $\operatorname{Opt}$ is a committed sharded step. Frozen blocks execute forward passes but skip $dW$. By default, selective windows freeze non-block parameters (embeddings, final norm, LM head) and omit forced input gradients so autograd halts at the earliest $0$-based active block $m = \min\{l - 1 : l \in \mathcal{A}^{(t)}\}$ (Sec.~\ref{app:additional-results}).

\paragraph{Why Frozen Weights Hide Optimizer Corruption.}
A frozen weight can remain bitwise unchanged while its AdamW~\cite{loshchilov2019decoupled} moments silently decay. ZeRO-2 flattens each parameter group into a shared FP32 master buffer stepped uniformly by AdamW; setting \texttt{requires\_grad=False} alone leaves frozen slices exposed to momentum and weight decay. Full GPU state snapshots OOM on $7$-rank $14\text{B}$ RL ($+7.38\text{ GiB}$ on rank~$0$), whereas CPU snapshots stall steps by ${>}7\text{ s}$. With zero gradient on a frozen slice ($0 < \beta_1, \beta_2 < 1$), restoring cloned FP32 masters recovers weights bit-exactly and analytic inversion ($m \leftarrow m/\beta_1$, $v \leftarrow v/\beta_2$) recovers moments up to roundoff without extra moment buffers, preserving the shared step clock (Sec.~\ref{app:theoretical-analysis}). Yet standard training uses two groups ($G_{\mathrm{opt}} = 2$: decay $g_0$, no-decay $g_1$), and DeepSpeed \texttt{0.17.6}/\texttt{0.18.9} lazily marks optimizer fragments linked before later groups initialize, causing legacy view-based guards to miss $g_1$ while still reporting zero frozen-weight drift.

\paragraph{Two-Tier Repair Frontier: View Repair vs.\ Fail-Closed Inversion.}
Lightweight \emph{mapping repair} rebinds these lazy fragment views in place with minimal overhead. For fail-closed distributed safety, \textbf{Alg.~\ref{alg:guard}} (Sec.~\ref{app:impl}) instead slices flattened FP32 partitions directly in three stages: \emph{(i)~snapshot} owned frozen FP32 master slices before stepping each group ($3.03\text{ GiB}$/GPU on $8$ ranks); \emph{(ii)~step and invert}, restoring frozen masters bit-exactly, inverting frozen $m, v$ (zeroing on a group's first step), and scanning full shards for nonfinite values; and \emph{(iii)~consensus commit}, gating ZeRO-2's \texttt{all\_gather} so ranks commit together, skip together, or abort on mismatch (memory tradeoff in Secs.~\ref{sec:systems-causal}, \ref{sec:scaling-systems}).

\subsection{Prefix-Truncated Backward Cost and Cycle Amortization}
\label{sec:theory-summary}
Why do equal-width masks ($K{=}25/40$) exhibit dramatically different wall-clock speeds, and when can periodic probes amortize their cost? Extending GreenTrainer's single-node FLOPs split~\cite{huang2024greentrainer} to distributed ZeRO-2, Proposition~\ref{prop:prefix-backward-cost} (Sec.~\ref{app:theoretical-analysis}) derives the exact selective gradient support: with frozen embeddings and no decoder-input gradient, autograd stops at the earliest active block $m = \min\{l - 1 : l \in \mathcal{A}\}$, so exactly $K$ blocks execute $dW$, $L - m$ receive $dY$, and $L - 1 - m$ propagate $dX$. Under homogeneous per-block costs and additive runtime, this yields the linear timing model
\begin{equation}
T_{\mathrm{bwd}} = \widetilde{C}_{\mathrm{fixed}} + K C^{dW} + (L - 1 - m) C^{dX}_{\mathrm{eff}},
\label{eq:prefix-law}
\end{equation}
which depends on prefix depth $m$ rather than mask contiguity. Across a cycle with probe fraction $q$ and per-step phase times $(T_E, T_P, T_F)$ for E2E, probe, and selective steps, Proposition~\ref{prop:cycle-update-saving} gives net fractional update-time saving
\begin{equation}
\mathcal{S} = \big[(1 - q)(T_E - T_F) - q(T_P - T_E)\big] / T_E.
\label{eq:cycle-saving}
\end{equation}
Equations~\eqref{eq:prefix-law}--\eqref{eq:cycle-saving} expose two structural pressures (Corollary~\ref{cor:prefix-utility-frontier}): preserving an energy-dense shallow block (small $m$) carries a linear $dX$ tax on every selective step, and any scoring-hook tax ($T_P - T_E > 0$) compounds linearly with probe fraction $q$, favoring minimal $q$---or one-shot freezing ($q \to 0$ post-warmup) and terminal cooldown---whenever mask rankings stabilize early.

\subsection{Controlled Schedule Ladder and Spike-Influence Theory}

\paragraph{Online Gradient-Energy Proxy.}
During probe windows, all blocks perform standard updates so no batches are wasted. Across $R$ ranks and $B$ micro-batches, backward hooks accumulate pre-reduction squared gradient norms $\|\tilde{\bm{g}}_{p,r,b}^{(t)}\|_2^2$ into per-block worker RMS values, average them via one length-$L$ all-reduce, and update an EMA with $a = \alpha_{\mathrm{ema}} = 0.25$ and $\beta = 1 - a$ (distinct from full Fisher~\cite{fisher1922mathematical,kirkpatrick2017overcoming,martens2020new}):
\begin{align}
g_{l,r}^{(t)} &= \sqrt{\tfrac{1}{|\theta_l|}\textstyle\sum_{b,p}\|\tilde{\bm{g}}_{p,r,b}^{(t)}\|_2^2}, \qquad g_l^{(t)} = \tfrac{1}{R}\textstyle\sum_{r=1}^{R} g_{l,r}^{(t)}, \label{eq:worker-rms}\\
s_l^{(t)} &= \alpha_{\mathrm{ema}} \big(g_l^{(t)}\big)^2 + (1 - \alpha_{\mathrm{ema}}) s_l^{(t-1)}. \label{eq:ema-update}
\end{align}
Scores initialize to zero and update only on committed probes; hooks detach during selective windows. Oracle top-$K$ squared energies maximize a local masked descent bound (Sec.~\ref{app:theoretical-analysis}, Prop.~\ref{prop:local-masked-descent}, Cor.~\ref{cor:topk-local-optimality}), retaining at least $K/L$ of energy and cosine alignment $\sqrt{\Gamma^{\mathrm{sync}}(\mathcal{A})}$; the EMA factor $1 - \beta^k$ cancels under positive-mass L1 normalization (Lemma~\ref{lem:ema-variance-tracking}, Remark~\ref{rem:worker-rms}).

\begin{algorithm}[t]
\caption{Controlled Five-Schedule Ladder and Optional Terminal Cooldown}
\label{alg:freelunch}
\fontsize{6.5pt}{7.4pt}\selectfont
\begin{algorithmic}[1]
\REQUIRE $\Theta, \mathcal{L}$, budget, $T{=}100$, $w{=}30$, $\alpha{=}0.1$, $\rho{=}0.625$, $a{=}0.25$, $c{=}0.125$, $M{\ge}0$, mode $\in\{\text{E2E, 1-shot, unscored, scored}\}$, cooldown, guard (Alg.~\ref{alg:guard})
\STATE $K{\gets}\max(1,\lfloor\rho L\rfloor)$ (or matched); $\bm s{\gets}\bm0$, $P{\gets}\emptyset$, $T_p{\gets}\max(1,\lfloor\alpha T\rfloor)$
\FOR{cycle $k=1,2,\ldots$ while budget remains}
  \STATE $p{\gets}\max(w,T_p)$ ($k{=}1$), $0$ (1-shot), else $T_p$; $\sigma{\gets}\text{mode}{\neq}\text{E2E}\land(k{=}1\lor\text{scored})$
  \IF{cooldown \textbf{and} mode$\neq$E2E \textbf{and} $k{>}1$ \textbf{and} $\widehat N_{\rm rem}<H_{\rm cool}$}
    \STATE $p{\gets}0$ \COMMENT{Suppress terminal probe for cycle $k$}
  \ENDIF
  \FOR{$j=1,\ldots,T$ (advance $j$ only on \texttt{COMMIT})}
    \STATE \textbf{if} budget exhausted \textbf{then return} $\Theta$
    \STATE \textbf{if} mode$=$E2E \textbf{and} ($k{>}1\lor j{>}w$) \textbf{then} unguarded full step; \textbf{continue}
    \STATE Probe if $j{\le}p$ (full; hooks if $\sigma$), else mask $P$; Alg.~\ref{alg:guard} $\to$ (st, valid $\nu$)
    \STATE \texttt{SKIP}: retry $j$; \texttt{COMMIT}: update $\bm s$ (Eq.~\ref{eq:ema-update}) if $j{\le}p\land\sigma\land\nu$
    \IF{$j=p$ \textbf{and} $p>0$ \textbf{and} $\sigma$}
      \STATE Compute $\bar{\bm s},\lambda_t,\bm u,C_t$ by Eqs.~\eqref{eq:l1-norm}--\eqref{eq:rel-hyst}
      \IF{$P=\emptyset$} \STATE $P{\gets}C_t$
      \ELSE
        \STATE $I{\gets}\operatorname{sort}_{(-u_l,l)}(C_t{\setminus}P)$, $O{\gets}\operatorname{sort}_{(u_l,l)}(P{\setminus}C_t)$
        \STATE $q_{\rm sw}{\gets}\min(M,|I|,|O|)$; $P{\gets}(P{\setminus}O_{1:q_{\rm sw}})\cup I_{1:q_{\rm sw}}$
      \ENDIF
    \ENDIF
  \ENDFOR
\ENDFOR
\STATE \textbf{return} $\Theta$
\end{algorithmic}
\end{algorithm}

\paragraph{Controlled Five-Schedule Ladder.}
Algorithm~\ref{alg:freelunch} parameterizes our controlled schedule comparison rather than advocating a single adaptive policy. Each $T{=}100$-step cycle runs $T_p{=}10$ probes ($w{=}30$ in cycle~1) and $90$ ($70$) hook-free selective steps under size-$K$ mask $P$. With total EMA mass $S_t = \sum_{l=1}^L s_l^{(t)}$ and $\xi = 10^{-30}$,
\begin{align}
\bar{s}_l^{(t)} &= \begin{cases} s_l^{(t)}/S_t, & S_t>\xi,\\ 1/L, & S_t\le\xi, \end{cases} \label{eq:l1-norm}\\
u_l^{(t)} &= \bar{s}_l^{(t)}+\lambda_t\mathbf{1}(l\in P),\quad C_t=\operatorname{TopK}(\bm u^{(t)},K), \label{eq:guard-candidate}\\
\lambda_t &= c\,\bar{s}_{(K),t}, \qquad c = 0.125, \label{eq:rel-hyst}
\end{align}
where $\lambda_t$ scales hysteresis with the $O(1/L)$ boundary score (Sec.~\ref{app:theoretical-analysis}, Table~\ref{tab:boundary-margin}), ties break deterministically, and at most $M$ swaps occur per boundary. Sharing the same $30$-step warmup yields five matched schedules: \textbf{E2E} (full updates), \textbf{Static-Fisher} (one-shot, $p{=}0$ for $k{>}1$), \textbf{Periodic-Full} (unhooked periodic full windows, fixed mask), \textbf{SMP} (scored periodic probes, $M{=}0$), and \textbf{FL-Auto} (scored probes, $\lambda_t$, $M{=}6$). \textbf{Terminal Cooldown} is an orthogonal scheduling intervention that suppresses probes for $k{>}1$ when remaining steps fall below $H_{\mathrm{cool}} = T - T_p$.

\paragraph{Stability and Normalization-Order Asymmetry.}
Under positive-mass L1 scores with sup-norm error $\le \epsilon_s$, $\lambda_t > 2\epsilon_s$ prevents inferior swaps and caps churn at $|G \triangle P| \le 2\min(M, \min(K, L - K))$. Normalization order creates a sharp asymmetry under rare gradient spikes: when a single probe with raw total energy $E_t = \sum_l (g_l^{(t)})^2$ dwarfs prior EMA mass $S_{t-1}$ ($R_t = E_t/S_{t-1} \to \infty$), \emph{post-EMA} L1 assigns it normalized weight $w_t = aR_t/(\beta + aR_t) \to 1$, overwriting accumulated history (Proposition~\ref{prop:normalization-influence}). Normalizing each observation \emph{before} EMA (pre-EMA unit-L1) strictly bounds single-step displacement for $t \ge 2$ by $\|\bar{\bm{z}}_t - \bar{\bm{z}}_{t-1}\|_1 \le 2a/(1 - \beta^t) \to 2a$ (proofs in Sec.~\ref{app:theoretical-analysis}).

\section{Empirical Deconstruction}
\label{sec:experiments}

\subsection{Experimental Setup and Verification Scope}
\label{sec:setup}

We evaluate code SFT on OpenCodeInstruct-20K~\cite{ahmad2025opencodeinstruct} and Magicoder-20K~\cite{wei2023magicoder}, math GRPO on GSM8K~\cite{cobbe2021training} ($4$/prompt), and code GRPO on MBPP-371 ($8$/prompt). Greedy Pass@1 spans HumanEval (HE, $164$)~\cite{chen2021evaluating}, HumanEval+ (HE+, $164$)~\cite{liu2023evalplus}, MBPP ($500$)~\cite{austin2021program}, and LiveCodeBench ($400$, $1{,}043$ public tests)~\cite{jain2024livecodebench}. We report pooled \textbf{T1228} and macro \textbf{M4} as primary metrics; because HE and HE+ share prompts, we also track deduplicated \textbf{T1064} and non-LCB \textbf{T828}. Math covers GSM8K, GSM-Hard~\cite{gao2023pal}, and SVAMP~\cite{patel2021svamp}.

Our $8{\times}$H200 program combines a primary equal-wall and RL suite ($67$ runs, $41{,}202$ guarded commits, zero skips or fatals), controlled $14\text{B}$ profiling and reactivation audits, a $5$-seed matched-schedule $14\text{B}$ SFT ladder ($30$ runs), and a $3$-seed paired equal-wall Static-Fisher check ($6$ runs), complemented by H800 and A800 cross-family runs. Complete run ledgers, hardware stacks, and verification coverage appear in Secs.~\ref{app:impl}--\ref{app:layer-analysis}.

\begin{table*}[t]
\caption{
    \textbf{Controlled $14\text{B}$ mask-placement profiling ($390$ steps) and $8{\times}$H200 reactivation audit ($501$ steps)} (all $13$ configs and both groups in Sec.~\ref{app:impl}; all-rank max timings). Panel~(b) highlights fail-closed Alg.~\ref{alg:guard} on decay ($g_0$) and no-decay ($g_1$) groups.
}
\label{tab:systems-s1-s2}
\centering
\fontsize{6.7pt}{7.6pt}\selectfont
\renewcommand{\arraystretch}{0.86}
\setlength{\tabcolsep}{1.2pt}
\begin{tabular*}{\textwidth}{@{\extracolsep{\fill}}lccccc@{\hspace{10pt}}lcccc@{}}
\toprule
\multicolumn{6}{c@{\hspace{10pt}}}{\textbf{(a) 14B ZeRO-2 Mask Placement ($K{=}25/40$, $3$ repeats)}} & \multicolumn{5}{c}{\textbf{(b) $8\times$H200 $8$-Layer Reactivation Audit ($501$ steps)}} \\
\cmidrule(r{10pt}){1-6}\cmidrule(l){7-11}
Condition (Input Grad) & $dX$/$dY$/$dW$ & Bwd (s) & Step (s) & Eng. (ms) & Contrast & Guard / Group & Frozen $m$ & Frozen $v$ & $e_{\mathrm{guard}}$ & $e_{\mathrm{clock}}$ \\
\midrule
E2E no-hook (Off) & 40/40/40 & 3.998 & 4.716 & 156.7 & Base ref. & Legacy $g_0$ & $2.24{\times}10^{-8}$ & $2.62{\times}10^{-9}$ & $2.38{\times}10^{-7}$ & $6.49{\times}10^{-4}$ \\
E2E + hooks (Off) & 40/40/40 & 4.456 & 5.174 & 156.6 & \textbf{$+$457.8 ms} & Legacy $g_1$ & $4.58{\times}10^{-3}$ & $7.31{\times}10^{-6}$ & $2.25{\times}10^{-3}$ & $5.48{\times}10^{-4}$ \\
Contig.\ $m{=}0$ (Off) & 39/40/25 & 3.273 & 4.001 & 191.3 & $m{=}0$ ref. & \cellcolor{flbg}\textbf{Alg.~\ref{alg:guard} $g_0$} & \cellcolor{flbg}\textbf{$1.86{\times}10^{-9}$} & \cellcolor{flbg}\textbf{$8.19{\times}10^{-11}$} & \cellcolor{flbg}\textbf{$2.38{\times}10^{-7}$} & \cellcolor{flbg}$6.49{\times}10^{-4}$ \\
SF/Auto $m{=}6$ (Off) & 33/34/25 & 3.025 & 3.755 & 190.3 & $-$247 ms & \cellcolor{flbg}\textbf{Alg.~\ref{alg:guard} $g_1$} & \cellcolor{flbg}\textbf{$1.40{\times}10^{-9}$} & \cellcolor{flbg}\textbf{$4.09{\times}10^{-11}$} & \cellcolor{flbg}\textbf{$1.19{\times}10^{-7}$} & \cellcolor{flbg}$5.48{\times}10^{-4}$ \\
SALF-prefix $m{=}15$ (Off) & 24/25/25 & 2.622 & 3.309 & 191.2 & \textbf{$-$651 ms} & \multicolumn{5}{l}{\textbf{Primary H200 Guard Tally ($56$ guarded runs):}} \\
\cellcolor{flsub}$m{=}6$ / $m{=}15$ (On)$^\dagger$ & \cellcolor{flsub}40/40/25 & \cellcolor{flsub}3.30/3.28 & \cellcolor{flsub}4.01/4.01 & \cellcolor{flsub}190/191 & \cellcolor{flsub}\textbf{$-$94/99\%} & \multicolumn{5}{l}{\textbf{$41{,}202$ commits}, \textbf{$0$ skips/fatals}, \textbf{$0.0$ drift ($53/53$ reporting)}} \\
\bottomrule
\end{tabular*}
\vspace{1pt}
{\scriptsize $^\dagger$Profiled in independent Input-Grad On/Off replay runs (E2E On$-$Off $=+2.3\text{ ms}$ bwd); engine contrasts ($+33.6$/$+34.6\text{ ms}$) use guarded E2E (Table~\ref{tab:app-s1-s2-full}). Path drift: $4.37{\times}10^{-3}$ ($g_0$), $2.75{\times}10^{-3}$ ($g_1$). Follow-up $14\text{B}$ suites are tallied separately in Sec.~\ref{app:impl} ($0$ fatals; $3{,}612$ commits and $0$ drift in equal-wall SF).}
\end{table*}

\subsection{Prefix-Truncation Law and Multi-Group Guard Verification}
\label{sec:systems-causal}

\paragraph{Controlled 14B Mask-Placement Profiling ($13$ Configs, $390$ Steps).}
Every profiled mask matches Eq.~\eqref{eq:prefix-law}'s exact $(dX, dY, dW)$ layer counts (e.g., $33/34/25$ at $m{=}6$ vs.\ $24/25/25$ at $m{=}15$; Table~\ref{tab:systems-s1-s2}a, Fig.~\ref{fig:systems-causal}a). Moving from E2E ($3.998\text{ s}$ backward) to contiguous $K{=}25, m{=}0$ saves $725.2\text{ ms}$ by skipping $15$ $dW$ computations; holding $K{=}25$ fixed while shifting $m \in \{0,6,12,15\}$ deeper cuts backward latency linearly by \textbf{$42.92\text{ ms}$/block} ($R^2{=}0.9993$; full step $-45.58\text{ ms}$/block, $R^2{=}0.9955$), saving another $650.6\text{ ms}$ ($692.2\text{ ms}$ step, $17.3\%$). At matched $m$, scattered and contiguous masks differ by at most $31.8\text{ ms}$ ($-4.4, +12.2, -31.8\text{ ms}$ for $m{=}0,6,12$), confirming prefix depth---not contiguity---governs backward speed.

To test this mechanism directly, we forced input gradients through all $40$ blocks. The backward gap between SF/Auto ($m{=}6$) and SALF-prefix ($m{=}15$) collapsed by \textbf{$94.04\%$} ($403.1\to 24.0\text{ ms}$) and the step gap by \textbf{$99.13\%$} ($446.8\to 3.9\text{ ms}$), while E2E shifted by $+2.3\text{ ms}$. Because the On and Off conditions used independent replay states, this contraction serves as descriptive mechanism evidence. Meanwhile, attaching scoring hooks adds \textbf{$+457.8\text{ ms}$/step} to backward pass ($4.456$ vs.\ $3.998\text{ s}$) despite only $1.23\text{ ms}$ of score finalization, directly penalizing frequent probes. Selective engine steps add $+33.6$--$34.6\text{ ms}$ over guarded E2E ($0.7\%$), and Eq.~\eqref{eq:cycle-saving} predicts $500$-step $14\text{B}$ wall reductions within $2.2\text{ pp}$ ($16.2\%$ vs.\ $14.05\%$ FL-Auto; $29.8\%$ vs.\ $28.2\%$ SALF-prefix).

\paragraph{Shallow Layer-6 Energy Cliff vs.\ Preconditioning Tension.}
On $14\text{B}$ SFT, layer~6 alone carries $39.00\%$ of probe energy (Fig.~\ref{fig:systems-causal}b). Retaining $m{=}6$ captures $92.31\%$ of energy ($92.39\%$ Oracle), whereas skipping layer~6 drops retention by $38.04\text{ pp}$ to $54.27\%$ ($m{=}7\text{--}13$, opt.\ $m{=}13$) and by $38.61\text{ pp}$ to $53.69\%$ (SALF-prefix, $m{=}15$). Retaining block~6 therefore anchors norm- or Fisher-based selectors at $m{=}6$, incurring an extra $403\text{ ms}$ of backward time per selective step relative to SALF-prefix. Yet AdamW rescales layer~6 to $0.43\%$--$2.68\%$ of $g^\top d$ (Sec.~\ref{sec:scaling-systems}), leaving whether layer~6 causally drives accuracy---or can be bypassed by preconditioned selectors---for future work.

\paragraph{Multi-Group Reactivation Audit and Safety--Memory Frontier.}
Frozen weights alone can mask severe optimizer corruption: in an $8$-layer distributed stress test ($501$ steps, five reactivations, $8{\times}$H200 DeepSpeed \texttt{0.17.6}; Table~\ref{tab:systems-s1-s2}b, Fig.~\ref{fig:systems-causal}c), both legacy and hardened guards achieve $0.0$ frozen FP32/bf16 weight drift, yet the error surfaces immediately upon reactivation. Measuring $e_{\mathrm{guard}} \triangleq \|\Delta w_t^{\mathrm{actual}} - \Phi_t(z_f, g_t)\|_\infty$ against a shard-local FP32 oracle at shared clock $t$ separates guard error from bias-correction clock shift ($e_{\mathrm{clock}} = 5.5$--$6.5{\times}10^{-4}$) and trajectory drift ($2.8$--$4.4{\times}10^{-3}$). Legacy misses the unlinked no-decay group $g_1$ ($2.25{\times}10^{-3}$), whereas Alg.~\ref{alg:guard} cuts $g_1$ reactivation error \textbf{$18{,}884\times$ to $1.19{\times}10^{-7}$}. Companion audits pass $9/9$ fault injections, $6/6$ micro-batch subdivisions (\texttt{0.17.6}/\texttt{0.18.9}), live Qwen3-4B vLLM weight readback, and a $350$-step local-clock control (Sec.~\ref{app:impl}).

Five paired $14\text{B}$ replays on $8{\times}$H200 (Tables~\ref{tab:app-q2-parta-timing}--\ref{tab:app-q2-vram}) quantify fail-closed overhead: guarding full updates adds $41.2\text{ ms}$ engine and $20.2\text{ ms}$ step time ($+0.42\%$, $[13.9, 26.4]\text{ ms}$; selective vs.\ native E2E: $+74.7$/$+75.6\text{ ms}$) while raising peak allocated memory from $62.15$ to $70.75\text{ GiB}$ ($+8.60\text{ GiB}$ on E2E; $76.34$/$77.53\text{ GiB}$ on FL-Auto/SALF-prefix). Controlled Qwen3-4B restoration benchmarks (Table~\ref{tab:app-q2-partb-baselines}) map the two-tier tradeoff: Alg.~\ref{alg:guard} reduces max no-decay error $69{,}632\times$ below legacy while saving $2.79\text{ GiB}$ over full snapshots, whereas lightweight \emph{mapping repair} matches Alg.~\ref{alg:guard}'s measured restoration accuracy while saving a further $1.40\text{ GiB}$ and $16.2\text{ ms}$/step; Alg.~\ref{alg:guard}'s extra cost buys full-shard finiteness scanning and cross-rank commit consensus.

\subsection{Schedule Deconstruction: Static Masks, Formatting Sensitivity, and Cooldown}
\label{sec:equal-wall}

\begin{figure*}[t]
    \centering
    \includegraphics[width=0.87\textwidth]{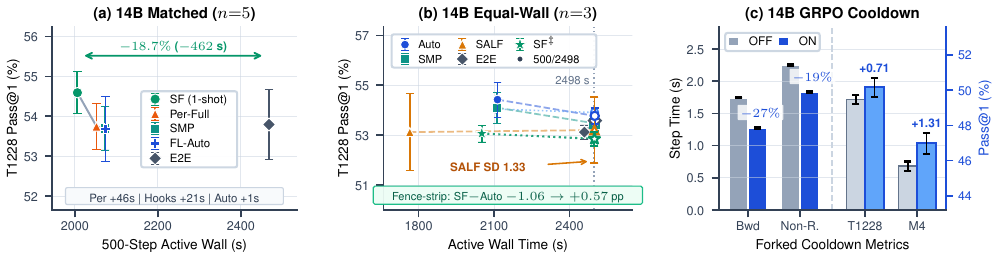}
    \caption{
        \textbf{$14\text{B}$ schedule deconstruction (Tables~\ref{tab:matched-14b-main}--\ref{tab:equal-wall-main}; mean $\pm$ 1 SD, primary strict extractor).}
        \textbf{(a)}~Matched-schedule $500$-step SFT ($n{=}5$, shared step-$30$): Static-Fisher saves $18.71\%$ active time ($-462\text{ s}$) with the highest mean T1228; periodic windows ($+46\text{ s}$), hooks ($+21\text{ s}$), and hysteresis ($+1\text{ s}$) isolate each tax.
        \textbf{(b)}~Equal-wall SFT ($n{=}3$, filled~$=$ step~$500$, open~$=$ $2{,}498\text{ s}$): primary four arms plus paired Static-Fisher$^\ddagger$; the exploratory fence-strip banner compares Static-Fisher$^\ddagger$ against the separately paired FL-Auto$^\ddagger$ replication in Table~\ref{tab:equal-wall-main}b ($-1.06\to+0.57\text{ pp}$).
        \textbf{(c)}~Step-$300$ forked GRPO cooldown ($n{=}3$, $\text{KL}{=}0.02$): $-27.30\%$ tail bwd and $-18.77\%$ non-rollout ($p_t{\le}4.8{\times}10^{-4}$).
    }
    \label{fig:wallclock-frontier}
\end{figure*}

\paragraph{Matched-Schedule 14B SFT ($n{=}5$): Where Adaptive Overhead Goes.}
Resuming each seed from one guarded step-$30$ checkpoint under matched data order and a $500$-step linear LR schedule (Table~\ref{tab:matched-14b-main}, Fig.~\ref{fig:wallclock-frontier}a) isolates schedule overhead cleanly. One-shot \textbf{Static-Fisher} finishes in $2{,}006.0\text{ s}$, cutting active time by \textbf{$18.71\%$} ($-461.8\text{ s}$) while lifting T1228 over E2E ($53.79\%\to 54.59\%$, $+0.80\text{ pp}$, $[0.25,1.35]$, $p_{\mathrm{ex}}{=}0.0625$). Stepping up the ladder reveals where adaptive runtime goes: adding four unhooked full windows (\textbf{Periodic-Full}) costs $+46.0\text{ s}$ ($-0.85\text{ pp}$ T1228; LCB $-3.10\text{ pp}$), and adding scoring hooks (\textbf{SMP}, $M{=}0$) costs another $+20.7\text{ s}$. Even with mask swaps disabled, these two components already account for \textbf{$98.4\%$} ($66.7/67.8\text{ s}$) of \textbf{FL-Auto}'s observed mean runtime tax over Static-Fisher; enabling bounded swaps adds only $+1.1\text{ s}$ ($-15.97\%$ vs.\ E2E; T1228 $-0.11\text{ pp}$, $[-1.32,1.09]$) and triggers just two single-layer swaps ($\text{L12}\to\text{L33}$) across five runs. This stability aligns with $14\text{B}$ probe traces (Table~\ref{tab:mechanism-6seed}b), where step~$30$ already retains $92.31\%$ of energy against a $92.39\%$ oracle ($\rho_s{=}0.988$). Strict \texttt{SF$-$Auto} is $+0.91\text{ pp}$ ($[0.11,1.71]$, $p_{\mathrm{ex}}{=}0.0625$), narrowing to $+0.52\text{ pp}$ ($[-0.16,1.21]$, $p_{\mathrm{ex}}{=}0.125$) under fence stripping, while trailing slightly on T828 ($-0.22\text{ pp}$).

\begin{table}[t]
\caption{
    \textbf{Matched-schedule $14\text{B}$ SFT ladder ($n{=}5$, $500$ steps, $K{=}25/40$).} Shared guarded step-$30$ start ($163.6\text{ s}$), matched data/LR (Tables~\ref{tab:app-q1-perseed}--\ref{tab:app-q1-paired}).
}
\label{tab:matched-14b-main}
\centering
\fontsize{6.8pt}{7.8pt}\selectfont
\renewcommand{\arraystretch}{0.88}
\setlength{\tabcolsep}{1.6pt}
\begin{tabular*}{\columnwidth}{@{\extracolsep{\fill}}lccccc@{}}
\toprule
Schedule ($500$ st) & Act (s) & $\Delta$Wall & \textbf{T1228} & T828 & Swaps$^*$ \\
\midrule
E2E (unguarded) & 2467.9 & Ref. & 53.79$\pm$0.87 & 58.65 & --- \\
\textbf{Static-Fisher (1-shot)} & \textbf{2006.0} & \textbf{$-$18.71\%} & \textbf{54.59}$\pm$0.53 & 58.94 & 0 \\
Periodic-Full (no hook) & 2052.0 & $-$16.85\% & 53.75$\pm$0.58 & \textbf{59.18} & 0 \\
SMP (scored, $M{=}0$) & 2072.7 & $-$16.01\% & 53.70$\pm$0.54 & 59.15 & 0 \\
FL-Auto (scored, $M{=}6$) & 2073.8 & $-$15.97\% & 53.68$\pm$0.83 & 59.15 & 2 \\
\bottomrule
\end{tabular*}
\vspace{1pt}
{\scriptsize $^*$Total swaps over $5$ seeds ($1$ each on $2$ runs); $25$ guarded runs ($5$ shared + $20$ sel.\ cont., $0$ fatals; Sec.~\ref{app:impl}). Strict \texttt{SF$-$Auto} $+0.91\text{ pp}$ ($p_{\mathrm{ex}}{=}0.0625$); fence-stripped $+0.52\text{ pp}$ ($[-0.16,1.21]$, $p_{\mathrm{ex}}{=}0.125$).}
\end{table}

\begin{table*}[t]
\caption{
    \textbf{Uncapped $8{\times}$H200 equal-wall SFT ($4\text{B}$, $14\text{B}$) and step-$300$ forked $14\text{B}$ GRPO+vLLM cooldown} ($n{=}3$, \texttt{42/123/2026}; mean $\pm$ 1 SD for T1228/M4, plain means for HE+/LCB; primary strict LCB extractor). Panel~(c) highlights the causal cooldown fork (Tables~\ref{tab:app-h200-b3-b5-full}--\ref{tab:app-e0-lcb}, Fig.~\ref{fig:app-eqwall-reversal-e0}).
}
\label{tab:equal-wall-main}
\centering
\fontsize{6.8pt}{7.7pt}\selectfont
\renewcommand{\arraystretch}{0.84}
\setlength{\tabcolsep}{3.0pt}
\begin{tabular*}{\textwidth}{@{\extracolsep{\fill}}lcccccc@{}}
\toprule
\multicolumn{7}{@{}l@{}}{\textbf{(a) Qwen3-4B Uncapped Equal-Wall SFT} (OpenCodeInstruct-20K, $2{,}250\text{ s}$ budget, matched $K{=}24/36$)} \\
Method (Active) & $1{,}000$-step (s) & Wall (s) & Steps & T1228 & M4 & Swaps/run \\
\midrule
E2E ($36/36$) & --- & 2251 & 980.0 & 47.53$\pm$1.32 & 54.27$\pm$1.35 & --- \\
FL-Auto ($24/36$) & 1987 & 2251 & 1132.0 & 47.91$\pm$1.29 & 54.64$\pm$0.79 & 2 \\
SMP ($24/36$) & 1985 & 2251 & 1133.0 & 48.18$\pm$1.63 & \textbf{55.00}$\pm$1.34 & 0 \\
SALF-prefix ($24/36$) & \textbf{1652} & 2251 & \textbf{1361.3} & \textbf{48.40}$\pm$1.55 & 54.82$\pm$1.26 & 0 \\
LISA ($24/36$) & 2116 & 2251 & 1064.0 & 47.64$\pm$2.51 & 53.87$\pm$3.02 & $\sim$427 \\
\midrule
\multicolumn{7}{@{}l@{}}{\textbf{(b) Qwen3-14B Uncapped SFT} (OpenCodeInstruct-20K, $K{=}25/40$, linear wall-clock LR to $2{,}498\text{ s}$)} \\
Method (Active) & $500$-step (s) & T1228 at $500$ & Steps at $2{,}498\text{ s}$ & Final T1228 & Final M4 & Swaps/run \\
\midrule
E2E ($40/40$) & 2459.1 & 53.12$\pm$0.29 & 508.3 & 53.58$\pm$0.22 & \textbf{61.23}$\pm$0.33 & --- \\
FL-Auto ($25/40$) & 2113.7 & \textbf{54.42}$\pm$0.70 & 592.0 & \textbf{53.77}$\pm$0.33 & 61.20$\pm$0.32 & 0 \\
SMP ($25/40$) & 2112.9 & 54.10$\pm$0.62 & 592.3 & 53.47$\pm$0.33 & 61.06$\pm$0.38 & 0 \\
SALF-prefix ($25/40$) & \textbf{1765.3} & 53.12$\pm$1.54 & \textbf{709.0} & 53.20$\pm$1.33 & 60.16$\pm$1.00 & 0 \\
\cmidrule(lr){1-7}
\multicolumn{7}{@{}l@{}}{\textit{Separately paired equal-wall Static-Fisher follow-up ($n{=}3$, Table~\ref{tab:app-eqwall-sf})}} \\
Static-Fisher$^\ddagger$ ($25/40$) & 2051.3 & 53.07$\pm$0.34 & 611.0 & 52.85$\pm$0.29 & 60.28$\pm$0.32 & 0 \\
FL-Auto (paired)$^\ddagger$ ($25/40$) & 2109.6 & 54.04$\pm$0.91 & 593.0 & 53.91$\pm$0.91 & 61.51$\pm$0.98 & 0 \\
\midrule
\multicolumn{7}{@{}l@{}}{\textbf{(c) Qwen3-14B Step-$300$ Forked Cooldown GRPO+vLLM} ($7{+}1$ GPUs, MBPP-371, $\text{KL}{=}0.02$, $K{=}25/40$)} \\
Arm (Forked at Step $300$) & Final Steps & Tail Bwd$^\dagger$ & HE+ & Final T1228 & Final M4 & LCB \\
\midrule
Base Model ($0$ steps) & 0 & --- & 38.41 & \textbf{51.63} & \textbf{48.32} & \textbf{66.00} \\
E2E (unforked) & 300.0 & --- & 37.40 & 50.27$\pm$0.84 & 47.05$\pm$1.84 & 63.42 \\
Shared Step-$300$ & 300.0 & --- & 35.98 & 49.95$\pm$0.74 & 46.32$\pm$1.27 & 63.75 \\
SMP (independent) & 310.3 & --- & \textbf{38.62} & 50.43$\pm$0.53 & 47.42$\pm$1.30 & 63.33 \\
\rowcolor{flbg}
\textbf{FL Cooldown ON (fork)} & \textbf{322.0} & \textbf{1.270 s} & 37.60 & 50.16$\pm$0.53 & 46.99$\pm$0.59 & 63.67 \\
FL Cooldown OFF (fork) & 321.3 & 1.747 s & 35.16 & 49.46$\pm$0.26 & 45.69$\pm$0.27 & 63.25 \\
\bottomrule
\end{tabular*}
\vspace{1pt}
{\scriptsize $^\dagger$Mean backward time over paired steps $301$--$320$ ($-27.30\%$, $p_t{=}1.9{\times}10^{-4}$); full-step and length details in text. $^\ddagger$All guarded runs completed with $0$ skips, fatals, or state drift (Sec.~\ref{app:impl}).}
\end{table*}

\paragraph{Uncapped Equal-Wall SFT ($n{=}3$) and LiveCodeBench Formatting Sensitivity.}
Under wall-clock linear LR decay to $2{,}498\text{ s}$ on $14\text{B}$ SFT (Table~\ref{tab:equal-wall-main}b, Fig.~\ref{fig:wallclock-frontier}b), \textbf{FL-Auto} cuts $500$-step time by \textbf{$14.05\%$} ($2{,}113.7$ vs.\ $2{,}459.1\text{ s}$) and runs $16.5\%$ more updates by $2{,}498\text{ s}$ ($592.0$ vs.\ $508.3$; T1228 $+0.19\text{ pp}$, $[-1.13,+1.51]$; step-$500$ accuracy reflects differing wall-clock LR progress). Making zero swaps on all seeds, \textbf{FL-Auto} matches \textbf{SMP} ($2{,}112.9\text{ s}$; $53.77\%$ vs.\ $53.47\%$), whereas \textbf{SALF-prefix} runs fastest ($1{,}765.3\text{ s}$ / $709.0$ steps) with lower $500$-step HE/HE+ ($-3.86$/$-4.07\text{ pp}$) and wider final SD ($1.33$ vs.\ $0.33\text{ pp}$ FL-Auto/SMP, $0.22\text{ pp}$ E2E). On $4\text{B}$ SFT ($2{,}250\text{ s}$, $K{=}24/36$; Table~\ref{tab:equal-wall-main}a), selective schedules run $8.6\%$--$38.9\%$ more steps than E2E while pairwise T1228 CIs span zero and FL-Auto yields the smallest M4 SD ($0.79$ vs.\ $3.02\text{ pp}$ LISA).

A separately paired equal-wall follow-up comparing \textbf{Static-Fisher}$^\ddagger$ against \textbf{FL-Auto (paired)}$^\ddagger$ ($n{=}3$; Table~\ref{tab:equal-wall-main}b$^\ddagger$) exposes a sharp evaluation sensitivity. Static-Fisher runs $18.0$ more updates by $2{,}498\text{ s}$ ($611.0$ vs.\ $593.0$) yet under strict extraction \emph{reverses sign} on all three seeds---shifting from $+0.92\text{ pp}$ on the same three seeds under matched LR to $-0.98\text{ pp}$ ($[-2.50,+0.55]$) at step~$500$ and $-1.06\text{ pp}$ ($[-2.79,+0.67]$, $p_{\mathrm{ex}}{=}0.250$) at $2{,}498\text{ s}$---even though neither method swaps layers and full-update LR shares match closely across protocols (Table~\ref{tab:app-eqwall-sf}).

Auditing all $24{,}400$ cached LiveCodeBench completions across $61$ $14\text{B}$ checkpoints shows this reversal is highly sensitive to unmatched fences. At $2{,}498\text{ s}$, $443/1{,}200$ Static-Fisher responses (vs.\ $276/1{,}200$ FL-Auto) began with an unmatched \texttt{\textasciigrave\textasciigrave\textasciigrave python} header and failed strict syntax parsing. Keeping strict scores primary, an exploratory symmetric re-evaluation stripping only that header (Table~\ref{tab:app-e0-lcb}, Fig.~\ref{fig:app-eqwall-reversal-e0}) recovers $167$ vs.\ $107$ passes ($+60$ net), shifting \texttt{SF$-$Auto} from $-1.06$ to $+0.57\text{ pp}$ ($[-1.36,+2.50]$; step~$500$: $+0.65\text{ pp}$) and shrinking cross-protocol drift from $-1.98$ to $-0.08\text{ pp}$. Outside LCB, Static-Fisher trails $-0.85\text{ pp}$ on T828 ($[-1.15,-0.55]$), showing residual LR sensitivity.

\paragraph{Forked 14B GRPO Cooldown Micro-Benchmark ($n{=}3$, $\text{KL}{=}0.02$).}
On $14\text{B}$ MBPP-371 RL without prior SFT warmup, all arms---including E2E ($50.27\%$)---finish below the $51.63\%$ base model (Sec.~\ref{app:additional-results}); we therefore evaluate this setup strictly as a controlled \emph{tail-cooldown micro-benchmark} rather than an accuracy-improving RL recipe (Table~\ref{tab:equal-wall-main}c, Fig.~\ref{fig:wallclock-frontier}c). Forking \texttt{Cooldown ON/OFF} from step~$300$ eliminates pre-cooldown drift: over steps $301$--$320$, suppressing the unamortized probe cuts backward time by \textbf{$27.30\%$} ($1.747\to 1.270\text{ s}$, $p_t{=}1.9{\times}10^{-4}$) and non-rollout time by \textbf{$18.77\%$} ($2.253\to 1.830\text{ s}$, $p_t{=}4.8{\times}10^{-4}$) at matched lengths ($50.51$ vs.\ $50.56$ tokens, $p{=}0.866$), while vLLM rollouts limit full-step savings to $6.25\%$ ($p{=}0.314$). \texttt{ON} finishes ahead of \texttt{OFF} on final T1228 ($+0.71\text{ pp}$, $[-0.14,+1.55]$) and M4 ($+1.31\text{ pp}$).

\subsection{When Do Masks Change? Three Regimes and RL Spike Hijacking}
\label{sec:mechanism}

\begin{figure*}[t]
    \centering
    \includegraphics[width=0.87\textwidth]{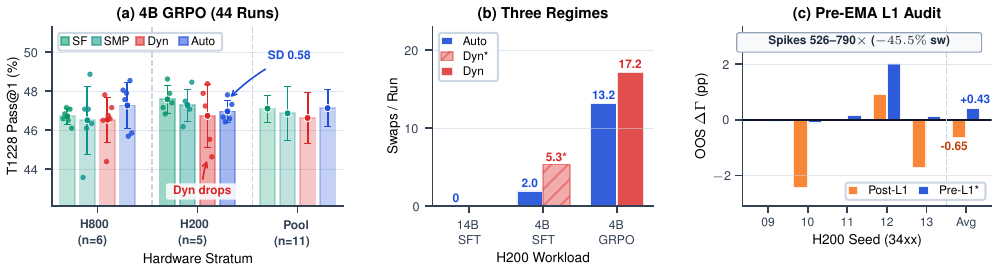}
    \caption{
        \textbf{Three reallocation regimes and $44$-run paired $4\text{B}$ Code GRPO study (Table~\ref{tab:mechanism-6seed}).}
        \textbf{(a)}~Two experimental cohorts---H800 ($n{=}6$) and H200 ($n{=}5$, $96.2\%$ zero-var.\ rewards)---plus exploratory pool ($n{=}11$): static masks stay competitive on H200, greedy Dyn-TopK drops on high-churn seeds, and FL-Auto cuts H200 SD ($0.58$ vs.\ $1.59\text{ pp}$).
        \textbf{(b)}~Mean swaps/run across regimes ($14\text{B}$: primary $n{=}3$ equal-wall; $n{=}5$ matched has $2$ swaps across $5$ runs).
        \textbf{(c)}~$5$-seed fixed-trace offline replay ($526$--$790\times$ spikes): post-EMA $\Delta\Gamma{=}{-}0.65\text{ pp}$ ($66$ swaps) vs.\ pre-EMA L1 ${+}0.43\text{ pp}$ ($36$ swaps, $-45.5\%$).
    }
    \label{fig:mechanism-6seed}
\end{figure*}

\begin{table*}[t]
\caption{
    \textbf{Stratified $11$-seed paired $4\text{B}$ Code GRPO ($44$ runs, $K{=}22/36$) and H200 regime/spike audit.}
    \textbf{(a)}~Two cohorts---H800 ($n{=}6$) and H200 ($n{=}5$, strictly forked, $96.2\%$ zero-var.\ rewards)---plus exploratory pool $n{=}11$ (Sec.~\ref{app:layer-analysis}). \textbf{(b)}~H200 reallocation and spike audit ($\rho_s$: step-$101$ EMA; EW: energy-weighted).
}
\label{tab:mechanism-6seed}
\centering
\fontsize{6.6pt}{7.5pt}\selectfont
\renewcommand{\arraystretch}{0.86}
\setlength{\tabcolsep}{1.1pt}
\begin{tabular*}{\textwidth}{@{\extracolsep{\fill}}llcccc@{\hspace{10pt}}lcccc@{}}
\toprule
\multicolumn{6}{c@{\hspace{10pt}}}{\textbf{(a) Stratified Paired $4\text{B}$ Code GRPO (H800 $6$ / H200 $5$ / Pool $11$)}} & \multicolumn{5}{c}{\textbf{(b) H200 Three-Regime Reallocation \& Spike Audit}} \\
\cmidrule(r{10pt}){1-6}\cmidrule(l){7-11}
Cohort & Arm & Sw./r & \textbf{T1228} & M4 & LCB & Workload ($n$) & $\rho_s$ & Swaps & Step $\Delta\Gamma$ & EW $\Delta\Gamma$ \\
\midrule
H800 & SF / SMP & 0/0 & 46.70$\pm$.39/46.50$\pm$1.7 & 46.4/45.9 & 52.5/52.8 & 14B SFT (3, Auto) & .988 & \textbf{0} (0/0/0) & 0.00 & 0.00 \\
H800 & Dyn / FL & 15.0/10.3 & 46.53$\pm$1.2/\textbf{47.26}$\pm$1.2 & 45.8/\textbf{46.7} & 53.6/\textbf{54.5} & 4B SFT (3, Auto) & .981 & \textbf{6} (2/2/2) & $+$0.29 pp & $+$0.29 pp \\
\cmidrule(r{10pt}){1-6}
H200 & SF / SMP & 0/0 & \textbf{47.57}$\pm$.70/47.28$\pm$.82 & \textbf{47.2}/47.2 & \textbf{54.3}/53.2 & 4B SFT (3, Dyn$^*$) & .981 & 16 & $+$0.34 pp & $+$0.34 pp \\
H200 & Dyn (2 drops) & 17.2 & 46.73$\pm$1.59 & 46.17 & 53.25 & 4B RL (5, Post-L1) & .967 & 66 & $-$0.65 pp & $-$0.34 pp \\
H200 & FL-Auto & 13.2 & 46.95$\pm$\textbf{0.58} & 46.74 & 53.00 & \cellcolor{flbg}\textbf{4B RL (5, Pre-L1$^*$)} & \cellcolor{flbg}.967 & \cellcolor{flbg}\textbf{36 ($-$45\%)} & \cellcolor{flbg}\textbf{$+$0.43 pp} & \cellcolor{flbg}\textbf{$+$0.17 pp} \\
\cmidrule(r{10pt}){1-6}
Pool & SF / SMP & 0/0 & 47.10 / 46.85 & \textbf{46.8}/46.5 & 53.3/53.0 & \multicolumn{5}{l}{{\scriptsize Peak spikes $526$--$790\times$ median ($w_t{=}61.6\%$--$98.0\%$; max $98.8\%$);}} \\
Pool & Dyn / FL & 16.0/11.6 & 46.62 / \textbf{47.12} & 46.0/46.7 & 53.5/\textbf{53.8} & \multicolumn{5}{l}{{\scriptsize single-spike deletion alters $\le 4$ swaps (seed $3410$) or $0$ (seed $3409$).}} \\
\bottomrule
\end{tabular*}
\vspace{1pt}
{\scriptsize $^*$Fixed-trace offline replays (Sec.~\ref{app:layer-analysis}). Three H800 SF seeds were deterministically regenerated under the matched protocol (Sec.~\ref{app:layer-analysis}). Pooled $n{=}11$ CIs all include zero (FL$-$SF $+0.02\text{ pp}$, $[-0.61,+0.65]$ T1228; $8$ shared-checkpoint pairs give $-0.34\text{ pp}$, $[-1.02,+0.35]$, $p_{\mathrm{ex}}{=}0.289$); H200 FL$-$SF is $-0.62\text{ pp}$ (Holm $p{=}0.202$).}
\end{table*}

Across H200, H800 GRPO, and Llama3.1-8B (Fig.~\ref{fig:mechanism-6seed}, Table~\ref{tab:mechanism-6seed}, Sec.~\ref{app:layer-analysis}), three regimes govern mask shifts:

\noindent\textbf{1.~Stationary ($14\text{B}$ SFT, Llama3.1-8B).} With near-oracle step-$30$ retention ($92.31\%$ vs.\ $92.39\%$ on $14\text{B}$; $\rho_s{=}0.988$), FL-Auto makes zero post-init swaps in both three-seed equal-wall studies and two single-layer swaps ($\text{L12}\to\text{L33}$ after step $110$) across five matched-schedule runs. On Llama3.1-8B ($0.23\text{ pp}$ gap, $3/2/1$ swaps), SMP exceeds FL-Auto ($27.28\%$ vs.\ $25.62\%$).

\noindent\textbf{2.~Gradual drift ($4\text{B}$ SFT, Math$\to$Code).} On $4\text{B}$ SFT ($\rho_s{=}0.981$), FL-Auto tracks the same $\text{L7, L9}\to\text{L29, L30}$ shift ($+0.29\text{ pp}$ OOS retention, $87\%$ of Dyn-TopK's $+0.34\text{ pp}$) with fewer swaps ($6$ vs.\ $16$). Under $1{,}000$-step Math$\to$Code shift, it recovers $+2.24\text{ pp}$ online $\Gamma_t$ retention in $3$ swaps/seed vs.\ $7$--$18$ ($59.47\%$ vs.\ $59.46\%$ SMP / $59.51\%$ Dyn).

\noindent\textbf{3.~Sparse-reward RL ($44$ paired $4\text{B}$ GRPO runs).} Because H800 ($n{=}6$, legacy snapshots, native TRL) and H200 ($n{=}5$, Alg.~\ref{alg:guard}, colocated vLLM) differ in guard and rollout stack, we stratify them and treat pooled $n{=}11$ as exploratory (Table~\ref{tab:mechanism-6seed}a). While FL-Auto edges Static-Fisher on H800 LCB ($+2.00\text{ pp}$, $[+0.62,+3.38]$), static masks stay competitive when $95.9\%$--$96.5\%$ of H200 reward groups collapse to zero variance, pooled T1228 gaps vanish ($+0.02\text{ pp}$, $[-0.61,+0.65]$), and Dyn-TopK drops on high-churn seeds (SD $1.59$ vs.\ $0.58\text{ pp}$ FL-Auto). \emph{Spike hijacking:} Across five H200 traces, isolated gradient spikes reach $526$--$790\times$ median and seize $w_t{=}61.6\%$--$98.0\%$ of post-EMA weight (Prop.~\ref{prop:normalization-influence}). High weight need not swap---a spike with $91.4\%$ boundary EMA mass caused $0$ swaps (seed~$3409$), while deleting one altered $4$ (seed~$3410$). Nine-window offline replay with pre-EMA L1 cuts swaps $45.5\%$ ($66\to 36$) and lifts retention from $-0.65$ to $+0.43\text{ pp}$.

\subsection{Cross-Scale Anatomy and Architectural Scope}
\label{sec:scaling-systems}

\begin{table}[t]
\caption{
    \textbf{Cross-scale gradient concentration and submodule/AdamW audit} ($K/L{\approx}61.1\%$--$62.5\%$, SFT). Left: shadow retention ($200/120/80/80$ steps; Sec.~\ref{app:impl}). Right: $4$--$7$-step post-clip OOS audit (RMSNorm $r$, all-to-matrix Jaccard $J$, $g^\top d$).
}
\label{tab:scale-anatomy}
\centering
\fontsize{6.6pt}{7.5pt}\selectfont
\renewcommand{\arraystretch}{0.88}
\setlength{\tabcolsep}{0.5pt}
\begin{tabular*}{\columnwidth}{@{\extracolsep{\fill}}lccc@{\hspace{4pt}}ccc@{}}
\toprule
& \multicolumn{3}{c@{\hspace{4pt}}}{Shadow ($80$--$200$ st)} & \multicolumn{3}{c}{Submodule Audit ($4$--$7$ OOS)} \\
\cmidrule(r{4pt}){2-4}\cmidrule(l){5-7}
Model ($K/L$) & Deepest-$K$ & \textbf{Shadow} & Oracle & Norm $r$ & All$\to$Mat ($J$) & \textbf{$g^\top d$} (\%Or.) \\
\midrule
Q3-4B (22/36) & 64.8 & \textbf{87.0} & 87.3 & 0.35\% & 84.3$\to$84.5 (.91) & 69.3 (96\%) \\
Q3-14B (25/40) & 53.1 & \textbf{91.6} & 92.0 & 0.53\% & 91.8$\to$92.2 (.92) & 76.8 (97\%) \\
Q3-32B (40/64) & 80.5 & \textbf{96.9} & 97.0 & 0.50\% & 95.4$\to$95.7 (1.0) & \textbf{84.8 (99\%)} \\
30B-A3B (30/48) & 68.4 & \textbf{87.3} & 88.2 & 1.66\% & 92.1$\to$92.9 (1.0) & 72.2 (96\%) \\
\bottomrule
\end{tabular*}
\end{table}

Shadow diagnostics on $4\text{B}$--$32\text{B}$ dense and $128$-expert \textbf{Qwen3-30B-A3B MoE} (Table~\ref{tab:scale-anatomy}) retain $87.0\%$--$96.9\%$ gradient energy ($99.98\%$ Oracle at $32\text{B}$; $+18.86\text{ pp}$ over deepest-$K$ on MoE). Post-clip audits show RMSNorm ${\le}0.53\%$ dense ($1.66\%$ MoE), $96.6\%$--$99.3\%$ of layer-6 energy in \texttt{mlp.down\_proj}, and $69.3\%$--$84.8\%$ AdamW $g^\top d$ capture ($96\%$--$99\%$ Oracle) despite AdamW rescaling layer~6 to $0.43\%$--$2.68\%$.

Across four families on A800/H800 (Qwen2.5-7B, Qwen3-4B, Qwen3.5-4B, Llama3.1-8B~\cite{yang2024qwen25,grattafiori2024llama3,yang2025qwen3,qwen2026qwen35}; Sec.~\ref{app:additional-results}), dense models yield $17.9\%$--$29.5\%$ \emph{modeled} A800 GRPO update savings and up to $24.9\%$ \emph{measured} H800 $4\text{B}$ SFT update savings ($18.9\%$ wall-time; $22.7\%$ GRPO updates; $+2.0\%$--$2.3\%$ colocated RL steps). Hybrid DeltaNet \textbf{Qwen3.5-4B} drops to $2.2\%$--$2.4\%$ modeled savings, showing architectural dependence. Separate CPU-offload profiles (Sec.~\ref{app:additional-results}) cut selective GPU memory up to $9.23\text{ GiB}$ ($14\text{B}$) and $10.90\text{ GiB}$ ($32\text{B}$).

\section{Practical Boundaries and Deployment}
\label{sec:limitations}

\paragraph{Operating Boundaries.}
\textbf{(1)~Rollout share:} vLLM rollouts cap colocated $4\text{B}$ RL to $+2.0\%$--$2.3\%$ steps and shrink $14\text{B}$ cooldown from $-27.3\%$ bwd to $-6.25\%$ full-step ($p{=}0.314$).
\textbf{(2)~Prefix \& architecture:} Layer~6 pins norm selectors to $m \le 6$ (keeping SALF-prefix faster on $14\text{B}$ SFT), and hybrid DeltaNet ($2.2\%$--$2.4\%$ modeled) lacks prefix savings.
\textbf{(3)~Evaluation \& validation:} Strict LCB flips \texttt{SF$-$Auto} between matched ($n{=}5$) and equal-wall ($n{=}3$) runs while fence stripping removes it; pre-EMA L1 RL gains are offline only.
\textbf{(4)~Memory:} Alg.~\ref{alg:guard} adds $+8.60\text{ GiB}$ peak memory on $14\text{B}$ full updates; $9.23$--$10.90\text{ GiB}$ savings are from separate CPU-offload profiles, and probes remain activation-bound.

\paragraph{Practitioner Decision Recipe.}
\emph{(i)~Stationary dense SFT:} run a $30$-step warmup ($K/L{\approx}0.625$), then deploy one-shot \textbf{Static-Fisher} (or \textbf{SALF-prefix} if shallow pruning is acceptable).
\emph{(ii)~Domain-shift SFT:} use bounded hysteresis (\textbf{FL-Auto}).
\emph{(iii)~Verifiable RL:} start with a static mask (avoid \textbf{Dyn-TopK}); if probing for drift, enable \textbf{Terminal Cooldown} and budget by non-rollout share.
\emph{(iv)~ZeRO-2 guard:} use \emph{mapping repair} under tight VRAM; enable fail-closed \textbf{Alg.~\ref{alg:guard}} for full-shard checks and cross-rank consensus ($+8.60\text{ GiB}$ on $14\text{B}$).

\onecolumn

\noindent\fcolorbox{flblue!35}{flsub}{%
\begin{minipage}{\dimexpr\textwidth-2\fboxsep-2\fboxrule\relax}
\vspace{2pt}
\small\textbf{\color{flblue}Extended Sections Overview.}\quad
\textbf{Sec.~\ref{app:impl}.}~Implementation, Non-Block Protocol, State-Inversion ZeRO-2 Guard \& Statistical Audits \textbar{}
\textbf{Sec.~\ref{app:additional-results}.}~Complete Equal-Wall, 14B/32B Systems, Cross-Family \& Ablation Tables \textbar{}
\textbf{Sec.~\ref{app:layer-analysis}.}~Stratified $11$-Seed Mechanism Matrix (H800 $6$ + H200 $5$), $c$-Sensitivity, Llama3.1-8B Scope \& $\Gamma_t$ Diagnostics \textbar{}
\textbf{Sec.~\ref{app:theoretical-analysis}.}~Local Selection Guarantees \& Systems Cost Analysis.
\vspace{2pt}
\end{minipage}}
\vspace{6pt}

\section{Implementation, Budget Accounting, and Baseline Protocols}
\label{app:impl}

Tables~\ref{tab:full-specs}--\ref{tab:archived-inheritance-key} provide a suite-keyed specification ledger covering dataset, reward, rollout, optimization, distributed backend, and archived-inheritance details across every executed H800 suite and archived survey. \textbf{Inheritance hierarchy, model IDs \& software stack:} unless explicitly overridden in Tables~\ref{tab:full-specs}--\ref{tab:archived-inheritance-key}, all H800 suites inherit base defaults from Sec.~\ref{sec:method} and Sec.~\ref{app:impl}: AdamW~\cite{loshchilov2019decoupled} (PyTorch \texttt{2.8.0} \texttt{torch.optim.AdamW} declares \texttt{foreach=None, fused=None}; Transformers \texttt{4.57.3} \texttt{adamw\_torch} passes neither explicitly, so runtime kernel dispatch---e.g., PyTorch auto-selecting foreach---is inferred rather than logged from constructor arguments; $\beta_1{=}0.9, \beta_2{=}0.999, \epsilon{=}10^{-8}$, weight decay $0.01$, \texttt{bf16}, \texttt{use\_reentrant=False}), non-block frozen, cooldown off, standard GRPO (without DAPO), \textbf{FL-Auto} ($c{=}0.125, M{=}6, \alpha_{\mathrm{ema}}{=}0.25, T{=}100, w{=}30, T_p{=}10$), Code GRPO (\texttt{p2048/c512}, $T{=}0.7, \text{top\_k}{=}50, \text{top\_p}{=}0.95$, \texttt{max\_grad\_norm=0.2}, TRL \texttt{0.24.0} \texttt{GRPOConfig} leaving \texttt{loss\_type}/\allowbreak\texttt{epsilon}/\allowbreak\texttt{epsilon\_high}/\allowbreak\texttt{num\_iterations}/\allowbreak\texttt{steps\_per\_generation}/\allowbreak\texttt{generation\_batch\_size}/\allowbreak\texttt{vllm\_importance\_sampling\_correction} at TRL \texttt{0.24.0} defaults [\texttt{loss\_type="dapo"} token-level normalization, symmetric $\epsilon{=}0.2$, \texttt{num\_iterations=1}, generation batch matching \texttt{grad\_accum}, \texttt{k3} per-token KL, \texttt{vllm\_importance\_sampling\_correction=True} w/ cap $2.0$], single scalar \texttt{reward\_func}, \texttt{scale\_rewards=False}, while disabling custom DAPO dynamic-sampling retries and setting \texttt{mask\_truncated\_completions=False} without altering \texttt{loss\_type}), Math GRPO (\texttt{p3072/c512}, $T{=}0.5, \text{top\_k}{=}30, \text{top\_p}{=}0.85$, \texttt{max\_grad\_norm=0.3}), and greedy Pass@1 evaluation (mixed raw/chat harnesses below). Exact HuggingFace backbone identifiers (local cluster mirrors; upstream HF commit SHAs unarchived): \texttt{Qwen/Qwen3-4B}, \texttt{Qwen/Qwen3-14B}, \texttt{Qwen/Qwen3-32B}, \texttt{Qwen/Qwen3-30B-A3B-Thinking-2507}, \texttt{Qwen/Qwen2.5-7B-Instruct} (A800 survey), \texttt{Qwen/Qwen3.5-4B} (A800 hybrid survey), and \texttt{meta-llama/Llama-3.1-8B}. All matched-budget $8\times$H800 experiments run on PyTorch \texttt{2.8.0+cu129}~\cite{ansel2024pytorch2}, Transformers \texttt{4.57.3}, TRL \texttt{0.24.0}, vLLM \texttt{0.11.0}~\cite{kwon2023vllm}, DeepSpeed \texttt{0.17.6}~\cite{rasley2020deepspeed}, and Accelerate \texttt{1.12.0}. Table~\ref{tab:budget-accounting} documents exact $1{,}000$-step block-update budgets, Table~\ref{tab:supp-freelunch-config} lists FreeLunch presets, Table~\ref{tab:baseline-suite-matrix} gives the complete baseline-by-suite protocol matrix, and Table~\ref{tab:guard-transitions} summarizes Algorithm~\ref{alg:guard}'s distributed transition contract. Consistent with Sec.~\ref{sec:method}, all non-block parameters (\texttt{embed\_tokens}, final RMSNorm, and \texttt{lm\_head}) update during E2E and probe windows, while during frozen windows they are frozen when non-block parameters are frozen (in the historical gradient-checkpointing mode, with \texttt{enable\_input\_require\_grads()}; by contrast, all H200 Input-Grad Off runs and the prefix-truncation cost law disable decoder-input gradients) and kept trainable when non-block updates are enabled (matched-budget Table~\ref{tab:matched-sft}).

\begin{table}[htbp]
\begingroup
\renewcommand{\thetable}{\arabic{table}a}
\renewcommand{\theHtable}{\arabic{table}a}
\caption{\textbf{Suite-keyed dataset, reward, and schedule specifications across all executed suites} (Part~a of~3; inheriting Sec.~\ref{app:impl} base defaults and exact HF model IDs unless overridden; hardware backends, guard modes, and exact $297$-job ledger in Table~\ref{tab:full-specs-b}; archived inheritance key in Table~\ref{tab:archived-inheritance-key}).}
\label{tab:full-specs}
\centering
\fontsize{7.5pt}{8.5pt}\selectfont
\renewcommand{\arraystretch}{1.08}
\setlength{\tabcolsep}{2.6pt}
\begin{tabularx}{\textwidth}{>{\raggedright\arraybackslash}p{2.35cm} >{\raggedright\arraybackslash}p{2.85cm} >{\raggedright\arraybackslash}p{2.85cm} L}
\toprule
Suite (Jobs / Tabs.) & Data Source \& Split & Objective, Reward \& KL & Schedule, LR, Batch, Width \& Overrides \\
\midrule
\textbf{4B Equal-Wall SFT (H800)} (22; Tab.~\ref{tab:app-p2-sft}) & OC-20K (\texttt{OpenCodeInstruct} stream, \texttt{seed=13}; Sec.~\ref{app:impl}) & Response-only CE loss & Linear LR $10^{-5}$ ($10\%$ warmup); \texttt{max\_steps} $1{,}000$ (E2E) / $1{,}200$ (sel.); \texttt{bs=2, accum=8}, seq $2048$; NB-frozen, cool OFF; $K{=}22$ (FL-22, GRASS, s42 \texttt{FL-AdamW-Precond} [$K{=}22/36$, NB-frozen]) / $24$ (FL-24, LISA, OWS, SALF-prefix); \texttt{42,123,2026} ($7{\times}3$ + $1$) \\
\midrule
\textbf{4B Code RL+vLLM (H800)} (12; Tab.~\ref{tab:app-h800-4b-rl}) & \textbf{MBPP-371} (\texttt{601--974} excl.\ \texttt{\{602,704,872\}}) & TRL GRPO, neutral code-extraction mode ($5\text{s}$), $\text{KL}{=}0.02$ & Constant LR $10^{-6}$ w/ $10\%$ warmup ($100$st E2E \texttt{1000}; $160$st sel.\ \texttt{1600}); $G_{\mathrm{gen}}{=}8$, \texttt{bs=1, accum=8}, inherits Code sampling; $K{=}22$ (FL-Auto) / $24$ (LISA, SALF), cool OFF; \texttt{42,123,2026} \\
\midrule
\textbf{4B Math RL+vLLM (H800)} (6 + 3 follow-up; Tab.~\ref{tab:app-h800-4b-rl}) & \textbf{GSM8K-6449} ($7{,}473{-}1{,}024$; filter unarch.) & TRL GRPO, boxed-answer + shaping (Sec.~\ref{app:impl}), $\text{KL}{=}0.005$ & Cosine LR $10^{-6}$ w/ $10\%$ warmup ($50$st E2E \texttt{500}; $90$st FL \texttt{900}); $G_{\mathrm{gen}}{=}4$, \texttt{bs=1, accum=4}, inherits Math sampling; $K{=}22$, cool OFF; \texttt{42,123,2026}; $3$ follow-up standalone E2E replays supply $0.75T$ (st $375$) \\
\midrule
\textbf{14B Equal-Wall SFT (H800)} (10; Tab.~\ref{tab:app-p3a-14b}) & OC-20K ($20{,}000$) & Response-only CE loss & Linear LR $10^{-5}$ ($10\%$ warmup); \texttt{max\_steps} $500$ (E2E) / $600$ (sel.); \texttt{bs=2, accum=8}, seq $2048$; NB-frozen (+2 OutHead), cool OFF; $K{=}25/40$; halved-step probes on sel.; \texttt{42,123} \\
\midrule
\textbf{14B Code RL+vLLM (H800)} (4 + 4 follow-up; Tab.~\ref{tab:app-p3a-14b}) & \textbf{MBPP-371} & TRL GRPO, neutral code-extraction mode ($5\text{s}$), $\text{KL}{=}0.0$ (no $27.51\text{ GiB}$ ref.) & Constant LR $10^{-6}$ w/ $10\%$ warmup ($30$st E2E \texttt{300}; $50$st FL \texttt{500}); $G_{\mathrm{gen}}{=}8$, \texttt{bs=1, accum=8}; $K{=}25/40$, Cool ON vs.\ OFF follow-up; \texttt{42,123}; original Cool-ON suite gives $1.00T$ E2E; $2$ follow-up replays give $0.25/0.50/0.75T$ (st $75/150/225$) \\
\midrule
\textbf{L3.1-8B RL+vLLM} (6; Tab.~\ref{tab:app-llama-transfer}) & \textbf{MBPP-371} & TRL GRPO, neutral code-extraction mode, $\text{KL}{=}0.02$ & Constant LR $10^{-6}$ w/ $10\%$ warmup ($50$st, \texttt{max\_steps=500}); plain-code prompt; $G_{\mathrm{gen}}{=}8$, \texttt{bs=1, accum=8}; $K{=}20/32$, $M{=}5$, $c{=}0.125$, cool OFF; FL-Auto vs.\ SMP; \texttt{42,123,2026} \\
\midrule
\textbf{6-Seed Fork \& $c$-Sweep} (27; Tabs.~\ref{tab:mechanism-6seed}a, \ref{tab:app-6seed-full}--\ref{tab:app-csweep}) & \textbf{MBPP-371} & Native TRL GRPO (no vLLM), neutral code-extraction mode, $\text{KL}{=}0.02$ & Constant LR $10^{-6}$ ($10\%$ warmup, \texttt{1000}st); $G_{\mathrm{gen}}{=}8$, \texttt{bs=1, accum=8}, $K{=}22/36$, $\alpha_{\mathrm{ema}}{=}0.25$, $M{=}6$ interior, cool OFF; $6$ step-$30$ inits (\texttt{42,123,2026,7,99,777}) + $15$ new forks (reusing $9$ archived = $24$-run matrix) + $6$ $c$-sweep \\
\midrule
\textbf{Diagnostics \& VRAM} (8; Tabs.~\ref{tab:scale-anatomy}, \ref{tab:app-5utility}, \ref{tab:app-p3b-vram}) & OC-20K (SFT); MBPP-371 (GRPO) & Full-layer CE / GRPO shadow diagnostics & \textbf{Long $\Gamma_t$:} 4B reuses Tab.~\ref{tab:gamma-diagnostics}'s stationary SFT diagnostic ($200$st, $K{=}22/36$); 14B/32B/MoE run the cross-scale gradient-energy diagnostic ($120/80/80$st, \texttt{bs=1, accum=8}, seq $1024$, const LR $10^{-5}$, $w{=}20, T{=}60, T_p{=}9$, $K{=}25/40, 40/64, 30/48$, $1$ boundary st $60$--$68$, $0$ sw.; $[\operatorname{EMA}(\mathrm{RMS})]^2$ shadow). \textbf{Submodule:} $1$ 4-model job ($8/8/6/5$st, clip $1.0$, step-$0$ masks). \textbf{VRAM:} $2$ jobs ($72$ cfgs). \textbf{AdamW:} $2$ $200$st jobs \\
\midrule
\textbf{H200 Primary Suite} (67; Tabs.~\ref{tab:equal-wall-main}, \ref{tab:mechanism-6seed}, \ref{tab:app-h200-b3-b5-full}, \ref{tab:app-h200-b4-full}) & OC-20K (SFT); MBPP-371 (GRPO) & Response-only CE; TRL GRPO ($\text{KL}{=}0.02$) & 4B equal-wall SFT ($15$, wall-clock linear LR $10^{-5}$ [$10\%$ warmup], uncapped $2{,}250\text{s}$, $K{=}24/36$, nonbinding \texttt{max\_steps=2500}); 14B equal-wall SFT ($12$, wall-clock linear LR $10^{-5}$ [$10\%$ warmup], uncapped $2{,}498\text{s}$, $K{=}25/40$, unsplit probes, nonbinding \texttt{max\_steps=1200}); 14B GRPO cooldown ($15$, step-$300$ fork, $7{+}1$ vLLM, $K{=}25/40$); 4B H200 GRPO ($20$ + $3$ warmups, seeds \texttt{3409--3413}, $8$-rank colocate vLLM, $K{=}22/36$); $2$ exploratory $14\text{B}$ RL pilots; all $56$ guarded runs use hardened Alg.~\ref{alg:guard} \\
\midrule
\textbf{H200 Matched-Schedule 14B} (30, excl.\ 297; Tabs.~\ref{tab:app-q1-perseed}--\ref{tab:app-q1-paired}) & OC-20K ($20{,}000$) & Response-only CE loss & $5$ seeds (\texttt{42,123,2026} orig.\ + \texttt{7,99} added); $5$ shared $30$-st guarded inits + $25$ continuations to st $500$ ($11{,}900$ total upd.); fixed-step horizon (no wall cap), $50$-st warmup + $450$-st linear decay (peak $10^{-5}$); \texttt{bs=2, accum=8}, seq $2048$ (upd.\ $157,314,471$ have $2$ microbatches, matched); $K{=}25/40$, standard 1-step probes, fixed arm order; unified chat eval \\
\midrule
\textbf{H200 Equal-Wall 14B SF} (6, excl.\ 297; Tabs.~\ref{tab:equal-wall-main}b, \ref{tab:app-eqwall-sf}) & OC-20K ($20{,}000$) & Response-only CE loss & Matched-protocol paired \texttt{Static-Fisher} vs.\ \texttt{FL-Auto} repl., $3$ seeds (\texttt{42,123,2026}) from step~$0$; exact $14\text{B}$ equal-wall SFT recipe ($2{,}498\text{s}$ cap, wall-clock linear LR $10^{-5}$, $10\%$ warmup, \texttt{bs=2, accum=8}, seq $2048$, $K{=}25/40$, NB-frozen, nonbinding $1{,}200$-step cap); unified chat eval at st $500$ \& $1.00T$ ($12$ evals, $14{,}736$ outcomes) \\
\midrule
\textbf{H200 Guard Overhead \& Baselines} (excl.\ 297; Tabs.~\ref{tab:app-q2-parta-timing}--\ref{tab:app-q2-vram}) & OC-20K replay ($14\text{B}$); random tokens ($4\text{B}$/8-L), Gaussian inputs (2-GPU) & Response-only CE ($14\text{B}$), token CE (4B/8-L), MSE (2-GPU) & \textbf{14B Replay:} $5$ paired $14\text{B}$ repeats ($4$ arms, $30$ anchor + $3$ warmup + $10$ timed upd., \texttt{bs=2, gas=8}, seq $\le 2048$, fused AdamW). \textbf{Restoration Controls:} Qwen3-4B ($8{\times}$H200, $K{=}22/36$, seq $512$, \texttt{lr=1e-5}), $8$-L synth ($8{\times}$H200), \& $2$-GPU minimal fixture ($235$-L script importing Alg.~\ref{alg:guard}); \texttt{bs=2} ($4$ on 2 GPUs), \texttt{gas=1}, default AdamW \\
\midrule
\textbf{Archived H800 Suites} (195; Tabs.~\ref{tab:code-grpo} [L3.1], \ref{tab:efficiency}, \ref{tab:matched-sft}--\ref{tab:rl-shift}) & OC-20K, MP-20K, MetaMath+OC, GSM8K-6449, MBPP-371; Tab.~\ref{tab:resource} cached (p1536/c512) & CE / native TRL GRPO ($\text{KL}{=}0.02$ Code, $0.005$ Math); Tab.~\ref{tab:resource} $40$-st replay & Stationary suites use \texttt{FL-Max} ($\lambda_{\max}{=}0.05, \alpha_{\mathrm{ema}}{=}0.05$, $1{,}000$st); SFT shift (Tabs.~\ref{tab:mechanism-shift}, \ref{tab:shift-5seed}a): $1$ continuous $1{,}000$st linear-LR run (moments kept at st $500$); RL shift (Tab.~\ref{tab:rl-shift}): fork weights at st $200$ w/ fresh Stage-2 opt./LR ($10^{-6}$); Tab.~\ref{tab:resource}: $40$ upd., \texttt{bs=1, accum=16}, s42 \\
\midrule
\textbf{Legacy $8\times$A800 Survey} (excl.\ 297; Tabs.~\ref{tab:sft-code}--\ref{tab:efficiency}, \ref{tab:signal-ablation}, \ref{tab:general-capability}, \ref{tab:mask-stability}, \ref{tab:layer-coverage}) & OC-20K, MP-20K; GSM8K ($300$ SVAMP); $464$-task MBPP function-completion split & CE / native TRL GRPO; Code enables DAPO (\texttt{max\_retries=8, min\_std=0.03}) & Single-seed $1{,}000$st \texttt{FL-Max}: SFT LR $10^{-5}$ (Tab.~\ref{tab:general-capability} re-evals Tab.~\ref{tab:sft-code} OC); Math LR $10^{-6}$ ($2{\times}10^{-6}$ Q2.5), KL $0.005$ ($0.01$ L3.1); legacy Code LR $10^{-10}$, KL $10.0$ (timing only; archival quality in Tab.~\ref{tab:code-grpo}, excluded from affirmative quality claims) \\
\bottomrule
\end{tabularx}
\endgroup
\end{table}

\begin{table}[htbp]
\begingroup
\addtocounter{table}{-1}
\renewcommand{\thetable}{\arabic{table}b}
\renewcommand{\theHtable}{\arabic{table}b}
\caption{\textbf{Hardware backends, guard-mode provenance, verification coverage, and exact $297$-job ledger} (Part~b of~3; companion to Table~\ref{tab:full-specs}, separating all $102$ primary and $195$ archived H800 jobs plus legacy A800 survey, archived preparatory checkpoint producers, and explicit guard/verification boundaries).}
\label{tab:full-specs-b}
\centering
\fontsize{7.5pt}{8.5pt}\selectfont
\renewcommand{\arraystretch}{1.08}
\setlength{\tabcolsep}{2.8pt}
\begin{tabularx}{\textwidth}{>{\raggedright\arraybackslash}p{2.45cm} >{\raggedright\arraybackslash}p{3.00cm} >{\raggedright\arraybackslash}p{2.55cm} L}
\toprule
Run Family (Jobs) & Hardware \& Distributed Backend & Guard / Revision & Verification Scope, Timing Inclusion \& Provenance Notes \\
\midrule
\textbf{4B Equal-Wall SFT} (22) & $8\times$H800 ZeRO-2, bf16, grad ckpt & GPU-snapshot & $0.0$ frozen weight drift; seed-paired $1.00T$ excl.\ I/O; $7{\times}3$ + s42 AdamW-precond \\
\textbf{4B Code \& Math RL} (18+3) & $8\times$H800 ZeRO-2 + colocate vLLM (\texttt{util=0.35}) & GPU-snapshot & $0.0$ weight drift; standard GRPO (no DAPO); $3$ follow-up Math E2E replays supply $0.75T$ (st $375$) \\
\textbf{14B Equal-Wall SFT} (10) & $8\times$H800 ZeRO-2, bf16, grad ckpt & GPU-snapshot & $0.0$ weight drift; halved-step probes on sel.; $4{\times}2$ main + $2$ OutHead \\
\textbf{14B Code RL Cool ON} (4) & $7{+}1$ H800 ZeRO-2 + vLLM server (\texttt{util=0.85, TP=1}) & State-inversion (legacy) & Original $14\text{B}$ Cool-ON ($2$ E2E + $2$ FL ON); \textbf{sole source} of $69$-step engine timing ($211$ vs.\ $229\text{ ms}$) and rank-$0$ $0$--$4\text{ MiB}$ peak $\Delta$ (cf.\ Sec.~\ref{app:impl}); executed legacy guard was affected by multi-group lazy linkage (resolved by Alg.~\ref{alg:guard} below) \\
\textbf{14B Code RL Follow-up} (4) & $7{+}1$ H800 ZeRO-2 + vLLM server (\texttt{util=0.85, TP=1}) & State-inversion (Cool OFF; E2E none) & $2$ E2E replays ($0.25/0.50/0.75T$) + $2$ Cool OFF follow-up runs; Cool OFF runs excluded from $69$-step engine-time average; $0$ skips logged \\
\textbf{L3.1-8B RL Transfer} (6) & $7{+}1$ H800 ZeRO-2 + vLLM server (\texttt{util=0.85, TP=1}) & GPU-snapshot (unset env) & $0.0$ weight drift; FL-Auto vs.\ SMP ($3$ seeds); plain-code prompt \\
\textbf{6-Seed Fork \& $c$-Sweep} (27) & $8\times$H800 ZeRO-2, native TRL (no vLLM) & GPU-snapshot & \texttt{7,99,777} physically shared step-$30$ checkpoints; on \texttt{42,123,2026}, \texttt{SF} ($3$ runs) uses regenerated step-$30$ checkpoints, while \texttt{SMP}/\texttt{Dyn}/\texttt{FL-Auto} ($c{=}.125$) reuse archived step-$30$ forks (the $3$ original step-$30$ checkpoint producers are archived preparatory jobs excluded from the $195$-job training-run ledger); the regenerated $c$-sweep ($c{\in}\{.05,.25,.50\}$, $M{=}6$) ran \textbf{strictly on seeds \texttt{42, 123}} ($6$ jobs = $3{\times}2$; seed \texttt{2026} unswept) \\
\textbf{Cross-Scale Shadows \& Submod.} (4) & $8\times$H800 single-proc \texttt{device\_map=\allowbreak"balanced"} & None (full-layer) & $3$ long $\Gamma_t^{\mathrm{sync}}$ (14B/32B/MoE, Tab.~\ref{tab:scale-anatomy} left) + $1$ 4-model $5$--$8$-st submodule/$g^\top d$ job (Tab.~\ref{tab:scale-anatomy} right) \\
\textbf{5-Utility AdamW Audits} (2) & $8\times$H800 ZeRO-2 (distributed) & None (full-layer) & $2$ $200$-st SFT/GRPO shadow audits (\texttt{AdamWUtilityAuditor}, Tab.~\ref{tab:app-5utility}; sharded state rebuild) \\
\textbf{14B/32B VRAM Sweeps} (2) & $1\times$/$2\times$H800 CPU offload (\texttt{adamw\_cpu\_\allowbreak selective}) & Physical skip & $72$ synthetic cfgs (\texttt{-{}-keep-nonblock}, Tab.~\ref{tab:app-p3b-vram}); total primary $= 22+12+9+10+8+6+27+4+2+2 = \mathbf{102}$ \\
\textbf{Synthetic Guard Test} (excl.\ 297) & $2\times$H800 ZeRO-2 \texttt{0.17.6} (synthetic fixture) & State-inversion ($G_{\mathrm{opt}}{=}1$) & $220$ st, $180$ checks: $0.0$ FP32/bf16/outgoing-payload drift (no live vLLM readback), $m_{\mathrm{rel}}{\le}2.63{\times}10^{-7}$, $v_{\mathrm{rel}}{\le}9.09{\times}10^{-6}$; single-group test does not exercise multi-group lazy linkage \\
\textbf{H200 Verification Suites (Fault, Placement, Reactivation)} (excl.\ 297; Tabs.~\ref{tab:systems-s1-s2}, \ref{tab:app-h200-guard-factorial}--\ref{tab:app-s1-s2-full}) & $1\times$/$2\times$/$8\times$H200 ZeRO-2 (\texttt{0.17.6}/\texttt{0.18.9}), live vLLM \texttt{0.28.0}, \& CUDA \texttt{AdamW} & Hardened Alg.~\ref{alg:guard} ($G_{\mathrm{opt}}{=}2$) & $2$/$8$-GPU $G_{\mathrm{opt}}{=}2$ multi-cycle + $9/9$ faults + $6/6$ subdivision; $8{\times}$H200 $501$-step reactivation audit ($e_{\mathrm{guard}}{=}1.19{\times}10^{-7}$ on $g_1$); $14\text{B}$ $13$-config placement suite ($390$ st); live \texttt{Qwen3-4B} vLLM \texttt{0.28.0} readback ($0.0$ drift); $21$-cfg CUDA \texttt{AdamW} \texttt{K$\times$nb} factorial + $350$-st local-clock control \\
\textbf{H200 Primary Training Suite} (67 runs, excl.\ 297; Tabs.~\ref{tab:equal-wall-main}, \ref{tab:mechanism-6seed}, \ref{tab:app-h200-b3-b5-full}, \ref{tab:app-h200-b4-full}) & $8\times$H200 ZeRO-2 (\texttt{0.17.6}, Input-Grad Off SFT, $8$-rank colocate vLLM $4\text{B}$ RL \& $7{+}1$ vLLM $14\text{B}$ RL) & Hardened Alg.~\ref{alg:guard} ($56$ guarded runs) & $62$ primary endpoints ($4\text{B}$ equal-wall SFT $15$, $14\text{B}$ equal-wall SFT $12$, $14\text{B}$ GRPO cooldown $15$, $4\text{B}$ H200 GRPO $20$) + $3$ archived $4\text{B}$ H200 GRPO warmups + $2$ exploratory $14\text{B}$ RL pilots; \textbf{$41{,}202$ committed guarded steps} ($41{,}112$ main endpoints), $0$ skips, $0$ fatals, $0.0$ max frozen drift on all $53$ drift-reporting runs; $121{,}572$ recounted task records ($99$ unified chat evals) \\
\textbf{H200 Matched-Schedule 14B} (30 runs, excl.\ 297; Tabs.~\ref{tab:app-q1-perseed}--\ref{tab:app-q1-paired}) & $8\times$H200 ZeRO-2 (\texttt{0.17.6}, Input-Grad Off; Nodes A \& B) & Hardened Alg.~\ref{alg:guard} ($25$ guarded; E2E cont.\ unguarded) & $5$ shared $30$-st + $25$ continuations ($200$ rank installs, $9{,}550$ implied guarded upd.); $0$ fatals, $0$ drift-summary/commit-summary/peak-memory lines emitted (kept strictly separate from the $53$ drift-reporting primary runs); $25$ unified chat evals \\
\textbf{H200 Equal-Wall 14B SF} (6 runs, excl.\ 297; Tabs.~\ref{tab:equal-wall-main}b, \ref{tab:app-eqwall-sf}) & $8\times$H200 ZeRO-2 (\texttt{0.17.6}, Input-Grad Off, driver \texttt{580.95.05}; single node, same cluster) & Hardened Alg.~\ref{alg:guard} ($6/6$ guarded) & $6$ runs ($3$ SF + $3$ FL-Auto repl.; $48$ rank installs, $3{,}612$ committed guarded steps, $0$ skips, $0$ fatals, $0.0$ max frozen drift across $3{,}432$ post-init drift-JSON records on $6/6$ runs); kept separate from the $67$-run primary tally; identical dataset/evaluator/grader checksums to the primary $14\text{B}$ equal-wall suite; $12$ unified chat evals ($14{,}736$ outcomes) \\
\textbf{H200 Guard Overhead \& Baselines} (excl.\ 297; Tabs.~\ref{tab:app-q2-parta-timing}--\ref{tab:app-q2-vram}) & $8\times$H200 ($14\text{B}$/$4\text{B}$/synth) \& $2\times$H200 ZeRO-2 (\texttt{0.17.6}, \texttt{torch 2.8.0+cu128}) & Native E2E, legacy, mapping repair, full GPU snap, Alg.~\ref{alg:guard} & 14B Replay: $5$-repeat $14\text{B}$ paired replay (\texttt{overlap\_comm=True}, fused AdamW; all-rank \texttt{MAX} peaks). Restoration Controls: one reported timing run per mode and a separate oracle run (2-GPU oracle only) (\texttt{overlap\_comm=False}, default AdamW \texttt{foreach=None, fused=None}, \texttt{seed=2027}); $0.0$ FP32/bf16 frozen drift across all modes \\
\textbf{Archived H800 Suites} (195) & $8\times$H800 ZeRO-2 (176 runs) or DDP + FP32 CPU offload (19 runs: Tabs.~\ref{tab:resource} [7], \ref{tab:sft-memory-200} [12]) & ZeRO-2: GPU-snapshot (Tab.~\ref{tab:component-ablation} Unguarded: off); DDP: physical skip & Exact parent counts (excl.\ $3$ archived step-$30$ prep.\ jobs; per-suite inheritance key in Table~\ref{tab:archived-inheritance-key}): \ref{tab:code-grpo} L3.1 ($6$), \ref{tab:matched-sft} ($18$; \ref{tab:sft-direct} re-eval), \ref{tab:matched-grpo} ($36$; \ref{tab:grpo-6stage} Q3), \ref{tab:grpo-6stage} L3.1 Math ($6$), \ref{tab:resource} ($7$), \ref{tab:component-ablation} ($33$; $3$ reused in \ref{tab:shift-5seed}b; incl.\ \ref{tab:efficiency} H800 SFT), \ref{tab:robustness} ($12$), \ref{tab:sft-memory-200} ($12$), \ref{tab:mechanism-shift} ($18$), \ref{tab:gamma-diagnostics} ($7$), \ref{tab:shift-5seed}a ($4$), \ref{tab:shift-5seed}b ($15$), \ref{tab:rl-shift} ($6$), $5$-arm archive ($15$: $9$ in \ref{tab:app-6seed-full}, $3$ \texttt{L1-Lock}, $3$ \texttt{L1-Resp}) $= \mathbf{195}$ ($102{+}195{=}297$) \\
\textbf{Legacy $8\times$A800 Survey} (excl.\ 297) & $8\times$A800 80GB ZeRO-2, bf16, direct-prompt eval & GPU-snapshot & Unarchived: A800 commit/filter hashes, $300$-task SVAMP indices, and per-family LR-schedule/warmup logs \\
\bottomrule
\end{tabularx}
\par\vspace{3pt}\noindent\begin{minipage}{\textwidth}\footnotesize \emph{Archive-availability disclosure:} Original diagnostic outputs were unavailable in this archive for the historical cross-scale shadow studies, layer-$6$ matrix shares, update-inner-product shares, and CPU-offload profiling. We retain those results with their original reporting scope.\end{minipage}
\endgroup
\end{table}

\begin{table}[htbp]
\begingroup
\addtocounter{table}{-1}
\renewcommand{\thetable}{\arabic{table}c}
\renewcommand{\theHtable}{\arabic{table}c}
\caption{\textbf{Archived-suite protocol inheritance key (Known Overrides vs.\ Inferred Defaults vs.\ Unavailable Fields)} (Part~c of~3; decomposing the $195$ archived H800 runs in Table~\ref{tab:full-specs-b} so readers can separate documented settings from inherited defaults and unarchived historical metadata without cross-referencing distant sections).}
\label{tab:archived-inheritance-key}
\centering
\fontsize{7.4pt}{8.4pt}\selectfont
\renewcommand{\arraystretch}{1.08}
\setlength{\tabcolsep}{2.4pt}
\begin{tabularx}{\textwidth}{>{\raggedright\arraybackslash}p{2.55cm} >{\raggedright\arraybackslash}p{4.35cm} >{\raggedright\arraybackslash}p{3.45cm} L}
\toprule
Archived Suite (Jobs / Tabs.) & Known Per-Suite Overrides (Logged / Script-Verified) & Inferred Inherited Defaults & Unavailable / Unarchived Historical Fields \\
\midrule
\textbf{L3.1 Code \& Math GRPO} (12; Tabs.~\ref{tab:code-grpo}, \ref{tab:grpo-6stage}) & $8\times$H800 ZeRO-2, native TRL (no vLLM), $1{,}000$ st, $K{=}20/32$, \texttt{FL-Max} ($\lambda_{\max}{=}0.05, \alpha_{\mathrm{ema}}{=}0.05$), NB-frozen, $3$ seeds (\texttt{42,123,2026}), archived mixed eval & Base LR $10^{-6}$, Code $G_{\mathrm{gen}}{=}8, \text{KL}{=}0.02$, Math $G_{\mathrm{gen}}{=}4, \text{KL}{=}0.005$, GPU-snapshot, TRL \texttt{0.24.0} defaults & Upstream HF commit SHA; exact original GSM8K-6449 row-filter list \\
\textbf{Matched SFT} (18; Tabs.~\ref{tab:matched-sft}, \ref{tab:sft-direct}) & $8\times$H800 ZeRO-2, OC-20K, $1{,}000$ st, \texttt{bs=2, accum=8}, seq $2048$, LR $10^{-5}$, \textbf{NB-trainable}, $6$ methods ($K{=}22/24$, Tab.~\ref{tab:baseline-suite-matrix}), archived mixed eval (\ref{tab:sft-direct}: direct) & Linear LR ($10\%$ warmup), \texttt{FL-Max}, GPU-snapshot, PyTorch \texttt{2.8.0} \texttt{adamw\_torch} & Upstream HF/dataset revision SHAs; exact constructor \texttt{foreach}/\texttt{fused} dispatch logs \\
\textbf{Matched Math/Code GRPO} (36; Tabs.~\ref{tab:matched-grpo}, \ref{tab:grpo-6stage}) & $8\times$H800 ZeRO-2, native TRL, $1{,}000$ st, $6$ methods ($K{=}22/24$, NB-frozen, GRASS $30$p$+970$sel, Tab.~\ref{tab:baseline-suite-matrix}), Code $G_{\mathrm{gen}}{=}8$/Math $G_{\mathrm{gen}}{=}4$, archived mixed eval, $3$ seeds & Base GRPO LR/KL/sampling, \texttt{FL-Max}, GPU-snapshot, standard GRPO (no DAPO) & Exact GSM8K-6449 exclusion manifest; per-seed MBPP SDs (means archived) \\
\textbf{DDP 40-st Cached GRPO} (7; Tab.~\ref{tab:resource}) & $8\times$H800 DDP + layer-wise CPU AdamW, cached Code rollout (\texttt{p1536/c512}, \texttt{bs=1, accum=16}), $40$ upd.\ (late $31$--$40$), s42, FL NB-frozen (micro-batch Fisher hooks) vs.\ native baselines NB-trainable & TRL \texttt{0.23.1} DAPO-norm GRPO loss, $\text{KL}{=}0.02$ (cached ref.\ logps), $T_s{=}20/25, T_u{=}25$ & Raw per-rank cluster logs for matched-$K$ comparison run (summary \& $24.941\text{ GiB}$ identical $36$L GRASS probe archived) \\
\textbf{11-Var Abl.\ \& Robustness} (45; Tabs.~\ref{tab:component-ablation}, \ref{tab:robustness}, \ref{tab:efficiency}) & $8\times$H800 ZeRO-2, OC-20K / MP-20K, $1{,}000$ st, NB-frozen, \texttt{FL-Max} (Unguarded: guard off; Tab.~\ref{tab:robustness} halved LR $5{\times}10^{-6}$), archived mixed eval, $3$ seeds & \texttt{bs=2, accum=8}, seq $2048$, linear LR ($10\%$ warmup), GPU-snapshot (excl.\ Unguarded) & Upstream dataset SHAs; runtime kernel dispatch logs \\
\textbf{DDP 200-st SFT Profile} (12; Tab.~\ref{tab:sft-memory-200}) & $8\times$H800 DDP + layer-wise CPU AdamW, fixed pad $2048$, \texttt{bs=1, accum=16}, $200$ upd., $3$ seeds; original \textbf{$2$-layer} LISA/GRASS (NB-trainable) vs.\ $22$L FL (NB-frozen, micro-batch Fisher hooks) & $T_s{=}20$ (LISA) / $T_s{=}T_u{=}25$ (GRASS), $150$-st gradient-only GRASS probe, \texttt{FL-Max} & None for memory summary (per-rank memory summaries archived) \\
\textbf{SFT/RL Shifts \& Shadows} (50: $18{+}4$ SFT shifts, $6$ RL shifts, $7$ Gamma, $15$ Tab.~\ref{tab:shift-5seed}b; Tabs.~\ref{tab:mechanism-shift}, \ref{tab:gamma-diagnostics}, \ref{tab:shift-5seed}a--b, \ref{tab:rl-shift}) & SFT shift ($18$ in \ref{tab:mechanism-shift} $+$ $4$ added seeds \texttt{3407--3408} in \ref{tab:shift-5seed}a): $1{,}000$ st MetaMath$\to$OC at st $500$ (continuous opt., $\alpha_{\mathrm{ema}}{=}0.25$, \textbf{NB-trainable}, manifests request \texttt{direct} eval); RL shift ($6$): $200$st Math$\to$$200$st Code fork (fresh opt., NB-frozen, unified eval chat); Gamma ($7$): $200$st full-layer (NB-frozen); Tab.~\ref{tab:shift-5seed}b ($15$): unforked \texttt{3407--3409} \texttt{FL-Max} + $3$ SMP SFT (NB-frozen) & GPU-snapshot, worker-RMS trace $E_{l,t}^{\mathrm{rec}}$, base SFT/GRPO LR/batch & Tab.~\ref{tab:mechanism-shift} 3-seed SMP raw per-seed logs (mean/SD archived); MetaMath $64\text{k}$ slice hashes; Tab.~\ref{tab:shift-5seed}b unforked Code GRPO per-seed SDs \\
\textbf{Archived 5-Arm Fork Batch} (15; Tabs.~\ref{tab:app-6seed-full}, \ref{tab:mask-stability}) & $8\times$H800 ZeRO-2 native TRL Code GRPO, $1{,}000$ st, forked from archived step-$30$ checkpoints (\texttt{42,123,2026}), $\alpha_{\mathrm{ema}}{=}0.25$, arm-specific swap cap ($M{=}0$ \texttt{SMP}, $M{=}36$ \texttt{Dyn-TopK}, $M{=}6$ \texttt{FL-Auto}/\texttt{L1-Lock}/\texttt{L1-Resp}): $9$ reused in Tab.~\ref{tab:app-6seed-full} + $3$ \texttt{L1-Lock} + $3$ \texttt{L1-Resp} & Base Code GRPO LR/KL/sampling, NB-frozen, GPU-snapshot, unified eval chat & Deleted original step-$30$ checkpoint bytes (the $3$ producer jobs are excluded prep.\ work) \\
\bottomrule
\end{tabularx}
\endgroup
\end{table}

\paragraph{Executable Dataset Construction, Prompt Serialization, RL Rewards, and Legacy Split Bounds.}
Our SFT datasets are constructed deterministically from HuggingFace streaming \texttt{split="train"} using \texttt{clean\_text(v)} $\triangleq$ \texttt{"" if v is None else str(v).strip()} and dataset \texttt{extract\_code(s)}, which returns the first fenced \texttt{python}/\texttt{py}/\texttt{Python} block (\texttt{r"\textasciigrave\textasciigrave\textasciigrave(?:python|py|Python)?\textbackslash s*\textbackslash n(.*?)\textasciigrave\textasciigrave\textasciigrave"}, \texttt{DOTALL}), falling back to the first generic triple-backtick block or \texttt{s.strip()}:
\textbf{(1)~OC-20K (\texttt{nvidia/OpenCodeInstruct}):} scan up to \texttt{max\_scan=250,000} rows in stream order; cast \texttt{average\_test\_score} to float (default $0.0$) and reject $<1.0$; parse \texttt{tests\_execution\_status} via \texttt{json.loads} (falling back to regex split on \texttt{[,;\textbackslash s]+}) and reject if non-empty and not \texttt{all(s.lower()=="pass")}; extract \texttt{task=clean\_text(input)} and \texttt{solution=extract\_code(clean\_text(output))}, rejecting empty fields or \emph{character lengths} outside $20 \le \texttt{len(solution)} \le 12{,}000$; stop upon accepting $20{,}000$ rows, and shuffle in-place with \texttt{random.Random(13).shuffle(rows)}.
\textbf{(2)~MP-20K (\texttt{ise-uiuc/Magicoder-OSS-Instruct-75K}):} identical streaming scan (\texttt{max\_scan=250,000}, $20{,}000$ accepted rows, \texttt{random.Random(13).shuffle}), requiring \texttt{lang=="python"} (when present), non-empty \texttt{problem/instruction/input}, and extracted \texttt{solution/response/output} character length $20$--$12{,}000$.
\textbf{(3)~Training prompt serialization:}
\emph{SFT:} chat-list prompts are rendered via \texttt{tokenizer.apply\_chat\_template(prompt, tokenize=False, add\_generation\_prompt=True)} (falling back to plain string concatenation if a non-chat string is passed), encoded without extra special tokens, concatenated with \texttt{ground\_truth + [eos\_token\_id]}, and truncated to \texttt{max\_length=2048}; loss is response-only (\texttt{labels=-100} on all prompt tokens and any \texttt{<think>...</think>} spans), dynamically padded to batch max length.
\emph{Code GRPO (\textbf{MBPP-371}, $371$ rows = official \texttt{task\_id 601--974} [$374$] excluding \texttt{\{602,704,872\}}, $3$ hidden unit-test assertions/task = $1{,}113$ assertions, $0$ assertions in prompts):} Every row sets the system instruction to \emph{``You are an expert Python programming assistant. Return only complete valid Python code, without explanations or Markdown fences.''} and the user prompt to \emph{``Write a complete Python solution for the following task. Output only Python code.\textbackslash nRequired interface: define a top-level function named \texttt{`\{fn\}`}.\textbackslash n\textbackslash n\{problem\_text\}''}. Qwen3 suites use chat-message format (system + user roles, rendered by TRL via \texttt{apply\_chat\_template} with thinking disabled); Llama3.1-8B transfer (Table~\ref{tab:app-llama-transfer}) uses plain-code format joining the instruction and user prompt with a blank line followed by \emph{``\textbackslash n\textbackslash nPython code:\textbackslash n''} (no chat template).
\emph{Math GRPO:} uses raw boxed-answer prompts (no chat template): \emph{``Solve the following math problem. Show concise reasoning, then put your final answer in \texttt{\textbackslash boxed\{\}}.\textbackslash n\textbackslash nProblem:\textbackslash n\{input\}\textbackslash n\textbackslash nSolution:\textbackslash n''}.
\textbf{(4)~Exact executed RL scalar rewards:}
\emph{Code GRPO (execution reward in neutral code-extraction mode; up to $4$ public examples / $32$ hidden tests per problem, $5\text{s}$ timeout):} strips \texttt{\textbackslash x00} and \texttt{<think>...</think>} and extracts \texttt{<code>...</code>}, else longest fenced \texttt{python}/\texttt{py} block, else raw compilable code, else code-like lines (falling back to stripped text), leaving execution rewards unpenalized for formatting. Empty/no-code completions return $-0.1$; syntax/compile errors return $-0.5$; missing tests return $-0.1$. Valid code executes each test in an isolated \texttt{python -I -S} subprocess with \texttt{/dev/stdin}-only \texttt{open} and a $26$-module standard-library allowlist (\texttt{\_datetime, \_io, array, bisect, cmath, collections, copy, dataclasses, datetime, decimal, enum, fractions, functools, heapq, io, itertools, json, math, operator, random, re, statistics, string, sys, time, typing}): returning $+1.0$ if all tests pass, $-0.05$ on timeout or zero-pass runtime error, $\min(c, c\cdot\text{pass\_ratio})$ on partial pass ($c{=}0.05$ hidden / $0.02$ public), and $0.0$ on normal run with $0$ passes (or on public-example fallback if AST inspection flags sample-literal hardcoding or missing stdin reads under non-empty public inputs; inactive on hidden-test MBPP-371).
\emph{Math GRPO (boxed-answer reward):} strips terminal \texttt{<|im\_end|>}/\texttt{<|endoftext|>}/\texttt{</s>}, normalizes numbers via whitespace trimming, dropping trailing `\texttt{.}', `\texttt{\$}', spaces, and commas, and casting \texttt{str(float(ans))} (lowercase fallback); exact \texttt{\textbackslash boxed\{\}} match scores $1.0 + 0.05\,\mathbf{1}[\text{count}{=}1] - \min(0.20, 0.05\max(0,\text{count}{-}1)) + \mathbf{1}[w{\le}350]\cdot 0.05(350{-}w)/350 - \mathbf{1}[w{>}350]\cdot\min(0.20,(w{-}350)/1200)$ clamped to $[0.0, 1.10]$ ($w{=}\max(1,\text{word\_count})$); fallback bridges award $0.35$ for explicit final-answer markers (\texttt{<answer>}/\texttt{\#\#\#\#}/\texttt{Final Answer:}) and $0.05$ for last-number match, else $0.0$ (including empty responses).
\textbf{(5)~Unarchived / approximate reconstructions:} upstream HF model/dataset revision SHAs and exact dataset manifests were not archived; exact row-exclusion lists for \textbf{GSM8K-6449} ($1{,}024$ rows removed from $7{,}473$), \textbf{MetaMath} ($64\text{k}$ cycled shift prefix), the A800 $300$-task \textbf{SVAMP} subset, and legacy A800 per-family LR-schedule/direct-prompt templates were not separately archived, so reproducing those legacy splits from Table~\ref{tab:full-specs} alone is explicitly approximate (whereas MBPP-371 exclusions \texttt{\{602,704,872\}} are exact).

\paragraph{Suite-Keyed Specification Ledger ($297 = 102$ Primary $+ 195$ Archived H800 Jobs/Runs) and Derived-Table Parent Map.}
The $102$ primary H800 jobs sum identically across categories: $67$ trajectories ($18$ 4B RL + $22$ 4B SFT + $10$ 14B SFT + $4$ 14B RL + $6$ L3.1 RL + $7$ follow-up replays [$2$ standalone 14B E2E intermediate-curve replays at $0.25T/0.50T/0.75T$, $2$ standalone 14B Cool OFF runs, $3$ standalone 4B Math E2E $0.75T$ replays]), $27$ fork/$c$/init jobs ($15$ new 6-seed fork runs reusing $9$ archived runs to form the $24$-run Table~\ref{tab:app-6seed-full} matrix + $6$ $c$-sweep runs on seeds \texttt{42,123} + $6$ step-$30$ init-checkpoint producer runs for seeds \texttt{42,123,2026,7,99,777}), $6$ standalone diagnostics ($2$ AdamW 200-step audits + $3$ 14B/32B/MoE long $\Gamma_t$ runs + $1$ 4-model $5$--$8$-step submodule/$g^\top d$ audit job), and $2$ multi-config VRAM sweep jobs ($72$ configurations). Adding the $195$ distinct archived H800 runs tabulated in Tables~\ref{tab:full-specs-b}--\ref{tab:archived-inheritance-key} yields exactly $297$ H800 jobs/runs. \textbf{Complete parent map for all derived / re-evaluated tables:} (i) Table~\ref{tab:sft-direct} re-evaluates the $18$ Table~\ref{tab:matched-sft} checkpoints; (ii) Table~\ref{tab:general-capability} evaluates the single-seed $8\times$A800 OC-20K SFT checkpoints from Table~\ref{tab:sft-code}; (iii) Table~\ref{tab:mask-stability} top rows 1--2 (OC Fisher 50/62.5/75\%, OC/MP GSNR including MP-GSNR $J{=}0.942$) and all $6$ rows of Table~\ref{tab:layer-coverage} (OC/MP Fisher, GSNR including MP-GSNR $30.45/54.55/15.00\%$, Static-Top) derive from the single-seed $8\times$A800 SFT survey; (iv) Table~\ref{tab:mask-stability} top rows 3--4 (Q3/L3.1 GRPO \texttt{FL-Max}) derive from archived H800 Tables~\ref{tab:code-grpo}, \ref{tab:matched-grpo}, and \ref{tab:grpo-6stage}; (v) Table~\ref{tab:mask-stability} bottom rows derive from the archived $15$-run $5$-arm Code GRPO batch (\texttt{FL-L1-Resp} $9$--$20$ swaps from its $3$ \texttt{L1-Resp} runs on seeds \texttt{42,123,2026}; \texttt{Dyn}/\texttt{FL-Auto} from its $9$ runs reused in Table~\ref{tab:app-6seed-full} plus new Table~\ref{tab:app-6seed-full} seeds \texttt{7,99,777}), Table~\ref{tab:mechanism-shift}, and Table~\ref{tab:rl-shift}; and (vi) Table~\ref{tab:rl-shift}'s $6$ archived H800 jobs comprise $2$ stage-1 $200$-step Math GRPO init-checkpoint producers (seeds \texttt{42, 123}) plus $4$ stage-2 $200$-step forked Code GRPO runs (\texttt{SMP}/\texttt{Dyn-TopK}/\texttt{FL-Auto} on seed \texttt{42} and \texttt{SMP} on seed \texttt{123}). \textbf{Explicitly excluded from the $297$ completed H800 count:} (i)~the legacy single-seed $8\times$A800 survey (Tables~\ref{tab:sft-code}--\ref{tab:code-grpo} [excl.\ L3.1 H800], \ref{tab:efficiency} [A800 rows], \ref{tab:signal-ablation}, \ref{tab:general-capability}, \ref{tab:mask-stability} [top], \ref{tab:layer-coverage}); (ii)~the lightweight $100$-step L1 boundary-margin probe (Table~\ref{tab:boundary-margin}); (iii)~the standalone $2$-GPU $220$-step ZeRO-2 guard stress test (Sec.~\ref{app:impl}); (iv)~aborted diagnostic pre-runs of $14\text{B}$ GRPO+vLLM under GPU-snapshot (OOM at step $31$) and CPU-snapshot (single-seed \texttt{42} pre-run logging engine times of $7{,}766$/$7{,}542$/$7{,}318\text{ ms}$ at frozen steps $31$/$36$/$51$, $3$-point mean $7{,}542\text{ ms}$, before restarting under in-place state inversion); (v)~the standalone $40$-step deterministic GPU-vs.-CPU offload loss-equivalence check (Sec.~\ref{app:impl}); and (vi)~the $3$ archived step-$30$ checkpoint-producer jobs for seeds \texttt{42,123,2026} (archived preparatory jobs excluded from the $195$-job training-run ledger, distinct from the $6$ newly executed step-$30$ checkpoint producers counted inside the $102$ primary jobs).

\begin{table}[htbp]
\centering
\begin{minipage}[t]{0.505\textwidth}
\captionof{table}{\textbf{Exact $1{,}000$-step logical block-update accounting} on Qwen3-4B ($L=36$) under closely matched budgets (logical block updates do not imply identical physical wall-clock compute across selectors with differing hooks, probes, or non-block policies). LISA/OWS/SALF-24 and GRASS-24 run slightly more block updates than FreeLunch-22; GRASS-22 (SFT) adds $5{,}400$ gradient-only probe backwards.}
\label{tab:budget-accounting}
\centering
\scriptsize
\renewcommand{\arraystretch}{1.12}
\setlength{\tabcolsep}{2.5pt}
\begin{tabular*}{\linewidth}{@{\extracolsep{\fill}}lcccc@{}}
\toprule
Method & Full & Selective & Block Updates & Probe \\
\midrule
E2E (36L) & 1,000 & 0 & 36,000 (100\%) & 0 \\
\rowcolor{flbg}
\textbf{FreeLunch-22} & 120 & 880$\times$22 & \textbf{23,680 (65.8\%)} & 0 (amort.) \\
LISA-24 & 0 & 1000$\times$24 & 24,000 (66.7\%) & 0 \\
OWS-24 & 0 & 1000$\times$24 & 24,000 (66.7\%) & $\sim$4s cal \\
SALF-24 & 0 & 1000$\times$24 & 24,000 (66.7\%) & $\sim$3s cal \\
GRASS-22 (SFT) & 0 & 1000$\times$22 & 22,000 (+5.4k) & 150p (296s) \\
GRASS-24 (GRPO) & 30 & 970$\times$24 & 24,360 (67.7\%) & hooks/step \\
\bottomrule
\end{tabular*}
\end{minipage}\hfill
\begin{minipage}[t]{0.475\textwidth}
\begingroup
\renewcommand{\thetable}{\arabic{table}a}
\renewcommand{\theHtable}{\arabic{table}a}
\captionof{table}{\textbf{FreeLunch preset naming and hyperparameters} (\texttt{FL-Auto} sole default vs.\ \texttt{FL-L1-Resp}, \texttt{FL-L1-Lock}, and archived \texttt{FL-Max}; baseline-by-suite matrix in Table~\ref{tab:baseline-suite-matrix}).}
\label{tab:supp-freelunch-config}
\centering
\scriptsize
\renewcommand{\arraystretch}{1.12}
\setlength{\tabcolsep}{2.5pt}
\begin{tabular*}{\linewidth}{@{\extracolsep{\fill}}lc@{}}
\toprule
Hyperparameter & Value \\
\midrule
Selection Strategy & Fisher-guided Guarded \\
Active Ratio $\rho$ & $62.5\%$ nominal ($K{=}\max(1,\lfloor \rho L \rfloor)$; $61.1\%$ 4B) \\
Cycle Length $T$ & $100$ steps (steady $10\%$/$90\%$; $12\%$/$88\%$ 1k) \\
Warmup / Periodic Probe & $30$ (cyc.\ 1) / $10$ steps ($\alpha=0.1$) \\
Frozen Window $T_f$ & $70$ (cyc.\ 1) / $90$ steps \\
Score Normalization & L1 (\texttt{Auto}/\texttt{Resp}/\texttt{Lock}); max (\texttt{Arch}) \\
Hysteresis $\lambda$ & $0.125\bar{s}_{(K),t}$ (\texttt{Auto}); $.002_{\mathrm{L1}}$; $.05_{\mathrm{L1}}$; $.05_{\max}$ \\
Maximum Layer Swap $M$ & $6$ ($4$ \texttt{FL-Max} Math; $5$ L3.1 transfer) \\
EMA $\alpha_{\mathrm{ema}}$ (Eq.~\ref{eq:ema-update}) & $0.25$ (\texttt{Auto}/\texttt{L1-*}); $0.05$ (\texttt{FL-Max}) \\
\bottomrule
\end{tabular*}
\endgroup
\end{minipage}
\end{table}

\subsection{Unified Baseline Adaptation Protocols}
\label{app:baselines}
All four layer-wise baselines are re-implemented inside our unified ZeRO-2 and DDP+CPU offload harness (complete baseline-by-suite protocol matrix in Table~\ref{tab:baseline-suite-matrix}, explicitly distinguishing matched-budget $K{=}22/24/25$ adaptations from Table~\ref{tab:sft-memory-200}'s original $2$-layer LISA/GRASS runs) with verified zero inactive-weight drift (adapting original paper defaults where needed for compute-matched comparison; stochastic selectors use sequential categorical sampling without replacement in our unified baseline selectors, falling back to uniform sampling over remaining candidates only if residual probability sums to $0$ under numerical underflow):
\begin{itemize}
    \item \textbf{LISA}~\cite{pan2024lisa}: Uniformly resamples $K$ blocks without replacement every $T_s{=}20$ steps ($K{=}24$ in $4\text{B}$ ZeRO-2, $K{=}25$ in $14\text{B}$ SFT, $K{=}22/24$ in Table~\ref{tab:resource}, and original $K{=}2$ in Table~\ref{tab:sft-memory-200}) while matching each suite's non-block handling (non-block trainable in Tables~\ref{tab:matched-sft}, \ref{tab:resource}, and \ref{tab:sft-memory-200}; NB-frozen in equal-wall and matched-GRPO suites).
    \item \textbf{GRASS}~\cite{tian-etal-2026-grass}: Executes its $150$-step gradient-only initial probe (zero optimizer state allocated, skipped weight/LR updates, $+296\text{s}$ in SFT and $+785.4\text{s}$ extrapolated in Table~\ref{tab:resource}; Table~\ref{tab:matched-grpo} online GRPO uses $30$ productive full + $970$ selective updates) and tracks active-layer gradient norms via backward hooks (ZeRO-2) or post-accumulation \texttt{p.grad} RMS (DDP offload), resampling via MGN softmax without replacement. In our unified implementation, probabilities initialize uniformly ($1/L$); at the end of the $150$-step probe, $\text{MGN}_l$ is set to the probe-mean RMS per block, $\tau_{\mathrm{eff}} = \tau \cdot \max(\operatorname{mean}(\text{MGN}), 10^{-30})$ with completion defaults $\alpha{=}0.1$ and $\tau{=}1.0$ (original~\citet{tian-etal-2026-grass} omits numeric defaults for $\alpha, \tau, T_u$), and softmax probabilities refresh before the first selective update (counted strictly over post-probe optimizer updates rather than probe batches). The resampling period ($T_s{=}25$, matching~\citet{tian-etal-2026-grass} App.\ Table~9) and MGN probability-update period ($T_u{=}25$) \textbf{coincide at $25$ updates}: inactive layers with zero observations during a $25$-step window retain their prior $\text{MGN}_l$ unchanged, and because MGN statistics and softmax probabilities refresh at the \emph{end} of every $25$th completed update while mask selection runs at the \emph{start} of the next step, probability updates strictly precede resampling at every boundary. Our unified ZeRO-2/DDP harness isolates algorithmic scheduling and does not reproduce GRASS's custom asynchronous per-layer offload overlap kernels or shorter-probe ablations (App.\ C.3 of~\citet{tian-etal-2026-grass}).
    \item \textbf{OWS}~\cite{li-etal-2025-outlier}: Adapted to full-rank block selection (our full-rank OWS adaptation without OWS's rank-$128$ gradient projection): runs deterministic rank-$0$ forward calibration across $128$ randomly sampled training examples (\texttt{seed=42, bs=2}, $\sim 4\text{s}$, broadcast to all ranks; included in all full-run wall clocks, pre-computed and excluded from Table~\ref{tab:resource}'s $40$-step cached replay and $1\text{k}$-step projection), computes activation-weighted outlier score $A_{ij} = \|X_j\|_2 |W_{ij}|$ and outlier ratio $D_l$ at a $5\times$-mean threshold (vs.\ original $\tau{=}13, \gamma{=}5$), and resamples $K{=}24$ blocks without replacement every $T_s{=}20$ steps with probability $p_l = D_l / \sum_m D_m$ (falling back to uniform $1/L$ if $\sum_m D_m = 0$).
    \item \textbf{SALF-style fixed prefix}~\cite{gu-etal-2025-semantic}: Runs deterministic rank-$0$ forward calibration on $128$ training examples (\texttt{seed=42, bs=2}, $\sim 3\text{s}$ on $4\text{B}$ / $\sim 5\text{s}$ on $14\text{B}$, broadcast to all ranks; included in full-run wall clocks, excluded from Table~\ref{tab:resource}'s $40$-step replay and $1\text{k}$-step projection), computes token-aligned hidden-state semantic deviations $d_k = 1 - \cos(f_k, \vec{v})$ against \texttt{lm\_head} target embeddings, and freezes the contiguous shallow prefix matching our active budget (blocks $0$--$11$ on $4\text{B}$ [$K{=}24/36$]; blocks $0$--$14$ on $14\text{B}$ [$K{=}25/40$]; vs.\ original argmax layer-gain cutoff---once prefix width is fixed to match budget, calibration scores no longer alter the cutoff, so this baseline is labeled \emph{SALF-prefix} (abbreviated SALF or SALF-24 in tables and compact table notes)).
\end{itemize}

\begin{table}[htbp]
\begingroup
\addtocounter{table}{-1}
\renewcommand{\thetable}{\arabic{table}b}
\renewcommand{\theHtable}{\arabic{table}b}
\caption{\textbf{Selected baseline-by-suite protocol matrix across ZeRO-2 and DDP+CPU offload benchmarks} (explicitly listing active width $K$, resampling / probability-update clocks $T_s/T_u$, probe/calibration design, optimizer-update counts, non-block policy, calibration inclusion in reported wall/projection, and replay/input contract across Tables~\ref{tab:equal-wall-main}, \ref{tab:app-h200-b3-b5-full}, \ref{tab:app-h800-4b-rl}, \ref{tab:app-p2-sft}, \ref{tab:app-p3a-14b}, \ref{tab:matched-sft}--\ref{tab:resource}, and \ref{tab:sft-memory-200}; $14\text{B}$ forked GRPO cooldown and Math-RL specifications appear in Table~\ref{tab:full-specs}).}
\label{tab:baseline-suite-matrix}
\centering
\fontsize{7.0pt}{8.0pt}\selectfont
\renewcommand{\arraystretch}{1.08}
\setlength{\tabcolsep}{1.8pt}
\begin{tabularx}{\textwidth}{>{\raggedright\arraybackslash}p{2.25cm} >{\raggedright\arraybackslash}p{1.90cm} >{\raggedright\arraybackslash}p{1.45cm} >{\raggedright\arraybackslash}p{2.10cm} >{\raggedright\arraybackslash}p{1.55cm} >{\raggedright\arraybackslash}p{1.95cm} >{\raggedright\arraybackslash}p{1.40cm} L}
\toprule
Suite (Tabs.) & Width $K$ & $T_s / T_u$ & Probe / Calib. & Opt.\ Upd. & Non-Block & Cal.\ Incl. & Replay / Input \\
\midrule
\textbf{H200 Uncapped SFT} (\ref{tab:equal-wall-main}a--b, \ref{tab:app-h200-b3-b5-full}) & 4B: matched $24/36$; 14B: $25/40$ & LISA $20$/---; SALF static & FL/SMP $10\%$ prod.\ ($30$w, unsplit); SF: $30$ initial full updates only (Table~\ref{tab:app-eqwall-sf}); SALF $\sim 3\text{s}$ / $5\text{s}$ & Wall-clock LR; uncapped $2{,}250\text{s}$ / $2{,}498\text{s}$ & NB-frozen (Input-Grad Off) all sel.\ arms & Yes (all in wall) & Online OC-20K (\texttt{bs=2, acc=8}, seq $2048$) \\
\textbf{4B Eq-Wall SFT (H800)} (\ref{tab:app-p2-sft}) & FL $22/24$; LISA/\allowbreak OWS/\allowbreak SALF $24$; GRASS $22$ & LISA/\allowbreak OWS $20$/---; GRASS $25$/$25$; SALF static & FL $10\%$ prod.\ ($30$w); GRASS $150$ grad-only; OWS $4\text{s}$; SALF $3\text{s}$ & $1.00T$ wall ($996$--$1{,}200$ cap) & NB-frozen all selective arms & Yes (all in $1.00T$ wall) & Online OC-20K (\texttt{bs=2, acc=8}, seq $2048$) \\
\textbf{14B Eq-Wall SFT (H800)} (\ref{tab:app-p3a-14b}) & FL/\allowbreak LISA/\allowbreak SALF $25/40$ ($62.5\%$) & LISA $20$/---; SALF static (frz $0$--$14$) & FL $10\%$ prod.\ (halved-step probes); SALF $3\text{s}$ & $1.00T$ wall ($527$--$600$ cap) & NB-frozen all (+2 OutHead FL) & Yes (in $1.00T$ wall) & Online OC-20K (\texttt{bs=2, acc=8}, seq $2048$) \\
\textbf{4B Code RL+vLLM (H800)} (\ref{tab:app-h800-4b-rl}) & FL $22$; LISA/\allowbreak SALF $24$ & LISA $20$/---; SALF static & FL $10\%$ prod.\ ($30$w); SALF $3\text{s}$ & $1.00T$ wall ($974$--$1{,}115$) & NB-frozen all selective arms & Yes (in $1.00T$ wall) & Online MBPP-371 colocate vLLM ($G_{\mathrm{gen}}{=}8$) \\
\textbf{Matched SFT} (\ref{tab:matched-sft}, \ref{tab:sft-direct}) & FL/\allowbreak GRASS $22$; LISA/\allowbreak OWS/\allowbreak SALF $24$ & LISA/\allowbreak OWS $20$/---; GRASS $25$/$25$; SALF static & FL $120$p prod.; GRASS $150$ grad-only ($+296\text{s}$); OWS $4\text{s}$; SALF $3\text{s}$ & $1{,}000$ fixed upd.\ ($22$--$24\text{k}$ blk) & NB-trainable all $6$ arms & Yes (in Total Wall) & Online OC-20K (\texttt{bs=2, acc=8}, seq $2048$) \\
\textbf{Matched GRPO} (\ref{tab:matched-grpo}, \ref{tab:grpo-6stage}) & FL $22$; LISA/\allowbreak GRASS/\allowbreak OWS/\allowbreak SALF $24$ & LISA/\allowbreak OWS $20$/---; GRASS $25$/$25$; SALF static & FL $120$p prod.; GRASS $30$p prod.\ + hooks; OWS $4\text{s}$; SALF $3\text{s}$ & $1{,}000$ fixed upd.\ ($23.7$--$24.4\text{k}$ blk) & NB-frozen all selective arms & Yes (in Upd.\ \& Wall) & Online GSM8K ($G_{\mathrm{gen}}{=}4$) \& MBPP-371 ($G_{\mathrm{gen}}{=}8$) \\
\textbf{40-st DDP GRPO} (\ref{tab:resource}) & FL/\allowbreak GRASS $22$; LISA $22/24$; OWS/\allowbreak SALF $24$ & LISA/\allowbreak OWS $20$/---; GRASS $25$/$25$; SALF static & FL $120$p/$880$sel proj.; GRASS $+150$ grad-only ($785.4\text{s}$, $24.941\text{ GiB}$); OWS pre-comp.\ scores & $40$ measured (late $31$--$40$) $\to$ $1\text{k}$ proj. & FL NB-frozen (probe-only); native baselines NB-trainable & \textbf{No} (OWS/\allowbreak SALF $3$--$4\text{s}$ excl.\ from $40$st \& $1\text{k}$ proj.) & Fixed cached Code rollout (\texttt{p1536/c512}, \texttt{bs=1, acc=16}) \\
\textbf{200-st DDP SFT} (\ref{tab:sft-memory-200}) & FL $22$; \textbf{LISA/\allowbreak GRASS $2$} (orig.\ paper width) & LISA $20$/---; GRASS $25$/$25$ & FL $30$w$+10$p/cyc.; GRASS $150$ grad-only (no opt.\ state) & $200$ measured upd.\ ($3$ seeds) & FL NB-frozen (probe-only); LISA/\allowbreak GRASS NB-trainable & N/A (no OWS/\allowbreak SALF; GRASS probe logged) & Online OC-20K fixed pad $2048$ (\texttt{bs=1, acc=16}) \\
\bottomrule
\end{tabularx}
\endgroup
\end{table}

\subsection{ZeRO-2 Frozen-Slice Protection (In-Place State Inversion), Swap Ordering, and Numerical Verification}
During frozen windows, FreeLunch disables gradient computation (\texttt{requires\_grad=False}) and clears gradients for inactive Transformer blocks (and non-block parameters when frozen), so frozen slices receive zero optimizer input even when their mathematical loss gradient is nonzero. Because DeepSpeed ZeRO-2 steps a flattened FP32 master buffer with a shared global AdamW~\cite{loshchilov2019decoupled} step counter across parameter partitions, stale Adam momentum or decoupled weight decay can perturb inactive slices unless guarded. \textbf{Authoritative guard-mode provenance across suites (Table~\ref{tab:full-specs-b}):} Table~\ref{tab:full-specs-b} provides the single authoritative run-family-by-backend matrix mapping guard modes, revisions, verification coverage, and timing inclusion: all archived H800 selective $4\text{B}$ ZeRO-2 runs, archived H800 $14\text{B}$ SFT, and $7{+}1$ Llama3.1-8B transfer used the GPU-snapshot guard ($0.0$ weight drift), except Table~\ref{tab:component-ablation}'s \texttt{Unguarded Fisher} arm (guard disabled); all $56$ guarded primary H200 training runs, the H200 verification suites, and the $25$ guarded runs of the matched-schedule $14\text{B}$ study executed hardened Algorithm~\ref{alg:guard}; DDP/CPU-offload suites (Tables~\ref{tab:app-p3b-vram}, \ref{tab:resource}, \ref{tab:sft-memory-200}) skip frozen parameters physically without ZeRO-2 flattening; and \textbf{all four} completed archived H800 $14\text{B}$ GRPO+vLLM FreeLunch runs ($2$ original Cooldown-ON seeds plus $2$ follow-up Cooldown-OFF seeds, as well as the $2$-GPU synthetic stress test) executed the legacy state-inversion guard (with the $69$-step engine-step timing comparison [$229$ vs.\ $211\text{ ms}$] drawn strictly from the $2$ original Cooldown-ON seeds, excluding Cooldown-OFF follow-ups). On $7$-rank $14\text{B}$ GRPO+vLLM ($15/40$ frozen blocks + non-block $= 6.51\text{B}$ params; rank-$0$ shard holds $990.9\text{M}$ frozen FP32 elements), full GPU snapshotting (master + $m$ + $v$) requires $11.07\text{ GiB}$ ($11.89\text{ GB}$) on rank~$0$ ($+7.38\text{ GiB}$ / $+7.93\text{ GB}$ beyond master-only cloning; $7$-rank avg $10.39$ vs.\ $3.46\text{ GiB/GPU}$), triggering CUDA OOM at step~$31$ ($76.85$/$79.18\text{ GiB}$ H800 capacity), while an aborted single-seed (\texttt{42}) CPU-snapshot diagnostic pre-run raised the measured $14\text{B}$ engine-step time from $211\text{ ms}$ ($69$-step E2E avg) to $7{,}542\text{ ms}$ ($7{,}766$/$7{,}542$/$7{,}318\text{ ms}$ at frozen steps $31$/$36$/$51$, $3$-pt mean; $+7{,}331\text{ ms}$ incremental, exceeding the $2.72\text{ s}$ backward pass). Our in-place state-inversion guard eliminates both bottlenecks by intercepting DeepSpeed \texttt{0.17.6} ZeRO-2's inner per-group optimizer step (hardened Algorithm~\ref{alg:guard}; note the legacy GPU-snapshot guard also clones FP32 master fragments [$0.0$ weight drift verified across all groups] while looking up optimizer moments through per-parameter optimizer-fragment pointers and zeroing newly materialized tensors, so archived H800 ZeRO-2 runs shared DeepSpeed \texttt{0.17.6}'s lazy multi-group fragment linkage, now resolved and independently verified under $G_{\mathrm{opt}}{=}2$ on H200 below). Execution proceeds in strict order: (a)~the intercepted per-group optimizer step executes the inner AdamW step, restores frozen FP32 master slices bit-exactly, and inverts frozen moments in-place when committed; (b)~DeepSpeed's ZeRO-2 step casts the flattened FP32 partitions back to BF16/FP16 parameter groups and runs the data-parallel \texttt{all\_gather}; and (c)~subsequently at rollout generation time, TRL's GRPO trainer checks whether weights must be transferred to vLLM.

\begin{algorithm}[htbp]
\caption{Hardened In-Place State-Inversion ZeRO-2 Guard (flat-partition $G_{\mathrm{opt}}{\ge}1$ addressing, 5-state collective machine)}
\label{alg:guard}
\fontsize{7.4pt}{8.5pt}\selectfont
\begin{algorithmic}[1]
\REQUIRE DeepSpeed \texttt{0.17.6} ZeRO-2 optimizer (also verified on $2$-GPU \texttt{0.18.9}); PyTorch AdamW; $G_{\mathrm{opt}}$ flattened parameter groups (decay/no-decay $G_{\mathrm{opt}}{=}2$); persistent initialized-group set $\mathcal{G}_{\mathrm{init}}\subseteq E{\triangleq}\{0,\dots,G_{\mathrm{opt}}{-}1\}$ and expected step map $t_{\mathrm{exp}}[g]$; optional frozen-weight verification and probe-hook finiteness check; process-wide non-blocking guard lock and active-step context; absorbing fatal abort exception \texttt{CoordinatedGuardAbort} (inherits from \texttt{BaseException} so generic exception handlers cannot swallow it).
\STATE \textbf{Construction and persistent installation:} at initialization, for each $g\in E$, walk the BF16 parameter group accumulating element offsets against rank $r$'s partition $[P_{\mathrm{start}}^{(g)}, P_{\mathrm{end}}^{(g)})$ where $P_{\mathrm{start}}^{(g)}{=}r\cdot N_{\mathrm{flat}}^{(g)}$; record exact positive intersection $(s_p^{\mathrm{loc}}, n_p^{\mathrm{loc}})$ per owned parameter and $(-1,0)$ otherwise, and on resumed checkpoints synchronize initial optimizer state to seed $\mathcal{G}_{\mathrm{init}}$ and $t_{\mathrm{exp}}$. On installation, \textbf{persistently wrap} the per-group optimizer step and engine step until uninstall.
\STATE \textbf{Non-boundary bypass:} if the engine is \textbf{not} at a gradient-accumulation boundary, \textbf{then} record outcome \texttt{BYPASS} and delegate directly to the unwrapped engine step.
\STATE \textbf{Boundary-scoped setup (single-engine, non-reentrant):} acquire the non-blocking process-wide guard lock and assert no active step context exists (else raise \texttt{RuntimeError} \emph{before any mutation}). Initialize $\mathrm{state}\leftarrow\texttt{PRE-CONSENSUS}$, call count $c_{\mathrm{call}}\leftarrow 0$, seen groups $\mathcal{S}\leftarrow\emptyset$, pending initialized groups $\mathcal{G}_{\mathrm{pend}}\leftarrow\emptyset$, pending steps $t_{\mathrm{pend}}\leftarrow\{\}$, finiteness flags $\mathrm{pre\_finite}\leftarrow\mathrm{True}$, $\mathrm{post\_finite}\leftarrow\mathrm{True}$, and error slots $\mathrm{fatal}\leftarrow\mathrm{None}$, $\mathrm{exc}_{\mathrm{out}}\leftarrow\mathrm{None}$, $\mathrm{exc}_{\mathrm{post}}\leftarrow\mathrm{None}$. If frozen-weight verification is enabled, clone frozen BF16 parameters before the step. Inside the outer \texttt{try}, save the original data-parallel \texttt{all\_gather} routine, publish the active step context, and bind the ZeRO-2 \texttt{all\_gather} entry point to the consensus interceptor.
\STATE \textbf{Nested engine call:} invoke the unwrapped engine step; re-raise \texttt{CoordinatedGuardAbort} directly; on any other exception $\mathrm{exc}$, if $\mathrm{state}=\texttt{PRE-CONSENSUS}$ record $\mathrm{exc}_{\mathrm{out}}\leftarrow\mathrm{exc}$, \textbf{elif} $\mathrm{state}=\texttt{GATHER-DONE}$ record $\mathrm{exc}_{\mathrm{post}}\leftarrow\mathrm{exc}$, \textbf{else} (during \texttt{GATHER-AUTHORIZED}) set $\mathrm{state}\leftarrow\texttt{TERMINAL-FATAL}$ and \textbf{raise} \texttt{CoordinatedGuardAbort}.
\STATE \textbf{Per-group guarded optimizer step for group $g$ (under \texttt{no\_grad}):}
\STATE \quad \textbf{try:} validate $g\in E$ and $g\notin\mathcal{S}$; add $g$ to $\mathcal{S}$ and increment $c_{\mathrm{call}}\mathrel{+}=1$. Bind the inner AdamW optimizer and rank-$r$ flat FP32 buffer $\theta_{\mathrm{flat}}^{(g)}$; read $(\beta_1,\beta_2)$ from group $g$ without mutating it, asserting $0<\beta_1,\beta_2<1$.
\STATE \qquad \emph{Deferred pre-gradient finiteness:} if the flat gradient exists and contains any non-finite value, set $\mathrm{pre\_finite}\leftarrow\mathrm{False}$ (deferred; does not raise).
\STATE \qquad \emph{Frozen-slice validation:} for each frozen canonical slice $(p, s_p^{\mathrm{loc}}, n_p^{\mathrm{loc}})$ in group $g$: if $n_p^{\mathrm{loc}}=0$ require no local partition mapping; else require a valid partition mapping with matching start address, element count, storage pointer/offset, zero overlap, and, when present, a finite all-zero flat gradient slice (raises on violation).
\STATE \qquad \emph{State-continuity invariant:} if $g\in\mathcal{G}_{\mathrm{init}}$, verify existing first/second moments $(m,v)$ and $t_{\mathrm{before}} = t_{\mathrm{exp}}[g]$; else require absent/empty optimizer state and $t_{\mathrm{before}}=0$.
\STATE \qquad \emph{Snapshot, step \& bit-exact master restore:} clone owned frozen FP32 master slices into local snapshots; invoke the unwrapped per-group AdamW step (operating directly on flat partition buffers, bypassing lazy per-parameter optimizer-fragment pointers); restore every cloned master slice via bit-exact in-place copy.
\STATE \qquad \emph{Moment restoration \& staging:} if group $g$ was uninitialized before the step, assert $t_{\mathrm{after}}=1$, zero frozen $(m,v)$ slices, add $g$ to $\mathcal{G}_{\mathrm{pend}}$, and stage $t_{\mathrm{pend}}[g]\leftarrow 1$; else assert $t_{\mathrm{after}}=t_{\mathrm{before}}+1$, divide frozen $(m,v)$ slices in-place by $(\beta_1,\beta_2)$, and stage $t_{\mathrm{pend}}[g]\leftarrow t_{\mathrm{after}}$.
\STATE \qquad \emph{Deferred post-state finiteness:} verify full finiteness on $\theta_{\mathrm{flat}}^{(g)}$, $m$, and $v$; on failure set $\mathrm{post\_finite}\leftarrow\mathrm{False}$ (deferred). \textbf{return} step result (retaining snapshots in function scope).
\STATE \quad \textbf{except Exception as exc:} if $\mathrm{fatal}=\mathrm{None}$, set $\mathrm{fatal}\leftarrow\mathrm{exc}$; \textbf{re-raise} (no group-local hyperparameter mutation or snapshot rollback).
\STATE \textbf{Pre-gather consensus gate:} if $\mathrm{state}\neq\texttt{PRE-CONSENSUS}$, set $\mathrm{state}\leftarrow\texttt{TERMINAL-FATAL}$ and \textbf{raise} \texttt{CoordinatedGuardAbort}. Set vote $\mathrm{code}\leftarrow 1$ (\texttt{COMMIT}) iff $\mathrm{fatal}=\mathrm{None} \wedge c_{\mathrm{call}}=G_{\mathrm{opt}} \wedge \mathcal{S}=E$; else $\mathrm{code}\leftarrow 2$ (\texttt{FATAL}). Run ordered \texttt{MIN}/\texttt{MAX} all-reduce on $\mathrm{code}$ and set $\mathrm{state}\leftarrow\texttt{CONSENSUS-DONE}$. Unless $g_{\min}=g_{\max}=1$, set $\mathrm{state}\leftarrow\texttt{TERMINAL-FATAL}$, publish \texttt{FATAL}, and \textbf{raise} \texttt{CoordinatedGuardAbort} (skipping post-gather sync). Else set $\mathrm{state}\leftarrow\texttt{GATHER-AUTHORIZED}$, invoke the original data-parallel \texttt{all\_gather}, and set $\mathrm{state}\leftarrow\texttt{GATHER-DONE}$.
\STATE \textbf{Outer exit (inside outer \texttt{try}, \emph{before} outer \texttt{finally}):}
\STATE \quad \textbf{if} $\mathrm{state}=\texttt{PRE-CONSENSUS}$ \textbf{then}: set $\mathrm{code}\leftarrow 0$ (\texttt{SKIP}) iff $\mathrm{exc}_{\mathrm{out}}=\mathrm{None} \wedge \mathrm{fatal}=\mathrm{None} \wedge c_{\mathrm{call}}=0 \wedge \text{optimizer overflow}$; else $\mathrm{code}\leftarrow 2$ (\texttt{FATAL}). Run ordered \texttt{MIN}/\texttt{MAX} all-reduce: on unanimous \texttt{0}, hold $t_{\mathrm{succ}}$, increment consecutive skips, publish \texttt{SKIP}, and raise \texttt{CoordinatedGuardAbort} at the inclusive skip limit or return below it; else set \texttt{TERMINAL-FATAL}, publish \texttt{FATAL}, and \textbf{raise} \texttt{CoordinatedGuardAbort}.
\STATE \quad \textbf{elif} $\mathrm{state}=\texttt{GATHER-DONE}$ \textbf{then}: evaluate optional probe-hook finiteness ($\in\{0,1\}$) and optional frozen-weight verification ($b_{\mathrm{drift}}{=}1$ iff $\max|\Delta|{=}0.0$). Run one ordered $4$-element \texttt{MIN} reduction over $[\mathbf{1}[\mathrm{exc}_{\mathrm{post}}{=}\mathrm{None}\wedge b_{\mathrm{drift}}{=}1],\allowbreak \mathrm{pre\_finite},\allowbreak \mathrm{post\_finite},\allowbreak \mathrm{probe\_ok}]$. If any of the first three reduced entries equals $0$, set \texttt{TERMINAL-FATAL}, publish \texttt{FATAL}, and \textbf{raise} \texttt{CoordinatedGuardAbort}. Else merge $\mathcal{G}_{\mathrm{pend}}$ and $t_{\mathrm{pend}}$, increment $t_{\mathrm{succ}}\mathrel{+}=1$, reset consecutive skips to $0$, publish \texttt{COMMIT} (carrying probe-hook validity), and \textbf{return} the step result.
\STATE \textbf{Outer \texttt{finally}:} restore the original data-parallel \texttt{all\_gather} reference, clear the active step context, and release the process-wide guard lock (rebuilding from a valid checkpoint is required after any \texttt{FATAL} outcome).
\end{algorithmic}
\end{algorithm}

\begin{table}[htbp]
\begingroup
\addtocounter{table}{-1}
\renewcommand{\thetable}{\arabic{table}c}
\renewcommand{\theHtable}{\arabic{table}c}
\caption{\textbf{Algorithm~\ref{alg:guard} 5-state transition contract, narrowed recoverable failure domain, and framework clock-ownership matrix} (implemented and verified on $2$-GPU/$8$-GPU DeepSpeed \texttt{0.17.6} and $2$-GPU \texttt{0.18.9}; \texttt{CoordinatedGuardAbort} is an absorbing terminal transition that bypasses generic exception handlers so ranks never diverge onto mismatched post-gather collectives; failures occurring \emph{inside} collective execution or after uncertain enqueue escalate to launcher termination + fresh-engine checkpoint rebuild; in-process recovery of partially updated optimizer state is outside the evaluated contract).}
\label{tab:guard-transitions}
\centering
\fontsize{7.0pt}{8.0pt}\selectfont
\renewcommand{\arraystretch}{1.07}
\setlength{\tabcolsep}{2.0pt}
\begin{tabularx}{\textwidth}{>{\raggedright\arraybackslash}p{3.00cm} >{\raggedright\arraybackslash}p{1.90cm} >{\raggedright\arraybackslash}p{1.50cm} >{\raggedright\arraybackslash}p{1.60cm} L}
\toprule
Execution Path / Fault Trigger & Protocol State & Local \texttt{code} & Collective & Action, Clock Update \& Recovery Contract \\
\midrule
Non-boundary micro-step & Bypass & N/A & Standard accum. & Records \texttt{BYPASS} outcome and passes through to the unwrapped engine step (bypasses protocol; exact zero overhead unmeasured) \\
Re-entrant / concurrent entry & Lock held & Pre-mut.\ error & None & Rejected via the process-wide guard lock and active step context before any wrapper or optimizer mutation \\
Normal full-group commit ($c_{\mathrm{call}}{=}G_{\mathrm{opt}}$, $\mathcal{S}{=}E$, no fatal) & \texttt{PRE}$\to$\allowbreak\texttt{AUTH}$\to$\allowbreak\texttt{DONE} & \texttt{1} (\texttt{COMMIT}) & Unanimous \texttt{1} & Execute original \texttt{all\_gather}; $4$-elem.\ \texttt{MIN} sync (first $3$ entries $=1$); merge pending metadata; publish \texttt{COMMIT}; $t_{\mathrm{succ}}\mathrel{+}=1, n_{\mathrm{skip}}{\leftarrow}0$ \\
Pre-loop overflow (overflow flag set, $c_{\mathrm{call}}{=}0$) & \texttt{PRE-}\allowbreak\texttt{CONSENSUS} & \texttt{0} (\texttt{SKIP}) & Unanimous \texttt{0} & Authenticated \texttt{SKIP}; publish \texttt{SKIP}; hold $t_{\mathrm{succ}}$/phase/EMA; $n_{\mathrm{skip}}\mathrel{+}=1$ (abort at the consecutive-skip limit) \\
Pre-gather local/outer fault (bad $g$, dup., state mismatch, bad mapping, nonzero frozen grad, rank-asymmetric exc.) & \texttt{PRE}$\to$\allowbreak\texttt{TERM-}\allowbreak\texttt{FATAL} & \texttt{2} (\texttt{FATAL}) or mismatch & $\max{=}2$ or $\min{\neq}\max$ & Local group errors record the local fatal cause and re-raise (no group-local rollback); outer catch routes to pre-gather/exit \texttt{MIN}/\texttt{MAX}; \texttt{CoordinatedGuardAbort} skips post-gather sync; rebuild engine from valid checkpoint \\
Post-gather exc., optional BF16 drift, or deferred non-finite grad/state flag & \texttt{GATHER-}\allowbreak\texttt{DONE}$\to$\allowbreak\texttt{TERM-}\allowbreak\texttt{FATAL} & $0$ in first $3$ flags & $4$-elem.\ \texttt{MIN}${=}0$ & Entered \emph{only} when all ranks unanimously reached \texttt{GATHER-DONE}; checked \emph{before} committing guard metadata; coordinated abort + rebuild engine from valid checkpoint \\
Fault \emph{inside} collective / CUDA loss / OOM in restore / kill & Unrecoverable & N/A & Outside in-process domain & Escalate to launcher termination (\texttt{torchrun}/job scheduler) + fresh-engine resume from last finite checkpoint \\
\midrule
\multicolumn{5}{>{\raggedright\arraybackslash}p{16.5cm}}{\textbf{Framework Clock \& State Ownership Matrix (Overflow-Enabled / Rollback Contract; Commit-Outcome Channel)}} \\
\textbf{DeepSpeed \texttt{0.17.6}/\texttt{0.18.9}} & \multicolumn{4}{>{\raggedright\arraybackslash}p{13.1cm}}{Owns flattened FP32 masters/moments \& gradient accumulation; the engine step counter increments unconditionally on skips $\Rightarrow$ the authoritative commit counter is the guard's $t_{\mathrm{succ}}$, advanced on \texttt{COMMIT} (matches the engine step counter on fresh step-$0$ zero-skip runs; relative $t_{\mathrm{succ}}{=}\text{step}-t_{\mathrm{start}}$ when installed fresh on resumed zero-skip runs).} \\
\textbf{HF Trainer / Accelerate} & \multicolumn{4}{>{\raggedright\arraybackslash}p{13.1cm}}{Accelerate calls \texttt{engine.step()} inside \texttt{backward()} and discards return value $\Rightarrow$ the outer Trainer reads the guard's last commit outcome; disable HF LR step (or set \texttt{constant}) when a single-owner scheduler (a wall-clock linear LR callback or $t_{\mathrm{succ}}$-gated scheduler) owns LR so LR never advances twice.} \\
\textbf{TRL GRPO + vLLM} & \multicolumn{4}{>{\raggedright\arraybackslash}p{13.1cm}}{Gate vLLM weight broadcast on an explicit \texttt{COMMIT} outcome (not the raw global step counter); on rollback, discard buffered generation inputs/caches and broadcast restored weights to vLLM workers (exact replay requires persisted sampler + external generation RNG; otherwise restart resumes from restored policy/optimizer with fresh rollouts).} \\
\bottomrule
\end{tabularx}
\endgroup
\end{table}

\paragraph{Why in-place state inversion over per-block parameter groups?}
In DeepSpeed \texttt{0.17.6} ZeRO Stage-2, splitting HuggingFace/TRL's standard $2$ parameter groups (weight-decay / no-decay) into $2L{+}2$ per-block groups ($82$ on $14\text{B}$, $130$ on $32\text{B}$) constructs $2L{+}2$ separate flattened BF16 buffers and FP32 shards with per-group NCCL alignment padding, invokes data-parallel \texttt{all\_gather} once with $O(G)$ internal per-group traversals and group-dependent communications (alongside per-group BF16 weight updates and overflow checks), and still executes all-gathers across all groups unless DeepSpeed internals are forked. On $4\text{B}$ ZeRO-2, the isolated optimizer stage already accounts for $<1\%$ of step time ($10\text{ ms} / 4{,}587\text{ ms} = 0.22\%$ in Table~\ref{tab:grpo-6stage}; $10$--$20\text{ ms}$ across $4\text{B}$ suites); at $14\text{B}$ GRPO, total \texttt{engine.step()} time ($211$--$229\text{ ms}$, inclusive of FP32$\to$BF16 casting, data-parallel \texttt{all\_gather}, and ZeRO bookkeeping) is $\sim 2.9\%$--$3.3\%$ of total step time ($\sim 7.2/6.8\text{ s}$), while the $+18\text{ ms}$ observed difference stays $<0.3\%$ of step time. Thus in-place state inversion preserves ZeRO-2's $2$ coalesced communication buffers and drop-in Trainer/TRL compatibility without fracturing bucketing.

\paragraph{Multi-Cycle Verification (H800 $G_{\mathrm{opt}}{=}1$ \& H200 $G_{\mathrm{opt}}{=}2$ / Live vLLM / Local-Clock) and AdamW Clock Semantics.}
To verify multi-cycle correctness inside real DeepSpeed \texttt{0.17.6} ZeRO-2 (\texttt{bf16}, default \texttt{check\_grad\_overflow=False}, JSON config \texttt{allgather\_partitions=True}, \texttt{overlap\_comm=True}, $2\times$H800 GPUs, PyTorch \texttt{2.8.0} \texttt{torch.optim.AdamW}, $\text{lr}{=}10^{-3}$, $\text{wd}{=}0.01$, \textbf{single flat parameter group $G_{\mathrm{opt}}{=}1$}), we first ran a $220$-step stress test on a $6$-layer synthetic Transformer ($d{=}256$, \texttt{LayerNorm + SiLU FFN + linear head}, \texttt{bs=4}, \texttt{seq=16}, \texttt{accum=1}, MSE loss) across two full $90$-step frozen windows and one intervening reactivation ($30$ full warmup $\to$ $90$ frozen \#1 [freezing $\{0,2,4\}$, active $\{1,3,5\}$] $\to$ $10$ full probe reactivation $\to$ $90$ swapped frozen \#2 [freezing $\{1,3,5\}$, active $\{0,2,4\}$]; $180$ per-step frozen assertions), explicitly separating three guarantees on that $G_{\mathrm{opt}}{=}1$ fixture:
\textbf{(i) Bit-exact frozen weights (outgoing-payload check):} across both frozen windows, max absolute error (all-reduced with \texttt{MAX} across ranks) is identically \textbf{$0.0$} on FP32 master weights, \textbf{$0.0$} on bf16 parameters after data-parallel \texttt{all\_gather}, and \textbf{$0.0$} on the simulated \emph{outgoing vLLM sync payload} (gathered BF16 parameter tensors).
\textbf{(ii) FP32-accurate moment recovery ($G_{\mathrm{opt}}{=}1$):} defining relative recovery error per frozen tensor fragment as $m_{\mathrm{rel}} \triangleq \max_{p,r} \|m_{p,r} - m_{p,r}^{\mathrm{ref}}\|_\infty / (\|m_{p,r}^{\mathrm{ref}}\|_\infty + 10^{-12})$ (and analogously $v_{\mathrm{rel}}$, all-reduced with \texttt{MAX} across ranks, read via optimizer-fragment pointers), recovered AdamW moments match pre-freeze states to $m_{\mathrm{rel}} = 2.63\times 10^{-7}$ / $2.30\times 10^{-7}$ and $v_{\mathrm{rel}} = 8.76\times 10^{-6}$ / $9.085\times 10^{-6}$ ($\le 9.09\times 10^{-6}$, inside the approximate idealized $90$-step paired multiply/divide FP32 reference envelope $(1+2^{-24})^{180}-1 \approx 1.07\times 10^{-5}$; note PyTorch \texttt{2.8.0} \texttt{AdamW} may employ \texttt{lerp\_} interpolation for \texttt{exp\_avg}, so this envelope is an approximate reference rather than an exact op-by-op trace), with $0$ non-finite updates on reactivation (max update $0.0156$).
\textbf{(iii) Shared global-clock reactivation semantics:} because ZeRO-2 stores one scalar step counter per flattened group, reactivated blocks inherit global step $t$ rather than local active count $t_{\mathrm{loc}}$. Writing $a(n) = \sqrt{1-\beta_2^n}/(1-\beta_1^n)$, neglecting Adam's $\epsilon$ and decoupled decay, the effective adaptive-step multiplier is $\rho_{\mathrm{eff}}(t, t_{\mathrm{loc}}) = a(t)/a(t_{\mathrm{loc}})$. Note that for $(\beta_1,\beta_2)=(0.9,0.999)$, the complete sequence $a(n)$ ($n \ge 1$) is non-monotonic: it \emph{decreases strictly} across integer steps $n \in [1,12]$ to its discrete minimum at $n{=}12$, and \emph{increases strictly} for all $n \ge 12$. Consequently, without periodic probes at $t{=}1{,}000$, $\rho_{\mathrm{eff}}(1000, t_{\mathrm{loc}})$ peaks at $t_{\mathrm{loc}}{=}12$ ($5.223\times$), equals $2.515\times$ at $t_{\mathrm{loc}}{=}1$ and $3.379\times$ at $t_{\mathrm{loc}}{=}2$, and decreases monotonically for $t_{\mathrm{loc}} \ge 12$ ($4.963\times$ at $20$, $4.428\times$ at $30$, $3.581\times$ at $50$, $2.577\times$ at $100$). At our stress-test reactivation ($t{=}121, t_{\mathrm{loc}}{=}31$), $\mathrm{bc}_1(121)/\mathrm{bc}_1(31) = 1.040\times$ and $\sqrt{\mathrm{bc}_2(121)/\mathrm{bc}_2(31)} = 1.932\times$, giving $\rho_{\mathrm{eff}}(121,31) = 1.859\times$ ($+85.9\%$). Crucially, under standard $T{=}100$ periodic $10\%$ probing ($30$ warmup then $10$ probe steps every $100$ steps), even a block \emph{never} selected in any frozen window satisfies the post-update bound $t_{\mathrm{loc}}(101{+}100k) \ge 31 + 10k \ge 31$ at every reactivation update $t{=}101{+}100k$ ($k \ge 0$, strictly inside the monotonic region $n \ge 12$), certifying a \textbf{uniform upper bound} $\rho_{\mathrm{eff}} \le 2.409\times$ across all actual probe-only updates (exact global maximum at $(601,81)$, certified by exact integer cross-multiplication for $t{<}2{,}000$ and $\rho_{\mathrm{eff}}{<}2.349$ for all $t{\ge}2{,}000$), decaying back to $1.0\times$ as $t{\to}\infty$. Removing this clock skew in future work would require only $O(L)$ per-block scalar counters inside a custom fused AdamW kernel. \textbf{Direct guard timing scope, memory units \& API dependency:} in-place state inversion hooks into DeepSpeed \texttt{0.17.6}'s internal per-group optimizer step and high-precision partition mappings without patching installed DeepSpeed source files (compatibility with future DeepSpeed refactors requires matching hook signatures). On archived H800 $14\text{B}$ GRPO+vLLM (rank-$0$ wall-clock around \texttt{engine.step()} with step-boundary CUDA synchronization), total engine step time averaged over the $69$ frozen steps $31$--$99$ across $2$ seeds (\texttt{42,123}) is $211\text{ ms}$ for E2E and $229\text{ ms}$ for in-place state inversion ($+18\text{ ms/step}$ observed difference between guarded selective and E2E engine steps; strict isolation of guard-only cost would require an otherwise identical unguarded selective run, and this $+18\text{ ms}$ is distinct from the coincidental $+18\text{ ms}$ inclusive $4\text{B}$ Code \texttt{Other} stage delta in Table~\ref{tab:grpo-6stage}); by comparison, the aborted single-seed (\texttt{42}) CPU-snapshot diagnostic pre-run logged engine-step times of $7{,}766\text{ ms}$ (step $31$), $7{,}542\text{ ms}$ (step $36$), and $7{,}318\text{ ms}$ (step $51$) ($3$-point mean $7{,}542\text{ ms}$, $+7{,}331\text{ ms/step}$ over E2E; $32.9\times$ slower than in-place state inversion). For $15/40$ frozen blocks plus non-block parameters ($6.51\text{B}$ total), frozen-master snapshots average $3.03\text{ GiB/GPU}$ over $8$ ranks and $3.46\text{ GiB/GPU}$ over $7$ ranks (vs.\ $9.10$/$10.39\text{ GiB/GPU}$ average for full master+$m$+$v$ GPU snapshots; max single-rank $8$-way clone is $6.88\text{ GiB}$, Table~\ref{tab:app-q2-vram}). The earlier $0$--$4\text{ MiB}$ peak difference ($66{,}374\text{ MiB}$ on s42 and $66{,}378\text{ MiB}$ on s123 vs.\ E2E $66{,}374\text{ MiB}$; $1\text{ MiB}{=}2^{20}\text{ B}, 1\text{ GiB}{=}2^{30}\text{ B}$; raw per-step efficiency logs from those archived runs are unavailable locally) was recorded on rank~$0$ of the $7$-rank GRPO configuration using the legacy guard. By contrast, the hardened $8$-rank SFT replay measures the maximum allocated memory across all ranks and includes additional validation, rising by $+8.60$ to $+15.38\text{ GiB}$ above native E2E (Tables~\ref{tab:app-q2-parta-timing} and~\ref{tab:app-q2-vram}); the $14\text{B}$ bf16 reference model is $\approx 27.51\text{ GiB}$ / $29.54$ decimal GB, written $\sim 28\text{ GiB}$.

Under a finite swap cap $M$, candidate additions $j \in \mathcal{I}^{(t)}$ are ordered lexicographically by $(-u_j^{(t)}, j)$ and candidate removals $i \in \mathcal{O}^{(t)}$ by $(u_i^{(t)}, i)$, swapping the top $q = \min(M, |\mathcal{I}^{(t)}|, |\mathcal{O}^{(t)}|)$ pairs deterministically (no explicit incumbent-first preference beyond the additive hysteresis bonus $\lambda_t\mathbf{1}(l{\in}P)$). To prevent preset ambiguity, we distinguish four named presets throughout: (i)~\textbf{\texttt{FL-Auto}} (sole default: L1-norm, zero-initialized EMA $s_l^{(0)}{=}0$, $\lambda_t{=}0.125\,\bar{s}_{(K),t}, \alpha_{\mathrm{ema}}{=}0.25$); (ii)~\texttt{FL-L1-Resp} (fixed L1 $\lambda_{\mathrm{L1}}{=}0.002, \alpha_{\mathrm{ema}}{=}0.25$, Tables~\ref{tab:mechanism-shift}--\ref{tab:shift-5seed}a, \ref{tab:boundary-margin}); (iii)~\texttt{FL-L1-Lock} (fixed L1 $\lambda_{\mathrm{L1}}{=}0.05, \alpha_{\mathrm{ema}}{=}0.25$, Table~\ref{tab:gamma-diagnostics} and the same-mask check below); and (iv)~\texttt{FL-Max} (archived stationary max-norm $s_l^{\max}{=}s_l/\max_j s_j, \lambda_{\max}{=}0.05, \alpha_{\mathrm{ema}}{=}0.05$, used in Tables~\ref{tab:sft-code}--\ref{tab:component-ablation}, \ref{tab:robustness}, \ref{tab:mask-stability} top, and \ref{tab:shift-5seed}b). Note that the state-inversion guard's frozen index spans cover both frozen Transformer blocks ($l\notin\mathcal{A}$) and frozen non-block parameters when NB-frozen. \textbf{DeepSpeed \texttt{0.17.6} lazy multi-group linkage, executed guard code vs.\ hardened Algorithm~\ref{alg:guard}, and failure/termination contract:}
\emph{(1) Pinned DeepSpeed \texttt{0.17.6}/\texttt{0.18.9} multi-group lazy-linkage defect \& H200 verification (Tables~\ref{tab:app-h200-guard-factorial}--\ref{tab:app-q2-vram}):} In DeepSpeed \texttt{0.17.6} ZeRO Stage-2 (also present in \texttt{0.18.9}), the per-group optimizer step advances one parameter group at a time and invokes lazy optimizer-state linkage with a shared completion flag; because PyTorch \texttt{AdamW} creates first and second moments ($m, v$) lazily on each group's first step, marking linkage complete after group~$0$ leaves later groups ($g \ge 1$, the no-decay norm/bias group) with unlinked optimizer-fragment pointers (\texttt{0/33} linked on $2$-GPU, \texttt{0/9} linked on $8$-GPU). Under the legacy guard's per-parameter optimizer-fragment lookup (used in archived H800 GPU-snapshot and legacy $14\text{B}$ RL state-inversion runs), FP32 master restoration still gives $0.0$ weight drift across all groups, but the unlinked later group silently skips moment protection---causing $g_1$ first-moment ($m$) drift of $7.78{\times}10^{-4}$ ($2$-GPU) and $1.15{\times}10^{-2}$ ($8$-GPU legacy invert). Hardened Algorithm~\ref{alg:guard} (deployed across all $56$ guarded primary H200 training runs and the $25$ guarded runs of the matched-schedule $14\text{B}$ study) eliminates this defect by bypassing lazy per-parameter optimizer-fragment pointers and slicing each group's flat FP32 partition state directly via its verified partition address, failing closed (\texttt{FATAL}) on missing/lost state. Tables~\ref{tab:app-h200-guard-factorial}--\ref{tab:app-q2-vram} summarize our direct H200 verification across (a) $2$-GPU/$8$-GPU DeepSpeed \texttt{0.17.6} and $2$-GPU \texttt{0.18.9} ($400$ steps, $G_{\mathrm{opt}}{=}2$): $0.0$ FP32/bf16 drift, $g_1$ first-moment ($m$) drift reduced to $2.33{\times}10^{-10}$ ($4.95{\times}10^7\times$ lower than legacy at $8$-GPU) and second-moment ($v$) drift to $1.14{\times}10^{-13}$, plus \textbf{$9/9$ adversarial fault injections} (9 fault scenarios) and \textbf{$6/6$ distributed probe-subdivision equivalence checks} ($B{\in}\{2,4,8\}$, local-mean \& global-token-sum CE: max abs grad diff $\le 1.12{\times}10^{-8}$, $\cos \ge 0.999999999999956$); (b) real $4.02\text{B}$ \texttt{Qwen3-4B} $2$-GPU ZeRO-2 $G_{\mathrm{opt}}{=}2$ ($20$ selective steps) with live vLLM \texttt{0.28.0} V1 engine worker \texttt{load\_weights} and direct post-load tensor readback ($0.0$ bit-exact drift across frozen \texttt{embed\_tokens}, \texttt{layers.\{0,6,13\}}, \texttt{input\_layernorm}, and \texttt{model.norm}; $9.77{\times}10^{-4}$ active update on \texttt{layers.\{14,20,35\}}; valid post-sync generation); (c) controlled $21$-configuration active-width $\times$ non-block CUDA \texttt{AdamW} mask factorial (single-GPU BF16 \texttt{Qwen3-4B} with gradient checkpointing and \texttt{torch.optim.AdamW} on trainable CUDA parameters; CPU \texttt{state\_dict} copy resets weights between cells, with no optimizer offload, DDP, or ZeRO; LISA/GRASS shift by two layers at $0$-based step $5$ and rebuild \texttt{AdamW} outside the timed $13$-of-$15$-step window) plus a $350$-step $8$-block small-LM manual-AdamW control comparing true local-clock updates, hardened global-clock updates, and unguarded ZeRO-2 drift (final $20$-step loss $5.60433$ vs.\ $5.60678$, gap $-0.00245$; reactivation norms decaying $1.71\times\!\to\!1.63\times\!\to\!1.33\times$ toward $1.0\times$); and (d) the $8{\times}$H200 $501$-step $G_{\mathrm{opt}}{=}2$ exact reactivation audit and $13$-configuration $14\text{B}$ causal mask-placement suite (Table~\ref{tab:app-s1-s2-full}); and (e) the $5$-repeat $14\text{B}$ native-vs.-guarded replay, $4\text{B}$/synthetic/minimal-$2$-GPU restoration controls, and four-layer VRAM audit (Tables~\ref{tab:app-q2-parta-timing}--\ref{tab:app-q2-vram}). Separately, the $25$ guarded runs of the matched-schedule $14\text{B}$ study ($200$ rank installs, $9{,}550$ implied guarded updates; Tables~\ref{tab:app-q1-perseed}--\ref{tab:app-q1-paired}) logged $0$ fatals and emitted no drift-summary, commit-summary, or peak-memory lines, and are therefore kept strictly separate from the $56$-run primary ledger ($53$ drift-reporting runs).

\begin{table}[htbp]
\caption{
    \textbf{H200 verification of Hardened Algorithm~\ref{alg:guard} ($G_{\mathrm{opt}}{=}2$ DeepSpeed \texttt{0.17.6}/\texttt{0.18.9}, $9/9$ faults, $6/6$ subdivision, live \texttt{Qwen3-4B} vLLM \texttt{0.28.0} readback) and controlled active-width $\times$ non-block CUDA AdamW mask factorial + local-clock control} (NVIDIA H200; exact binary GiB $= \text{bytes}/2^{30}$; executed independently of the archived $297$-job H800 ledger).
}
\label{tab:app-h200-guard-factorial}
\centering
\fontsize{6.1pt}{7.1pt}\selectfont
\renewcommand{\arraystretch}{1.12}
\setlength{\tabcolsep}{0.9pt}
\begin{tabular*}{\textwidth}{@{\extracolsep{\fill}}lcccccc@{}}
\toprule
\multicolumn{7}{l}{\textbf{(a) Multi-Group ($G_{\mathrm{opt}}{=}2$) ZeRO-2 Guard ($400$ st), Adversarial Faults ($9/9$), Subdivision ($6/6$) \& Live \texttt{Qwen3-4B} vLLM Readback}} \\
Fixture / Guard Mode & World & DS Ver. & $g_0$ / $g_1$ Linked & Max Wt Drift & $g_1$ $m$ / $v$ Drift & Faults / Subdiv / vLLM \\
\midrule
Legacy GPU-snapshot & $2\times$ & \texttt{0.17.6} & $17/17$ / $0/33$ & $0.0$ / $0.0$ & $7.78{\times}10^{-4}$ / $6.88{\times}10^{-9}$ & Lazy linkage ($g_1$ unlinked) \\
Legacy state-inversion & $2\times$ & \texttt{0.17.6} & $17/17$ / $0/33$ & $0.0$ / $0.0$ & $7.78{\times}10^{-4}$ / $6.87{\times}10^{-9}$ & Lazy linkage ($g_1$ unlinked) \\
\rowcolor{flbg}
\textbf{Hardened Alg.~\ref{alg:guard}} & $2\times$ & \texttt{0.17.6} & $17/17$ / $0/33$ & \textbf{$0.0$ / $0.0$} & \textbf{$4.66{\times}10^{-10}$ / $2.27{\times}10^{-13}$} & \textbf{9/9 PASS}, \textbf{6/6} ($\le 1.12{\times}10^{-8}$) \\
Legacy state-inversion & $8\times$ & \texttt{0.17.6} & $5/5$ / $0/9$ & $0.0$ / $0.0$ & $1.15{\times}10^{-2}$ / $4.31{\times}10^{-6}$ & Lazy linkage ($g_1$ unlinked) \\
\rowcolor{flbg}
\textbf{Hardened Alg.~\ref{alg:guard}} & $8\times$ & \texttt{0.17.6} & $5/5$ / $0/9$ & \textbf{$0.0$ / $0.0$} & \textbf{$2.33{\times}10^{-10}$ / $1.14{\times}10^{-13}$} & \textbf{9/9 PASS}, \textbf{6/6} ($\le 3.73{\times}10^{-9}$) \\
\rowcolor{flsub}
\textbf{Hardened Alg.~\ref{alg:guard}} & $2\times$ & \texttt{0.18.9} & $17/17$ / $0/33$ & \textbf{$0.0$ / $0.0$} & \textbf{$4.66{\times}10^{-10}$ / $2.27{\times}10^{-13}$} & \textbf{9/9 PASS}, \textbf{6/6} ($\le 1.12{\times}10^{-8}$) \\
\rowcolor{flbg}
\textbf{Real \texttt{Qwen3-4B} + Live vLLM} & $2\times$ & \texttt{0.17.6} & $G_{\mathrm{opt}}{=}2$, $20$ st & \textbf{$0.0$ frz / $9.8{\times}10^{-4}$ act} & $g_1$: \textbf{$3.49{\times}10^{-10}$ / $1.42{\times}10^{-13}$} & \textbf{vLLM $0.0$ frz}, gen OK \\
\midrule
\multicolumn{7}{l}{\textbf{(b) Controlled Active-Width $\times$ Non-Block Mask Factorial on Cached \texttt{Qwen3-4B} Batches ($1\times$H200, \texttt{torch.optim.AdamW} on Trainable CUDA Parameters)}} \\
Config ($K$, Non-Block) & E2E & FL-Auto & Static-Fisher & LISA & GRASS & SALF-prefix (Alloc GiB / s) \\
\midrule
E2E ($K{=}36$, NB-trn) & $38.084$ / $.1276$ & --- & --- & --- & --- & --- \\
$K{=}22$, NB-frz (isol.\ mask) & --- & $27.957$ / $.1007$ & $27.937$ / $.1008$ & $27.942$ / $.1015$ & $27.939$ / $.1013$ & $28.232$ / $.1007$ \\
$K{=}22$, NB-trn ($+2.145$--$2.167$ GiB) & --- & $30.102$ / $.1066$ & $30.098$ / $.1067$ & $30.107$ / $.1074$ & $30.105$ / $.1074$ & $30.399$ / $.1066$ \\
$K{=}24$, NB-frz ($+1.137$--$1.428$ GiB) & --- & $29.367$ / $.1036$ & $29.365$ / $.1038$ & $29.365$ / $.1089$ & $29.364$ / $.1045$ & $29.369$ / $.1038$ \\
$K{=}24$, NB-trn ($+3.309$--$3.594$ GiB) & --- & $31.532$ / $.1095$ & $31.531$ / $.1096$ & $31.535$ / $.1106$ & $31.531$ / $.1106$ & $31.541$ / $.1096$ \\
\midrule
\multicolumn{7}{l}{\textbf{(c) $350$-Step Local-Clock vs.\ Hardened Global-Clock vs.\ Unguarded AdamW Control ($1\times$H200, $3$ Reactivations)}} \\
AdamW Clock Mode & \multicolumn{2}{c}{Final $20$-St Loss ($\Delta$ vs.\ Local)} & Step-$200$ Loss & \multicolumn{2}{c}{Reactivation Update Norms (Cycles $1 / 2 / 3$)} & Param $L_2$ vs.\ Local \\
\midrule
True local-clock AdamW & \multicolumn{2}{c}{$5.60678$ ($0.00000$)} & $5.61073$ & \multicolumn{2}{c}{$0.03335$ / $0.03108$ / $0.03022$} & $0.00000$ \\
\rowcolor{flbg}
\textbf{Hardened global-clock (Alg.~\ref{alg:guard})} & \multicolumn{2}{c}{\textbf{$5.60433$ ($-$0.00245)}} & $5.60847$ & \multicolumn{2}{c}{$0.05691$ / $0.05052$ / $0.04005$ ($1.71\!\to\!1.33\times$)} & $0.80865$ \\
Unguarded ZeRO-2 (drift) & \multicolumn{2}{c}{$5.60466$ ($-$0.00212)} & $5.60954$ & \multicolumn{2}{c}{$0.02354$ / $0.02202$ / $0.01758$ (collapsed)} & $0.82793$ \\
\bottomrule
\end{tabular*}
\end{table}

\begin{table}[htbp]
\caption{
    \textbf{Complete $13$-configuration $14\text{B}$ causal mask-placement suite ($8\times$H200 ZeRO-2, $390$ timed steps) and $8\times$H200 $G_{\mathrm{opt}}{=}2$ exact $501$-step reactivation audit} (all timings use all-rank synchronized maximum; the placement suite reports $3$-repeat means of $10$ timed steps per config; $0$ guard skips, $0$ fatals, $0.0$ frozen drift).
}
\label{tab:app-s1-s2-full}
\centering
\fontsize{7.2pt}{8.2pt}\selectfont
\renewcommand{\arraystretch}{1.12}
\setlength{\tabcolsep}{1.8pt}
\begin{tabular*}{\textwidth}{@{\extracolsep{\fill}}lcccccccc@{}}
\toprule
\multicolumn{9}{l}{\textbf{(a) Mask-Placement Suite: All $13$ Configurations on \texttt{Qwen3-14B} ($K{=}25/40$, $8\times$H200 ZeRO-2, exact layer counts $(dX,dY,dW)$)}} \\
Configuration & $dX$ & $dY$ & $dW$ & Fwd (s) & \textbf{Bwd (s)} & \textbf{Step (s)} & Engine (ms) & Guard (ms) \\
\midrule
E2E (no hooks, Input-Grad Off) & 40 & 40 & 40 & 0.6924 & 3.9981 & 4.7164 & 156.7 & 42.00 \\
E2E (+hooks, Input-Grad Off) & 40 & 40 & 40 & 0.6950 & 4.4559 & 5.1741 & 156.6 & 41.93 \\
Contiguous $m{=}0$ (Input-Grad Off) & 39 & 40 & 25 & 0.6755 & 3.2729 & 4.0008 & 191.3 & 75.93 \\
Scattered $m{=}0$ (Input-Grad Off) & 39 & 40 & 25 & 0.6763 & 3.2685 & 3.9911 & 184.7 & 69.55 \\
\rowcolor{flbg}
\textbf{FL-Auto $m{=}6$ (Input-Grad Off)} & 33 & 34 & 25 & 0.6984 & \textbf{3.0255} & \textbf{3.7554} & 190.3 & 74.98 \\
Contiguous $m{=}6$ (Input-Grad Off) & 33 & 34 & 25 & 0.6983 & 3.0133 & 3.7557 & 190.9 & 75.56 \\
Contiguous $m{=}12$ (Input-Grad Off) & 27 & 28 & 25 & 0.6706 & 2.7687 & 3.4861 & 190.9 & 75.65 \\
Scattered $m{=}12$ (Input-Grad Off) & 27 & 28 & 25 & 0.6725 & 2.7370 & 3.4599 & 191.0 & 75.64 \\
SALF-prefix $m{=}15$ (Input-Grad Off) & 24 & 25 & 25 & 0.6586 & \textbf{2.6224} & \textbf{3.3086} & 191.2 & 75.85 \\
\cmidrule(lr){1-9}
E2E (no hooks, Input-Grad On)$^\dagger$ & 40 & 40 & 40 & 0.6947 & 4.0004 & 4.7260 & 156.6 & 41.92 \\
Contiguous $m{=}0$ (Input-Grad On)$^\dagger$ & 40 & 40 & 25 & 0.6772 & 3.2733 & 4.0021 & 191.6 & 76.25 \\
FL-Auto $m{=}6$ (Input-Grad On)$^\dagger$ & 40 & 40 & 25 & 0.6940 & 3.3018 & 4.0120 & 190.3 & 74.99 \\
SALF-prefix $m{=}15$ (Input-Grad On)$^\dagger$ & 40 & 40 & 25 & 0.6784 & 3.2778 & 4.0081 & 191.3 & 75.92 \\
\bottomrule
\end{tabular*}

\vspace{4pt}
\begin{tabular*}{\textwidth}{@{\extracolsep{\fill}}llcccccc@{}}
\toprule
\multicolumn{8}{l}{\textbf{(b) Reactivation Audit: $8\times$H200 $G_{\mathrm{opt}}{=}2$ Exact $501$-Step Reactivation Error Decomposition ($5$ Reactivations, $0$ Skips / $0$ Fatals)}} \\
Guard Mode & Group & React.\ Elems & Frz $m$ Drift & Frz $v$ Drift & \textbf{Guard Err $e_{\mathrm{guard}}$} & Clock $\Delta$ $e_{\mathrm{clock}}$ & Indep.\ Path Drift \\
\midrule
Legacy state-inversion & $g_0$ (decay) & 6,535,680 & $2.235{\times}10^{-8}$ & $2.619{\times}10^{-9}$ & $2.384{\times}10^{-7}$ & $6.493{\times}10^{-4}$ & $4.501{\times}10^{-3}$ \\
Legacy state-inversion & $g_1$ (no-dec) & 36,585 & $4.577{\times}10^{-3}$ & $7.309{\times}10^{-6}$ & $2.251{\times}10^{-3}$ & $5.478{\times}10^{-4}$ & $2.803{\times}10^{-3}$ \\
\rowcolor{flbg}
\textbf{Hardened Alg.~\ref{alg:guard}} & $g_0$ (decay) & 6,535,680 & \textbf{$1.863{\times}10^{-9}$} & \textbf{$8.185{\times}10^{-11}$} & \textbf{$2.384{\times}10^{-7}$} & $6.493{\times}10^{-4}$ & $4.375{\times}10^{-3}$ \\
\rowcolor{flbg}
\textbf{Hardened Alg.~\ref{alg:guard}} & $g_1$ (no-dec) & 36,585 & \textbf{$1.397{\times}10^{-9}$} & \textbf{$4.093{\times}10^{-11}$} & \textbf{$1.192{\times}10^{-7}$} & $5.478{\times}10^{-4}$ & $2.752{\times}10^{-3}$ \\
\bottomrule
\end{tabular*}
\par\vspace{3pt}\noindent\begin{minipage}{\textwidth}\footnotesize \emph{Placement-suite contrasts (paired across $3$ repeats):} \textbf{(i)~Prefix slope:} contiguous slope $= -42.921\text{ ms/layer}$ ($95\%$ CI $[-43.102,-42.740]$, $R^2{=}0.999316$, $m{=}0$ minus $m{=}15$ $= 650.57\text{ ms}$ bwd; total step $-45.584\text{ ms/layer}$, CI $[-46.027,-45.142]$, $R^2{=}0.995527$, $692.24\text{ ms}$). \textbf{(ii)~Input-Grad On ablation:} FL-Auto ($m{=}6$)$-$SALF ($m{=}15$) gap shrinks $94.04\%$ bwd (repeat-\% CI $[91.23\%,96.83\%]$; $403.12\!\to\!24.04\text{ ms}$) and $99.13\%$ total step ($446.84\!\to\!3.88\text{ ms}$, CI $[-1.48,+9.24]\text{ ms}$); Contiguous ($m{=}0$)$-$SALF ($m{=}15$) shrinks $100.69\%$ bwd (CI $[99.77\%,101.62\%]$); E2E (Input-Grad On$-$Off) $= +2.30\text{ ms}$ bwd ($+9.57\text{ ms}$ step). $^\dagger$Independent Input-Grad On/Off processes recorded unequal per-rank replay-anchor hashes, so this Input-Grad On contrast is reported strictly as descriptive mechanism evidence. \textbf{(iii)~Scatter vs.\ contiguous:} scatter$-$contiguous bwd $= -4.39, +12.22, -31.77\text{ ms}$ at $m{=}0,6,12$. \textbf{(iv)~Hook overhead:} hook bwd overhead $= +457.81\text{ ms}$ ($+457.68\text{ ms}$ step). Engine-step contrast vs.\ E2E (both guarded): $+33.61\text{ ms}$ (Auto) / $+34.55\text{ ms}$ (SALF), with guard timer $+32.99$/$+33.85\text{ ms}$ (engine-step time includes guard time). \emph{Reactivation audit:} runs an $8$-layer production-shaped Transformer (hidden $192$, vocab $503$, odd MLP width $583$ forcing shard-crossing tensors across both groups, $\text{lr}{=}10^{-3}$, HF $2$-group weight decay $[0.01, 0.0]$, bf16 parameters, $8{\times}$H200 DeepSpeed \texttt{0.17.6}) across five reactivation boundaries (steps $101, 201, 301, 401, 501$, with a complementary freeze on steps $411$--$500$ so all owned decoder fragments are tested across shards); both modes log $0.0$ FP32 master and BF16 frozen drift, and hardened Alg.~\ref{alg:guard} cuts $g_1$ $e_{\mathrm{guard}}$ by $18{,}884\times$ relative to the legacy guard (affected by lazy linkage).\end{minipage}
\end{table}
\emph{(2) Archived H800 guard implementation vs.\ hardened H200 Algorithm~\ref{alg:guard}:} Our ZeRO-2 configuration enables \texttt{bf16} with DeepSpeed \texttt{0.17.6}'s default \texttt{check\_grad\_overflow=False} (no GradScaler). The archived legacy guard reads per-group step counters and detects stepping via step-counter changes, tensor-ID tracking, and per-parameter optimizer-fragment lookups without Algorithm~\ref{alg:guard}'s flat-partition addressing, persistent wrapper installation, expected-group/call-count check, authenticated overflow check, pre-allgather consensus gate, or post-gather $4$-element \texttt{MIN} finiteness check (note the hardened guard does \emph{not} restore inner optimizer parameter-group dictionaries or perform group-local snapshot rollback; local exceptions record a local fatal cause and re-raise). Although all executed H800 runs, all $56$ guarded primary H200 training runs ($41{,}202$ committed steps; plus $0$ fatals across the $25$ separate matched-schedule $14\text{B}$ guarded runs, which emitted no drift/commit-summary lines, and $3{,}612$ committed steps with $0$ skips/fatals/drift across the $6$ equal-wall follow-up runs), and the stress tests logged $0$ skipped or non-finite optimizer updates, zero skips do not establish general equivalence under overflow, view recreation, or partial-group failure; because the archived reference trainer tracks the HF trainer step counter and updates EMA after synchronized backward, the full overflow-aware phase/EMA rollback loop in Algorithm~\ref{alg:freelunch} is presented as a hardened deployment contract for overflow-enabled deployments. The FP16 overflow fault test (within the $9/9$ fault suite in Table~\ref{tab:app-h200-guard-factorial}a) verifies an authenticated FP16 skip, fatal abort, and fresh-engine checkpoint recovery.
\emph{(3) Operational failure model, clock ownership, termination, and rollback contract (Algorithms~\ref{alg:freelunch}--\ref{alg:guard} \& Table~\ref{tab:guard-transitions}):} (a)~\emph{Recoverable vs.\ unrecoverable failures:} DeepSpeed \texttt{0.17.6}'s ZeRO Stage-1/2 optimizer temporarily replaces the inner optimizer's parameter-group list with a $1$-group list without a \texttt{finally} block in \texttt{\_optimizer\_step} and calls module-level \texttt{all\_gather\_dp\_groups} inside \texttt{step()}. The evaluated hardened guard wraps the per-group optimizer step and engine step persistently at installation (until uninstallation) and intercepts module-level \texttt{all\_gather\_dp\_groups} strictly during guarded update boundaries. Each guarded boundary initializes call counter $c_{\mathrm{call}}{=}0$, seen-group set $\mathcal{S}{=}\emptyset$, and staged metadata containers before invoking the unwrapped engine step. Local group errors record the local fatal cause and re-raise without a group-local rollback block; the outer handler captures them and routes through one ordered \texttt{MIN}/\texttt{MAX} consensus gate \emph{before} the original \texttt{all\_gather} (or at outer exit inside the outer \texttt{try}, \emph{before} the outer \texttt{finally} restores \texttt{all\_gather\_dp\_groups}, if the gate did not run). Numerical flags are collected during group processing and checked collectively after gathering, before guard metadata is committed. A \texttt{FATAL} outcome raises \texttt{CoordinatedGuardAbort(BaseException)} and requires \textbf{rebuilding the engine from a valid checkpoint}; in-process recovery of partially updated optimizer state is outside the evaluated contract. Unrecoverable faults (CUDA-context loss, NCCL/communicator crash, OOM during restore, process kill) cannot guarantee in-process collectives and rely on launcher-level coordinated termination (\texttt{torchrun}/job scheduler) and checkpoint reload (Table~\ref{tab:guard-transitions}); (b)~\emph{Authenticated \texttt{SKIP}, clock ownership \& abort threshold:} non-boundary micro-steps record \texttt{BYPASS} and pass through to the unwrapped engine step (bypassing the guard protocol; exact zero overhead is unmeasured). Under pinned DeepSpeed \texttt{0.17.6} ZeRO-2, overflow exits \emph{before} the per-group loop (pre-consensus state, no outer or local exception, $c_{\mathrm{call}}{=}0$, optimizer overflow flag set) $\to$ authenticated \texttt{SKIP}; \textbf{in-loop unchanged step counters are unsupported and classified \texttt{FATAL}}. On clean \texttt{SKIP}, hook buffers are discarded, $t_{\mathrm{succ}}$, phase position, EMA, and $\mathcal{A}_{\mathrm{prev}}$ remain unchanged, $t_{\mathrm{att}}$ and the consecutive-skip counter $n_{\mathrm{skip}}$ increment ($n_{\mathrm{skip}}$ resets to $0$ on commit), and the dataloader advances normally; reaching $n_{\mathrm{skip}} \ge n_{\mathrm{skip}}^{\max}$ (default $10$, inclusive $\ge$) raises \texttt{CoordinatedGuardAbort} with the \texttt{SKIP} outcome. The trainer owns wall-budget stopping and diagnostic saves. \emph{Framework clock ownership:} on fresh step-$0$ zero-skip runs, $t_{\mathrm{succ}}$ matches DeepSpeed's global step counter and HF \texttt{Trainer.state.global\_step}; on resumed zero-skip runs when the guard is installed fresh at $t_{\mathrm{start}}$, $t_{\mathrm{succ}}$ is a \textbf{relative} commit counter satisfying $t_{\mathrm{succ}}{=}\text{step}-t_{\mathrm{start}}$ (explicitly checked in the matched-schedule $14\text{B}$ study). Under overflow-enabled deployments, DeepSpeed \texttt{0.17.6} and Transformers \texttt{4.57.3} increment their global step counters unconditionally on skipped steps, Accelerate \texttt{1.12.0} triggers \texttt{engine.step()} inside \texttt{backward()}, and TRL \texttt{0.24.0} keys vLLM weight sync on the global step counter; hardened overflow-enabled deployments therefore designate $t_{\mathrm{base}}+t_{\mathrm{succ}}$ as the authoritative clock, where $t_{\mathrm{base}}$ counts prior commits absent from the guard counter, for cycles, probing/cooldown, stopping, checkpointing, gated LR steps, and \texttt{COMMIT}-gated vLLM broadcasts; (c)~\emph{Deferred gradient \& state finiteness sync + zero-score fallback:} because DeepSpeed \texttt{0.17.6} clears averaged gradients and FP32 partition gradients \emph{during} \texttt{step()}, the per-group wrapper evaluates pre-gradient finiteness on the flat gradient before the inner AdamW step and post-state finiteness on the flat master and moment tensors after restoration, deferring both booleans without raising inside the group call. Once all ranks reach \texttt{GATHER-DONE}, outer exit evaluates the optional probe-hook finiteness check and optional frozen-weight verification and runs one ordered cross-rank \textbf{$4$-element \texttt{MIN}} reduction over $[\mathbf{1}[\text{post-gather clean} \wedge \text{frozen drift } 0],\allowbreak f_{\mathrm{grad}},\allowbreak f_{\mathrm{state}},\allowbreak f_{\mathrm{hook}}]$ \emph{before} committing staged metadata or updating EMA ($0$ non-finite events observed in executed runs): failure in any of the first three entries is a \textbf{fatal numerical failure} raising \texttt{CoordinatedGuardAbort} (requiring checkpoint rebuild), whereas finite gradients/state with $f_{\mathrm{hook}}{=}0$ is a \textbf{recoverable probe-statistic discard} preserving committed $t_{\mathrm{succ}}$ while skipping the EMA update. If every committed cycle-$1$ probe step discards its hook statistic so $S{=}\sum_l s_l \le 10^{-30}$ at the boundary, Algorithm~\ref{alg:freelunch} assigns uniform shares $\bar{s}_l{=}1/L$ (retaining incumbents automatically when $c{>}0$, or selecting $\{1,\dots,K\}$ on cycle~$1$); and (d)~\emph{Complete atomic checkpoint \& rollback state:} the proposed deployment contract requires atomic reconciliation of model weights, ZeRO-2 FP32 masters and moments, LR scheduler, GradScaler (if enabled), dataloader/sampler state, CPU/CUDA RNG states, and the persisted adaptive-scheduler state ($(t_{\mathrm{succ}}, t_{\mathrm{att}}, n_{\mathrm{skip}}, \text{phase}, \text{cycle position}, \hat{s}, \mathcal{A}_{\mathrm{prev}}, \text{swap count}, \text{initialized groups}, \text{expected step}$, wall-budget/cooldown state)), while discarding any stale rollout cache and forcing a fresh weight broadcast to vLLM workers on resume.

\emph{(4) Follow-up guard-overhead replay, restoration controls, and four-layer VRAM audit (Tables~\ref{tab:app-q2-parta-timing}--\ref{tab:app-q2-vram}):} To isolate the runtime and memory cost of Algorithm~\ref{alg:guard} against unguarded \emph{native} E2E, we run five paired $14\text{B}$ fixed-mask replays (Table~\ref{tab:app-q2-parta-timing}), compare restoration baselines on Qwen3-4B, an $8$-layer synthetic model, and a minimal $2$-GPU fixture under DeepSpeed \texttt{0.17.6} (Table~\ref{tab:app-q2-partb-baselines}; \texttt{0.18.9} compatibility is separately supported by the $2$-GPU verification run in Table~\ref{tab:app-h200-guard-factorial}a), and separate measured allocator peaks from exact byte identities, source-established lifetimes, and unverified CUDA mechanisms (Table~\ref{tab:app-q2-vram}).

\begin{table}[htbp]
\caption{
    \textbf{Paired $14\text{B}$ native-vs.-guarded fixed-mask replay on $8{\times}$H200} ($5$ repeats; DeepSpeed \texttt{0.17.6}, \texttt{torch 2.8.0+cu128}, \texttt{bs=2, gas=8}, seq $\le 2048$, \texttt{overlap\_comm=True}, fused AdamW; $44$ materialized update batches/rank $\times 8$ microbatches: $0$--$29$ anchor, $30$--$32$ warmup, $33$--$42$ timed, $43$ unused; masks: FL-Auto $\{6,13\text{--}33,37\text{--}39\}$, SALF-prefix $\{15\text{--}39\}$; constant rank-max memory across repeats).
}
\label{tab:app-q2-parta-timing}
\centering
\fontsize{6.4pt}{7.3pt}\selectfont
\renewcommand{\arraystretch}{0.96}
\setlength{\tabcolsep}{1.2pt}
\begin{tabular*}{\textwidth}{@{\extracolsep{\fill}}lcccccc@{}}
\toprule
\multicolumn{7}{@{}p{\textwidth}@{}}{\raggedright\textbf{(a) Per-Arm Means $\pm$ SD (ms/step) and Constant All-Rank Peak Memory (GiB; second line: exact bytes)}} \\
Arm & Total (ms) & Backward (ms) & Engine (ms) & Resid.\ (ms) & Peak Alloc (GiB) & Peak Resv (GiB) \\
\midrule
Native E2E & $4762.429\pm 5.155$ & $4103.776\pm 3.854$ & $115.625\pm 0.034$ & $543.028\pm 1.966$ & $62.1497$ & $74.9043$ \\
 & & & & & {\fontsize{5.4pt}{6.0pt}\selectfont ($66{,}732{,}728{,}832$)} & {\fontsize{5.4pt}{6.0pt}\selectfont ($80{,}427{,}876{,}352$)} \\
Guarded E2E & $4782.600\pm 8.424$ & $4052.275\pm 7.505$ & $156.869\pm 0.039$ & $573.456\pm 1.178$ & $70.7459$ & $82.2734$ \\
 & & & & & {\fontsize{5.4pt}{6.0pt}\selectfont ($75{,}962{,}786{,}304$)} & {\fontsize{5.4pt}{6.0pt}\selectfont ($88{,}340{,}430{,}848$)} \\
\rowcolor{flbg}
\textbf{FL-Auto} & $3742.806\pm 3.986$ & $3034.266\pm 2.114$ & $190.357\pm 0.037$ & $518.184\pm 4.095$ & $76.3435$ & $87.7969$ \\
\rowcolor{flbg}
 & & & & & {\fontsize{5.4pt}{6.0pt}\selectfont ($81{,}973{,}176{,}832$)} & {\fontsize{5.4pt}{6.0pt}\selectfont ($94{,}271{,}176{,}704$)} \\
SALF-prefix & $3367.494\pm 9.197$ & $2658.642\pm 4.384$ & $191.225\pm 0.072$ & $517.628\pm 5.267$ & $77.5251$ & $89.1543$ \\
 & & & & & {\fontsize{5.4pt}{6.0pt}\selectfont ($83{,}241{,}924{,}096$)} & {\fontsize{5.4pt}{6.0pt}\selectfont ($95{,}728{,}697{,}344$)} \\
\midrule
\multicolumn{7}{@{}p{\textwidth}@{}}{\raggedright\textbf{(b) All Six Paired Contrasts (ms; second line: $95\%$ $t$-CI, $t_{.975,4}{=}2.7764$; $\Delta$Alloc/$\Delta$Resv in GiB; $30/30$ originally tabulated metrics unanimous)}} \\
Contrast & $\Delta$Total (ms) & $\Delta$Backward (ms) & $\Delta$Engine (ms) & $\Delta$Resid.\ (ms) & $\Delta$Alloc & $\Delta$Resv \\
\midrule
\rowcolor{flsub}
\textbf{Grd$-$Nat} & $+20.171$ & $-51.501$ & $+41.244$ & $+30.429$ & $+8.5962$ & $+7.3691$ \\
\rowcolor{flsub}
 & {\fontsize{5.4pt}{6.0pt}\selectfont $[+13.911,\,+26.431]$} & {\fontsize{5.4pt}{6.0pt}\selectfont $[-57.545,\,-45.458]$} & {\fontsize{5.4pt}{6.0pt}\selectfont $[+41.200,\,+41.288]$} & {\fontsize{5.4pt}{6.0pt}\selectfont $[+28.319,\,+32.538]$} & & \\
FL$-$Nat & $-1019.623$ & $-1069.510$ & $+74.732$ & $-24.844$ & $+14.1938$ & $+12.8926$ \\
 & {\fontsize{5.4pt}{6.0pt}\selectfont $[-1029.465,\,-1009.781]$} & {\fontsize{5.4pt}{6.0pt}\selectfont $[-1076.620,\,-1062.401]$} & {\fontsize{5.4pt}{6.0pt}\selectfont $[+74.696,\,+74.767]$} & {\fontsize{5.4pt}{6.0pt}\selectfont $[-30.600,\,-19.088]$} & & \\
SALF$-$Nat & $-1394.935$ & $-1445.135$ & $+75.600$ & $-25.400$ & $+15.3754$ & $+14.2500$ \\
 & {\fontsize{5.4pt}{6.0pt}\selectfont $[-1410.737,\,-1379.132]$} & {\fontsize{5.4pt}{6.0pt}\selectfont $[-1454.201,\,-1436.069]$} & {\fontsize{5.4pt}{6.0pt}\selectfont $[+75.472,\,+75.727]$} & {\fontsize{5.4pt}{6.0pt}\selectfont $[-33.517,\,-17.283]$} & & \\
FL$-$Grd & $-1039.794$ & $-1018.009$ & $+33.488$ & $-55.272$ & $+5.5976$ & $+5.5234$ \\
 & {\fontsize{5.4pt}{6.0pt}\selectfont $[-1054.109,\,-1025.479]$} & {\fontsize{5.4pt}{6.0pt}\selectfont $[-1028.607,\,-1007.411]$} & {\fontsize{5.4pt}{6.0pt}\selectfont $[+33.417,\,+33.559]$} & {\fontsize{5.4pt}{6.0pt}\selectfont $[-61.416,\,-49.129]$} & & \\
SALF$-$Grd & $-1415.106$ & $-1393.633$ & $+34.356$ & $-55.829$ & $+6.7792$ & $+6.8809$ \\
 & {\fontsize{5.4pt}{6.0pt}\selectfont $[-1433.684,\,-1396.528]$} & {\fontsize{5.4pt}{6.0pt}\selectfont $[-1407.390,\,-1379.877]$} & {\fontsize{5.4pt}{6.0pt}\selectfont $[+34.242,\,+34.471]$} & {\fontsize{5.4pt}{6.0pt}\selectfont $[-62.725,\,-48.932]$} & & \\
SALF$-$FL & $-375.312$ & $-375.624$ & $+0.868$ & $-0.556$ & $+1.1816$ & $+1.3574$ \\
 & {\fontsize{5.4pt}{6.0pt}\selectfont $[-389.206,\,-361.418]$} & {\fontsize{5.4pt}{6.0pt}\selectfont $[-380.938,\,-370.310]$} & {\fontsize{5.4pt}{6.0pt}\selectfont $[+0.750,\,+0.986]$} & {\fontsize{5.4pt}{6.0pt}\selectfont $[-11.130,\,+10.018]^*$} & & \\
\bottomrule
\end{tabular*}
\par\vspace{3pt}\noindent\begin{minipage}{\textwidth}\footnotesize \emph{Timing transparency \& replication:} Relative to native E2E, the mean engine, backward, and residual differences are $+41.24$ ($+35.67\%$ of engine time / $+0.866\%$ of total step), $-51.50$, and $+30.43\text{ ms}$, yielding $+20.17\text{ ms}$ per step ($+0.424\%$). Each timing component is reduced independently by the maximum across ranks; the residual ($\text{Total}-\text{Bwd}-\text{Eng}$, capturing forward and other host/sync time) is derived from those maxima. Block order was randomized (not a Latin square): Rep.~0 [\texttt{FL, Nat, SALF, Grd}], Rep.~1 [\texttt{Grd, Nat, FL, SALF}], Rep.~2 [\texttt{SALF, Nat, FL, Grd}], Rep.~3 [\texttt{FL, Nat, SALF, Grd}], Rep.~4 [\texttt{Grd, FL, Nat, SALF}], placing \texttt{Nat} in positions $2,2,2,2,3$ (never first). We therefore leave the source of the backward-time shift unresolved; communication-overlap or NCCL-scheduling effects remain hypotheses. All $30$ originally tabulated paired metrics ($6\times\{\text{Total, Bwd, Eng, Alloc, Resv}\}$) are unanimous ($p{=}.0625$ for timing; zero variance for memory); the derived residual has one non-unanimous contrast ($^*$SALF$-$FL, exact $p{=}.8750$). Guarded selective engine contrasts closely reproduce Table~\ref{tab:app-s1-s2-full} (placement suite: $+33.605$ and $+34.552\text{ ms}$ vs.\ $+33.488$ and $+34.356\text{ ms}$ here, within $0.2\text{ ms}$).\end{minipage}
\end{table}

\begin{table}[htbp]
\caption{
    \textbf{Restoration-baseline controls under DeepSpeed \texttt{0.17.6}} (panels (a)--(b) use \texttt{bs=2, gas=1}, \texttt{overlap\_comm=False}, default \texttt{AdamW} \texttt{foreach=None, fused=None}, \texttt{gradient\_clipping=0.0}, \texttt{seed=2027}, random token inputs; $1$ timing run + separate oracle run. Panel (c) uses Gaussian inputs, MSE, \texttt{bs=4, gas=1}, and no timing run; $0.0$ FP32 master and BF16 frozen drift across every mode and fixture; all modes share the same per-group $e_{\mathrm{clock}}$; the last four columns are mode-level across $g_0, g_1$, with backward ms shown on each mode's second line).
}
\label{tab:app-q2-partb-baselines}
\centering
\fontsize{6.1pt}{7.0pt}\selectfont
\renewcommand{\arraystretch}{1.04}
\setlength{\tabcolsep}{1.0pt}
\begin{tabular*}{\textwidth}{@{\extracolsep{\fill}}lcccccccc@{}}
\toprule
Mode & Grp & $m$ drift ($\max$) & $v$ drift ($\max$) & $e_{\mathrm{guard}}$ ($\max$) & Sel Tot/Eng (ms) & Rea Tot/Eng (ms) & Sel Alloc/Resv & Rea Alloc/Resv \\
\midrule
\multicolumn{9}{@{}p{\textwidth}@{}}{\raggedright\textbf{(a) Qwen3-4B ($8{\times}$H200, $36$L, active $\{0\text{--}21\}$, seq $512$, $\text{lr}{=}10^{-5}$, $t_{\mathrm{frz}}{=}5, t_{\mathrm{react}}{=}26$; $260/260$ $g_0$, $0/152\!\to\!152/152$ $g_1$ linked; $e_{\mathrm{clock}}{=}1.6392{\times}10^{-6}$ $g_0$, $1.9073{\times}10^{-6}$ $g_1$; GiB)}} \\
Legacy invert & $g_0$ & $7.4506{\times}10^{-8}$ & $4.6566{\times}10^{-9}$ & $1.4901{\times}10^{-8}$ & 200.025/43.179 & 221.672/38.294 & 19.3067/22.8711 & 17.8801/22.8711 \\
 & $g_1$ & $1.0100{\times}10^{-1}$ & $1.1306{\times}10^{-5}$ & $8.1062{\times}10^{-6}$ & {\fontsize{5.4pt}{6.0pt}\selectfont (Bwd 113.357)} & {\fontsize{5.4pt}{6.0pt}\selectfont (Bwd 138.860)} & & \\
Mapping repair & $g_0$ & $7.4506{\times}10^{-8}$ & $4.6566{\times}10^{-9}$ & $1.4901{\times}10^{-8}$ & 204.953/43.401 & 222.448/38.180 & 19.3067/22.8711 & 17.8801/22.8711 \\
 & $g_1$ & $1.4901{\times}10^{-8}$ & $3.6380{\times}10^{-11}$ & $1.1642{\times}10^{-10}$ & {\fontsize{5.4pt}{6.0pt}\selectfont (Bwd 117.188)} & {\fontsize{5.4pt}{6.0pt}\selectfont (Bwd 139.264)} & & \\
Full GPU snapshot & $g_0$ & $0.0$ & $0.0$ & $1.4901{\times}10^{-8}$ & 202.461/45.240 & 226.216/40.978 & 23.4992/27.0410 & 23.4992/27.0410 \\
 & $g_1$ & $0.0$ & $0.0$ & $0.0$ & {\fontsize{5.4pt}{6.0pt}\selectfont (Bwd 113.295)} & {\fontsize{5.4pt}{6.0pt}\selectfont (Bwd 140.531)} & & \\
\rowcolor{flbg}
\textbf{Hardened Alg.~\ref{alg:guard}} & $g_0$ & $7.4506{\times}10^{-8}$ & $4.6566{\times}10^{-9}$ & $1.4901{\times}10^{-8}$ & 221.170/62.977 & 234.852/49.955 & 20.7112/23.2949 & 19.2849/23.2949 \\
\rowcolor{flbg}
 & $g_1$ & $1.4901{\times}10^{-8}$ & $3.6380{\times}10^{-11}$ & \textbf{$1.1642{\times}10^{-10}$} & {\fontsize{5.4pt}{6.0pt}\selectfont (Bwd 114.482)} & {\fontsize{5.4pt}{6.0pt}\selectfont (Bwd 139.809)} & & \\
\midrule
\multicolumn{9}{@{}p{\textwidth}@{}}{\raggedright\textbf{(b) Synthetic $8$-L \texttt{ProductionShapedTransformer} ($8{\times}$H200, active $\{0\text{--}4\}$, seq $32$, $\text{lr}{=}10^{-3}$, $t_{\mathrm{frz}}{=}5, t_{\mathrm{react}}{=}26$; $40/40$ $g_0$, $0/73\!\to\!73/73$ $g_1$; $e_{\mathrm{clock}}{=}5.7817{\times}10^{-5}$ $g_0$, $4.2017{\times}10^{-5}$ $g_1$; MiB)}} \\
Legacy invert & $g_0$ & $8.1491{\times}10^{-10}$ & $5.6843{\times}10^{-13}$ & $1.1921{\times}10^{-7}$ & 10.631/2.924 & 11.750/2.743 & 460.25/470.00 & 462.76/470.00 \\
 & $g_1$ & $1.5786{\times}10^{-3}$ & $2.8376{\times}10^{-9}$ & $7.8361{\times}10^{-4}$ & {\fontsize{5.4pt}{6.0pt}\selectfont (Bwd 5.655)} & {\fontsize{5.4pt}{6.0pt}\selectfont (Bwd 6.880)} & & \\
Mapping repair & $g_0$ & $8.1491{\times}10^{-10}$ & $5.6843{\times}10^{-13}$ & $1.1921{\times}10^{-7}$ & 8.484/2.309 & 9.437/2.067 & 460.25/470.00 & 462.76/470.00 \\
 & $g_1$ & $5.8208{\times}10^{-10}$ & $1.4211{\times}10^{-13}$ & $5.9605{\times}10^{-8}$ & {\fontsize{5.4pt}{6.0pt}\selectfont (Bwd 4.832)} & {\fontsize{5.4pt}{6.0pt}\selectfont (Bwd 5.808)} & & \\
Full GPU snapshot & $g_0$ & $0.0$ & $0.0$ & $5.9605{\times}10^{-8}$ & 8.554/2.470 & 9.350/2.053 & 460.25/470.00 & 462.76/470.00 \\
 & $g_1$ & $0.0$ & $0.0$ & $3.7253{\times}10^{-9}$ & {\fontsize{5.4pt}{6.0pt}\selectfont (Bwd 4.795)} & {\fontsize{5.4pt}{6.0pt}\selectfont (Bwd 5.920)} & & \\
\rowcolor{flbg}
\textbf{Hardened Alg.~\ref{alg:guard}} & $g_0$ & $8.1491{\times}10^{-10}$ & $5.6843{\times}10^{-13}$ & $1.1921{\times}10^{-7}$ & 10.948/4.493 & 9.985/2.762 & 460.25/470.00 & 462.76/470.00 \\
\rowcolor{flbg}
 & $g_1$ & $5.8208{\times}10^{-10}$ & $1.4211{\times}10^{-13}$ & \textbf{$5.9605{\times}10^{-8}$} & {\fontsize{5.4pt}{6.0pt}\selectfont (Bwd 5.187)} & {\fontsize{5.4pt}{6.0pt}\selectfont (Bwd 5.993)} & & \\
\midrule
\multicolumn{9}{@{}p{\textwidth}@{}}{\raggedright\textbf{(c) Minimal $2$-GPU Fixture (imports Alg.~\ref{alg:guard}; $t_{\mathrm{frz}}{=}4, t_{\mathrm{react}}{=}21$; $32{,}768$ linked $g_0$ / $768$ unlinked $g_1$ elems; $e_{\mathrm{clock}}{=}6.1333{\times}10^{-5}$ $g_0$, $5.6624{\times}10^{-5}$ $g_1$)}} \\
Legacy invert & $g_0$ & $2.7940{\times}10^{-9}$ & $1.8190{\times}10^{-12}$ & $7.4506{\times}10^{-9}$ & --- & --- & --- & --- \\
 & $g_1$ & $4.9650{\times}10^{-3}$ & $1.9967{\times}10^{-8}$ & $6.4574{\times}10^{-4}$ & & & & \\
\rowcolor{flbg}
\textbf{Hardened Alg.~\ref{alg:guard}} & $g_0$ & $2.7940{\times}10^{-9}$ & $1.8190{\times}10^{-12}$ & $7.4506{\times}10^{-9}$ & --- & --- & --- & --- \\
\rowcolor{flbg}
 & $g_1$ & $9.3132{\times}10^{-10}$ & $4.5475{\times}10^{-13}$ & \textbf{$3.7253{\times}10^{-9}$} & & & & \\
\bottomrule
\end{tabular*}
\par\vspace{3pt}\noindent\begin{minipage}{\textwidth}\footnotesize \emph{Fair characterization \& exact reduction ratios:} Mapping repair temporarily rebinds the optimizer-moment views of owned fragments after validating their addresses and shapes. Hardened Algorithm~\ref{alg:guard} accesses flat optimizer state directly and adds numerical checks and distributed commit validation. Both methods depend on private DeepSpeed interfaces. On Qwen3-4B and synthetic $8$-L, mapping repair and Algorithm~\ref{alg:guard} yield \emph{identical reported error maxima} (oracle maxima do not certify bit-identical optimizer tensors). Exact $g_1$ legacy-to-hardened reductions: Qwen3-4B $e_{\mathrm{guard}}\;69{,}632{\times}$ ($m\;6{,}777{,}775.5{\times}$, $v\;310{,}785.6{\times}$); synthetic $8$-L $e_{\mathrm{guard}}\;13{,}146.8359375{\times}$ ($13{,}147{\times}$ rounded; $m\;2{,}711{,}947.6{\times}$, $v\;19{,}968{\times}$); minimal $2$-GPU $e_{\mathrm{guard}}\;173{,}340.375{\times}$ ($173{,}340{\times}$ rounded; $m\;5{,}331{,}174.5{\times}$, $v\;43{,}908{\times}$ rounded from $43{,}907.75{\times}$); all are distinct from Table~\ref{tab:app-s1-s2-full}'s $501$-step reactivation audit ($18{,}884{\times}$). On Qwen3-4B, Algorithm~\ref{alg:guard} minus mapping repair is $+1.4045\text{ GiB}$ sel.\ / $+1.4048\text{ GiB}$ rea.\ alloc, $+19.576\text{ ms}$ sel.\ engine ($+16.217\text{ ms}$ sel.\ total), and $+11.77\text{ ms}$ rea.\ engine (directly rounded from $11.7748\text{ ms}$); minus full GPU snapshot is $-2.7880\text{ GiB}$ alloc ($-3.7461\text{ GiB}$ resv) sel., $-4.2144\text{ GiB}$ alloc rea., and $+17.737\text{ ms}$ sel.\ engine. Note the minimal $2$-GPU fixture imports the hardened guard module directly rather than duplicating its logic standalone.\end{minipage}
\end{table}

\begin{table}[htbp]
\caption{
    \textbf{Four-layer guard VRAM audit: exact byte identities, contiguous partition skew, and historical peak reconciliation} ($S{=}28(p_0{+}p_1)$ denotes modeled persistent replicated BF16 weights plus local FP32 masters and moments on $8$ ranks, excluding gradients, communication buffers, and temporaries; coefficients denote bytes per local decay-group element $p_0$; $S{+}13p_0$ is \emph{not} claimed as a universal ceiling).
}
\label{tab:app-q2-vram}
\centering
\fontsize{6.3pt}{7.2pt}\selectfont
\renewcommand{\arraystretch}{1.08}
\setlength{\tabcolsep}{1.8pt}
\begin{tabular*}{\textwidth}{@{\extracolsep{\fill}}lrr@{\hspace{8pt}}lrrr@{\hspace{8pt}}lrrrr@{}}
\toprule
\multicolumn{3}{l}{\textbf{(a) Exact Byte Identities}} & \multicolumn{4}{l}{\textbf{(b) \% of Local Decay Shard Frozen}} & \multicolumn{5}{l}{\textbf{(c) Placement-Suite Peak Reconciliation (GiB)}} \\
\cmidrule(lr){1-3}\cmidrule(lr){4-7}\cmidrule(lr){8-12}
Quantity & 14B (vs.\ Nat.) & 4B (Rea.\ vs.\ Leg.) & Rank & 14B FL & 14B SALF & 4B Sel. & Mask & Raw Peak & $-$Anchor$^\dagger$ & New Max & Orig.\ Rk \\
\midrule
$p_0$ (elems) & $1{,}845{,}985{,}280$ & $502{,}784{,}000$ & 0 & $100.000\%$ & $100.000\%$ & $77.360\%$ & Guarded E2E & $91.3773$ & $70.7462$ & $70.7459$ & 6 \\
$p_1$ (elems) & $53{,}120$ & $24{,}512$ & 1 & $82.107\%$ & $100.000\%$ & $0\%$ & FL-Auto & $96.9749$ & $76.3438$ & $76.3435$ & 1 \\
$S$ (bytes) & $51{,}689{,}075{,}200$ & $14{,}078{,}638{,}336$ & 2 & $74.749\%$ & $100.000\%$ & $0\%$ & SALF-prefix & $98.1565$ & $77.5255$ & $77.5251$ & 2 \\
Ref.\ peak & $S{+}8p_0{+}275{,}771{,}392$ & $S{+}10p_0{+}92{,}119{,}808$ & 3 & $0\%$ & $10.535\%$ & $0\%$ & \multicolumn{5}{l}{\scriptsize $^\dagger$Anchor $= 20.6310868\text{ GiB}$ (Input-Grad Off replay anchor);} \\
Alg.~\ref{alg:guard} peak & $S{+}13p_0{+}275{,}902{,}464$ & $S{+}13p_0{+}92{,}119{,}808$ & 4 & $0\%$ & $0\%$ & $0\%$ & \multicolumn{5}{l}{\scriptsize residual reaches $\approx 0.00037\text{ GiB}$ (not $\le 0.0001$).} \\
Diff.\ (expr.) & $\mathbf{5p_0{+}131{,}072}$ & $\mathbf{3p_0}$ & 5 & $0\%$ & $0\%$ & $81.026\%$ & \multicolumn{5}{l}{\scriptsize New replay logs rank-reduced maxima only;} \\
Diff.\ (bytes) & $9{,}230{,}057{,}472$ & $1{,}508{,}352{,}000$ & 6 & $49.499\%$ & $0\%$ & $100.000\%$ & \multicolumn{5}{l}{\scriptsize peak-rank attribution on new replay is inferred.} \\
Diff.\ (GiB) & $+8.5962$ & $+1.4048$ & 7 & $46.321\%$ & $42.141\%$ & $100.000\%$ & \multicolumn{5}{l}{\scriptsize Exact SALF$-$FL gap: $1{,}268{,}747{,}264\text{ B}$ (see note).} \\
\bottomrule
\end{tabular*}
\par\vspace{3pt}\noindent\begin{minipage}{\textwidth}\footnotesize \emph{Layer 1 (measured peaks) \& Layer 2 (exact identities):} The measured peak differences equal $5p_0{+}128\text{ KiB}$ on $14\text{B}$ and $3p_0$ bytes during $4\text{B}$ reactivation (also $\Delta_{\mathrm{selective}}{=}3p_0{-}262{,}144\text{ B}$ [$+1.4045\text{ GiB}$] and $P_{\mathrm{full,react}}{-}P_{\mathrm{legacy,react}}{=}12p_0{+}98{,}304\text{ B}$). Crucially, the $4\text{B}$ reference is legacy/mapping-repair reactivation---not a measured native $4\text{B}$ E2E control---and the two comparisons differ in optimizer configuration, \texttt{overlap\_comm}, accumulation count, sequence length, and model structure. Total frozen $14\text{B}$ decay count is $6{,}510{,}346{,}240$ elements (mean FP32 master clone $3.0316\text{ GiB}$ over $8$ ranks / $3.4647\text{ GiB}$ over $7$ ranks; max single-rank clone $6.8768\text{ GiB}$). The exact $14\text{B}$ SALF$-$FL byte gap is $4(330{,}301{,}440)-52{,}468{,}736+10{,}240 = 1{,}268{,}747{,}264\text{ B}$ (including a $10\text{ KiB}$ term). \emph{Layer 3 (implementation-established lifetimes):} frozen-slice gradient finiteness/zero checks, full FP32 gradient \texttt{isfinite} before AdamW, cloning owned frozen FP32 master slices, inner optimizer step, master restore, moment decay inversion, full master/moment \texttt{isfinite}, and holding the snapshot dictionary until function return. Because Guarded E2E has \emph{zero} frozen slices, snapshot retention cannot explain its $+8.60\text{ GiB}$ baseline jump. \emph{Layer 4 (proposed, unverified mechanisms):} Allocation lifetimes on CUDA were not traced, so the decomposition remains a working explanation. In PyTorch \texttt{2.8.0}, FP32 \texttt{isfinite} creates intermediate tensors whose individual allocations can total $4N{+}3N$ bytes (simultaneous CUDA lifetime unmeasured); fused ($14\text{B}$) vs.\ default foreach ($4\text{B}$) AdamW paths may yield different baseline peaks ($\approx 8p_0$ vs.\ $\approx 10p_0$); and for SALF-prefix rank~$2$, although $100\%$ of its decay shard is frozen, its no-decay interval $[106{,}240, 159{,}360)$ overlaps $1{,}920$ active $g_1$ elements (layer~$15$ starts at $157{,}440$; ranks $0$--$1$ have none), which can retain the contiguous BF16 gradient buffer---an approximate model $\Delta P_r \approx 4F_{0,r} - 2W_r\mathbf{1}\{\text{no active }g_1\}$ matches historical traces to $\le 618.5\text{ KiB}$ across $7\text{ masks}\times 30\text{ steps}\times 8\text{ ranks}$ ($\le 94$ / $115\text{ KiB}$ for FL-Auto / SALF-prefix). Here $\Delta P_r$ is rank $r$'s peak change in bytes from guarded E2E, $F_{0,r}$ counts local frozen decay elements, and $W_r$ sums the full tensor sizes in elements of parameters intersecting either local shard. The indicator tests local $g_1$ overlap. \emph{Untested future optimizations:} chunking every full-shard \texttt{isfinite} call (preserving checks and semantics; no fixed peak guarantee is claimed) and releasing master snapshots earlier (ensuring no surviving local reference keeps a tensor alive). We do \emph{not} recommend disabling validation solely because \texttt{check\_grad\_overflow=False}.\end{minipage}
\end{table}

\textbf{Suite-keyed gradient statistics, \texttt{FL-AdamW-}\allowbreak\texttt{Precond}, $\Gamma_t$ measurement tensors, optimization, and evaluation specifications:}
(i)~\emph{Gradient-statistic provenance, probe-subdivision hook behavior, \texttt{FL-AdamW-}\allowbreak\texttt{Precond} vs.\ $g^\top d$ definitions, exact $\Gamma_t$ tensor map \& Table~\ref{tab:scale-anatomy} $2{\times}2$ audit:} All online ZeRO-2 SFT/GRPO runs and Table~\ref{tab:app-5utility} \texttt{Fisher (RMS)} use the backward-hook micro-batch statistic $(g_l^{(t)})^2$ (Eq.~\eqref{eq:worker-rms}, bounded in Remark~\ref{rem:worker-rms}: hooks sum FP32 squared micro-batch gradients $X_{l,r} \triangleq \sum_{b=1}^B \|\tilde{\bm{g}}_{l,r,b}^{(t)}\|_2^2$ on each rank $r$ prior to DeepSpeed reduction/clipping, compute $g_{l,r}^{(t)} = \sqrt{X_{l,r}/d_l}$, and run one length-$L$ all-reduce average $g_l^{(t)} = \frac{1}{R}\sum_{r=1}^R g_{l,r}^{(t)}$; hooks are removed during frozen windows). \emph{Probe micro-batch splitting (archived H800 $14\text{B}$ SFT halved-probe vs.\ H200 $14\text{B}$ equal-wall SFT unsplit probe):} (a)~\emph{Archived halved-probe path:} splits each \texttt{bs=2} micro-step along dim~$0$ into $2$ chunks and branches on whether a global token count (\texttt{num\_items\_in\_batch}) is provided: when provided, it passes the token count directly to the loss without rescaling; under local token-mean CE, it weights each chunk by its shifted valid-target token share (falling back to equal weights if zero valid targets), divides by the accumulation count when no DeepSpeed engine is active, and skips non-final zero-weight chunks rank-locally. On intermediate chunks, it disables the DeepSpeed accumulation boundary, runs engine backward, and restores the micro-step counter; on the final chunk, it restores the sync boundary and runs accelerator backward. \textbf{Disclosed limitations of archived halved-probe path:} (1)~character-level OC-20K filtering ($20 \le \texttt{len(solution)} \le 12{,}000$) does \emph{not} formally guarantee positive supervised tokens per example after prompt concatenation, \texttt{max\_length=2048} truncation, and \texttt{<think>} masking; (2)~archived backward calls omitted explicit \texttt{scale\_wrt\_gas=False} under global token-sum loss (unlike Transformers \texttt{4.57.3} \texttt{Trainer.training\_step}, which passes \texttt{scale\_wrt\_gas=False} whenever \texttt{num\_items\_in\_batch} is set so DeepSpeed does not additionally divide by accumulation steps); and (3)~rank-local skipping on an empty non-final chunk can create unequal per-rank backward participation. Consequently, the archived halved-probe $14\text{B}$ SFT runs serve as empirical recipe-level evidence rather than certified exact-gradient equivalence under global token-sum loss. (b)~\emph{Hardened distributed subdivision contract (verified in our distributed probe-subdivision test):} under additive per-token cross-entropy separability, deterministic/compatible dropout, matching attention/padding masks, and exact-once normalization, mathematical accumulated-gradient equivalence (up to FP reduction-order tolerance, measured $\le 1.12\times 10^{-8}$ max abs diff and $\cos \ge 0.99999999999995$ across $B\in\{2,4,8\}$) holds under two explicit contracts: \emph{(i)~Local-mean CE:} weight each sub-chunk $j$ by its shifted valid-target share $w_j = n_j/\sum_k n_k$ and divide by $B$ once; \emph{(ii)~Global token-sum CE:} verify the model loss strictly computes unnormalized token sums and scale each sub-chunk once by $\text{world\_size}/N_{\mathrm{global}}$ with \texttt{scale\_wrt\_gas=False}. Both contracts require globally consistent preprocessing eliminating zero-supervision chunks rather than synthetic dummy backwards, collective-consistent chunk participation across all ranks, and strictly one accumulation boundary (disabling the sync boundary and preserving the micro-step counter on $j < d{-}1$, syncing only on $j = d{-}1$). Backward hooks fire per sub-chunk (summing squared norms over $2B$ half-size chunks rather than $B$ unsplit micro-batches, which replaces $B$ by $2B$ in Remark~\ref{rem:worker-rms}'s lower bound $\frac{1}{2B}e_{l,t}^{\mathrm{agg}}$ and changes the micro-batch dispersion term in either direction depending on split alignment; all $4\text{B}$ SFT/GRPO, H200 $14\text{B}$ SFT, and $14\text{B}$ GRPO runs use unsplit probes). \emph{Three distinct AdamW estimands---online \texttt{FL-AdamW-}\allowbreak\texttt{Precond} (Table~\ref{tab:app-p2-sft}, s42) vs.\ offline $g^\top d$ audits (Tables~\ref{tab:scale-anatomy}, \ref{tab:app-5utility}):} For actual online selection in Table~\ref{tab:app-p2-sft} ($K{=}22/36$, NB-frozen, compared against \texttt{FL-Auto-22}), \texttt{FL-AdamW-}\allowbreak\texttt{Precond} avoids persistent per-parameter optimizer copies (using only $O(L)$ scalar accumulators plus transient slice-local temporaries inside each micro-batch backward hook on each rank's disjoint ZeRO-2 slice $\bm{g}_{\mathrm{frag}}$ and local optimizer second-moment fragment $v_{\mathrm{prev}}$): forming the upcoming bias-corrected second moment $\hat{v}_{\mathrm{eff}} = (\beta_2 v_{\mathrm{prev}} + (1{-}\beta_2)\bm{g}_{\mathrm{frag}}^2)/(1{-}\beta_2^{t+1})$ (pre-clipping, no first moment $m$, no decoupled weight decay; whenever $v_{\mathrm{prev}}$ is absent---at step~$0$ before initialization or on any later-group parameter left unlinked under DeepSpeed \texttt{0.17.6}'s lazy multi-group linkage---it falls back silently per parameter to the L1 gradient norm $\sum|\bm{g}_{\mathrm{frag}}|$ rather than raising an error), accumulating $\sum_i g_i^2/(\sqrt{\hat{v}_{\mathrm{eff},i}}+\epsilon)$ per block, dividing by $|\theta_l|$, running one length-$L$ \texttt{all\_reduce(SUM)} across disjoint ZeRO-2 shards, updating EMA $\hat{p}_l^{(t)} = 0.25\,p_l^{(t)} + 0.75\,\hat{p}_l^{(t-1)}$ (init $0.0$), and feeding $\hat{p}_l^{(t)}$ into \textbf{FL-Auto}'s L1 simplex normalization, $\lambda_t{=}0.125\bar{s}_{(K),t}$, and $M{=}6$. Because this operational surrogate omits first moments $m$, operates on unclipped micro-batch fragments, and falls back to L1 norm on unlinked optimizer fragments, the single-seed $-1.06\text{ pp}$ drop vs.\ \texttt{FL-Auto-22} evaluates only \texttt{FL-AdamW-}\allowbreak\texttt{Precond} and does not prove that a full first-order $g^\top d$ selector would underperform. In contrast, both offline audits compute full first-order AdamW descent $\bm{g}^\top\bm{d}$ with $\bm{d} = \hat{\bm{m}}_{t+1}/(\sqrt{\hat{\bm{v}}_{t+1}}+\epsilon)$ (upcoming step $t{=}t_{\mathrm{prev}}{+}1$, bias-corrected $\hat{\bm{m}},\hat{\bm{v}}$, $\beta_1{=}0.9, \beta_2{=}0.999, \epsilon{=}10^{-8}$, no weight decay): Table~\ref{tab:app-5utility}'s offline AdamW utility auditor uses pre-clip rank-sharded exact accumulated gradients $\bar{\bm{g}}_{l,t}$ with FP32 shadow moments initialized from $0$ at step~$1$ (in-sample instantaneous top-$K$, positive-clipped per-layer descent $e_{l,t}^{\mathrm{fo}}=\max(0, \bar{\bm{g}}_{l,t}^\top \bm{d}_{l,t})$, returning $0.0$ if $\sum_l e_{l,t}^{\mathrm{fo}} \le 0$), whereas Table~\ref{tab:scale-anatomy} right uses post-global-clip ($1.0$) accumulated full-layer gradients with out-of-sample step-$0$ masks and unclipped signed ratios ($\sum_{l\in\mathcal{A}} \bm{g}_{l,t}^\top \bm{d}_{l,t} / \sum_{l=1}^L \bm{g}_{l,t}^\top \bm{d}_{l,t}$, total $>0$ on $100\%$ of steps). \emph{Exact suite-keyed $\Gamma_t$ measurement tensor map and reduction-order distinction:} We distinguish three distinct gradient-energy tensors explicitly across all suites: (a)~Cross-scale diagnostic (Table~\ref{tab:scale-anatomy} left for $14\text{B}$/$32\text{B}$/MoE): single-process ($R{=}1$) exact accumulated pre-clip squared gradient energy $E_{l,t}^{\mathrm{sync}} = \sum_{p\in\theta_l} \|\bar{\bm{g}}_{p,t}\|_2^2$ summed directly over \texttt{p.grad} (where Prop.~\ref{prop:masked-gradient-fidelity}'s cosine identity $\cos(\bm{g}_t,\bm{g}_{\mathcal{A},t})=\sqrt{\Gamma_t(\mathcal{A})}$ holds directly; note its shadow selector computes $s_{l,t}^{\mathrm{diag}} = [\operatorname{EMA}(\mathrm{RMS}_{l,t})]^2$ with first-observation initialization updated on every full-layer step, distinct from deployed FL-Auto's zero-initialized $\operatorname{EMA}(\mathrm{RMS}_{l,t}^2)$ updated on probe steps); (b)~Submodule breakdown diagnostic (Table~\ref{tab:scale-anatomy} right): single-process exact accumulated post-clip ($1.0$) energy $E_{l,t}^{\mathrm{clip}} = \sum_{p\in\theta_l} \|\bar{\bm{g}}_{p,t}^{\mathrm{clip}}\|_2^2$ (all vs.\ matrix-only); and (c)~multi-rank worker-RMS trace recorder (Table~\ref{tab:scale-anatomy} left $4\text{B}$ row, Tables~\ref{tab:mechanism-shift}--\ref{tab:gamma-diagnostics}, Fig.~\ref{fig:gamma-retention}, Table~\ref{tab:rl-shift} RL shift, and the $14\text{B}$ SFT s42 online probe trace): receives the finalized rank-averaged worker RMS $g_l^{(t)} = \frac{1}{R}\sum_{r=1}^R \sqrt{X_{l,r}/d_l}$ (Eq.~\eqref{eq:worker-rms}, pre-clip micro-batch hooks, never EMA scores) and forms $E_{l,t}^{\mathrm{rec}} = d_l (g_l^{(t)})^2 = \big(\frac{1}{R}\sum_{r=1}^R \sqrt{X_{l,r}}\big)^2$. Note carefully that $E_{l,t}^{\mathrm{rec}}$ is \emph{not} equal to the rank-averaged squared norm $\bar{X}_{l,t} \triangleq \frac{1}{R}\sum_{r=1}^R X_{l,r}$: by the variance identity, $\bar{X}_{l,t} - E_{l,t}^{\mathrm{rec}} = \operatorname{Var}_r(\sqrt{X_{l,r}}) \ge 0$ (which need not vanish for homogeneous block sizes $d_l$), and by Remark~\ref{rem:worker-rms} / Eq.~\eqref{eq:worker-rms-bound}, $E_{l,t}^{\mathrm{rec}}$ also differs from the synchronized accumulated gradient energy $E_{l,t}^{\mathrm{sync}} = \|\bar{\bm{g}}_{l,t}\|_2^2$ via micro-batch and inter-rank dispersion ($E_{l,t}^{\mathrm{sync}}/B \le E_{l,t}^{\mathrm{rec}} \le \bar{X}_{l,t}$). Consequently, Prop.~\ref{prop:masked-gradient-fidelity} applies directly to single-process $E_{l,t}^{\mathrm{sync}}$ ($14\text{B}$/$32\text{B}$/MoE), whereas multi-rank worker-RMS traces ($4\text{B}$ shadow, shifts, $14\text{B}$ online SFT) evaluate retention on the worker-RMS proxy $E_{l,t}^{\mathrm{rec}}$; Table~\ref{tab:scale-anatomy} left is therefore a mixed-protocol diagnostic across both horizon/schedule, EMA estimator, and tensor construction (uniform-protocol cross-scale replication is future work). \emph{Unified estimator \& backend key for all GSNR results (Tables~\ref{tab:app-5utility}, \ref{tab:component-ablation}, \ref{tab:signal-ablation}, \ref{tab:mask-stability}, \ref{tab:layer-coverage}):} Every GSNR baseline across the paper uses the identical deterministic zero-initialized ($\hat{\mu}_l^{(0)}{=}0.0, \hat{s}_l^{(0)}{=}0.0$) scalar magnitude-stability SNR $\mathrm{GSNR}_{l,t} = \hat{\mu}_{l,t}^2 / (\max(\hat{s}_{l,t} - \hat{\mu}_{l,t}^2, 0) + 10^{-8})$ over worker-RMS norms $g_l^{(t)}$ (not directional vector gradient SNR): (a)~Table~\ref{tab:app-5utility}'s offline $200$-step AdamW utility auditor ($8\times$H800 ZeRO-2) updates $\hat{\mu}_l,\hat{s}_l$ with $\alpha_{\mathrm{ema}}{=}0.25$ and computes per-step Spearman $\rho_s$ across $L{=}36$ layers (average-rank ties, averaged over $200$ steps; timing scopes are unmatched: Fisher $0.008$--$0.010\text{ ms}$ and GSNR $0.015$--$0.018\text{ ms}$ time CPU scalar aggregation only, whereas AdamW $2{,}394$--$3{,}125\text{ ms}$ times Python hook capture + ZeRO-2 sharded state rebuild, so these numbers do not establish an intrinsic estimator speed ratio; separate inclusive Table~\ref{tab:grpo-6stage} $4\text{B}$ Code \texttt{Other} $\Delta{=}+18\text{ ms}$ bundles hooks, guard, sync, and logging); and (b)~archived online GSNR runs in Table~\ref{tab:component-ablation} ($8\times$H800 ZeRO-2, $3$ seeds) and legacy Tables~\ref{tab:signal-ablation}, \ref{tab:mask-stability} top, \ref{tab:layer-coverage}, and Fig.~\ref{fig:depth-shift}b ($8\times$A800 ZeRO-2, $1$ seed) run our GSNR selector mode using the exact same formula over finalized worker-RMS gradient norms with the archived \texttt{FL-Max} parameters ($\alpha_{\mathrm{ema}}{=}0.05$, max-norm $\lambda_{\max}{=}0.05$). \emph{DDP+CPU offload replay provenance \& field attribution (Tables~\ref{tab:resource}, \ref{tab:sft-memory-200}):} Table~\ref{tab:resource} ($40$-step cached Code GRPO replay) and Table~\ref{tab:sft-memory-200} ($200$-step SFT memory profile) both run layer-wise CPU-offloaded AdamW, computing FreeLunch's Fisher scores via micro-batch backward hooks (matching Eq.~\eqref{eq:worker-rms}'s micro-batch proxy) and GRASS's MGN scores via post-accumulation unclipped \texttt{p.grad} RMS. Specifically, the GRPO replay benchmark samples $16$ prompts (\texttt{seed=42}, one per micro-batch) from the training split, generates $1$ completion per prompt per rank ($8$ generations/prompt across $8$ ranks, $T{=}0.7, \text{top\_k}{=}50, \text{top\_p}{=}0.95, \text{prompt\_length}{=}1536, \text{max\_new\_tokens}{=}512$) from the initial actor checkpoint (manifest records config/tokenizer checksums plus weight size/mtime; never used for quality claims), scores completions via special-token-excluded set-token Jaccard against the dataset reference to compute unscaled global group-mean-centered advantages ($r - \bar{r}$, aborting if all group variances vanish), masks tokens strictly after the first EOS (\texttt{mask\_truncated\_completions=False}), and caches \texttt{old\_per\_token\_logps} from the initial actor alongside cloned reference log-probabilities (no separate resident reference model; identical replay repeated across all $40$ steps). In Table~\ref{tab:resource}, \texttt{Sel.\ Step}, \texttt{Steady Alloc}, and \texttt{Peak Alloc / NVML} are measured directly over the terminal $10$-step window (steps $31$--$40$), as is GRASS's $24.941\text{ GiB}$ / $5.236\text{ s/st}$ zero-optimizer-state initial probe; \texttt{1k Amort.} and \texttt{Time-Wtd Alloc} (strictly the duration-weighted mean of per-phase peak allocations) are script-derived projections combining those measured phase means with the $120/880$ FL or $+150$-probe GRASS schedule, with OWS/SALF $\sim 3$--$4\text{s}$ calibration inherited as excluded. In Table~\ref{tab:sft-memory-200}, \texttt{Full Alloc} records the whole-run peak \texttt{torch.cuda.max\_memory\_allocated} across all phases (init + probe/warmup + selective updates), whereas \texttt{Sel.\ Alloc} records the selective-phase peak; because LISA ($2\text{L}$) runs no full-layer probe phase, its whole-run \texttt{Full Alloc} ($24.74\text{ GiB}$) equals its \texttt{Sel.\ Alloc} ($24.74\text{ GiB}$), whereas GRASS ($2\text{L}$)'s $150$-step $36$-block probe raises \texttt{Full Alloc} ($26.63\text{ GiB}$) above \texttt{Sel.\ Alloc} ($24.74\text{ GiB}$). Complete $2{\times}2$ mask-by-energy outputs in the submodule breakdown diagnostic ($T{=}8,8,6,5$ SFT steps on 4B/14B/32B/MoE, \texttt{bs=1, accum=4}, seq $1024$, const LR $10^{-5}$, seed \texttt{42}; step-$0$ $\mathcal{A}_{\mathrm{all}}$ / $\mathcal{A}_{\mathrm{mat}}$ / per-step Oracle over steps $1\ldots T{-}1$): \textbf{4B} ($J{=}.913$) All $84.27/85.37/86.56\%$, Mat $84.48/85.59/86.76\%$, $g^\top d$ $69.31/70.12/72.23\%$; \textbf{14B} ($J{=}.923$) All $91.79/91.93/92.20\%$, Mat $92.15/92.31/92.55\%$, $g^\top d$ $76.79/77.17/78.96\%$; \textbf{32B} ($J{=}1.0$) All $95.44/95.44/95.46\%$, Mat $95.73/95.73/95.73\%$, $g^\top d$ $84.80/84.80/85.48\%$; \textbf{MoE} ($J{=}1.0$) All $92.13/92.13/92.43\%$, Mat $92.93/92.93/93.25\%$, $g^\top d$ $72.17/72.17/75.05\%$. Thus on fixed $\mathcal{A}_{\mathrm{all}}$, every model obeys $|\Gamma_{\mathrm{all}}(\mathcal{A}_{\mathrm{all}})-\Gamma_{\mathrm{mat}}(\mathcal{A}_{\mathrm{all}})|\le r$, while on 4B/14B step-$0$ $\mathcal{A}_{\mathrm{mat}}$ generalizes slightly higher out-of-sample (still strictly below per-step Oracle).
(ii)~\emph{Exact optimization, TRL \texttt{0.24.0} GRPO \& vLLM \texttt{0.11.0} hyperparameters:} AdamW~\cite{loshchilov2019decoupled} (PyTorch \texttt{2.8.0} \texttt{torch.optim.AdamW} declares \texttt{foreach=None, fused=None}, and Transformers \texttt{4.57.3} \texttt{adamw\_torch} passes neither explicitly---so runtime kernel dispatch is inferred rather than logged from constructor arguments; $\beta_1{=}0.9, \beta_2{=}0.999, \epsilon{=}10^{-8}$, weight decay $0.01$ on standard $2$-group HF decay/no-decay excluding biases/norms, \texttt{bf16}, \texttt{use\_reentrant=False}). \textbf{SFT ($4\text{B}/14\text{B}$):} LR $10^{-5}$, linear decay w/ $10\%$ warmup, \texttt{max\_grad\_norm=1.0}, \texttt{bs=2, accum=8}, seq $2048$. \textbf{TRL \texttt{0.24.0} \texttt{GRPOConfig} resolved defaults:} \texttt{loss\_type}, \texttt{epsilon}, \texttt{epsilon\_high}, \texttt{num\_iterations}, \texttt{steps\_per\_generation}, \texttt{generation\_batch\_size}, \texttt{vllm\_importance\_sampling\_correction}, and \texttt{vllm\_importance\_sampling\_cap} are left at TRL \texttt{0.24.0} defaults (\texttt{loss\_type="dapo"} token-level normalization, symmetric clip $\epsilon{=}0.2$, \texttt{num\_iterations=1}, generation batch matching \texttt{grad\_accum} $\times$ world size, TRL default \texttt{k3} per-token KL penalty \texttt{beta}, \texttt{vllm\_importance\_sampling\_correction=True} with cap $2.0$ when \texttt{use\_vllm=True}, single scalar \texttt{reward\_func}, \texttt{scale\_rewards=False}); disabling our optional DAPO wrapper leaves our custom DAPO dynamic-sampling retry loop (\texttt{dapo\_max\_retries}/\texttt{dapo\_min\_reward\_std}) and setting \texttt{mask\_truncated\_completions=False} without altering TRL's \texttt{loss\_type="dapo"}. \textbf{Stage-2 Code GRPO:} LR $10^{-6}$, \texttt{constant\_with\_warmup} ($10\%$), \texttt{max\_grad\_norm=0.2}, $T{=}0.7, \text{top\_k}{=}50, \text{top\_p}{=}0.95$, \texttt{mask\_truncated\_completions=False} (\texttt{True} in archived A800 DAPO~\cite{yu2025dapo} survey with \texttt{max\_retries=8, min\_reward\_std=0.03}), neutral code-extraction mode sandboxed execution ($\le 4$ examples, $\le 32$ tests, $5\text{s}$ timeout). \textbf{Stage-2 Math GRPO:} LR $10^{-6}$ ($2{\times}10^{-6}$ Q2.5-7B), cosine w/ $10\%$ warmup, \texttt{max\_grad\_norm=0.3}, boxed-answer exact \texttt{\textbackslash boxed\{\}} + shaping clamped to $[0.0, 1.10]$ (with $0.35$/$0.05$/$0.0$ fallback bridges, Sec.~\ref{app:impl}), $T{=}0.5, \text{top\_k}{=}30, \text{top\_p}{=}0.85$ (Stage-1/Shift Math uses $T{=}0.7, \text{top\_k}{=}50, \text{top\_p}{=}0.9, \text{warmup }15\%$). \textbf{vLLM (\texttt{0.11.0}, \texttt{trl.scripts.vllm\_serve}):} \texttt{VLLM\_ENABLE\_V1\_MULTIPROCESSING=0}, \texttt{bfloat16}, \texttt{max\_model\_len=4096}, \texttt{gpu\_memory\_utilization} $0.35$ (4B colocate) / $0.85$ ($7{+}1$ server $14\text{B}$ \& L3.1-8B, \texttt{TP=1, DP=1}).
(iii)~\emph{Exact evaluation harnesses (archived vs.\ unified mixed raw/chat), rounding \& scheduler/cooldown rules:} Both harnesses run deterministic greedy decoding (\texttt{do\_sample=False}, \texttt{num\_return\_}\allowbreak\texttt{sequences=1}, \texttt{seed=0, bf16, sdpa, allow\_tf32=False, enable\_thinking=False}, \texttt{max\_input\_tokens=8192} with no silent truncation, \texttt{max\_new\_tokens=1024}). \emph{Archived mixed raw/chat code harness:} HumanEval ($164$) and HumanEval+ ($164$, \texttt{HumanEvalPlus-v0.1.10}) always use raw completion prompts (function-completion prefix truncated at the earliest stop marker \texttt{("\textbackslash nclass","\textbackslash ndef","\textbackslash n\#","\textbackslash nif","\textbackslash nprint","\textbackslash n@")}, graded by \texttt{evalplus 0.3.1}); MBPP-full (\texttt{task\_id 11--510}, $500$ tasks, official $3$-test list excl.\ challenge tests) and LiveCodeBench v1 public ($400$ problems, $1{,}043$ public test cases, \emph{public tests only}) use chat prompts (\texttt{apply\_chat\_template} with thinking disabled, system prompt \emph{``Solve the programming task. Output only Python code.''} / user task prompt), strict code extraction (strips \texttt{\textbackslash x00} and \texttt{<think>...</think>}, returns longest non-empty \texttt{python}/\texttt{py} fenced block else stripped text; hence any response beginning with an unmatched opening \texttt{\textasciigrave\textasciigrave\textasciigrave python} fence and no closing delimiter falls through to raw-text execution and fails with a syntax error---see Table~\ref{tab:app-e0-lcb} and Figure~\ref{fig:app-eqwall-reversal-e0} for the exploratory symmetric fence-strip sensitivity control), $6\text{s}$/$2048\text{ MB}$ MBPP sandbox, and $45\text{s}$ isolated-child LCB execution. The unified harness adds a selectable chat/direct prompt style, where \texttt{chat} matches the archived harness identically (used across all $99$ primary H200 evaluations, the archived $5$-arm fork batch, and retained RL shifts) and \texttt{direct} forces raw non-chat prompts on MBPP/LCB (used in Table~\ref{tab:sft-direct} and requested by both SFT-shift job manifests, Tables~\ref{tab:mechanism-shift} \& \ref{tab:shift-5seed}a); on base models lacking \texttt{tokenizer.chat\_template} (e.g., base Llama3.1-8B), the archived harness raises \texttt{ValueError} in chat mode (requiring raw plain-code prompts), whereas the unified harness falls back deterministically to \texttt{prompt + "\textbackslash n\textbackslash nAnswer:\textbackslash n"}. \emph{Math harness:} explicit H800 denominators are \textbf{$1{,}319$ GSM8K / $1{,}319$ GSM-Hard / $1{,}000$ SVAMP ($3{,}638$ total)}, prompted via \emph{``Solve the following math problem. Put your final answer in \textbackslash boxed\{\}.''} with \texttt{\textbackslash boxed\{\}} extraction and numeric normalization. Unless explicitly marked as archival rounded-first summaries, all primary H800 tables follow uniform round-half-up from exact task counts. \emph{Periodic cycle/cooldown rules (here $t_{\mathrm{succ}}$ counts total committed updates):} cycle $k$ sets $T_p^{(k)}{=}\min(T,\max(w,\max(1,\lfloor\alpha T\rfloor)))$ for $k{=}1$ and $\max(1,\lfloor\alpha T\rfloor)$ for $k{>}1$ ($0$ in one-shot mode), $T_f^{(k)}{=}\max(1,T{-}T_p^{(k)})$; if a budget expires mid-probe or mid-window, training returns $\Theta$ immediately without applying a pending mask switch. Terminal cooldown evaluates strictly at cycle boundaries ($k{>}1$, first step of cycle $k$) against the cooldown horizon $C_{\mathrm{cool}}$ (default $T_f^{(k)}$, or an explicit override), checking the \textbf{step cap first} ($T_{\max}{>}0$ and $T_{\max} - t_{\mathrm{succ}} < C_{\mathrm{cool}}$, strict $<$) and the \textbf{wall budget second} only if the step check does not trigger ($B_{\mathrm{wall}}{>}0$, $t_{\mathrm{elap}}{>}0$, $t_{\mathrm{succ}}{>}0$, $\max(0, B_{\mathrm{wall}}-t_{\mathrm{elap}})/\max(t_{\mathrm{elap}}/t_{\mathrm{succ}}, 10^{-6}) < C_{\mathrm{cool}}$, strict $<$, using rank-$0$-broadcast elapsed time and latching each suppressed cycle). Distributed $8\times$H800 checks verify $0.0$ max absolute inactive-weight drift across all compared selectors, and deterministic $40$-step checks verify $0.0000000$ max rank-local loss discrepancy between GPU-resident and CPU-offloaded optimizer states.

\paragraph{Exploratory 6-Seed Forked GRPO Statistical Audit, Subgroup Reversal, and Zero-Swap Forensic Check (Tables~\ref{tab:mechanism-6seed}a \& \ref{tab:app-6seed-full}).}
Extending our step-$30$ fork from $3$ seeds (\texttt{42,123,2026}) to $6$ seeds (adding \texttt{7,99,777} plus a dedicated $6$-seed \texttt{Static-Fisher} arm without periodic probes, $24$ full $1{,}000$-step runs total) enables exact paired inference and multi-arm permutation contrast testing (Table~\ref{tab:app-6seed-full}). \emph{Checkpoint identity \& exchangeability disclosure:} on seeds \texttt{7,99,777}, all $4$ arms fork from the physically identical saved step-$30$ checkpoint (shared regenerated step-$30$ checkpoints for seeds \texttt{7,99,777}); on original seeds \texttt{42,123,2026}, the $3$ reused archived arms (\texttt{SMP, Dyn-TopK, FL-Auto}) share their physically identical original archived step-$30$ fork, whereas the newly added \texttt{Static-Fisher} arm (and the three regenerated interior $c$-sweep arms $c\in\{0.05,0.25,0.50\}$ on \texttt{42,123}, whereas default $c{=}0.125$, \texttt{Dyn-TopK}, and \texttt{SMP} reuse archived runs forked from original archived step-$30$ checkpoints, making Table~\ref{tab:app-csweep}'s apparent $c{=}0.125$ optimum confounded with checkpoint generation and $n{=}2$ rather than a same-checkpoint four-way interior sweep) fork from same-seed regenerated step-$30$ checkpoints (regenerated step-$30$ checkpoints for seeds \texttt{42,123,2026}, same code/seed; original deleted archived init checkpoints were unavailable for byte-level hash comparison). Consequently, the reported sign-flip and multi-arm permutation $p$-values are exact enumerations under an \emph{assumed} within-seed exchangeability (or paired difference symmetry) null: physically shared step-$30$ checkpoints on all $6/6$ seeds for \texttt{SMP}/\texttt{Dyn-TopK}/\texttt{FL-Auto} and on \texttt{7,99,777} for \texttt{SF} strengthen cross-arm comparability, though independent on-policy rollouts and differing probe schedules mean exchangeability remains a modeling assumption rather than an exact randomization guarantee (and \texttt{SF} on \texttt{42,123,2026} additionally relies on regenerated same-seed inits). Because $n{=}6$ leaves wide paired intervals and spans $3$ control arms $\times 4$ metrics ($12$ contrasts), we treat the entire $n{=}6$ study as \textbf{exploratory} rather than confirmatory:
\textbf{(i) Hard LiveCodeBench ($400$ tasks):} Comparing full \textbf{FL-Auto} against \texttt{Static-Fisher} (bundling periodic probes and guarded swaps) yields $+2.00\text{ pp}$ ($54.46\pm 2.00\%$ vs.\ $52.46\pm 0.77\%$, $5/6$ wins, $1$ tie on seed \texttt{777}, $0$ losses), with paired $95\%$ $t$-CI $[+0.62, +3.38]$ ($t{=}3.73$, unadjusted two-sided paired $t$-test $p{=}0.0136$, exact sign-flip $p_{\text{1s}}{=}0.0313$ / $p_{\text{2s}}{=}0.0625$; under multiplicity adjustment, $4$-outcome Bonferroni gives $p{=}0.0543$ and $12$-contrast Bonferroni gives $p{=}0.163$). Under a distinct \emph{multi-arm permutation contrast} null (within-seed relabeling of FL-Auto vs.\ the mean of the specified comparison set), the $3^6{=}729$ test against $\{\texttt{Static-Fisher}, \texttt{SMP}\}$ gives $+1.81\text{ pp}$ ($p_{\text{1s}}{=}20/729{=}0.0274$, $p_{\text{2s}}{=}42/729{=}0.0576$). Isolating guarded swaps alone against same-probe \texttt{SMP} gives $+1.63\text{ pp}$ LCB ($95\%$ $t$-CI $[-1.76, +5.01]$, $4/6$ wins, sign-flip $p_{\text{1s}}{=}0.1406$/$p_{\text{2s}}{=}0.2813$), and isolating hysteresis/caps against greedy \texttt{Dyn-TopK} gives $+0.83\text{ pp}$ LCB ($[-2.63, +4.29]$, $3/6$ wins, $1$ tie, $p_{\text{1s}}{=}0.3125$/$p_{\text{2s}}{=}0.6250$): both show positive $6$-seed point estimates with wide CIs spanning zero.
\textbf{(ii) Aggregate T1228 / T1064 / M4 ($n{=}6$) \& Original-vs.-Added Subgroup Sensitivity:} \textbf{FL-Auto} attains the highest $6$-seed mean across all four metrics, though seeds \texttt{7} and \texttt{777} exhibit substantial on-policy rollout noise, widening $n{=}6$ paired $95\%$ $t$-CIs vs.\ \texttt{Static-Fisher} to $[-0.41,+1.52]$ (T1228, $4/6$ wins), $[-0.08,+1.43]$ (T1064, $4/6$ wins, $t{=}2.29$, $p_{\text{1s}}{=}0.0625$/$p_{\text{2s}}{=}0.1250$), and $[-1.31,+1.92]$ (M4, $4/6$ wins); vs.\ \texttt{SMP} to $[-1.46,+2.98]$ (T1228) / $[-1.40,+2.84]$ (T1064); and vs.\ \texttt{Dyn-TopK} to $[-1.27,+2.73]$ (T1228) / $[-1.13,+2.45]$ (T1064). Splitting the $6$ seeds by batch reveals a major qualification: on the original $3$ seeds (\texttt{42,123,2026}), \textbf{FL-Auto} leads \texttt{Static-Fisher} ($+2.92\text{ pp}$ LCB, $+0.97\text{ pp}$ T1064), \texttt{SMP} ($+2.25/+2.29/+2.21/+4.33\text{ pp}$ on T1228/T1064/M4/LCB), and \texttt{Dyn-TopK} ($+2.67\text{ pp}$ LCB); on the added $3$ seeds (\texttt{7,99,777}), \textbf{FL-Auto} still leads \texttt{Static-Fisher} on LCB ($+1.08\text{ pp}$), \textbf{whereas all four point estimates against \texttt{SMP} reverse direction ($-0.73/-0.85/-0.64/-1.08\text{ pp}$ on T1228/T1064/M4/LCB) and LCB vs.\ \texttt{Dyn-TopK} reverses ($-1.00\text{ pp}$)}. This subgroup reversal underscores that isolated swap benefits over same-probe \texttt{SMP} are not yet statistically established and require higher-powered multi-seed experiments.
\textbf{(iii) Same-Mask Run-to-Run Divergence Check:} On seeds \texttt{42,123,2026}, \texttt{SMP} ($M{=}0$) and \texttt{FL-L1-Lock} ($\lambda_{\mathrm{L1}}{=}0.05$) both executed $0/0/0$ post-init swaps, shared bit-for-bit identical masks across all $90$ probe steps, and executed identical $1{,}940$ \texttt{\_optimizer\_step} hook invocations ($2$ param groups $\times 970$ post-fork steps: $180$ probe-step zero-slice no-ops plus $1{,}760$ frozen-window restorations recovering $399.7\text{B}/266.5\text{B}/355.3\text{B}$ elements), yet diverged by $1.19\text{ pp}$ ($45.58\%$ vs.\ $46.77\%$) across $970$ autoregressive on-policy rollouts---illustrating substantial same-mask trajectory variance in online RL (potentially arising from non-deterministic bf16/CUDA reduction order, rollout sampling dynamics, or system scheduling; isolated kernel attribution is outside scope).

\paragraph{Aggregation Sensitivity (Non-Overlapping 1,064-Task \& Macro-Average).}
Because HumanEval ($164$) and HumanEval+ ($164$) share prompts with stricter tests, we also report \textbf{T1064} ($164$ HE+ $+ 500$ MBPP $+ 400$ LCB) and unweighted \textbf{M4}: on $6$-seed forked Code GRPO, \textbf{FL-Auto} leads both T1064 ($47.38\pm 1.15\%$) and M4 ($46.71\pm 1.57\%$); on $14\text{B}$ GRPO+vLLM, \textbf{FL-Auto} exceeds E2E on T1064 ($52.16\%$ vs.\ $51.88\%$) and M4 ($47.50\%$ vs.\ $46.74\%$); and on matched-budget Code GRPO (Table~\ref{tab:matched-grpo}), FreeLunch-22 exceeds E2E on T1228 ($47.18\%$ vs.\ $47.15\%$) and T1064 ($47.18\%$ vs.\ $46.90\%$) while running fastest ($4{,}587\text{s}$), whereas E2E leads FreeLunch head-to-head on unweighted M4 ($47.42\%$ vs.\ $46.90\%$; LISA leads all six methods at $47.71\%$) due to higher HE/HE+ weighting.

\FloatBarrier
\section{Complete Experimental Tables: Equal-Wall Frontiers, 14B/32B Systems, Cross-Family Benchmarks, and Ablations}
\label{app:additional-results}

\subsection{H200 Uncapped SFT \& Forked Cooldown Tables, Archived H800 Equal-Wall Trajectories, and 14B/32B Memory Sweeps}

\begin{figure}[htbp]
    \centering
    \includegraphics[width=0.98\textwidth]{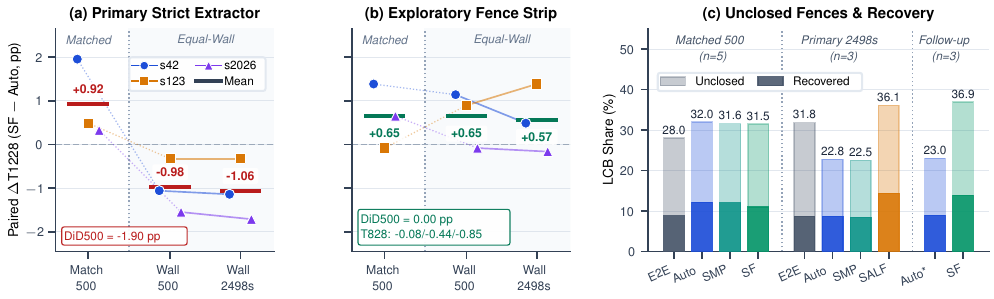}
    \caption{
        \textbf{Paired $14\text{B}$ \texttt{SF$-$Auto} cross-protocol comparison and LiveCodeBench unmatched-fence sensitivity ($n{=}3$ shared seeds \texttt{42/123/2026}).}
        \textbf{(a)}~Under the primary strict extractor, \texttt{SF$-$Auto} is positive at matched-schedule step~$500$ ($+0.92\text{ pp}$) and reverses sign under wall-clock LR decay by step~$500$ ($-0.98\text{ pp}$) and at $2{,}498\text{ s}$ ($-1.06\text{ pp}$).
        \textbf{(b)}~Under the exploratory symmetric fence-strip control (stripping a single unmatched leading \texttt{\textasciigrave\textasciigrave\textasciigrave python} header line on cached outputs; original scores remain primary), the sign reversal disappears ($+0.65$, $+0.65$, and $+0.57\text{ pp}$).
        \textbf{(c)}~Share of LCB responses with an unmatched opening fence (light) and recovered passes after fence stripping (dark) across arms and endpoints (\texttt{Auto}$^*$ denotes the separately paired follow-up \textbf{FL-Auto} replication); full counts and $n{=}5$ / primary $14\text{B}$ equal-wall rows are reported in Table~\ref{tab:app-e0-lcb}.
    }
    \label{fig:app-eqwall-reversal-e0}
\end{figure}

Table~\ref{tab:app-h200-b3-b5-full} reports full per-seed integer pass counts, matched-step checkpoints, paired $t$-CIs, and exploratory $14\text{B}$ RL pilot gates for our primary uncapped $8{\times}$H200 frontiers (Table~\ref{tab:equal-wall-main}); Table~\ref{tab:app-eqwall-sf} reports the complete matched-protocol paired $2{,}498\text{ s}$ equal-wall $14\text{B}$ Static-Fisher follow-up ($6$ runs, $12$ endpoint evaluations) and cross-run checks against primary $14\text{B}$ equal-wall SFT; Figure~\ref{fig:app-eqwall-reversal-e0} and Table~\ref{tab:app-e0-lcb} present the paired cross-protocol sign-reversal view and the exploratory zero-GPU symmetric LCB fence-strip sensitivity across all $61$ $14\text{B}$ endpoints; Tables~\ref{tab:app-q1-perseed}--\ref{tab:app-q1-paired} give the full $n{=}5$ matched-schedule $14\text{B}$ study and nested original $n{=}3$ sensitivity; Tables~\ref{tab:app-h800-4b-rl}--\ref{tab:app-p3b-vram} preserve all archived H800 equal-wall trajectories (including $4\text{B}$ Code/Math GRPO+vLLM, the single-seed \texttt{FL-AdamW-Precond} ablation, unforked $14\text{B}$ $\text{KL}{=}0$ RL, per-seed integer counts, and the $72$-config $14\text{B}$/$32\text{B}$ VRAM sweep).

\begin{table}[htbp]
\caption{
    \textbf{Complete $8{\times}$H200 uncapped $4\text{B}$ and $14\text{B}$ equal-wall SFT and step-$300$ forked $14\text{B}$ GRPO cooldown ($\text{KL}{=}0.02$) per-seed counts, matched checkpoints, and paired $95\%$ $t$-CIs} ($n{=}3$ seeds \texttt{42/123/2026}; hardened Alg.~\ref{alg:guard} across all guarded runs, $0$ skips/fatals/drift; counts \texttt{HE/HE+/MBPP/LCB} out of $164/164/500/400$).
}
\label{tab:app-h200-b3-b5-full}
\centering
\fontsize{6.8pt}{7.8pt}\selectfont
\renewcommand{\arraystretch}{1.12}
\setlength{\tabcolsep}{1.0pt}
\begin{tabular*}{\textwidth}{@{\extracolsep{\fill}}llcccc@{}}
\toprule
\multicolumn{6}{l}{\textbf{(a) $4\text{B}$ SFT (Matched $K{=}24/36$, Uncapped $2{,}250\text{s}$ \& $1{,}000$ st) and $14\text{B}$ SFT ($K{=}25/40$, $500$ st \& Uncapped $2{,}498\text{s}$)}} \\
Suite / Endpoint & Method & Seed \texttt{42} (Counts; st, wall) & Seed \texttt{123} (Counts; st, wall) & Seed \texttt{2026} (Counts; st, wall) & Mean T1228 / M4 \\
\midrule
4B SFT ($2{,}250\text{s}$) & E2E ($36/36$) & 121/111/214/155 (984, 2250.3s) & 118/107/206/150 (982, 2251.9s) & 117/107/209/136 (974, 2251.0s) & 47.53$\pm$1.32 / 54.27$\pm$1.35 \\
\rowcolor{flbg}
4B SFT ($2{,}250\text{s}$) & \textbf{FL-Auto ($24/36$)} & 118/110/206/163 (1132, 2251.0s) & 116/108/208/166 (1130, 2251.5s) & 120/110/205/135 (1134, 2251.0s) & 47.91$\pm$\textbf{1.29} / 54.64$\pm$\textbf{0.79} \\
4B SFT ($2{,}250\text{s}$) & SMP ($24/36$) & 117/110/205/167 (1133, 2251.8s) & 121/111/211/164 (1135, 2250.9s) & 119/109/203/138 (1131, 2250.4s) & 48.18$\pm$1.63 / \textbf{55.00}$\pm$1.34 \\
4B SFT ($2{,}250\text{s}$) & SALF-prefix ($24/36$) & 121/113/209/137 (1362, 2250.3s) & 113/105/213/156 (1352, 2251.1s) & 118/108/215/175 (1370, 2250.5s) & \textbf{48.40}$\pm$1.55 / 54.82$\pm$1.26 \\
4B SFT ($2{,}250\text{s}$) & LISA ($24/36$) & 120/109/210/154 (1061, 2250.8s) & 120/109/212/170 (1069, 2250.9s) & 109/98/209/135 (1062, 2250.0s) & 47.64$\pm$2.51 / 53.87$\pm$3.02 \\
\cmidrule(lr){1-6}
\rowcolor{flbg}
4B SFT ($1{,}000$ st) & \textbf{FL-Auto ($24/36$)} & 119/112/204/160 (1986s) & 114/105/208/166 (1993s) & 119/110/203/137 (1982s) & 47.69$\pm$1.18 / \textbf{54.40}$\pm$0.92 \\
4B SFT ($1{,}000$ st) & SMP ($24/36$) & 114/107/206/145 (1988s) & 114/105/206/172 (1980s) & 119/109/208/132 (1987s) & 47.15$\pm$1.28 / 53.63$\pm$0.72 \\
4B SFT ($1{,}000$ st) & SALF-prefix ($24/36$) & 118/110/212/128 (1652s) & 116/107/215/162 (1668s) & 114/102/214/163 (1636s) & \textbf{47.80}$\pm$1.37 / 54.01$\pm$0.78 \\
4B SFT ($1{,}000$ st) & LISA ($24/36$) & 121/110/210/151 (2122s) & 118/108/213/166 (2106s) & 110/99/208/125 (2119s) & 47.20$\pm$2.71 / 53.57$\pm$3.03 \\
\midrule
14B SFT ($500$ st) & E2E ($40/40$) & 132/121/230/169 (2456.9s) & 134/121/232/169 (2461.1s) & 134/123/234/158 (2459.2s) & 53.12$\pm$0.29 / 60.81$\pm$0.21 \\
\rowcolor{flbg}
14B SFT ($500$ st) & \textbf{FL-Auto ($25/40$)} & 132/122/241/181 (2112.4s) & 135/122/236/166 (2110.9s) & 138/126/232/174 (2117.7s) & \textbf{54.42}$\pm$0.70 / \textbf{62.05}$\pm$0.68 \\
14B SFT ($500$ st) & SMP ($25/40$) & 130/120/242/179 (2111.3s) & 135/122/236/163 (2109.2s) & 137/125/231/173 (2118.2s) & 54.10$\pm$0.62 / 61.62$\pm$0.60 \\
14B SFT ($500$ st) & SALF-prefix ($25/40$) & 129/119/233/192 (1758.7s) & 129/116/234/169 (1767.6s) & 128/115/233/160 (1769.5s) & 53.12$\pm$1.54 / 59.92$\pm$1.41 \\
\cmidrule(lr){1-6}
14B SFT ($2{,}498\text{s}$) & E2E ($40/40$) & 133/121/231/170 (509, 2502.4s) & 134/121/234/171 (508, 2499.9s) & 135/124/235/165 (508, 2500.0s) & 53.58$\pm$\textbf{0.22} / \textbf{61.23}$\pm$0.33 \\
\rowcolor{flbg}
14B SFT ($2{,}498\text{s}$) & \textbf{FL-Auto ($25/40$)} & 130/119/241/174 (592, 2500.1s) & 135/122/232/167 (593, 2500.9s) & 135/122/233/171 (591, 2499.2s) & \textbf{53.77}$\pm$0.33 / 61.20$\pm$\textbf{0.32} \\
14B SFT ($2{,}498\text{s}$) & SMP ($25/40$) & 131/121/238/169 (593, 2501.6s) & 134/121/231/166 (593, 2498.3s) & 135/123/232/169 (591, 2500.6s) & 53.47$\pm$0.33 / 61.06$\pm$0.38 \\
14B SFT ($2{,}498\text{s}$) & SALF-prefix ($25/40$) & 128/119/232/193 (711, 2498.4s) & 130/120/231/161 (708, 2499.3s) & 128/116/229/173 (708, 2499.4s) & 53.20$\pm$1.33 / 60.16$\pm$1.00 \\
\midrule
\multicolumn{6}{l}{\textbf{(b) $14\text{B}$ Step-$300$ Forked Cooldown GRPO+vLLM ($\text{KL}{=}0.02$, $K{=}25/40$; Fixed H200 Base: \texttt{67/63/240/264} $=51.63\%$ T1228)}} \\
14B RL (final) & E2E ($300$ st) & 60/56/241/249 (300, 1869.2s) & 73/69/234/250 (300, 1852.4s) & 64/59/235/262 (300, 1893.8s) & 50.27$\pm$0.84 / 47.05$\pm$1.84 \\
14B RL (st $300$) & Shared-300 (parent) & 59/57/239/250 (300, 1814.3s) & 61/57/232/262 (300, 1808.4s) & 68/63/239/253 (300, 1870.6s) & 49.95$\pm$0.74 / 46.32$\pm$1.27 \\
14B RL (final) & SMP (independent) & 63/59/235/256 (303, 1873.4s) & 64/62/238/255 (315, 1858.4s) & 72/69/236/249 (313, 1895.4s) & 50.43$\pm$0.53 / 47.42$\pm$1.30 \\
\rowcolor{flbg}
14B RL (final) & \textbf{FL Cool ON (fork)} & 65/61/233/251 (322, +124.5s) & 64/61/233/257 (323, +123.5s) & 67/63/237/256 (321, +121.1s) & 50.16$\pm$0.53 / 46.99$\pm$0.59 \\
14B RL (final) & FL Cool OFF (fork) & 61/58/236/251 (323, +125.0s) & 64/59/232/250 (321, +124.5s) & 58/56/239/258 (320, +125.0s) & 49.46$\pm$0.26 / 45.69$\pm$0.27 \\
\bottomrule
\end{tabular*}
\par\vspace{3pt}\noindent\begin{minipage}{\textwidth}\footnotesize \emph{Paired $95\%$ $t$-CIs ($n{=}3$, T1228 pp) \& provenance:} $4\text{B}$ SFT ($2{,}250\text{s}$): FL$-$E2E $+0.38$ ($[-1.84,+2.60]$), FL$-$SMP $-0.27$ ($[-1.31,+0.77]$), FL$-$SALF-prefix $-0.49$ ($[-7.52,+6.55]$), FL$-$LISA $+0.27$ ($[-2.97,+3.51]$); matched $1{,}000$-st mean wall: FL $1{,}987.0\text{s}$, SMP $1{,}984.9\text{s}$, SALF-prefix $1{,}652.2\text{s}$, LISA $2{,}115.9\text{s}$ (E2E ends at $974$--$984$ st at $2{,}250\text{s}$). $14\text{B}$ SFT: at $500$ st, FL$-$E2E $+1.30$ ($[-0.99,+3.60]$), FL$-$SMP $+0.33$ ($[+0.12,+0.53]$, $p_t{=}.020$, Holm $p{=}.121$, exact two-sided sign-flip $p{=}.250$), FL$-$SALF-prefix $+1.30$ ($[-1.95,+4.56]$); at $2{,}498\text{s}$, FL$-$E2E $+0.19$ ($[-1.13,+1.51]$), FL$-$SMP $+0.30$ ($[-0.01,+0.61]$; $0/0/0$ post-init swaps; final Auto/SMP IoU $24/26, 25/25, 25/25$ on \texttt{42/123/2026}), FL$-$SALF-prefix $+0.57$ ($[-2.06,+3.20]$). $14\text{B}$ RL step-$320$ eval (paired updates $301$--$320$): \texttt{ON} $50.14\pm .79\%$ vs.\ \texttt{OFF} $49.89\pm .12\%$ ($\Delta{=}+0.24$, CI $[-1.89,+2.38]$); bwd $\Delta{=}-0.4769\text{s}$ ($[-0.5054,-0.4484]$, $p{=}1.93{\times}10^{-4}$), non-rollout $\Delta{=}-0.4230\text{s}$ ($[-0.4628,-0.3832]$, $p{=}4.79{\times}10^{-4}$), step $\Delta{=}-0.3672\text{s}$ ($[-1.5519,+0.8175]$, $p{=}.314$), comp.\ length $\Delta{=}-0.048$ tok ($[-1.115,+1.020]$, $p{=}.866$). \emph{Archived $14\text{B}$ RL recipe pilots:} two exploratory $14\text{B}$ SFT$\to$RL pilots on seed \texttt{42} halted automatically under preregistered stopping gates---pilot~1 at $150$ steps (insufficient accuracy gain over parent, $\Delta_{\text{parent}}{=}+0.08\text{ pp}$, late zero-variance fraction $79.0\%$) and pilot~2 at $300$ steps (late zero-variance fraction $96.7\%$, $\text{KL}{=}0.049$).\end{minipage}
\end{table}
\FloatBarrier
\begin{table}[htbp]
\caption{
    \textbf{Paired $2{,}498\text{ s}$ equal-wall Qwen3-14B Static-Fisher follow-up ($n{=}3$ seeds \texttt{42/123/2026}): per-seed integer counts, guard audit, and paired/cross-run contrasts} (single-node $8{\times}$H200, exact $14\text{B}$ equal-wall SFT recipe, $K{=}25/40$, hardened Alg.~\ref{alg:guard} on $6/6$ runs; all scores recomputed from raw per-task outcome logs, $164/164/500/400 = 1{,}228$ outcomes; \texttt{T828} excludes LCB; \texttt{T1064} excludes HE; deltas in pp from unrounded counts, unadjusted two-sided paired $95\%$ $t$-CIs, exact rational two-sided sign-flip $p_{\mathrm{ex}}$).
}
\label{tab:app-eqwall-sf}
\centering
\fontsize{6.1pt}{7.0pt}\selectfont
\renewcommand{\arraystretch}{1.12}
\setlength{\tabcolsep}{0.8pt}
\begin{tabular*}{\textwidth}{@{\extracolsep{\fill}}llccccc@{}}
\toprule
\multicolumn{7}{@{}l@{}}{\textbf{(a) Per-Seed Raw Pass Counts (\texttt{HE/HE+/MBPP/LCB}), Steps, Active Wall Time, and Guard Totals (0 skips, 0 fatals, 0.0 max drift on 6/6 runs)}} \\
Endpoint & Method (Probes; Swaps) & Seed \texttt{42} (Counts; st, wall) & Seed \texttt{123} (Counts; st, wall) & Seed \texttt{2026} (Counts; st, wall) & T1228 / T828 / M4 & Commits (Drift) \\
\midrule
$500$ st & Static-Fisher ($30$; $0/0/0$) & 131/121/235/168 (2040.2s) & 133/121/237/156 (2058.8s) & 133/121/237/162 (2055.0s) & 53.07$\pm$.34 / 59.14$\pm$.28 / 60.56$\pm$.21 & --- \\
$500$ st & FL-Auto repl.\ ($70$; $0/0/0$) & 132/121/241/174 (2104.9s) & 134/121/236/160 (2104.1s) & 136/125/234/177 (2119.9s) & 54.04$\pm$.91 / 59.58$\pm$.25 / 61.57$\pm$.94 & --- \\
\cmidrule(lr){1-7}
$2{,}498\text{ s}$ & Static-Fisher ($30$; $0/0/0$) & 130/120/232/164 (614, 2498.5s) & 132/120/232/164 (609, 2499.0s) & 133/120/237/163 (610, 2499.7s) & 52.85$\pm$.29 / 58.62$\pm$.50 / 60.28$\pm$.32 & 1{,}833 (0.0) \\
$2{,}498\text{ s}$ & FL-Auto repl.\ ($80$; $0/0/0$) & 131/121/238/170 (595, 2501.6s) & 135/122/233/162 (594, 2498.3s) & 137/124/236/177 (590, 2498.6s) & 53.91$\pm$.91 / 59.46$\pm$.49 / 61.51$\pm$.98 & 1{,}779 (0.0) \\
\bottomrule
\end{tabular*}
\vspace{2pt}
\begin{tabular*}{\textwidth}{@{\extracolsep{\fill}}llcccccc@{}}
\toprule
\multicolumn{8}{@{}l@{}}{\textbf{(b) Paired Follow-Up, Replication, and Cross-Run Contrasts vs.\ Primary $14\text{B}$ Equal-Wall SFT (do not pool cross-run rows as paired)}} \\
Scope / Endpoint & Contrast & $\Delta$\texttt{T1228} [95\% CI] & W/T/L ($p_{\mathrm{ex}}$) & $\Delta$\texttt{T828} [95\% CI] ($p_{\mathrm{ex}}$) & $\Delta$M4 [95\% CI] & $\Delta$LCB pass / share & $\Delta$Wall (s) or $\Delta$St \\
\midrule
\rowcolor{flbg}
Paired ($500$ st) & \textbf{SF$-$FL} (new) & $-0.98$ $[-2.50,+0.55]$ & 0/0/3 (.250) & $-0.44$ $[-1.50,+0.61]$ (.500) & $-1.01$ $[-2.92,+0.90]$ & $-25/{-}36$ ($69.4\%$) & $-58.3\text{ s}$ ($-2.76\%$) \\
\rowcolor{flbg}
Paired ($2{,}498\text{ s}$) & \textbf{SF$-$FL} (new) & $-1.06$ $[-2.79,+0.67]$ & 0/0/3 (.250) & $-0.85$ $[-1.15,-0.55]$ (.250) & $-1.24$ $[-3.01,+0.54]$ & $-18/{-}39$ ($46.2\%$) & $+18.0\text{ st}$ ($+3.04\%$) \\
\cmidrule(lr){1-8}
Repl.\ ($500$ st) & FL$_{\text{new}}$$-$FL$_{\text{hist}}$ & $-0.38$ $[-1.55,+0.79]$ & 1/0/2 (.500) & $-0.16$ $[-0.33,+0.01]$ (.250) & $-0.48$ $[-1.16,+0.20]$ & $-10/{-}14$ ($71.4\%$) & $-4.1\text{ s}$ ($-0.19\%$) \\
Repl.\ ($2{,}498\text{ s}$) & FL$_{\text{new}}$$-$FL$_{\text{hist}}$ & $+0.14$ $[-1.85,+2.12]$ & 1/0/2 (1.00) & $+0.32$ $[-0.81,+1.46]$ (.500) & $+0.31$ $[-1.51,+2.13]$ & $-3/{+}5$ (---) & $+1.0\text{ st}$ ($+0.17\%$) \\
\cmidrule(lr){1-8}
Cross ($500$ st) & SF$-$E2E$_{\text{hist}}$ & $-0.05$ $[-1.52,+1.41]$ & 2/0/1 (1.00) & $+0.32$ $[-0.37,+1.01]$ (.500) & $-0.25$ $[-1.26,+0.77]$ & $-10/{-}2$ (---) & $-407.7\text{ s}$ ($-16.58\%$) \\
Cross ($2{,}498\text{ s}$) & SF$-$E2E$_{\text{hist}}$ & $-0.73$ $[-1.34,-0.13]$ & 0/0/3 (.250) & $-0.48$ $[-0.78,-0.18]$ (.250) & $-0.96$ $[-1.04,-0.87]$ & $-15/{-}27$ ($55.6\%$) & $+102.7\text{ st}$ ($+20.20\%$) \\
Cross ($2{,}498\text{ s}$) & SF$-$SMP$_{\text{hist}}$ & $-0.62$ $[-1.58,+0.33]$ & 0/0/3 (.250) & $-0.40$ $[-1.65,+0.85]$ (.500) & $-0.78$ $[-1.31,-0.25]$ & $-13/{-}23$ ($56.5\%$) & $+18.7\text{ st}$ ($+3.15\%$) \\
Cross ($2{,}498\text{ s}$) & SF$-$SALF$_{\text{hist}}$ & $-0.35$ $[-4.15,+3.44]$ & 2/0/1 (1.00) & $+0.93$ $[-1.50,+3.35]$ (.250) & $+0.11$ $[-3.13,+3.35]$ & $-36/{-}13$ (---) & $-98.0\text{ st}$ ($-13.82\%$) \\
\bottomrule
\end{tabular*}
\par\vspace{3pt}\noindent\begin{minipage}{\textwidth}\footnotesize \emph{Protocol parity, probe windows, and frozen-layer LR share:} All six runs match the primary $14\text{B}$ equal-wall suite on dataset, task-suite, evaluator, and patched EvalPlus grader checksums; total guarded commits $= 3{,}612$ ($614{+}609{+}610{=}1{,}833$ SF; $595{+}594{+}590{=}1{,}779$ FL-Auto; $3{,}432$ post-init drift-JSON records, $0.0$ max drift, $0$ preflight/analysis warnings). Deduplicated \texttt{T1064} paired SF$-$FL is $-0.97\text{ pp}$ ($-31/3{,}192$, CI $[-2.53,+0.58]$ at $500$ st; $[-2.92,+0.97]$ at $2{,}498\text{ s}$, $p_{\mathrm{ex}}{=}.250$). Static-Fisher probes only steps $1$--$30$; FL-Auto probes steps $1$--$30$ plus $101$--$110$, $201$--$210$, $301$--$310$, $401$--$410$, and $501$--$510$ ($70$ by step $500$, $80$ total). All six runs keep $25/40$ blocks with $m{=}6$ and drop $\{0\text{--}5,7\text{--}12,34,35,36\}$, except seed \texttt{42} Static-Fisher, which drops L33 instead of L34 after a tight step-$30$ boundary flip across independently initialized wall-clock runs ($(3.34, 3.54)\times 10^{-11}$ in SF vs.\ $(3.26, 3.09)\times 10^{-11}$ in FL-Auto). Because step~$30$ starts at $6.4\%$--$6.5\%$ of the $2{,}498\text{ s}$ LR clock ($6.6\%$--$6.7\%$ post-step active wall; inside the $10\%$ linear warmup peaking at steps $52$--$53$), the $15$ frozen blocks accumulate $3.20\%$ of total scheduled LR exposure under Static-Fisher ($9.86{\times}10^{-5} / 3.08{\times}10^{-3}$) versus $12.19\%$ under FL-Auto ($3.63{\times}10^{-4} / 2.98{\times}10^{-3}$; $3.69{\times}$ higher full-update sum, $3.81{\times}$ share; scheduled LR exposure does not directly measure parameter displacement or AdamW update norm). The matched-schedule protocol gives similar full-update scheduled LR shares ($3.48\%$ vs.\ $12.21\%$ on the original three seeds), so these exposure differences alone cannot explain the reversal; see Figure~\ref{fig:app-eqwall-reversal-e0} and Table~\ref{tab:app-e0-lcb} for the exploratory LCB fence-strip sensitivity. Per-seed step-$500$ SF$-$FL active-time differences are $[-64.6,-45.3,-64.9]\text{ s}$ ($95\%$ CI $[-86.2,-30.3]\text{ s}$). Cross-run \texttt{SF$-$FL}$_{\text{hist}}$ gives $-1.36\text{ pp}$ ($[-2.27,-0.45]$) at $500$ st and $-0.92\text{ pp}$ ($[-2.09,+0.25]$) at $2{,}498\text{ s}$ (both $0/0/3$, $p_{\mathrm{ex}}{=}.250$); \texttt{FL}$_{\text{new}}$$-$\texttt{E2E}$_{\text{hist}}$ gives $+0.92\text{ pp}$ at $500$ st and $+0.33\text{ pp}$ ($[-2.01,+2.66]$) at $2{,}498\text{ s}$.\end{minipage}
\end{table}

\begin{table}[htbp]
\caption{
    \textbf{Exploratory zero-GPU symmetric LiveCodeBench fence-strip sensitivity across all $61$ archived $14\text{B}$ SFT endpoints ($24{,}400$ LCB responses)} (original strict-extractor scores remain primary; the exploratory control strips only a single unmatched leading \texttt{\textasciigrave\textasciigrave\textasciigrave python} line when no closed fenced block and exactly one triple-backtick delimiter appear, after removing null bytes and \texttt{<think>...</think>} tags, and re-executes the $4{,}301$ deduplicated \texttt{(task, code)} pairs with the identical LiveCodeBench public grader in isolated sandboxed Python~3.12.9 subprocesses; $0$ infrastructure errors).
}
\label{tab:app-e0-lcb}
\centering
\fontsize{6.3pt}{7.2pt}\selectfont
\renewcommand{\arraystretch}{1.10}
\setlength{\tabcolsep}{1.3pt}
\begin{tabular*}{\textwidth}{@{\extracolsep{\fill}}llccccc@{}}
\toprule
\multicolumn{7}{@{}l@{}}{\textbf{(a) Per-Arm Unmatched Opening Fences, Recovered Passes, and Mean Accuracy (Original $\to$ Fence-Strip; \texttt{T828} unchanged)}} \\
Suite / Endpoint ($n$) & Arm & Unclosed / Total & Recovered (Rate) & LCB ($\%$) & \textbf{T1228} ($\%$, mean$\pm$SD) & M4 ($\%$) \\
\midrule
EqWall $500$ st ($3$) & Static-Fisher & 439 / 1{,}200 & 166 (37.8\%) & 40.50 $\to$ 54.33 & 53.07$\pm$.34 $\to$ 57.57$\pm$.41 & 60.56 $\to$ 64.02 \\
EqWall $500$ st ($3$) & FL-Auto (new) & 268 / 1{,}200 & 106 (39.6\%) & 42.58 $\to$ 51.42 & 54.04$\pm$.91 $\to$ 56.92$\pm$.70 & 61.57 $\to$ 63.78 \\
EqWall $2{,}498\text{ s}$ ($3$) & Static-Fisher & 443 / 1{,}200 & 167 (37.7\%) & 40.92 $\to$ 54.83 & 52.85$\pm$.29 $\to$ 57.38$\pm$.42 & 60.28 $\to$ 63.76 \\
EqWall $2{,}498\text{ s}$ ($3$) & FL-Auto (new) & 276 / 1{,}200 & 107 (38.8\%) & 42.42 $\to$ 51.33 & 53.91$\pm$.91 $\to$ 56.81$\pm$.73 & 61.51 $\to$ 63.74 \\
\cmidrule(lr){1-7}
Matched $500$ st ($3^\dagger$) & Static-Fisher / FL-Auto & 399 / 390 (of 1{,}200) & 133 / 143 & 44.75$\to$55.83 / 41.75$\to$53.67 & 54.45$\to$58.06 / 53.53$\to$57.41 & 61.90$\to$64.67 / 61.01$\to$63.99 \\
Matched $500$ st ($5$) & E2E & 560 / 2{,}000 & 176 (31.4\%) & 43.75 $\to$ 52.55 & 53.79$\pm$.87 $\to$ 56.66$\pm$1.02 & 61.03 $\to$ 63.23 \\
Matched $500$ st ($5$) & Static-Fisher & 629 / 2{,}000 & 220 (35.0\%) & 45.60 $\to$ 56.60 & 54.59$\pm$.53 $\to$ 58.18$\pm$.54 & 61.80 $\to$ 64.55 \\
Matched $500$ st ($5$) & Periodic-Full & 627 / 2{,}000 & 239 (38.1\%) & 42.50 $\to$ 54.45 & 53.75$\pm$.58 $\to$ 57.64$\pm$.67 & 61.19 $\to$ 64.17 \\
Matched $500$ st ($5$) & SMP & 631 / 2{,}000 & 240 (38.0\%) & 42.40 $\to$ 54.40 & 53.70$\pm$.54 $\to$ 57.61$\pm$.28 & 61.07 $\to$ 64.07 \\
Matched $500$ st ($5$) & FL-Auto & 640 / 2{,}000 & 244 (38.1\%) & 42.35 $\to$ 54.55 & 53.68$\pm$.83 $\to$ 57.65$\pm$.63 & 61.10 $\to$ 64.15 \\
\cmidrule(lr){1-7}
Primary $2{,}498\text{ s}$ ($3$) & E2E & 382 / 1{,}200 & 104 (27.2\%) & 42.17 $\to$ 50.83 & 53.58$\pm$.22 $\to$ 56.41$\pm$.05 & 61.23 $\to$ 63.40 \\
Primary $2{,}498\text{ s}$ ($3$) & FL-Auto & 273 / 1{,}200 & 104 (38.1\%) & 42.67 $\to$ 51.33 & 53.77$\pm$.33 $\to$ 56.60$\pm$.28 & 61.20 $\to$ 63.37 \\
Primary $2{,}498\text{ s}$ ($3$) & SMP & 270 / 1{,}200 & 102 (37.8\%) & 42.00 $\to$ 50.50 & 53.47$\pm$.33 $\to$ 56.24$\pm$.17 & 61.06 $\to$ 63.18 \\
Primary $2{,}498\text{ s}$ ($3$) & SALF-prefix & 433 / 1{,}200 & 172 (39.7\%) & 43.92 $\to$ 58.25 & 53.20$\pm$1.33 $\to$ 57.87$\pm$.45 & 60.16 $\to$ 63.75 \\
\bottomrule
\end{tabular*}
\vspace{2pt}
\begin{tabular*}{\textwidth}{@{\extracolsep{\fill}}lccccc@{}}
\toprule
\multicolumn{6}{@{}l@{}}{\textbf{(b) Key Paired Contrasts and Cross-Protocol DiD ($\Delta$T1228 in pp, unadjusted $95\%$ $t$-CI, exact two-sided sign-flip $p_{\mathrm{ex}}$)}} \\
Contrast ($n$) & Original $\Delta$T1228 [CI] ($p_{\mathrm{ex}}$) & Fence-Strip $\Delta$T1228 [CI] ($p_{\mathrm{ex}}$) & $\Delta$Rec (LCB) & Non-LCB $\Delta$T828 ($p_{\mathrm{ex}}$) & $\Delta$M4 (Orig $\to$ Strip) \\
\midrule
\rowcolor{flbg}
EqWall $500$ st: SF$-$Auto ($3$) & $-0.98$ $[-2.50,+0.55]$ (.250) & $+0.65$ $[-0.95,+2.26]$ (.500) & $+60$ & $-0.44$ (.500) & $-1.01 \to +0.24$ \\
\rowcolor{flbg}
EqWall $2{,}498\text{ s}$: SF$-$Auto ($3$) & $-1.06$ $[-2.79,+0.67]$ (.250) & $+0.57$ $[-1.36,+2.50]$ (.500) & $+60$ & $-0.85$ (.250) & $-1.24 \to +0.01$ \\
Matched $500$ st: SF$-$Auto ($3^\dagger$) & $+0.92$ $[-1.31,+3.15]$ (.250) & $+0.65$ $[-1.17,+2.47]$ (.500) & $-10$ & $-0.08$ (.750) & $+0.89 \to +0.68$ \\
DiD $500$ st: EqW$-$Match ($3^\dagger$) & $-1.90$ $[-4.63,+0.83]$ (.250) & $+0.00$ $[-2.19,+2.19]$ (1.00) & $+70$ & --- & --- \\
DiD final: EqW$-$Match ($3^\dagger$) & $-1.98$ $[-4.82,+0.85]$ (.250) & $-0.08$ $[-3.41,+3.25]$ (1.00) & $+70$ & --- & --- \\
\cmidrule(lr){1-6}
Matched $500$ st: SF$-$Auto ($5$) & $+0.91$ $[+0.11,+1.71]$ (.0625) & $+0.52$ $[-0.16,+1.21]$ (.125) & $-24$ & $-0.22$ (.500) & $+0.70 \to +0.40$ \\
Matched $500$ st: SF$-$E2E ($5$) & $+0.80$ $[+0.25,+1.35]$ (.0625) & $+1.51$ $[+0.58,+2.45]$ (.0625) & $+44$ & $+0.29$ (.1875) & $+0.77 \to +1.32$ \\
Matched $500$ st: Auto$-$E2E ($5$) & $-0.11$ $[-1.32,+1.09]$ (.875) & $+0.99$ $[+0.06,+1.93]$ (.0625) & $+68$ & $+0.51$ (.0625) & $+0.06 \to +0.91$ \\
Primary $2{,}498\text{ s}$: Auto$-$E2E ($3$) & $+0.19$ $[-1.13,+1.51]$ (.750) & $+0.19$ $[-0.39,+0.77]$ (.500) & $0$ & $+0.04$ (1.00) & $-0.03 \to -0.03$ \\
Primary $2{,}498\text{ s}$: Auto$-$SALF ($3$) & $+0.57$ $[-2.06,+3.20]$ (.500) & $-1.28$ $[-2.31,-0.24]$ (.250) & $-68$ & $+1.45$ (.250) & $+1.04 \to -0.38$ \\
\bottomrule
\end{tabular*}
\par\vspace{3pt}\noindent\begin{minipage}{\textwidth}\footnotesize $^\dagger$Nested original three seeds (\texttt{42/123/2026}). Across all $61$ endpoints ($24{,}400$ LCB items, including Primary $500$-step endpoints where unclosed/recovered counts are $384/111$ E2E, $248/93$ FL-Auto, $263/104$ SMP, and $443/172$ SALF-prefix), $7{,}209$ items had an unmatched opening fence ($0$ originally passed) and $2{,}627$ passed after stripping; across the $4{,}301$ deduplicated \texttt{(task, code)} pairs executed, $4{,}223$ completed grading cleanly, $77$ remained syntax errors after stripping, $1$ candidate timed out, and $0$ hit infrastructure errors. By generated non-padding token counts, $177/24{,}400$ ($0.73\%$) responses overall, $137/7{,}209$ ($1.90\%$) unclosed-fence outputs, and $0/2{,}627$ recovered passes reached the $1{,}024$-token generation ceiling (reaching $1{,}024$ tokens does not distinguish exact-length EOS from truncation, but rules out length-cap truncation for all recovered passes). \emph{Scope caveat:} This symmetric fence-strip check is an exploratory post-hoc sensitivity control run on cached model outputs in a separate local Python~3.12 environment rather than the original H200 Linux container (with identical evaluator code and benchmark assets verified by checksum); primary tables keep original recorded scores unchanged. Notably, \texttt{SALF-prefix} also exhibits elevated unmatched-fence rates ($433/1{,}200$ vs.\ $273/1{,}200$ for FL-Auto at $2{,}498\text{ s}$), reversing \texttt{Auto$-$SALF} on T1228 while \texttt{T828} stays $+1.45\text{ pp}$.\end{minipage}
\end{table}

\begin{table}[htbp]
\caption{
    \textbf{Matched-schedule Qwen3-14B SFT ($n{=}5$ seeds): per-seed integer pass counts, checkpoint-clock timing, and nested original $n{=}3$ summary} ($8{\times}$H200 ZeRO-2 \texttt{0.17.6}; $K{=}25/40$, unsplit probes, fixed-step horizon (no wall cap), $50$-st warmup + $450$-st linear decay to $0$ [peak $10^{-5}$; update $500 \approx 2.2222{\times}10^{-8}$; max LR diff.\ $0$ or $1.694{\times}10^{-21}$]; unified chat counts \texttt{HE/HE+/MBPP/LCB} out of $164/164/500/400$ [$1{,}228$ outcomes; no MBPP+; LCB v1 public tests only]; \texttt{T1064} excludes HE).
}
\label{tab:app-q1-perseed}
\centering
\fontsize{5.9pt}{6.7pt}\selectfont
\renewcommand{\arraystretch}{1.02}
\setlength{\tabcolsep}{1.1pt}
\begin{tabular*}{\textwidth}{@{\extracolsep{\fill}}llcccccccc@{}}
\toprule
Seed (Split, Node) & Schedule & \texttt{HE/HE+/MBPP/LCB} & \texttt{T1228} & \texttt{T1064} & M4 (\%) & Act (s) & Cont (s) & Save (s) & Sw \\
\midrule
\texttt{42} (orig, Node A) & E2E (unguarded cont.) & 132/121/234/172 & 659 & 527 & 61.017 & 2460.731 & 2295.684 & 14.508 & --- \\
\rowcolor{flbg}
{\scriptsize sh.\ 165.0s} & \textbf{Static-Fisher (one-shot)} & 135/125/230/177 & 667 & 532 & 62.197 & 2000.781 & 1835.734 & 14.990 & 0 \\
 & Periodic full (no hooks) & 133/124/236/156 & 649 & 516 & 60.727 & 2043.974 & 1878.927 & 15.121 & 0 \\
 & SMP (scored, $M{=}0$) & 132/124/235/157 & 648 & 516 & 60.587 & 2070.464 & 1905.417 & 15.144 & 0 \\
\rowcolor{flsub}
 & \textbf{FL-Auto (scored, $M{=}6$)} & 131/123/234/155 & 643 & 512 & 60.107 & 2067.308 & 1902.261 & 15.012 & 0 \\
\cmidrule(lr){1-10}
\texttt{123} (orig, Node A) & E2E (unguarded cont.) & 132/119/232/178 & 661 & 529 & 60.987 & 2468.859 & 2304.419 & 15.335 & --- \\
\rowcolor{flbg}
{\scriptsize sh.\ 164.4s} & \textbf{Static-Fisher (one-shot)} & 135/121/231/185 & 672 & 537 & 62.137 & 2004.364 & 1839.924 & 15.027 & 0 \\
 & Periodic full (no hooks) & 134/119/234/173 & 660 & 526 & 61.080 & 2046.324 & 1881.884 & 15.220 & 0 \\
 & SMP (scored, $M{=}0$) & 133/119/236/175 & 663 & 530 & 61.152 & 2073.784 & 1909.344 & 14.930 & 0 \\
\rowcolor{flsub}
 & \textbf{FL-Auto (scored, $M{=}6$)} & 134/120/236/176 & 666 & 532 & 61.520 & 2070.567 & 1906.127 & 15.546 & 0 \\
\cmidrule(lr){1-10}
\texttt{2026} (orig, Node B) & E2E (unguarded cont.) & 132/123/233/161 & 649 & 517 & 60.584 & 2458.528 & 2295.088 & 14.767 & --- \\
\rowcolor{flbg}
{\scriptsize sh.\ 163.4s} & \textbf{Static-Fisher (one-shot)} & 132/120/240/175 & 667 & 535 & 61.352 & 2005.234 & 1841.794 & 14.599 & 0 \\
 & Periodic full (no hooks) & 132/121/238/168 & 659 & 527 & 60.967 & 2059.548 & 1896.108 & 14.830 & 0 \\
 & SMP (scored, $M{=}0$) & 132/121/239/167 & 659 & 527 & 60.955 & 2072.953 & 1909.513 & 14.726 & 0 \\
\rowcolor{flsub}
 & \textbf{FL-Auto (scored, $M{=}6$)} & 133/122/238/170 & 663 & 530 & 61.397 & 2073.421 & 1909.981 & 14.668 & 0 \\
\cmidrule(lr){1-10}
\texttt{7} (added, Node B) & E2E (unguarded cont.) & 133/121/231/193 & 678 & 545 & 62.332 & 2472.511 & 2311.408 & 15.373 & --- \\
\rowcolor{flbg}
{\scriptsize sh.\ 161.1s} & \textbf{Static-Fisher (one-shot)} & 134/120/235/192 & 681 & 547 & 62.470 & 2002.876 & 1841.773 & 15.095 & 0 \\
 & Periodic full (no hooks) & 136/122/232/178 & 668 & 532 & 62.054 & 2053.812 & 1892.709 & 15.446 & 0 \\
 & SMP (scored, $M{=}0$) & 134/121/233/176 & 664 & 530 & 61.522 & 2072.057 & 1910.954 & 15.361 & 0 \\
\rowcolor{flsub}
 & \textbf{FL-Auto (scored, $M{=}6$)} & 135/121/232/180 & 668 & 533 & 61.874 & 2076.191 & 1915.088 & 15.220 & 1 \\
\cmidrule(lr){1-10}
\texttt{99} (added, Node A) & E2E (unguarded cont.) & 129/118/238/171 & 656 & 527 & 60.240 & 2478.680 & 2314.591 & 15.357 & --- \\
\rowcolor{flbg}
{\scriptsize sh.\ 164.1s} & \textbf{Static-Fisher (one-shot)} & 129/118/235/183 & 665 & 536 & 60.840 & 2016.836 & 1852.747 & 14.701 & 0 \\
 & Periodic full (no hooks) & 131/120/238/175 & 664 & 533 & 61.100 & 2056.499 & 1892.410 & 15.523 & 0 \\
 & SMP (scored, $M{=}0$) & 132/120/238/173 & 663 & 531 & 61.127 & 2074.436 & 1910.347 & 15.085 & 0 \\
\rowcolor{flsub}
 & \textbf{FL-Auto (scored, $M{=}6$)} & 131/120/239/166 & 656 & 525 & 60.587 & 2081.520 & 1917.431 & 15.454 & 1 \\
\midrule
\multicolumn{10}{l}{\textbf{Pooled $n{=}5$ Totals (counts out of $820/820/2{,}500/2{,}000$; \texttt{T1228}/\texttt{T1064}/M4 in $\%$, means $\pm$ SD) \& Nested Original $n{=}3$ ($492/492/1{,}500/1{,}200$)}} \\
\textbf{All $n{=}5$} & E2E (unguarded cont.) & 658/602/1168/875 & 53.795$\pm$0.874 & 49.718$\pm$0.949 & 61.032$\pm$0.794 & 2467.86$\pm$8.33 & 2304.24$\pm$8.88 & 15.07 & --- \\
\rowcolor{flbg}
{\scriptsize (means$\pm$SD)} & \textbf{Static-Fisher (one-shot)} & 665/604/1171/912 & \textbf{54.593}$\pm$0.526 & \textbf{50.508}$\pm$0.534 & \textbf{61.799}$\pm$0.678 & \textbf{2006.02}$\pm$6.28 & 1842.39$\pm$6.29 & 14.88 & 0 \\
 & Periodic full (no hooks) & 666/606/1178/850 & 53.746$\pm$0.579 & 49.511$\pm$0.635 & 61.185$\pm$0.508 & 2052.03$\pm$6.65 & 1888.41$\pm$7.52 & 15.23 & 0 \\
 & SMP (scored, $M{=}0$) & 663/605/1181/848 & 53.697$\pm$0.542 & 49.511$\pm$0.585 & 61.069$\pm$0.339 & 2072.74$\pm$1.55 & 1909.12$\pm$2.17 & 15.05 & 0 \\
\rowcolor{flsub}
 & \textbf{FL-Auto (scored, $M{=}6$)} & 664/606/1179/847 & 53.681$\pm$0.825 & 49.474$\pm$0.810 & 61.097$\pm$0.727 & 2073.80$\pm$5.43 & 1910.18$\pm$6.24 & 15.18 & 2 \\
\cmidrule(lr){1-10}
\textbf{Orig $n{=}3$} & E2E (unguarded cont.) & 396/363/699/511 & 53.447$\pm$0.524 & 49.279$\pm$0.604 & 60.863$\pm$0.242 & 2462.71$\pm$5.44 & 2298.40$\pm$5.22 & 14.87 & --- \\
{\scriptsize (42, 123, 2026)} & Static-Fisher (one-shot) & 402/366/701/537 & 54.452$\pm$0.235 & 50.251$\pm$0.237 & 61.895$\pm$0.471 & 2003.46$\pm$2.36 & 1839.15$\pm$3.10 & 14.87 & 0 \\
 & Periodic full (no hooks) & 399/364/708/497 & 53.420$\pm$0.495 & 49.154$\pm$0.572 & 60.924$\pm$0.180 & 2049.95$\pm$8.40 & 1885.64$\pm$9.19 & 15.06 & 0 \\
 & SMP (scored, $M{=}0$) & 397/364/710/499 & 53.474$\pm$0.633 & 49.279$\pm$0.693 & 60.898$\pm$0.287 & 2072.40$\pm$1.73 & 1908.09$\pm$2.32 & 14.93 & 0 \\
 & FL-Auto (scored, $M{=}6$) & 398/365/708/501 & 53.529$\pm$1.018 & 49.311$\pm$1.035 & 61.008$\pm$0.783 & 2070.43$\pm$3.06 & 1906.12$\pm$3.86 & 15.08 & 0 \\
\bottomrule
\end{tabular*}
\par\vspace{3pt}\noindent\begin{minipage}{\textwidth}\footnotesize \emph{Protocol, clock consistency \& ledger separation:} Within each seed, all five continuations resume from the same guarded step-$30$ checkpoint (binary checkpoint payloads are not retained in the merged archive; shared-run means across $5$ seeds: checkpoint active-training elapsed time $163.624\pm 1.524\text{ s}$ [range $161.103$--$165.047\text{ s}$], raw wall $216.672\text{ s}$ [$213.263$--$218.867\text{ s}$], save $53.049\text{ s}$ [$52.161$--$53.821\text{ s}$]; note per-seed continuation rows use the single consistent checkpoint clock with $\text{Cont}=\text{Act}-\text{Shared}_{\mathrm{ckpt}}$, whereas the continuation patch initializes overhead tracking from the shared runtime clock $163.635\pm 1.525\text{ s}$ [range $161.114$--$165.059\text{ s}$]). All $8$ per-rank data checksums match identically across arms within every seed; nominal batch size is $128$ (\texttt{bs=2, gas=8}, seq $2048$), with updates $157, 314, 471$ containing $2$ microbatches instead of $8$ (matched across arms). Arms executed in fixed order; Node~B logs confirm driver \texttt{580.95.05} and $143{,}771\text{ MiB}$ GPU memory, while Node~A logs establish the software stack and H200 environment without certifying every hardware metadata field identical. Total block-update counts over $500$ steps: $20{,}000$ (E2E), $12{,}950$ (SF), $13{,}550$ (Periodic/SMP/FL-Auto; $+600 = +4.63\%$, not directly equivalent to FLOPs). Two-decimal $n{=}5$ E2E pooled accuracy rounds directly to $53.79\%$ ($3{,}303/6{,}140 = 53.7948\%$). Mean continuation step times ($\text{Cont}/470$): $4902.63$ (E2E), $3919.99$ (SF), $4017.89$ (Per), $4061.95$ (SMP), $4064.21\text{ ms/st}$ (FL). All $25$ guarded runs ($5$ shared + $20$ selective continuations; $200$ rank installs; $9{,}550$ implied guarded updates) logged $0$ fatals and emitted no drift-summary, commit-summary, or peak-memory lines, and are kept strictly separate from the $56$-run primary ledger ($53$ drift-reporting runs). \emph{Masks \& swaps:} seeds \texttt{42,123,2026} start at $\{6,13\text{--}33,37\text{--}39\}$ ($0$ swaps); seeds \texttt{7,99} start at $\{6,12\text{--}32,37\text{--}39\}$ and swap $\text{L12}\!\to\!\text{L33}$ after update $110$ (effective $111$). Because logged selection scores already include the additive incumbent bonus, the hysteresis-adjusted ratio threshold for swapping is $1$ (not $1.125$; triggered ratios $1.236$ and $1.146$). On swap seeds, FL$-$SMP differs by $+4$ and $-7$ outcomes; on zero-swap seeds, by $-5, +3, +4$ (we do not attribute residual run-to-run differences to CUDA/bf16 non-determinism without a controlled determinism experiment).\end{minipage}
\end{table}

\begin{table}[htbp]
\caption{
    \textbf{Matched-schedule Qwen3-14B SFT: all ten paired $n{=}5$ contrasts and six nested original $n{=}3$ contrasts} (accuracy deltas in percentage points; unadjusted two-sided paired $95\%$ $t$-CIs; exact rational two-sided sign-flip probabilities $p_{\mathrm{ex}}$ computed from unrounded integer pass counts; \texttt{W/T/L} counts seed-level wins/ties/losses on \texttt{T1228}; percentages on $\Delta$Act report change relative to the second arm's $500$-step active / $470$-step continuation mean).
}
\label{tab:app-q1-paired}
\centering
\fontsize{5.7pt}{6.6pt}\selectfont
\renewcommand{\arraystretch}{1.08}
\setlength{\tabcolsep}{0.55pt}
\begin{tabular*}{\textwidth}{@{\extracolsep{\fill}}lccccccccc@{}}
\toprule
\multicolumn{10}{@{}l@{}}{\textbf{(a) All Ten Paired $n{=}5$ Contrasts (shaded: four adjacent schedule steps; $^*$ marks the $5$ exact $p_{\mathrm{ex}}$ recomputed from exact integer counts)}} \\
Contrast & $\Delta$\texttt{T1228} [95\% CI] & W/T/L & $p_{\mathrm{ex}}$ & $\Delta$\texttt{T1064} ($p_{\mathrm{ex}}$) & $\Delta$M4 ($p_{\mathrm{ex}}$) & $\Delta$LCB ($p_{\mathrm{ex}}$) & $\Delta$MBPP ($p_{\mathrm{ex}}$) & $\Delta$Act s [95\% CI] (a/c\%) & $p_{\mathrm{ex}}$ \\
\midrule
\rowcolor{flbg}
\textbf{SF$-$E2E} & $+0.798$ $[+0.247,+1.349]$ & 5/0/0 & .0625 & $+0.789$ (.0625) & $+0.767$ (.0625) & $+1.85$ (.1250) & $+0.12$ (.9375) & $-461.84$ $[-469.30,-454.38]$ ($-18.71/{-}20.04$) & .0625 \\
Per$-$E2E & $-0.049$ $[-1.012,+0.915]$ & 2/0/3 & .8125 & $-0.207$ (.6875$^*$) & $+0.153$ (.5625) & $-1.25$ (.3750) & $+0.40$ (.1250) & $-415.83$ $[-427.91,-403.76]$ ($-16.85/{-}18.05$) & .0625 \\
SMP$-$E2E & $-0.098$ $[-1.185,+0.990]$ & 3/0/2 & .8125 & $-0.207$ (.7500$^*$) & $+0.036$ (.8750) & $-1.35$ (.3750) & $+0.52$ (.1250) & $-395.12$ $[-404.46,-385.78]$ ($-16.01/{-}17.15$) & .0625 \\
FL$-$E2E & $-0.114$ $[-1.318,+1.090]$ & 2/1/2 & .8750 & $-0.244$ (.6875) & $+0.065$ (.9375) & $-1.40$ (.3125) & $+0.44$ (.1250) & $-394.06$ $[-400.67,-387.46]$ ($-15.97/{-}17.10$) & .0625 \\
\rowcolor{flsub}
\textbf{Per$-$SF} & $-0.847$ $[-1.489,-0.205]$ & 0/0/5 & .0625 & $-0.996$ (.0625) & $-0.614$ (.1250) & $-3.10$ (.0625) & $+0.28$ (.5000) & $+46.01$ $[+38.21,+53.81]$ ($+2.29/{+}2.50$) & .0625 \\
SMP$-$SF & $-0.896$ $[-1.600,-0.192]$ & 0/0/5 & .0625 & $-0.996$ (.0625) & $-0.730$ (.1250) & $-3.20$ (.0625) & $+0.40$ (.3125) & $+66.72$ $[+60.32,+73.12]$ ($+3.33/{+}3.62$) & .0625 \\
FL$-$SF & $-0.912$ $[-1.713,-0.111]$ & 0/0/5 & .0625 & $-1.034$ (.0625) & $-0.702$ (.1250) & $-3.25$ (.0625) & $+0.32$ (.4375) & $+67.78$ $[+63.64,+71.92]$ ($+3.38/{+}3.68$) & .0625 \\
\rowcolor{flsub}
\textbf{SMP$-$Per} & $-0.049$ $[-0.303,+0.205]$ & 1/1/3 & .6250 & $+0.000$ (1.0000) & $-0.117$ (.4375) & $-0.10$ (.8125) & $+0.12$ (.5000) & $+20.71$ $[+13.20,+28.21]$ ($+1.01/{+}1.10$) & .0625 \\
FL$-$Per & $-0.065$ $[-0.682,+0.552]$ & 2/1/2 & .8750 & $-0.038$ (.9375$^*$) & $-0.088$ (.6875) & $-0.15$ (.9375) & $+0.04$ (1.0000) & $+21.77$ $[+16.15,+27.39]$ ($+1.06/{+}1.15$) & .0625 \\
\rowcolor{flsub}
\textbf{FL$-$SMP} & $-0.016$ $[-0.558,+0.525]$ & 3/0/2 & 1.0000 & $-0.038$ (.8750$^*$) & $+0.028$ (1.0000) & $-0.05$ (1.0000) & $-0.08$ (.6250$^*$) & $+1.06$ $[-4.56,+6.69]$ ($+0.05/{+}0.06$) & .5625 \\
\midrule
\multicolumn{10}{@{}l@{}}{\textbf{(b) Nested Original $n{=}3$ Sensitivity (seeds \texttt{42, 123, 2026}; six key contrasts; exact rational two-sided sign-flip $p_{\mathrm{ex}}$ over all $2^3{=}8$ sign patterns)}} \\
SF$-$E2E & $+1.004$ $[-0.034,+2.042]$ & 3/0/0 & .2500 & $+0.971$ (.2500) & $+1.032$ (.2500) & $+2.17$ (.2500) & $+0.13$ (1.0000) & $-459.25$ $[-473.24,-445.25]$ & .2500 \\
Per$-$SF & $-1.031$ $[-2.050,-0.013]$ & 0/0/3 & .2500 & $-1.096$ (.2500) & $-0.971$ (.2500) & $-3.33$ (.2500) & $+0.47$ (.5000) & $+46.49$ $[+29.59,+63.39]$ & .2500 \\
SMP$-$Per & $+0.054$ $[-0.367,+0.475]$ & 1/1/1 & 1.0000 & $+0.125$ (1.0000) & $-0.027$ (.7500) & $+0.17$ (.7500) & $+0.13$ (.7500) & $+22.45$ $[+2.95,+41.95]$ & .2500 \\
FL$-$SMP & $+0.054$ $[-0.944,+1.052]$ & 2/0/1 & 1.0000 & $+0.031$ (1.0000) & $+0.110$ (1.0000) & $+0.17$ (.7500) & $-0.13$ (.5000) & $-1.97$ $[-7.21,+3.27]$ & .5000 \\
FL$-$SF & $-0.923$ $[-3.151,+1.305]$ & 0/0/3 & .2500 & $-0.940$ (.2500) & $-0.887$ (.5000) & $-3.00$ (.2500) & $+0.47$ (.5000) & $+66.97$ $[+64.33,+69.62]$ & .2500 \\
FL$-$E2E & $+0.081$ $[-3.033,+3.196]$ & 2/0/1 & 1.0000 & $+0.031$ (1.0000) & $+0.145$ (1.0000) & $-0.83$ (.7500) & $+0.60$ (.5000) & $-392.27$ $[-408.84,-375.71]$ & .2500 \\
\bottomrule
\end{tabular*}
\par\vspace{3pt}\noindent\begin{minipage}{\textwidth}\footnotesize \emph{Statistical framing \& seed expansion:} We initially scheduled three seeds (\texttt{42, 123, 2026}) and added two further seeds (\texttt{7, 99}) under the same protocol before the original trio completed (launch logs establish neither preregistration nor outcome-dependent stopping). We report all five together and show the original three separately as a sensitivity analysis. Intervals are unadjusted paired $95\%$ $t$-intervals; the independent unit of inference is the seed, not the $1{,}228$ pooled benchmark outcomes. We also enumerate two-sided sign-flip probabilities under sign symmetry (smallest attainable probability with $5$ nonzero pairs is $2/32{=}.0625$; with $3$, $.2500$). Across the four adjacent \texttt{T1228} contrasts, Holm-adjusted sign-flip probabilities are $.25, .25, 1, 1$; across all ten \texttt{T1228} contrasts, the four unanimous SF comparisons adjust to $.625$. These comparisons are exploratory. For SMP$-$Per, the two-decimal upper CI bound on \texttt{T1228} rounds directly to $+0.20\text{ pp}$ (unrounded $+0.204931\text{ pp}$). \emph{Exact probability corrections ($^*$):} Exact sign-flip probabilities were recomputed from integer pass counts and rational macro-averages. Converting arm accuracies to rounded binary floating-point percentages before differencing perturbed tied sums in five archived $n{=}5$ comparisons (\texttt{Per$-$E2E} \texttt{T1064}: archived $.6250$, diff.\ $2/32$; \texttt{SMP$-$E2E} \texttt{T1064}: $.6875$, $2/32$; \texttt{FL$-$Per} \texttt{T1064}: $.8750$, $2/32$; \texttt{FL$-$SMP} \texttt{T1064}: $.8125$, $2/32$; \texttt{FL$-$SMP} \texttt{MBPP}: $.3750$, $8/32$; the analyzer summed the rounded differences exactly, and upward perturbations in two other $n{=}5$ MBPP comparisons and one $n{=}3$ MBPP comparison left $2{+}4$ and $2$ tied assignments (out of $2^n$) in the tail). We report the count-based probabilities here and retain the archived summary unchanged; all \texttt{T1228} and $n{=}3$ reported probabilities are unaffected. \emph{LiveCodeBench public-test share:} Public-only LCB accounts for $+37/{+}49 = 75.5\%$ of SF$-$E2E's pooled gain ($+12$ across the other three benchmarks), and $-62$ vs.\ $-52$ ($119.2\%$, i.e., $>100\%$ of the \emph{net} loss, partially offset by $+10$ elsewhere) for Per$-$SF (ascending-seed $[\texttt{7,42,99,123,2026}]$ LCB count diffs $[-14,-21,-8,-12,-7]$, $-3.10\text{ pp}$, CI $[-4.837,-1.363]$, $p{=}.0625$; other three benchmark means $+0.122/+0.244/+0.280\text{ pp}$, all CIs spanning $0$). Similarly, SMP$-$SF is $-64/{-}55$ ($+9$ elsewhere) and FL$-$SF is $-65/{-}56$ ($+9$ elsewhere). \emph{Interpretation limits \& unguarded E2E caveat:} SMP$-$Per captures the \emph{complete scoring path} (hooks, finalization, scoring, and selection; $+517.7\text{ ms}$ per extra probe step across $40$ steps). FL$-$SMP includes only $2$ swaps total ($+26.6\text{ ms}$ per extra probe step) and cannot identify per-swap overhead. Expressing SF$-$E2E as $-982.6\text{ ms}$ per continuation step ($/470$) and Per$-$SF as $+1150.3\text{ ms}$ per extra full-update step ($/40$; FL$-$SF $+1694.6\text{ ms}$ per such step) leaves an arithmetic residual of $\approx 167.7\text{ ms}$ between separately estimated averages, which we do not attribute to cache or phase-transition overhead without direct measurement. All arms share the guarded initial $30$ updates, while E2E runs unguarded during continuation; measured savings therefore compare complete training configurations. Under an unverified transport assumption across different instrumentation and machine conditions, extrapolating Table~\ref{tab:app-q2-parta-timing}'s Grd$-$Nat replay delta across $470$ continuation steps would give $470\times 20.171\text{ ms} = 9.48\text{ s}$ net ($470\times 41.244\text{ ms} = 19.38\text{ s}$ engine-only); there is no measured guarded E2E continuation through step $500$, and complete guarded vs.\ unguarded trajectory equivalence is not established. \emph{LCB extraction sensitivity:} Under the original strict extractor, $629/2{,}000$ Static-Fisher and $640/2{,}000$ FL-Auto LCB responses ($399$ vs.\ $390$ of $1{,}200$ on the nested original three seeds) opened with an unmatched \texttt{\textasciigrave\textasciigrave\textasciigrave python} fence and failed; under the exploratory symmetric fence-strip control (Table~\ref{tab:app-e0-lcb}), SF$-$FL-Auto shifts from $+0.91$ to $+0.52\text{ pp}$ ($[-0.16,+1.21]$, $p_{\mathrm{ex}}{=}.125$) while SF$-$E2E shifts from $+0.80$ to $+1.51\text{ pp}$.\end{minipage}
\end{table}

\begin{table}[htbp]
\caption{
    \textbf{Archived $8{\times}$H800 Qwen3-4B Code \& Math GRPO+vLLM equal-wall trajectories} (colocate mode, $n{=}3$ seeds \texttt{42/123/2026}, GPU-snapshot, $K{=}22$ FL-Auto vs.\ $24$ LISA/SALF-prefix; Math = Macro-3 over GSM8K / GSM-Hard / SVAMP; per-seed counts in Table~\ref{tab:app-perseed-primary}).
}
\label{tab:app-h800-4b-rl}
\centering
\fontsize{7.5pt}{8.5pt}\selectfont
\renewcommand{\arraystretch}{1.14}
\setlength{\tabcolsep}{2.2pt}
\begin{tabular*}{\textwidth}{@{\extracolsep{\fill}}lcccccccc@{}}
\toprule
Task \& Method & Steps & Wall (s) & $0.50T$ & $0.75T$ & Matched Steps & \textbf{1.00T Primary} & T1064 / GSM-H & M4 / SVAMP \\
\midrule
Code: E2E+vLLM & 1000.0 & \textbf{4140} & 46.99$\pm$0.53 & 45.79$\pm$0.37 & 46.06$\pm$1.05 & 46.06$\pm$1.05 & 46.59$\pm$0.48 & 44.89$\pm$2.16 \\
\rowcolor{flbg}
\textbf{Code: FL-Auto+vLLM} & 1022.7 & 4142 & 46.96$\pm$0.38 & 47.23$\pm$0.99 & \textbf{47.10}$^\dagger$$\pm$1.11 & 46.42$\pm$0.71 & 46.55$\pm$0.90 & 45.86$\pm$1.49 \\
Code: LISA-24+vLLM & \textbf{1066.3} & 4143 & 47.50$\pm$1.23 & 46.39$\pm$1.54 & 46.96$\pm$1.02 & \textbf{46.96}$\pm$1.00 & \textbf{46.65}$\pm$1.00 & \textbf{47.16}$\pm$1.21 \\
Code: SALF-prefix+vLLM & 1029.7 & 4146 & \textbf{47.61}$\pm$0.60 & \textbf{47.77}$\pm$0.96 & 46.34$^\S$$\pm$0.00 & 46.20$\pm$0.63 & 46.21$\pm$0.94 & 45.87$\pm$0.10 \\
\midrule
Math: E2E+vLLM (Base 80.19) & 500.0 & \textbf{1815} & 79.82$\pm$0.50 & 80.21$\pm$0.06 & 80.20$\pm$0.72 & 80.20$\pm$0.72 & 55.85$\pm$1.18 & \textbf{94.07}$\pm$0.35 \\
\rowcolor{flbg}
\textbf{Math: FL-Auto+vLLM} & \textbf{510.0} & 1818 & \textbf{80.40}$\pm$0.39 & \textbf{80.30}$\pm$0.34 & \textbf{80.33}$^\S$$\pm$0.69 & \textbf{80.23}$\pm$0.76 & \textbf{56.53}$\pm$0.88 & 93.77$\pm$0.65 \\
\bottomrule
\end{tabular*}
\par\vspace{2pt}\noindent\begin{minipage}{\textwidth}\footnotesize $^\dagger$At $1\text{k}$ st ($4{,}050\text{s}$, $n{=}3$), FL-Auto leads E2E/LISA on T1228 ($47.10\%$ vs.\ $46.06\%$/$46.96\%$) \& T1064 ($47.02\%$ vs.\ $46.59\%$/$46.46\%$); LISA leads M4 ($47.42\%$ vs.\ $46.98\%$). $0.25T$ Code RL T1228 ($n{=}3$): E2E $46.34\pm .16$, FL $46.47\pm .90$, LISA $46.58\pm .49$, SALF $47.15\pm .28$. $^\S$Partial milestone: SALF $n{=}2$ (s123 $974$ st); Math FL mixes s42/123 st $500$ + s2026 st $498$ ($n{=}2$ $80.00\pm .57$).\end{minipage}
\end{table}

\textbf{Equal-wall stopping tolerance \& cap/sync overshoots:} Wall-clock termination is checked at optimizer-step boundaries on rank $0$ and broadcast to all ranks (excluding checkpoint I/O), stopping on the first step crossing $T_{\mathrm{ref}}$ (within $1$ step on standard wall-stopped runs, up to $+12.7\text{s}$ / $+0.31\%$ on $4\text{B}$ Code SALF s42), excluding the disclosed multi-step cap/sync overshoots: $4\text{B}$ SFT FL-Auto-22 s123/s2026 ($+0.53\%$/$+1.18\%$, mean $+0.59\%$, from initial wall-cap sync before E2E re-timing) and $14\text{B}$ SFT LISA seed \texttt{123}, whose reference cap included save time so it ran to its $600$-step cap in $3{,}199.5\text{s}$ ($+6.1\%$ vs.\ E2E active $3{,}016.0\text{s}$; s42 stopped cleanly at $3{,}034.8\text{s}$, $+0.08\%$, yielding mean $3{,}117\text{s}$, $+3.1\%$; uniform \texttt{on\_step\_end} clock matching Tables~\ref{tab:app-p3a-14b}--\ref{tab:app-perseed-primary}).

\textbf{Exact LR schedules (audited from saved trainer states):} Primary H200 $4\text{B}$/$14\text{B}$ equal-wall SFT runs use wall-clock linear LR decay (peak $10^{-5}$, $10\%$ warmup) with nonbinding step caps ($2{,}500$/$1{,}200$). Archived H800 $4\text{B}$ and $14\text{B}$ Equal-Wall SFT use step-horizon linear LR decay ($10\%$ warmup, peak $10^{-5}$): E2E sets \texttt{max\_steps} to $1{,}000$ ($4\text{B}$, terminal LR $1.1\times 10^{-8}$) and $500$ ($14\text{B}$, $2.2\times 10^{-8}$), whereas all selective methods share a unified horizon of $1{,}200$ ($4\text{B}$; terminal LR at last step $s{-}1$: FL-Auto-24 $3$-seed mean $2.9\times 10^{-7}$ [per-seed $4.35, 2.41, 2.04\times 10^{-7}$], FL-Auto-22/SALF-24 range $0.9$--$3.7\times 10^{-8}$, LISA/OWS mean range $8.2$--$8.5\times 10^{-7}$ [$8.18$ / $8.55\times 10^{-7}$], GRASS mean $1.8\times 10^{-6}$) and $600$ ($14\text{B}$; FL-Auto seed range $1.1$--$1.4\times 10^{-6}$, LISA/SALF range $1.9$--$7.4\times 10^{-8}$). Both $4\text{B}$ and $14\text{B}$ Code GRPO+vLLM use constant post-warmup LR $10^{-6}$, avoiding terminal decay mismatch; however, because \texttt{warmup\_ratio=0.10} scales warmup duration with \texttt{max\_steps}, selective arms warm up longer than E2E ($160$ vs.\ $100$ steps at $4\text{B}$; $50$ vs.\ $30$ steps at $14\text{B}$), creating $\sim 3.2\%$--$3.5\%$ lower cumulative LR exposure over the matched-step horizon ($30$/$10$ peak-LR-equivalent steps). $4\text{B}$ Math GRPO+vLLM uses cosine decay ($10^{-6}$; E2E horizon $500$ annealing to $0$, FL-Auto horizon $900$ stopping at $510$ steps with $3$-seed mean terminal LR $4.7\times 10^{-7}$). Consequently, all equal-wall-clock suites evaluate complete training recipes under matched time budgets rather than strictly schedule-isolated layer selection (warmup-matched causal controls are left to future work).

\textbf{vLLM RL token throughput \& completion lengths (seed means):} Here \texttt{tok/s} denotes cumulative non-padding training tokens processed by the trainer (prompts plus generated completions, logged via TRL's \texttt{num\_tokens} across all ranks) divided by active training wall-clock seconds (excluding checkpoint I/O). On $4\text{B}$ Code GRPO, mean completion lengths match within $0.5$ tok (E2E $51.7$, FL-Auto $51.9$, LISA $51.6$, SALF $52.1$ tok; cumulative tokens $8.63\text{M}\!\to\!8.84\text{M}$, $2{,}085\!\to\!2{,}134$ tok/s for FL-Auto); on $4\text{B}$ Math GRPO, lengths are broadly similar (E2E $215.3$ vs.\ FL-Auto $213.5$ tok, $-0.84\%$, which cannot rule out a modest length contribution to Math's $+2.0\%$ step gain; $5.00\text{M}\!\to\!5.07\text{M}$, $2{,}752\!\to\!2{,}787$ tok/s); and on $14\text{B}$ Code GRPO ($7{+}1$ server), FL-Auto generates $5.8\%$--$6.7\%$ \emph{longer} completions than E2E (Cool ON $52.5$ / Cool OFF $52.9$ vs.\ E2E $49.6$ tok) yet processes $+8.5\%$ / $+5.8\%$ more tokens ($2.42\text{M}$ / $2.36\text{M}$ vs.\ $2.23\text{M}$) at $+8.2\%$ / $+5.5\%$ higher throughput ($1{,}109$ / $1{,}081$ vs.\ $1{,}025$ tok/s).

\begin{table}[htbp]
\caption{
    \textbf{Complete Qwen3-4B equal-wall-clock SFT trajectories} ($8\times$H800 ZeRO-2, OC-20K, NB-frozen, $1.00T{=}3{,}201\text{s}$, $3$-seed mean $\pm$ SD; plus single-seed \texttt{FL-AdamW-Precond} [$K{=}22/36$, NB-frozen] ablation on seed \texttt{42}).
}
\label{tab:app-p2-sft}
\centering
\fontsize{7.2pt}{8.2pt}\selectfont
\renewcommand{\arraystretch}{1.14}
\setlength{\tabcolsep}{1.1pt}
\begin{tabular*}{\textwidth}{@{\extracolsep{\fill}}lccccccccc@{}}
\toprule
Method (Active) & $0.50T$ (st/T1228) & $0.75T$ (st/T1228) & $1\text{k}$ (t/T1228) & \textbf{$1.00T$ St} & Wall & \textbf{T1228} & \textbf{T1064} & \textbf{M4} & HE/HE+ \\
\midrule
E2E ($36/36$) & 500 / 47.29$\pm$2.19 & 750 / 47.23$\pm$1.15 & 3201s / 48.89$\pm$1.73 & 1000.0 & 3201s & 48.89$\pm$1.73 & 45.14$\pm$1.94 & 55.65$\pm$1.53 & 73.17 / 67.68 \\
FL-Auto-22 ($22/36$) & 604 / 47.31$\pm$2.02 & 904 / 47.12$\pm$0.62 & 2653s / 47.80$\pm$0.57 & 1199.0 & 3220s & 48.34$\pm$0.54 & 44.67$\pm$0.68 & 55.07$\pm$0.30 & 72.15 / 67.68 \\
\rowcolor{flbg}
\textbf{FL-Auto-24 ($24/36$)} & 583 / 47.31$\pm$1.80 & 876 / 47.80$\pm$0.67 & 2738s / 47.64$\pm$0.80 & \textbf{1169.3} & 3203s & 48.94$\pm$0.45 & 45.14$\pm$0.68 & 55.85$\pm$\textbf{0.26} & \textbf{73.58 / 68.29} \\
LISA-24 ($24/36$) & 556 / 47.67$\pm$2.60 & 834 / 49.78$\pm$2.28 & 2881s / 48.24$\pm$1.93 & 1112.7 & 3203s & 48.83$\pm$2.38 & 45.30$\pm$2.44 & 55.14$\pm$2.56 & 71.75 / 66.06 \\
GRASS-22 ($22/36$) & 451 / 47.18$\pm$1.87 & 729 / 47.77$\pm$0.91 & 3188s / 48.86$^\S$$\pm$0.46 & 1006.0 & 3203s & 48.56$\pm$0.55 & 44.96$\pm$0.54 & 54.99$\pm$0.54 & 71.95 / 66.26 \\
OWS-24 ($24/36$) & 555 / 48.29$\pm$0.88 & 831 / 49.10$\pm$0.80 & 2891s / 49.76$\pm$0.53 & 1108.7 & 3203s & 49.95$\pm$1.72 & 46.40$\pm$1.60 & \textbf{56.41}$\pm$2.19 & 72.97 / 67.68 \\
SALF-prefix ($24/36$, cap) & 696 / 49.02$\pm$1.25 & 1044 / 49.40$\pm$0.74 & 2299s / 48.62$\pm$0.73 & 1200.0 & 2811s & \textbf{50.00}$\pm$\textbf{0.43} & \textbf{46.65}$\pm$0.33 & 56.06$\pm$0.95 & 71.75 / 66.46 \\
\midrule
FL-Auto-22 (s42 only) & 602 / 48.86 & 899 / 47.80 & 2646s / 48.37 & 1197 & 3168s & \textbf{48.62} & \textbf{45.02} & \textbf{55.09} & \textbf{71.95} / 67.07 \\
FL-AdamW-Precond (s42) & 595 / 48.53 & 901 / 47.48 & 2625s / 47.56 & 1199 & 3168s & 47.56 ($-$1.06) & 43.89 & 54.38 ($-$0.71) & 71.34 / \textbf{67.68} \\
\bottomrule
\end{tabular*}
\par\vspace{3pt}\noindent\begin{minipage}{\textwidth}\footnotesize \emph{Protocol \& stopping audit:} Linear LR decay ($10\%$ warmup, peak $10^{-5}$): E2E sets \texttt{max\_steps}$=1{,}000$; selective methods share a unified $1{,}200$-step horizon (terminal LRs disclosed above). $^\S$Two seeds (\texttt{123/2026}) reached step $1{,}000$ before $1.00T$ (s42 stopped at $996$ st). \textbf{Per-seed \texttt{on\_step\_end} active wall (\texttt{42 / 123 / 2026}, matching Table~\ref{tab:app-perseed-primary}):} E2E $3{,}166.3 / 3{,}230.8 / 3{,}204.9\text{s}$ ($1{,}000$ st); FL-Auto-24 $3{,}169.1 / 3{,}233.1 / 3{,}207.4\text{s}$ ($1{,}154 / 1{,}175 / 1{,}179$ st, mean $3{,}203.2\text{s}$, $\le +2.8\text{s}$); LISA-24 $3{,}168.5 / 3{,}231.7 / 3{,}207.5\text{s}$ ($1{,}109 / 1{,}143 / 1{,}086$ st, $\le +2.6\text{s}$); GRASS-22 $3{,}166.9 / 3{,}233.6 / 3{,}207.4\text{s}$ ($996 / 1{,}017 / 1{,}005$ st, $\le +2.81\text{s}$); OWS-24 $3{,}168.1 / 3{,}233.4 / 3{,}207.9\text{s}$ ($1{,}106 / 1{,}090 / 1{,}130$ st, $\le +3.0\text{s}$); SALF-prefix $2{,}797.8 / 2{,}841.4 / 2{,}793.1\text{s}$ ($1{,}200$-st cap on $3/3$); FL-Auto-22 $3{,}168.0\text{s}$ ($1{,}197$ st, wall-stopped s42) and $3{,}248.1 / 3{,}242.6\text{s}$ ($1{,}200$-st cap s123/s2026; exact unrounded overshoots $3{,}248.055{-}3{,}230.821 = +17.23\text{s}$ [$+17.2\text{s}$, $17.3\text{s}$ from $1$-dec display] and $3{,}242.628{-}3{,}204.944 = +37.68\text{s}$ [$+37.7\text{s}$] from initial wall-cap sync before E2E re-timing).\end{minipage}
\end{table}

\begin{table}[htbp]
\caption{
    \textbf{Qwen3-14B full-parameter SFT and Code GRPO+vLLM ($7{+}1$ server) checkpoints, per-seed breakdown, and unforked cooldown comparison} ($8\times$H800 ZeRO-2, seeds \texttt{42} and \texttt{123}; $K{=}25/40$, round-half-up).
}
\label{tab:app-p3a-14b}
\centering
\fontsize{7.5pt}{8.5pt}\selectfont
\renewcommand{\arraystretch}{1.14}
\setlength{\tabcolsep}{1.6pt}
\begin{tabular*}{\textwidth}{@{\extracolsep{\fill}}llcccccccc@{}}
\toprule
Regime & Method (Checkpoint) & Steps (s42/s123) & Wall (s) & T1228 (s42 / s123) & Mean T1228 & Mean T1064 & Mean M4 & HE / HE+ & MBPP / LCB \\
\midrule
14B SFT & E2E (fixed st 250; $\approx 0.50T$) & 250 / 250 & 1505 & 53.83 / 55.46 & 54.64$\pm$1.15 & 50.80$\pm$1.40 & 61.56$\pm$0.50 & 79.57 / 72.56 & 45.00 / 49.13 \\
14B SFT & E2E ($1.00T$, step 500) & 500 / 500 & 3024 & 54.32 / 54.72 & 54.52$\pm$0.29 & 50.56$\pm$0.40 & 61.81$\pm$0.03 & 80.18 / 74.39 & 45.30 / 47.38 \\
14B SFT & FL-Auto ($0.50T$) & 263 / 252 & 1515 & 51.30 / 54.64 & 52.97$\pm$2.36 & 49.06$\pm$2.66 & 59.98$\pm$1.78 & 78.35 / 71.95 & 45.50 / 44.13 \\
\rowcolor{flbg}
14B SFT & \textbf{FL-Auto (step 500)} & 500 / 500 & \textbf{2801} & 53.99 / 56.03 & 55.01$\pm$1.44 & 50.80$\pm$1.26 & \textbf{62.80}$\pm$1.52 & \textbf{82.32 / 76.52} & 45.50 / 46.88 \\
\rowcolor{flsub}
14B SFT & \textbf{FL-Auto ($1.00T$)} & 544 / 527 & 3027 & 54.07 / 55.46 & 54.76$\pm$0.98 & 50.70$\pm$1.00 & 62.33$\pm$0.63 & 81.10 / 75.91 & 45.80 / 46.50 \\
14B SFT & FL-Auto+OutHead ($1.00T$) & 546 / 541 & 3028 & 53.18 / 54.89 & 54.03$\pm$1.21 & 49.95$\pm$1.13 & 61.62$\pm$1.13 & 80.49 / 75.30 & 45.30 / 45.38 \\
14B SFT & LISA ($1.00T$ / cap 600) & 597 / 600 & 3117 & 54.72 / 54.97 & 54.85$\pm$0.17 & 51.13$\pm$0.27 & 61.54$\pm$0.89 & 78.96 / 72.56 & \textbf{46.40} / 48.25 \\
14B SFT & SALF-prefix (cap 600 st) & 600 / 600 & 2742 & 55.37 / 55.62 & \textbf{55.50}$\pm$0.17 & \textbf{51.83}$\pm$0.07 & 62.19$\pm$0.30 & 79.27 / 73.17 & 46.20 / \textbf{50.13} \\
\midrule
14B RL & Qwen3-14B Base ($0.00T$) & 0 & 0 & 51.14 (single) & \textbf{51.14} & \textbf{53.10} & 47.20 & 38.41 / 35.98 & \textbf{48.40} / \textbf{66.00} \\
14B RL & E2E+vLLM ($0.25T$, st 75) & 75 / 75 & 549 & 50.73 / 48.45 & 49.59$\pm$1.61 & 51.41$\pm$1.59 & 45.97$\pm$1.75 & 37.80 / 35.67 & 46.90 / 63.50 \\
14B RL & E2E+vLLM ($0.50T$, st 150) & 150 / 150 & 1081 & 50.08 / 50.08 & 50.08$\pm$0.00 & 51.83$\pm$0.20 & 46.49$\pm$0.34 & 38.72 / 35.98 & 47.40 / 63.88 \\
14B RL & E2E+vLLM ($0.75T$, st 225) & 225 / 225 & 1629 & 50.33 / 49.43 & 49.88$\pm$0.63 & 51.64$\pm$1.00 & 46.27$\pm$0.04 & 38.41 / 35.67 & 47.10 / 63.88 \\
14B RL & E2E+vLLM ($1.00T$, st 300) & 300 / 300 & 2176 & 50.49 / 49.84 & 50.16$\pm$0.46 & 51.88$\pm$0.13 & 46.74$\pm$1.03 & 39.02 / 36.89 & 47.30 / 63.75 \\
\cmidrule(lr){1-10}
\rowcolor{flsub}
14B RL & \textbf{FL-Auto ($0.50T$, Cool ON)} & 156 / 157 & \textbf{1091} & 50.65 / 50.81 & 50.73$\pm$0.12 & 52.11$\pm$0.20 & 47.82$\pm$0.06 & 41.77 / 38.72 & 47.80 / 63.00 \\
14B RL & FL-Auto (st 300, Cool ON) & 300 / 300 & 2055 & 49.43 / 50.00 & 49.71$\pm$0.40 & 51.41$\pm$0.40 & 46.21$\pm$0.48 & 38.72 / 35.98 & 47.40 / 62.75 \\
\rowcolor{flbg}
14B RL & \textbf{FL-Auto ($1.00T$, Cool ON)} & \textbf{318 / 319} & 2181 & 50.98 / 50.16 & 50.57$\pm$0.58 & 52.16$\pm$0.53 & 47.50$\pm$0.76 & 40.24 / 38.72 & 47.40 / 63.63 \\
14B RL & FL-Auto (st 300, Cool OFF) & 300 / 300 & 2104 & 50.24 / 51.38 & 50.81$\pm$0.81 & 52.49$\pm$1.26 & 47.50$\pm$0.03 & 39.94 / 37.80 & 47.50 / 64.75 \\
14B RL & FL-Auto ($1.00T$, Cool OFF) & 311 / 308 & 2179 & 50.33 / \textbf{51.95} & \textbf{51.14}$\pm$1.15 & 52.49$\pm$1.13 & \textbf{48.49}$\pm$1.33 & \textbf{42.38 / 40.55} & 47.90 / 63.13 \\
\bottomrule
\end{tabular*}
\par\vspace{3pt}\noindent\begin{minipage}{\textwidth}\footnotesize \emph{Protocol \& audit notes:} \textbf{14B SFT:} linear LR decay (\texttt{max\_steps} $500$ E2E / $600$ sel.; LISA s42 stops at $3{,}035\text{s}$/$597$ st; s123 hits $600$ st at $3{,}199.5\text{s}$ [$+6.1\%$], mean $3{,}117\text{s}$ [$+3.1\%$]; SALF-prefix caps at $600$ st/$2{,}742\text{s}$). On seed \texttt{42}'s archived $14\text{B}$ SFT online probe trace, the post-swap mask ($\text{L12}\!\to\!\text{L33}$ at st $109$, $\text{L13}\!\to\!\text{L34}$ at st $309$) exhibits $92.43\%$ measured $\Gamma_{509}^{\mathrm{rec}}$ vs.\ evaluating fixed \texttt{Init-Fisher} on that same trace ($91.85\%$, $+0.58\text{ pp}$; Oracle $92.49\%$; no independent static-policy counterfactual). \textbf{14B RL+vLLM:} const.\ LR $10^{-6}$ (warmup $30$ vs.\ $50$ st), $\text{KL}{=}0$ (omitting $\sim 28\text{ GiB}$ ref.\ model); under executed legacy state-inversion ($+18\text{ ms}$ \texttt{eng} $\Delta$ [$229$ vs.\ $211\text{ ms}$], rank-$0$ legacy $0$--$4\text{ MiB}$ peak $\Delta$ [$66{,}374$/$66{,}378$ vs.\ $66{,}374\text{ MiB}$]; cf.\ Sec.~\ref{app:impl}), observed frozen bwd drops $-30.9\%$ ($2.716\!\to\!1.876\text{s}$) and observed recipe-level throughput rises $+8.2\%$ ($1{,}109$ vs.\ $1{,}025$ tok/s; rollout/warmup/policy differences unisolated). E2E $0.25T$/$0.50T$/$0.75T$ come from $2$ standalone follow-up replays and $1.00T$ from the original Cool-ON runs (coinciding at $0.00T$). \textbf{Cooldown ON vs.\ OFF:} independent unforked runs already differ by $49\text{s}$ ($2{,}055$ vs.\ $2{,}104\text{s}$, $\sim 7.2$ st) and $1.10\text{ pp}$ T1228 ($49.71\%$ vs.\ $50.81\%$) at step $300$ (OFF s123 stopped at st $308$ mid-probe); observed post-step-$300$ tail step time (\texttt{on\_step\_end} clock matching Table~\ref{tab:app-perseed-primary}) is $6.81$ vs.\ $7.98\text{ s/st}$ ($-14.6\%$ pooled: $1{-}(251.95/37)/(151.56/19){=}14.63\%$; Cool ON $(2201.55{-}2076.47)/18=6.95\text{s}$ s42, $(2160.37{-}2033.50)/19=6.68\text{s}$ s123 [pooled $251.95/37=6.81\text{s}$]; Cool OFF $(2195.41{-}2108.08)/11=7.94\text{s}$ s42, $(2163.47{-}2099.24)/8=8.03\text{s}$ s123 [pooled $151.56/19=7.98\text{s}$]), confounded by rollout/policy differences; causal attribution requires a step-$300$ fork.\end{minipage}
\end{table}

\begin{table}[htbp]
\caption{
    \textbf{Per-seed primary endpoint integer pass counts, uniform \texttt{on\_step\_end} active-wall timestamps, and paired $95\%$ $t$-CIs across all five archived H800 equal-wall suites} (enabling exact reproduction of primary $1.00T$/cap endpoints plus $14\text{B}$ SFT st-$500$ and $14\text{B}$ RL $0.50T$/Cool in Tables~\ref{tab:app-h800-4b-rl}, \ref{tab:app-p2-sft}, and \ref{tab:app-p3a-14b}).
}
\label{tab:app-perseed-primary}
\centering
\fontsize{7.8pt}{8.9pt}\selectfont
\renewcommand{\arraystretch}{1.14}
\setlength{\tabcolsep}{1.6pt}
\begin{tabular*}{\textwidth}{@{\extracolsep{\fill}}llccc@{}}
\toprule
Suite & Method (Checkpoint) & Seed \texttt{42} (Counts; st, wall) & Seed \texttt{123} (Counts; st, wall) & Seed \texttt{2026} (Counts; st, wall) \\
\midrule
4B SFT & E2E ($1.00T$) & 122/113/216/159 (1000st, 3166.3s) & 119/111/210/175 (1000st, 3230.8s) & 119/109/210/138 (1000st, 3204.9s) \\
4B SFT & FL-Auto-22 ($1.00T$) & 118/110/218/151 (1197st, 3168.0s) & 118/111/209/160 (1200st, 3248.1s) & 119/112/212/143 (1200st, 3242.6s) \\
\rowcolor{flbg}
4B SFT & \textbf{FL-Auto-24 ($1.00T$)} & 121/112/216/157 (1154st, 3169.1s) & 118/111/207/166 (1175st, 3233.1s) & 123/113/211/148 (1179st, 3207.4s) \\
4B SFT & LISA-24 ($1.00T$) & 120/112/219/167 (1109st, 3168.5s) & 119/111/212/173 (1143st, 3231.7s) & 114/102/209/141 (1086st, 3207.5s) \\
4B SFT & GRASS-22 ($1.00T$) & 116/108/213/154 (996st, 3166.9s) & 119/108/214/163 (1017st, 3233.6s) & 119/110/213/152 (1005st, 3207.4s) \\
4B SFT & OWS-24 ($1.00T$) & 124/116/218/169 (1106st, 3168.1s) & 120/112/209/183 (1090st, 3233.4s) & 115/105/214/155 (1130st, 3207.9s) \\
4B SFT & SALF-prefix (cap 1200) & 120/113/216/171 (1200st, 2797.8s) & 114/105/217/174 (1200st, 2841.4s) & 119/109/215/169 (1200st, 2793.1s) \\
\midrule
4B Code RL & E2E+vLLM ($1.00T$) & 61/59/213/218 (1000st, 4153.8s) & 71/66/219/215 (1000st, 4020.4s) & 78/72/208/217 (1000st, 4244.9s) \\
\rowcolor{flbg}
4B Code RL & \textbf{FL-Auto+vLLM ($1.00T$)} & 67/62/217/218 (1006st, 4156.43s) & 81/75/207/203 (1029st, 4021.04s) & 76/69/214/221 (1033st, 4247.03s) \\
4B Code RL & LISA-24+vLLM ($1.00T$) & 76/72/210/216 (1084st, 4158.1s) & 84/76/217/213 (1000st, 4023.0s) & 81/71/215/199 (1115st, 4246.6s) \\
4B Code RL & SALF-prefix+vLLM ($1.00T$) & 73/68/217/218 (1069st, 4166.5s) & 77/70/213/205 (974st, 4024.5s) & 77/71/209/204 (1046st, 4247.6s) \\
\midrule
4B Math RL & E2E+vLLM ($1.00T$) & 1184/721/937 (500st, 1816.5s) & 1206/737/941 (500st, 1840.7s) & 1198/752/944 (500st, 1787.7s) \\
\rowcolor{flbg}
4B Math RL & \textbf{FL-Auto+vLLM ($1.00T$)} & 1177/739/931 (519st, 1819.9s) & 1192/739/944 (513st, 1843.2s) & 1208/759/938 (498st, 1789.8s) \\
\midrule
14B SFT & E2E ($1.00T$, 500st) & 132/123/223/189 (500st, 3032.3s) & 131/121/230/190 (500st, 3016.0s) & --- \\
\rowcolor{flbg}
14B SFT & \textbf{FL-Auto (step 500)} & 132/125/226/180 (500st, 2769.2s) & 138/126/229/195 (500st, 2833.2s) & --- \\
\rowcolor{flsub}
14B SFT & \textbf{FL-Auto ($1.00T$)} & 132/126/226/180 (544st, 3036.2s) & 134/123/232/192 (527st, 3017.3s) & --- \\
14B SFT & FL-Auto+OutHead ($1.00T$) & 130/124/227/172 (546st, 3036.5s) & 134/123/226/191 (541st, 3020.3s) & --- \\
14B SFT & LISA ($1.00T$ / cap 600) & 126/117/235/194 (597st, 3034.8s) & 133/121/229/192 (600st, 3199.5s) & --- \\
14B SFT & SALF-prefix (cap 600) & 129/120/233/198 (600st, 2720.0s) & 131/120/229/203 (600st, 2763.4s) & --- \\
\midrule
14B Code RL & E2E+vLLM ($0.50T$, st 150) & 62/58/238/257 (150st, 1087.0s) & 65/60/236/254 (150st, 1075.7s) & --- \\
14B Code RL & E2E+vLLM ($1.00T$) & 67/63/238/252 (300st, 2195.0s) & 61/58/235/258 (300st, 2156.1s) & --- \\
\rowcolor{flsub}
14B Code RL & \textbf{FL-Auto ($0.50T$)} & 69/64/238/251 (156st, 1098.9s) & 68/63/240/253 (157st, 1083.5s) & --- \\
\rowcolor{flbg}
14B Code RL & \textbf{FL-Auto Cool ON ($1.00T$)} & 67/65/237/257 (318st, 2201.55s) & 65/62/237/252 (319st, 2160.37s) & --- \\
14B Code RL & FL-Auto Cool OFF ($1.00T$) & 68/64/236/250 (311st, 2195.41s) & 71/69/243/255 (308st, 2163.47s) & --- \\
\bottomrule
\end{tabular*}
\par\vspace{3pt}\noindent\begin{minipage}{\textwidth}\footnotesize \emph{Denominators \& timing clock:} Code counts are \texttt{HE/HE+/MBPP/LCB} out of $164/164/500/400$; $4\text{B}$ Math counts are \texttt{GSM8K/GSM-Hard/SVAMP} out of $1{,}319/1{,}319/1{,}000$ (standalone follow-up $0.75T$ E2E replays: s42 $1196/743/937$ [$1366.1\text{s}$], s123 $1203/741/934$ [$1357.7\text{s}$], s2026 $1191/743/938$ [$1355.4\text{s}$]; remaining intermediate summaries are aggregated from per-seed outcome logs). Wall times use the uniform in-loop step-end active-training clock (excl.\ $+0.20$--$0.76\text{ s}$ post-loop teardown; every rounded mean matches the unrounded mean of these rows); intermediate wall-fraction checkpoints save on the first step crossing $f{\cdot}T_{\mathrm{ref}}$ while E2E uses fixed steps ($250$ for $14\text{B}$ SFT [$1{,}505\text{s}$ vs.\ $1{,}512\text{s}$], $75/150/225$ for $14\text{B}$ RL, $375$ for $4\text{B}$ Math). \textbf{Paired primary-metric $\Delta$ \& $95\%$ $t$-CI summary (pp; $n{=}3$ at $4\text{B}$, $n{=}2$ at $14\text{B}$; T1228 Code, Macro-3 Math):} 4B SFT FL24$-$E2E $+0.05$ ($[-3.28,+3.39]$), FL22$-$E2E $-0.54$ ($[-3.49,+2.40]$), FL24$-$SALF-prefix $-1.06$ ($[-1.99,-0.13]$, $p_t{=}.039$, exact 2s sign $.250$); 4B Code RL FL$-$E2E $+0.35$ ($[-1.47,+2.18]$); 4B Math RL FL$-$E2E $+0.03$ ($[-0.51,+0.58]$); 14B SFT FL(500st)$-$E2E $+0.49$ ($[-9.86,+10.84]$), FL($1.00T$)$-$E2E $+0.24$ ($[-5.96,+6.45]$); 14B Code RL Cool ON$-$E2E $+0.41$ ($[-0.63,+1.44]$), Cool OFF$-$E2E $+0.98$ ($[-13.51,+15.46]$). Wide CIs reflect small $n$ and preclude tight non-inferiority claims.\end{minipage}
\end{table}

\begin{table}[htbp]
\caption{
    \textbf{Complete $72$-configuration Peak-VRAM and OOM-boundary sweep on Qwen3-14B ($1\times$H800, FP32 CPU state) and Qwen3-32B ($2\times$H800, bf16 CPU state / FP32 GPU compute)} (\texttt{adamw\_cpu\_selective}, bf16, grad ckpt, \texttt{-{}-keep-nonblock}, exact binary GiB $= \text{bytes}/2^{30}$; all $18$ workloads $\times 4$ methods: E2E and probe-window subdivision \texttt{div}$\in\{1,2,4\}$).
}
\label{tab:app-p3b-vram}
\centering
\fontsize{7.8pt}{8.9pt}\selectfont
\renewcommand{\arraystretch}{1.14}
\setlength{\tabcolsep}{1.5pt}
\begin{tabular*}{\textwidth}{@{\extracolsep{\fill}}llcccccc@{}}
\toprule
Model (GPUs) & Seq$\times$BS & E2E Alloc/NVML & FL-d1 Frz (GiB) & FL-d4 Probe/NVML & Status (E/1/2/4) & Cyc.\ E2E$\to$d1/d4 & d1/d4 $\Delta$ \\
\midrule
Q3-14B ($1\times$) & $1024\times 2$ & 56.21 / 58.49 & \textbf{46.98 ($-$9.23)} & 56.21 / 58.49 & OK/OK/OK/OK & 75.6s $\to$ \textbf{46.4} / 46.6s & \textbf{$-$38.6} / $-$38.3\% \\
Q3-14B ($1\times$) & $1024\times 4$ & 56.36 / 59.33 & \textbf{47.14 ($-$9.23)} & 57.55 / 60.07 & OK/OK/OK/OK & 71.0s $\to$ 46.0 / \textbf{43.3s} & $-$35.1 / \textbf{$-$39.0\%} \\
Q3-14B ($1\times$) & $1024\times 8$ & 58.35 / 65.68 & \textbf{49.12 ($-$9.23)} & 60.00 / \textbf{63.25} & OK/OK/OK/OK & 74.6s $\to$ 55.2 / \textbf{48.0s} & $-$26.0 / \textbf{$-$35.6\%} \\
Q3-14B ($1\times$) & $2048\times 2$ & 56.36 / 59.33 & \textbf{47.14 ($-$9.23)} & 56.36 / 59.33 & OK/OK/OK/OK & 72.6s $\to$ \textbf{47.9} / 49.2s & \textbf{$-$34.0} / $-$32.2\% \\
Q3-14B ($1\times$) & $2048\times 4$ & 58.35 / 65.69 & \textbf{49.12 ($-$9.23)} & 60.00 / \textbf{63.25} & OK/OK/OK/OK & 74.4s $\to$ \textbf{47.2} / 48.8s & \textbf{$-$36.6} / $-$34.4\% \\
Q3-14B ($1\times$) & $2048\times 8$ & 66.90 / 70.51 & 66.90 (0.00) & \textbf{64.91} / 70.47 & OK/OK/OOM/OK & 76.2s $\to$ \textbf{50.0} / 56.2s & \textbf{$-$34.4} / $-$26.3\% \\
Q3-14B ($1\times$) & $4096\times 2$ & 58.35 / 65.69 & \textbf{49.12 ($-$9.23)} & 58.35 / 65.69 & OK/OK/OK/OK & 74.1s $\to$ \textbf{47.0} / 47.8s & \textbf{$-$36.6} / $-$35.5\% \\
Q3-14B ($1\times$) & $4096\times 4$ & 66.91 / 70.51 & 66.91 (0.00) & \textbf{64.92} / 70.47 & OK/OK/OOM/OK & 78.0s $\to$ 56.6 / \textbf{50.0s} & $-$27.5 / \textbf{$-$36.0\%} \\
Q3-14B ($1\times$) & $4096\times 8$ & OOM & OOM & OOM & OOM/OOM/OOM/OOM & --- & --- \\
\midrule
Q3-32B ($2\times$) & $1024\times 2$ & 63.98 / 66.99 & \textbf{53.08 ($-$10.90)} & 63.98 / 66.99 & OK/OK/OK/OK & 146.8s $\to$ \textbf{98.4} / 99.6s & \textbf{$-$33.0} / $-$32.2\% \\
Q3-32B ($2\times$) & $1024\times 4$ & 64.12 / 67.75 & \textbf{53.22 ($-$10.90)} & 65.00 / 67.78 & OK/OK/OK/OK & 147.8s $\to$ \textbf{99.7} / 100.6s & \textbf{$-$32.5} / $-$31.9\% \\
Q3-32B ($2\times$) & $1024\times 8$ & 65.99 / 73.72 & \textbf{55.10 ($-$10.90)} & 67.09 / \textbf{70.78} & OK/OK/OK/OK & 150.3s $\to$ \textbf{103.2} / 104.2s & \textbf{$-$31.3} / $-$30.7\% \\
Q3-32B ($2\times$) & $2048\times 2$ & 64.12 / 67.75 & \textbf{53.22 ($-$10.90)} & 64.12 / 67.75 & OK/OK/OK/OK & 149.4s $\to$ \textbf{98.4} / 100.0s & \textbf{$-$34.1} / $-$33.1\% \\
Q3-32B ($2\times$) & $2048\times 4$ & 65.99 / 73.72 & \textbf{55.10 ($-$10.90)} & 67.09 / \textbf{70.78} & OK/OK/OK/OK & 148.7s $\to$ \textbf{101.4} / unlog. & \textbf{$-$31.8\%} / --- \\
Q3-32B ($2\times$) & $2048\times 8$ & 69.75 / 73.68 & \textbf{64.93 ($-$4.82)} & 71.27 / 74.61 & OK/OK/OOM/OK & unlogged & --- \\
Q3-32B ($2\times$) & $4096\times 2$ & 66.00 / 73.73 & \textbf{55.10 ($-$10.90)} & 66.00 / 73.73 & OK/OK/OK/OK & unlogged & --- \\
Q3-32B ($2\times$) & $4096\times 4$ & 69.75 / 73.69 & \textbf{64.93 ($-$4.82)} & 71.27 / 74.48 & OK/OK/OOM/OK & unlogged & --- \\
Q3-32B ($2\times$) & $4096\times 8$ & OOM & OOM & OOM & OOM/OOM/OOM/OOM & --- & --- \\
\bottomrule
\end{tabular*}
\par\vspace{3pt}\noindent\begin{minipage}{\textwidth}\footnotesize \emph{Profiling contract, active mask \& findings:} Our VRAM profiler uses streaming selective CPU-offloaded AdamW (NB-trainable in both phases) with $K{=}\operatorname{round}(0.625 L)$ ($25/40$ on $14\text{B}$, $40/64$ on $32\text{B}$) and a deterministic evenly spaced active mask ($\operatorname{round}(i(L{-}1)/(K{-}1))$); probe subdivision splits along dim~$0$ (unsplit fallback if $\text{bs}<\texttt{div}$ or indivisible; frozen steps unsplit). Before each phase, we run garbage collection, synchronize CUDA, clear the allocator cache, and reset PyTorch peak-memory statistics on H800 nodes ($79.18\text{ GiB}$/GPU, $>1\text{ TiB}$ host RAM), logging $\max_g \texttt{max\_memory\_allocated}(g)$ and card-level \emph{NVML} in MiB converted to exact binary GiB ($\text{MiB}/1024$; $32\text{B}$ logs only cross-GPU $\max_g$, no separate per-GPU traces). Optimizer chunk streaming uses $64{\times}2^{20}$ elements per chunk ($768\text{ MiB}$ peak FP32 GPU buffer) with non-pinned synchronous \texttt{.to(device)} transfers. Deterministic synthetic runs use step-boundary CUDA sync: $14\text{B}$ \texttt{grad\_accum=2} ($1$ warmup excl.\ $\to 2$ probe / $3$ frozen measured steps); $32\text{B}$ \texttt{grad\_accum=1} ($1$ warmup excl.\ $\to 1$ measured step/phase). Cycle step time reports $0.10\,\bar{t}_{\mathrm{probe}} + 0.90\,\bar{t}_{\mathrm{frozen}}$ from profiler logs per divisor (\texttt{d1}/\texttt{d4}; separate phase times and \texttt{d1} probe/NVML columns omitted for compactness, so cycle times are reported rather than regenerated from this table alone; $32\text{B}$ $\ge 2048{\times}8$ timings and $2048{\times}4$ \texttt{d4} were not archived; all GiB/\% deltas computed from unrounded raw MiB/ms). Frozen windows cut max-GPU alloc by $9.23\text{ GiB}$ across $6/9$ $14\text{B}$ workloads ($0$ on activation-bound $2048{\times}8$/$4096{\times}4$) and $10.90\text{ GiB}$ across $6/9$ $32\text{B}$ workloads ($4.82\text{ GiB}$ at $2048{\times}8$/$4096{\times}4$), cutting \texttt{div1} cycle time $26.0\%$--$38.6\%$ ($14\text{B}$) and $31.3\%$--$34.1\%$ ($5$ timed $32\text{B}$ rows; \texttt{div4} up to $39.0\%$; Prop.~\ref{prop:cycle-update-saving}'s equal-cost ZeRO-2 ceiling excludes CPU-offload transfer/caching effects). Both scales share the $30$ OK / $6$ OOM pattern: \texttt{div2} OOMs early at $2048{\times}8$/$4096{\times}4$, while \texttt{div4} matches E2E to $4096{\times}8$ (exceeding E2E alloc by $+0.89$--$1.65\text{ GiB}$ unrounded [displayed $+0.88$--$1.65\text{ GiB}$] on $8$ rows; on $14\text{B}$ $2048{\times}8$/$4096{\times}4$, \texttt{div4} cuts probe alloc by $1.99\text{ GiB}$ while overall peak remains at unsplit frozen $66.90/66.91\text{ GiB}$).\end{minipage}
\end{table}

\FloatBarrier
\subsection{Cross-Family Scaling Suite and Matched-Budget 6-Method Benchmarks}

Tables~\ref{tab:sft-code}--\ref{tab:resource} provide the complete archived cross-family and matched-budget benchmark tables (covering the $8\times$A800 $4$-family SFT/Math/Code GRPO suite, per-step timing breakdowns, unified $8\times$H800 matched-budget $6$-method SFT and GRPO benchmarks, and the DDP+CPU offload resource replay). All code evaluations use greedy decoding (temperature $0$, single Pass@1 completion over $164$ HE, $164$ HE+, $500$ MBPP, and $400$ LCB tasks): primary $8\times$H200 code evaluations use the unified harness in its archived-compatible \texttt{chat} mode (raw completion on HE/HE+, chat template on MBPP/LCB), while historical $8\times$A800/H800 suites use the harness and prompt style documented per experiment (Table~\ref{tab:full-specs}--\ref{tab:archived-inheritance-key}), including direct-completion evaluations in the A800 survey, Table~\ref{tab:sft-direct}, and SFT-shift job manifests (and plain-code fallback for base models lacking a chat template).

\begin{table}[htbp]
\centering
\begin{minipage}[t]{0.485\textwidth}
\captionof{table}{\textbf{Single-seed A800 cross-family SFT on Qwen3-4B} (OC-20K and Magicoder-20K, \texttt{FL-Max}, greedy direct-eval exact task ratios out of $164$/$164$/$500$/$400$/$1{,}228$; $3$-seed H800 counterparts in Tables~\ref{tab:matched-sft}, \ref{tab:component-ablation}, \ref{tab:robustness}).}
\label{tab:sft-code}
\centering
\scriptsize
\renewcommand{\arraystretch}{1.15}
\setlength{\tabcolsep}{2.2pt}
\begin{tabular*}{\linewidth}{@{\extracolsep{\fill}}llccccc@{}}
\toprule
Data & Method & HE & HE+ & MBPP & LCB & \textbf{T1228} \\
\midrule
\multirow{2}{*}{OC}
& E2E & 67.68 & 61.59 & \textbf{61.20} & 47.00 & \textbf{57.49} \\
& \cellcolor{flbg}\textbf{FL} & \cellcolor{flbg}\textbf{68.29} & \cellcolor{flbg}\textbf{62.80} & \cellcolor{flbg}59.60 & \cellcolor{flbg}\textbf{47.75} & \cellcolor{flbg}57.33 \\
\midrule
\multirow{2}{*}{Magic}
& E2E & 67.07 & 60.37 & \textbf{61.40} & 41.00 & 55.37 \\
& \cellcolor{flbg}\textbf{FL} & \cellcolor{flbg}\textbf{69.51} & \cellcolor{flbg}\textbf{60.98} & \cellcolor{flbg}61.00 & \cellcolor{flbg}\textbf{41.25} & \cellcolor{flbg}\textbf{55.70} \\
\bottomrule
\end{tabular*}
\end{minipage}\hfill
\begin{minipage}[t]{0.485\textwidth}
\captionof{table}{\textbf{Single-seed A800 Math GRPO across four LLM families} (\texttt{FL-Max}, exact task ratios out of $1{,}319$ GSM8K / $1{,}319$ GSM-Hard / $300$ SVAMP; $3$-seed H800 Math GRPO in Tables~\ref{tab:app-h800-4b-rl} \& \ref{tab:matched-grpo}).}
\label{tab:math-grpo}
\centering
\scriptsize
\renewcommand{\arraystretch}{1.12}
\setlength{\tabcolsep}{2.2pt}
\begin{tabularx}{\linewidth}{l l Y Y Y Y}
\toprule
Model & Method & GSM8K & Hard & SVAMP & \textbf{M3} \\
\midrule
\multirow{2}{*}{Q2.5-7B}
& E2E & 88.40 & 46.47 & 83.00 & 72.62 \\
& \cellcolor{flbg}\textbf{FL} & \cellcolor{flbg}\textbf{88.55} & \cellcolor{flbg}\textbf{50.11} & \cellcolor{flbg}\textbf{87.00} & \cellcolor{flbg}\textbf{75.22} \\
\midrule
\multirow{2}{*}{Q3-4B}
& E2E & 90.60 & 47.23 & 90.00 & 75.94 \\
& \cellcolor{flbg}\textbf{FL} & \cellcolor{flbg}\textbf{90.75} & \cellcolor{flbg}\textbf{49.73} & \cellcolor{flbg}\textbf{91.33} & \cellcolor{flbg}\textbf{77.27} \\
\midrule
\multirow{2}{*}{Q3.5-4B}
& E2E & 91.36 & 58.00 & 91.33 & 80.23 \\
& \cellcolor{flbg}\textbf{FL} & \cellcolor{flbg}\textbf{92.49} & \cellcolor{flbg}\textbf{58.76} & \cellcolor{flbg}\textbf{92.00} & \cellcolor{flbg}\textbf{81.08} \\
\midrule
\multirow{2}{*}{L3.1-8B}
& E2E & 67.63 & 22.74 & 73.33 & 54.57 \\
& \cellcolor{flbg}\textbf{FL} & \cellcolor{flbg}\textbf{67.78} & \cellcolor{flbg}\textbf{23.12} & \cellcolor{flbg}\textbf{73.67} & \cellcolor{flbg}\textbf{54.86} \\
\bottomrule
\end{tabularx}
\end{minipage}
\end{table}

\begin{table}[htbp]
\caption{\textbf{Cross-family Code GRPO: descriptive archival single-seed $8\times$A800 survey (top, legacy $\text{LR}{=}10^{-10}, \text{KL}{=}10.0$ direct-eval exact ratios, excluded from affirmative quality claims; update-time scaling in Table~\ref{tab:efficiency}) and primary standardized $3$-seed $8\times$H800 mixed raw/chat evaluator (bottom, mean $\pm$ SD)} (\texttt{FL-Max}; Q3-4B $3$-seed H800 Code GRPO in Table~\ref{tab:matched-grpo}).}
\label{tab:code-grpo}
\centering
\scriptsize
\renewcommand{\arraystretch}{1.14}
\setlength{\tabcolsep}{4pt}
\begin{tabular*}{0.86\textwidth}{@{\extracolsep{\fill}}llccccc@{}}
\toprule
Model (Suite) & Method & HE & HE+ & MBPP & LCB & \textbf{T1228} \\
\midrule
\multirow{2}{*}{Q2.5-7B (A800, 1s)}
& E2E & \textbf{56.10} & \textbf{48.17} & \textbf{61.60} & 37.50 & 51.22 \\
& \cellcolor{flbg}\textbf{FL} & \cellcolor{flbg}55.49 & \cellcolor{flbg}47.56 & \cellcolor{flbg}\textbf{61.60} & \cellcolor{flbg}\textbf{39.00} & \cellcolor{flbg}\textbf{51.55} \\
\midrule
\multirow{2}{*}{L3.1-8B (A800, 1s)}
& E2E & 36.59 & \textbf{31.10} & 40.80 & 16.50 & 31.03 \\
& \cellcolor{flbg}\textbf{FL} & \cellcolor{flbg}\textbf{37.20} & \cellcolor{flbg}\textbf{31.10} & \cellcolor{flbg}\textbf{41.80} & \cellcolor{flbg}\textbf{17.25} & \cellcolor{flbg}\textbf{31.76} \\
\midrule
\multirow{2}{*}{Q3.5-4B (A800, 1s, hyb.)}
& E2E & 55.49 & 51.22 & 28.60 & \textbf{27.25} & \textbf{34.77} \\
& \cellcolor{flbg}\textbf{FL} & \cellcolor{flbg}\textbf{56.10} & \cellcolor{flbg}\textbf{51.83} & \cellcolor{flbg}\textbf{28.80} & \cellcolor{flbg}26.25 & \cellcolor{flbg}34.69 \\
\midrule
\multirow{2}{*}{Q3-4B (A800, 1s)$^*$}
& E2E & \textbf{68.90} & \textbf{62.20} & 4.20$^*$ & \textbf{34.25} & \textbf{30.37}$^*$ \\
& \cellcolor{flbg}\textbf{FL} & \cellcolor{flbg}67.68 & \cellcolor{flbg}61.59 & \cellcolor{flbg}\textbf{4.60}$^*$ & \cellcolor{flbg}\textbf{34.25} & \cellcolor{flbg}30.29$^*$ \\
\midrule
\multirow{2}{*}{L3.1-8B (H800 mixed, 3s)}
& E2E & 32.52$\pm$3.01 & \textbf{27.64}$\pm$2.46 & 31.73$\pm$1.51 & 11.25$\pm$4.27 & 24.62$\pm$1.19 \\
& \cellcolor{flbg}\textbf{FL} & \cellcolor{flbg}\textbf{32.72}$\pm$4.28 & \cellcolor{flbg}\textbf{27.64}$\pm$4.06 & \cellcolor{flbg}\textbf{31.93}$\pm$1.42 & \cellcolor{flbg}\textbf{12.75}$\pm$0.50 & \cellcolor{flbg}\textbf{25.22}$\pm$0.77 \\
\bottomrule
\end{tabular*}

\vspace{2pt}
{\scriptsize $^*$Under the A800 raw-prompt harness, Q3-4B showed a severe MBPP drop ($4.20\%/4.60\%$, suspected prompt-formatting/harness effect; no isolated same-checkpoint Q3 GRPO re-eval was run); standardized $3$-seed H800 mixed-eval Q3-4B Code GRPO ($42.40\%\!\to\!42.87\%$ MBPP, $47.15\%\!\to\!47.18\%$ T1228) is reported in Table~\ref{tab:matched-grpo}.}
\end{table}

\begin{table}[htbp]
\caption{
    \textbf{End-to-end per-step timing breakdown and update speedup} ($8\times$A800 ZeRO-2, 100-step GRPO profiling, vs.\ $1{,}000$-step $8\times$H800 ZeRO-2 Qwen3-4B runs). A800 \textbf{Cyc} values are \emph{modeled steady-state $10\%$/$90\%$ estimates} ($0.1\,t_{\mathrm{E2E}} + 0.9\,t_{\mathrm{frozen}}$, Prop.~\ref{prop:cycle-update-saving}); shaded H800 rows are \emph{directly measured $1{,}000$-step ($12\%$/$88\%$ finite-horizon) averages}.
}
\label{tab:efficiency}
\centering
\scriptsize
\renewcommand{\arraystretch}{1.12}
\setlength{\tabcolsep}{4pt}
\begin{tabular*}{\textwidth}{@{\extracolsep{\fill}}lcccccc@{}}
\toprule
Setting (ZeRO-2, bf16) & E2E (s) & FL (s) & \textbf{Wall $\Delta$} & Rollout (s, \% tot) & Update E2E$\to$FL (\% tot) & Upd $\Delta$ (Frz / \textbf{Cyc}) \\
\midrule
Qwen2.5-7B Math (A800) & 13.635 & 12.945 & \textbf{$-$5.1\%} & 12.048 (88.4\%) & 1.170$\to$0.786 (8.6\%) & $-$32.8\% / \textbf{$-$29.5\%} \\
Qwen2.5-7B Code (A800) & 15.152 & 14.301 & \textbf{$-$5.6\%} & 11.998 (79.2\%) & 2.209$\to$1.513 (14.6\%) & $-$31.5\% / \textbf{$-$28.4\%} \\
Llama3.1-8B Math (A800) & 16.622 & 15.463 & \textbf{$-$7.0\%} & 14.818 (89.1\%) & 1.207$\to$0.887 (7.3\%) & $-$26.5\% / \textbf{$-$23.9\%} \\
Llama3.1-8B Code (A800) & 18.444 & 17.906 & \textbf{$-$2.9\%} & 14.969 (81.2\%) & 2.272$\to$1.661 (12.3\%) & $-$26.9\% / \textbf{$-$24.2\%} \\
Qwen3-4B Math (A800) & 17.340 & 17.068 & \textbf{$-$1.6\%} & 15.899 (91.7\%) & 0.704$\to$0.564 (4.1\%) & $-$19.9\% / \textbf{$-$17.9\%} \\
Qwen3-4B Code (A800) & 25.920 & 25.232 & \textbf{$-$2.7\%} & 23.566 (90.9\%) & 1.478$\to$1.079 (5.7\%) & $-$27.0\% / \textbf{$-$24.3\%} \\
\midrule
Qwen3.5-4B Math (A800, hybrid) & 28.772 & 28.590 & $-$0.6\% & 22.097 (76.8\%) & 3.627$\to$3.531 (12.6\%) & $-$2.6\% / $-$2.4\% \\
Qwen3.5-4B Code (A800, hybrid) & 43.792 & 43.168 & $-$1.4\% & 29.003 (66.2\%) & 8.363$\to$8.159 (19.1\%) & $-$2.4\% / $-$2.2\% \\
\midrule
\rowcolor{flsub}
Qwen3-4B Code GRPO (H800, 1k) & 4.996 & 4.587 & \textbf{$-$8.2\%} & 3.055 (61.1\%) & 0.890$\to$0.688 (17.8\%) & \textbf{$-$22.7\%} (probe-incl.) \\
\rowcolor{flsub}
Qwen3-4B SFT (H800, 1k, NB-frozen) & 3.163 & 2.565 & \textbf{$-$18.9\%} & 0.000 (0.0\%) & 2.366$\to$1.778 (74.8\%) & \textbf{$-$24.9\%} (probe-incl.) \\
\bottomrule
\end{tabular*}
\end{table}

\begin{table}[htbp]
\caption{\textbf{Matched-budget 6-method SFT on Qwen3-4B} (OC-20K, $1{,}000$ steps, unified $8\times$H800 ZeRO-2, non-block trainable, mixed raw/chat eval, 3-seed mean $\pm$ SD). Wall includes probing/calibration ($-6.7\%$ vs.\ E2E; paired non-block frozen saves $18.9\%$, Table~\ref{tab:component-ablation}).}
\label{tab:matched-sft}
\centering
\scriptsize
\renewcommand{\arraystretch}{1.14}
\setlength{\tabcolsep}{5pt}
\begin{tabular*}{0.80\textwidth}{@{\extracolsep{\fill}}lccccc@{}}
\toprule
Method & Wall & \textbf{HE} & \textbf{HE+} & MBPP & LCB \\
\midrule
E2E (36L) & 2999s & 73.37$\pm$1.96 & 67.48$\pm$2.46 & 41.73$\pm$0.83 & 36.67$\pm$3.09 \\
\rowcolor{flbg}
\textbf{FreeLunch-22} & 2798s & \textbf{73.98}$\pm$0.93 & \textbf{68.29}$\pm$1.22 & 40.93$\pm$0.90 & 37.75$\pm$2.88 \\
LISA-24 & 2761s & 72.15$\pm$3.87 & 66.67$\pm$3.87 & 40.80$\pm$0.53 & 35.92$\pm$3.82 \\
GRASS-22 & 3120s$^\dagger$ & 73.58$\pm$0.93 & 67.68$\pm$1.22 & 41.00$\pm$0.40 & 37.42$\pm$4.45 \\
OWS-24 & \textbf{2737s} & 72.56$\pm$3.17 & 66.67$\pm$3.01 & 41.87$\pm$0.50 & \textbf{39.33}$\pm$1.89 \\
SALF-24 & 2778s & 71.54$\pm$0.35 & 66.06$\pm$0.93 & \textbf{42.87}$\pm$0.23 & 36.58$\pm$2.90 \\
\bottomrule
\end{tabular*}
\vspace{2pt}

{\scriptsize $^\dagger$GRASS-22 adds $+296\text{s}$ initial probe ($+4.0\%$ slower than E2E).}
\end{table}

\begin{table}[htbp]
\caption{
    \textbf{Matched-budget 6-method 1,000-step Math and Code GRPO} on Qwen3-4B (unified $8\times$H800 ZeRO-2, disjoint GSM8K $6{,}449$ and MBPP-train $371$, mixed raw/chat eval, 3-seed mean $\pm$ SD). All update and wall times include probing/calibration.
}
\label{tab:matched-grpo}
\centering
\scriptsize
\renewcommand{\arraystretch}{1.12}
\setlength{\tabcolsep}{3pt}
\begin{tabular*}{\textwidth}{@{\extracolsep{\fill}}lcccccccccc@{}}
\toprule
& \multicolumn{4}{c}{\textbf{Math GRPO (GSM8K train, $G_{\mathrm{gen}}{=}4$)}} & \multicolumn{6}{c}{\textbf{Code GRPO (MBPP-train 371, $G_{\mathrm{gen}}{=}8$)}} \\
\cmidrule(lr){2-5}\cmidrule(lr){6-11}
Method & Upd (s) & GSM8K & GSM-Hard & SVAMP & Upd (s) & Wall (s) & HE & HE+ & LCB & Total \\
\midrule
E2E (36L) & 0.493 & 90.52$\pm$0.53 & 56.66$\pm$1.14 & 93.93$\pm$0.55 & 0.890 & 4996 & 48.78$\pm$3.81 & \textbf{45.33}$\pm$3.92 & 53.17$\pm$2.24 & 47.15 \\
\rowcolor{flbg}
\textbf{FreeLunch-22} & \textbf{0.379} & 90.67$\pm$0.39 & 56.23$\pm$0.96 & \textbf{94.10}$\pm$0.17 & 0.688 & \textbf{4587} & 47.15$\pm$1.86 & 43.50$\pm$2.82 & 54.08$\pm$2.24 & 47.18 \\
LISA-24 & 0.428 & 90.75$\pm$0.53 & 56.00$\pm$1.56 & 94.03$\pm$0.61 & 0.727 & 4711 & \textbf{48.98}$\pm$2.46 & 45.12$\pm$1.83 & 53.33$\pm$1.66 & \textbf{47.61} \\
GRASS-24 & 0.494$^\dagger$ & 90.85$\pm$0.19 & 55.83$\pm$0.99 & 94.07$\pm$0.32 & 0.859 & 5046$^\dagger$ & 48.78$\pm$3.05 & 44.92$\pm$1.96 & 53.50$\pm$1.15 & 47.23 \\
OWS-24 & 0.435 & \textbf{91.23}$\pm$0.69 & \textbf{56.76}$\pm$0.27 & 93.83$\pm$0.38 & 0.724 & 4916 & 45.53$\pm$1.86 & 42.28$\pm$2.31 & 53.33$\pm$2.40 & 46.31 \\
SALF-24 & 0.389 & 90.90$\pm$0.80 & 55.52$\pm$0.57 & 93.83$\pm$0.38 & \textbf{0.664} & 4777 & 47.36$\pm$1.53 & 43.50$\pm$2.31 & \textbf{54.58}$\pm$1.66 & 47.31 \\
\bottomrule
\end{tabular*}
\vspace{2pt}
{\scriptsize $^\dagger$GRASS-24 is slower than E2E on Math updates ($+0.2\%$) and Code wall-clock ($+1.0\%$). MBPP: E2E $42.40$, FL $42.87$, LISA $43.40$, GRASS $42.47$, OWS $42.27$, SALF $42.73$.}
\end{table}

\begin{table}[htbp]
\caption{
    \textbf{Matched-budget GRPO complete-recipe resource and memory benchmark} (Qwen3-4B, $8\times$H800 DDP + FP32 CPU offload, $40$-step cached Code GRPO replay with layerwise CPU AdamW offload and micro-gradient Fisher tracking [late steps $31$--$40$, \texttt{p1536/c512}, \texttt{bs=1}, \texttt{accum=16}]; exact binary GiB $= \text{bytes}/2^{30}$; complete baseline-by-suite protocol in Table~\ref{tab:baseline-suite-matrix}). \textbf{1k Amort.} extrapolates $40$-step late-window phase means to $1{,}000$ steps ($120$ probe + $880$ selective for FL: $0.12{\times}10.937 + 0.88{\times}7.334 = 7.76636\text{s}$; GRASS-22 adds an \emph{extrapolated} $150{\times}5.236\text{s} = 785.4\text{s}$ gradient-only probe from its measured probe-step rate; one-time OWS/SALF $\sim 3$--$4\text{s}$ calibration is pre-computed and \textbf{excluded} from both the $40$-step replay and $1\text{k}$-step projection). \textbf{Time-Wtd Alloc} denotes the \emph{duration-weighted mean of per-phase peak allocations} (\texttt{max\_memory\_allocated}, not continuous integral VRAM) computed from unrounded intermediates: FreeLunch $[0.12{\cdot}10.937{\cdot}31.19 + 0.88{\cdot}7.334{\cdot}22.76]/7.76636 = 24.1846 \to 24.18\text{ GiB}$ (step-wtd $23.77\text{ GiB}$, $-23.8\%$); GRASS-22 uses its measured $36$-block zero-optimizer-state initial-probe peak allocation of \textbf{$24.941\text{ GiB}$} ($26{,}780{,}594{,}688\text{ B} / 2^{30}$), giving $[785.4{\cdot}24.941 + 8011.0{\cdot}28.55]/8796.4 = 28.2278 \to \mathbf{28.23\text{ GiB}}$ duration-wtd and $[150{\cdot}24.941 + 1000{\cdot}28.55]/1150 = 28.0793 \to 28.08\text{ GiB}$ step-wtd. \emph{Complete-recipe attribution:} this table compares complete deployment recipes rather than mask selection alone---FreeLunch-22 freezes non-block parameters (\texttt{embed\_tokens}/\texttt{lm\_head}/\texttt{norm}, NB-frozen) during selective steps, whereas native LISA/GRASS/OWS-full/SALF-prefix keep non-block parameters trainable on every step. On Qwen3-4B's tied \texttt{embed\_tokens}/\texttt{lm\_head} ($151{,}936\times 2{,}560 = 388.96\text{M}$ params; $0.72\text{ GiB}$ bf16 weights), keeping it trainable under \texttt{LayerwiseCPUAdamW} requires GPU allocation of the $0.72\text{ GiB}$ bf16 gradient, the $0.72\text{ GiB}$ DDP reduction bucket, and a $4.35\text{ GiB}$ FP32 \texttt{master+m+v} transfer-stream staging slab ($12\text{ B/param}$ prefetched on GPU during \texttt{step()}, with up to two groups coexisting under overlap)---totaling $\approx 16\text{ B/param} = 5.80\text{ GiB}$, closely matching the observed $5.77\text{ GiB}$ gap ($28.53$ vs.\ $22.76\text{ GiB}$). Our controlled $21$-config H200 \texttt{K$\times$nb} factorial (Table~\ref{tab:app-h200-guard-factorial}b) directly isolates $+2.145$--$2.167\text{ GiB}$ / $+5.9$--$6.1\text{ ms}$ from keeping non-block parameters trainable ($K{=}22$) and $+1.137$--$1.428\text{ GiB}$ from $K{=}24$ vs.\ $22$ (non-block frozen) across the $5$ selectors on identical batches.
}
\label{tab:resource}
\centering
\scriptsize
\renewcommand{\arraystretch}{1.12}
\setlength{\tabcolsep}{4pt}
\begin{tabular*}{\textwidth}{@{\extracolsep{\fill}}lcccccc@{}}
\toprule
Method & Active & Sel.\ Step (s) & \textbf{1k Amort.\ (s)} & \textbf{Steady Alloc (88\%, GiB)} & \textbf{Time-Wtd Alloc (GiB)} & Peak Alloc / NVML (GiB) \\
\midrule
E2E & 36 & 8.981 & 8.981 & 31.19 & 31.19 & 31.19 / 46.60 \\
LISA-24 & 24 & 8.788 & 8.788 ($-$2.1\%) & 28.91 & 28.91 & 28.91 / 43.67 \\
LISA-22 & 22 & 8.507 & 8.507 ($-$5.3\%) & 28.53 & 28.53 & 28.53 / 43.28 \\
GRASS-22 & 22 & 8.011 & 8.796 ($-$2.1\%) & 28.55 & 28.23 & 28.55 / 46.60 \\
SALF-prefix & 24 & 7.914 & 7.914 ($-$11.9\%) & 28.91 & 28.91 & 28.91 / 43.94 \\
OWS-full & 24 & 7.612 & \textbf{7.612 ($-$15.2\%)} & 28.90 & 28.90 & 28.91 / 43.74 \\
\rowcolor{flbg}
\textbf{FreeLunch-22} & \textbf{22} & \textbf{7.334 ($-$18.3\%)} & 7.766 ($-$13.5\%) & \textbf{22.76 ($-$27.0\%)} & \textbf{24.18 ($-$22.5\%)} & 31.19 / 46.31 \\
\bottomrule
\end{tabular*}
\end{table}

\FloatBarrier
\subsection{Active-Layer Budget Trade-Off, 11-Variant Ablation, and Utility / Direct-Eval Controls}

\begin{figure}[htbp]
    \centering
    \includegraphics[width=0.94\textwidth]{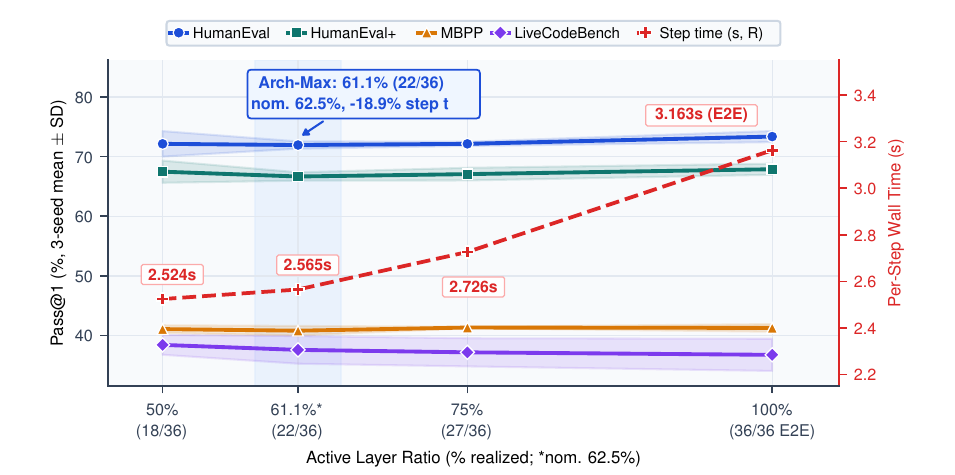}
    \caption{\textbf{Active-layer ratio sweep on Qwen3-4B SFT} (OpenCodeInstruct-20K, unified $8\times$H800 ZeRO-2, 3-seed mean $\pm$ SD with shaded $\pm 1\text{ SD}$ bands) alongside measured per-step wall-clock time. Default nominal $62.5\%$ ($22/36$ layers, $61.11\%$ realized) balances accuracy, tight cross-seed SD, and speed.}
    \label{fig:ratio-tradeoff}
\end{figure}

Figure~\ref{fig:ratio-tradeoff} sweeps the active-layer ratio from $50\%$ ($18/36$ blocks) to $100\%$ (E2E) on Qwen3-4B SFT under unified $8\times$H800 ZeRO-2 (non-block frozen), while Table~\ref{tab:component-ablation} presents the full $11$-variant unified component and guard ablation. Moving from $100\%$ to nominal $62.5\%$ ($22/36$ realized, $61.11\%$) cuts SFT step time from $3.163\text{s}$ to $2.565\text{s}$ ($-18.9\%$) while reducing HumanEval SD ($0.61$ vs.\ $0.93$) and improving LiveCodeBench ($37.58$ vs.\ $36.75$); pushing to $50\%$ inflates HE/HE+ cross-seed SD ($2.14 / 1.86$) for marginal extra speed ($2.524\text{s}$). Notably, Table~\ref{tab:component-ablation} reveals an important nuance in stationary single-domain SFT: simpler static or unguarded schedules---\texttt{Static-Top Deep} ($73.17/68.09$, $2.189\text{s}$), \texttt{Static-Fisher} ($72.15/66.67$, $2.402\text{s}$), \texttt{No Hysteresis} ($72.36/67.89$, $2.424\text{s}$), and \texttt{No Swap Cap} ($73.37/67.89$, $2.455\text{s}$)---match or modestly exceed full FreeLunch on stationary SFT point means and step speed, consistent with early layer-ranking stabilization (Table~\ref{tab:component-ablation} records endpoint outcomes without causally isolating stabilization). Full FreeLunch trades this modest stationary overhead for (i) data-driven depth selection without hand-picking deep layers (leading \texttt{Static-Top} and GSNR on LCB by $+10.25$/$+7.25\text{ pp}$ and on T1228 by $+2.28$/$+3.26\text{ pp}$ under single-seed A800 direct eval in Table~\ref{tab:signal-ablation}, though trailing \texttt{Static-Top} on HE/HE+/MBPP), (ii) tighter cross-seed stability (HE SD $0.61$ vs.\ $1.06$ \texttt{Static-Top} / $2.66$ \texttt{Random}; LCB SD $2.32$ vs.\ $3.12$ / $4.54$ \texttt{No Hysteresis}), and (iii) adaptability when task distributions shift (Table~\ref{tab:mechanism-shift}). In the A800 direct-eval suite, Table~\ref{tab:signal-ablation} reports exact single-seed task counts comparing Fisher-style utility against GSNR and fixed top-layer updating (\texttt{Static-Top}) at nominal $62.5\%$ ($22/36$ realized, $61.11\%$) active budget (complementing the $3$-seed H800 mixed-eval ablation in Table~\ref{tab:component-ablation}), and Table~\ref{tab:sft-direct} evaluates the exact same $18$ matched-budget SFT checkpoints from Table~\ref{tab:matched-sft} under direct-completion prompts.

\begin{table}[htbp]
\caption{\textbf{Full 11-variant component, budget, and guard ablation on Qwen3-4B SFT} (unified $8\times$H800 ZeRO-2, OC-20K, non-block frozen, mixed raw/chat eval, 3-seed mean $\pm$ SD).}
\label{tab:component-ablation}
\centering
\scriptsize
\renewcommand{\arraystretch}{1.12}
\setlength{\tabcolsep}{3pt}
\begin{tabular*}{\textwidth}{@{\extracolsep{\fill}}llccccc@{}}
\toprule
Variant & Ablated Component / Setting & HE & HE+ & MBPP & LCB & Step (s) \\
\midrule
E2E (36/36L) & Full-layer end-to-end anchor ($100\%$) & 73.37$\pm$0.93 & 67.89$\pm$0.93 & 41.27$\pm$0.64 & 36.75$\pm$2.70 & 3.163$\pm$0.066 \\
\rowcolor{flbg}
\textbf{\texttt{FL-Max} (22/36L)} & Fisher + max-norm hyst.\ ($\lambda_{\max}{=}0.05$) + cap ($M{=}6$) & 71.95$\pm$0.61 & 66.67$\pm$0.70 & 40.80$\pm$0.80 & 37.58$\pm$2.32 & 2.565$\pm$0.047 \\
Unguarded Fisher & Disable ZeRO-2 frozen-slice restoration hook & 73.17$\pm$0.61 & 67.68$\pm$0.00 & 41.27$\pm$0.31 & 38.75$\pm$3.97 & 2.565$\pm$0.033 \\
Random Dynamic & Uniform random $22/36$ selection per cycle & 72.56$\pm$2.66 & 67.48$\pm$2.46 & 41.87$\pm$0.46 & 35.58$\pm$1.38 & 2.813$\pm$0.040 \\
Static-Fisher (30p) & Single $30$-step initial Fisher probe + $970$ static steps & 72.15$\pm$1.27 & 66.67$\pm$1.41 & 41.80$\pm$0.20 & 39.25$\pm$1.89 & 2.402$\pm$0.053 \\
Static-Top Deep & Fixed top-$22$ deep blocks with periodic probes & 73.17$\pm$1.06 & 68.09$\pm$1.27 & 41.47$\pm$0.61 & 37.75$\pm$3.12 & \textbf{2.189}$\pm$0.018 \\
GSNR Estimator & Replace Fisher score with gradient SNR estimator & 70.93$\pm$0.70 & 66.26$\pm$0.93 & 41.00$\pm$0.72 & 40.08$\pm$2.57 & 2.416$\pm$0.029 \\
No Hysteresis ($\lambda=0$) & Remove persistence bonus ($\lambda=0$) & 72.36$\pm$0.93 & 67.89$\pm$0.93 & 41.00$\pm$1.00 & 37.92$\pm$4.54 & 2.424$\pm$0.013 \\
No Swap Cap ($M=\infty$) & Remove per-cycle maximum swap constraint & 73.37$\pm$0.93 & 67.89$\pm$1.53 & 40.80$\pm$0.53 & 38.33$\pm$2.50 & 2.455$\pm$0.015 \\
Fisher 18/36 (50\%) & Lower active-layer ratio ($\rho=0.50$) & 72.15$\pm$2.14 & 67.48$\pm$1.86 & 41.07$\pm$0.64 & 38.42$\pm$1.66 & 2.524$\pm$0.012 \\
Fisher 27/36 (75\%) & Higher active-layer ratio ($\rho=0.75$) & 72.15$\pm$0.35 & 67.07$\pm$1.06 & 41.33$\pm$0.12 & 37.17$\pm$2.36 & 2.726$\pm$0.040 \\
\bottomrule
\end{tabular*}
\end{table}

\begin{table}[htbp]
\centering
\begin{minipage}[t]{0.46\textwidth}
\captionof{table}{\textbf{Single-seed A800 direct-eval utility ablation at nominal $62.5\%$ ($22/36$ realized, $61.11\%$) active budget} (Qwen3-4B, OC-20K, greedy single-Pass@1; exact task ratios out of $164$/$164$/$500$/$400$/$1{,}228$; $3$-seed H800 mixed-eval counterpart in Table~\ref{tab:component-ablation}).}
\label{tab:signal-ablation}
\centering
\scriptsize
\renewcommand{\arraystretch}{1.16}
\setlength{\tabcolsep}{2.2pt}
\begin{tabular*}{\linewidth}{@{\extracolsep{\fill}}lccccc@{}}
\toprule
Estimator & HE & HE+ & MBPP & LCB & \textbf{T1228} \\
\midrule
Static-Top & \textbf{70.73} & \textbf{64.02} & \textbf{61.00} & 37.50 & 55.05 \\
GSNR & 66.46 & 60.98 & 58.60 & 40.50 & 54.07 \\
\rowcolor{flbg}
\textbf{Fisher-style} & 68.29 & 62.80 & 59.60 & \textbf{47.75} & \textbf{57.33} \\
\bottomrule
\end{tabular*}
\end{minipage}\hfill
\begin{minipage}[t]{0.51\textwidth}
\captionof{table}{\textbf{Matched-budget 6-method SFT under direct-completion prompts} (same $8\times$H800 checkpoints as Table~\ref{tab:matched-sft}, 3-seed mean $\pm$ SD; HE/HE+ match Table~\ref{tab:matched-sft} because HE/HE+ already use function-completion prompts under both harnesses, while MBPP/LCB switch from chat to direct).}
\label{tab:sft-direct}
\centering
\scriptsize
\renewcommand{\arraystretch}{1.14}
\setlength{\tabcolsep}{2.5pt}
\begin{tabular*}{\linewidth}{@{\extracolsep{\fill}}lcccc@{}}
\toprule
Method & \textbf{HE} & \textbf{HE+} & MBPP & LCB \\
\midrule
E2E (36L) & 73.37$\pm$1.96 & 67.48$\pm$2.46 & 42.80$\pm$1.31 & 39.75$\pm$3.19 \\
\rowcolor{flbg}
\textbf{FreeLunch-22} & \textbf{73.98}$\pm$0.93 & \textbf{68.29}$\pm$1.22 & 42.20$\pm$0.35 & 37.42$\pm$5.84 \\
LISA-24 & 72.15$\pm$3.87 & 66.67$\pm$3.87 & 42.27$\pm$0.61 & 40.75$\pm$5.83 \\
GRASS-22 & 73.58$\pm$0.93 & 67.68$\pm$1.22 & 42.33$\pm$1.15 & 38.83$\pm$4.71 \\
OWS-24 & 72.56$\pm$3.17 & 66.67$\pm$3.01 & \textbf{43.13}$\pm$1.10 & 40.42$\pm$3.33 \\
SALF-24 & 71.54$\pm$0.35 & 66.06$\pm$0.93 & 42.33$\pm$0.23 & \textbf{41.58}$\pm$2.13 \\
\bottomrule
\end{tabular*}
\end{minipage}
\end{table}

\FloatBarrier
\subsection{6-Stage GRPO Timing, General Capability, Robustness, and Extended SFT Memory Profile}

Table~\ref{tab:grpo-6stage} breaks down full $1{,}000$-step $8\times$H800 ZeRO-2 GRPO step time into Forward, Rollout, Reward, Backward, Optimizer, and Other (synchronization, logging, guard) across Qwen3-4B and Llama3.1-8B. FreeLunch reduces observed probe-inclusive Backward-stage time by $-23.5\%$ (Q3-4B Math), $-23.0\%$ (Q3-4B Code), $-28.2\%$ (L3.1-8B Math), and $-28.2\%$ (L3.1-8B Code) while leaving Forward and Other overhead nearly invariant. Importantly, on online Q3-4B Code GRPO ($4.996\!\to\!4.587\text{s}$, $-409\text{ ms}$ total), the observed Backward-stage reduction accounts for $-203\text{ ms}$ ($49.6\%$), while Rollout ($-83\text{ ms}$) and sandboxed Reward ($-130\text{ ms}$) vary stochastically across online policy trajectories (and online Backward itself can still reflect slight completion-length variation); conversely, on Q3-4B Math GRPO, stochastic Rollout growth ($+118\text{ ms}$) offsets Backward savings ($-114\text{ ms}$), leaving total step time approximately unchanged ($7.971\text{s}$ vs.\ $7.972\text{s}$)---reinforcing that controlled update-side isolation comes from fixed-batch cached-rollout replay (Table~\ref{tab:resource}) alongside Backward/Optimizer timing and matched-completion-length vLLM telemetry (Sec.~\ref{app:additional-results}). Note also the distinction between logical freezing and physical compute skipping: under DeepSpeed ZeRO-2's flattened FP32 master buffer, the executed H800 restoration guard verified exact $0.0$ inactive-weight drift (with $G_{\mathrm{opt}}{=}2$ flat-partition moment preservation now verified on H200 under hardened Alg.~\ref{alg:guard}, Table~\ref{tab:app-h200-guard-factorial}a) while physical speedups come primarily from Backward parameter-gradient skipping (Optimizer time stays invariant at $0.010$--$0.020\text{s}$); physical optimizer-step and frozen-window VRAM reductions appear under per-parameter DDP + CPU offload (Table~\ref{tab:resource}). Table~\ref{tab:general-capability} shows single-seed A800 FreeLunch closely matches E2E on general benchmarks (within $\pm 0.2\text{ pp}$), Table~\ref{tab:robustness} reports unified $8\times$H800 mixed-eval robustness (non-block frozen, \texttt{FL-Max}) on Magicoder-20K (cutting step time $-18.8\%$, $2.855\!\to\!2.319\text{s}$, while matching/improving HE/HE+/LCB) and halved learning rate ($5\times 10^{-6}$ on OC-20K, showing $10.4$--$11.5\times$ smaller observed unrounded HE/HE+ SD while trailing E2E on LCB by $-8.83\text{ pp}$), and Table~\ref{tab:sft-memory-200} reports an extended $200$-step unified $8\times$H800 DDP + FP32 CPU-offload SFT memory audit (fixed padding $2048$, \texttt{bs=1, accum=16}, 3 seeds; reporting PyTorch \emph{Full Alloc}/\emph{Full Res} during full steps, card-level \emph{NVML}, selective-window \emph{Sel.\ Alloc}, and host \emph{CPU RSS}; note original $2$-layer LISA/GRASS differ in trainable width from $22$-layer FreeLunch).

\begin{table}[htbp]
\caption{\textbf{Complete 6-stage per-step GRPO timing decomposition} ($8\times$H800 ZeRO-2, $1{,}000$ steps, 3-seed mean $\pm$ SD in s/step; all probe steps included). FreeLunch cuts observed Backward-stage time by $23.0\%$--$28.2\%$ with small Other/guard delta; online Rollout/Reward stages (and minor Backward variance) reflect policy trajectory variation (controlled fixed-batch replay in Table~\ref{tab:resource}).}
\label{tab:grpo-6stage}
\centering
\scriptsize
\renewcommand{\arraystretch}{1.12}
\setlength{\tabcolsep}{4pt}
\begin{tabular*}{\textwidth}{@{\extracolsep{\fill}}llcccccc@{}}
\toprule
Setting & Method & Forward & Rollout & Reward & \textbf{Backward} & Optimizer & Other \\
\midrule
Qwen3-4B Math & E2E & 0.205$\pm$0.009 & 6.919$\pm$0.349 & 0.010$\pm$0.002 & 0.483$\pm$0.004 & 0.010$\pm$0.000 & 0.344$\pm$0.048 \\
\rowcolor{flbg}
Qwen3-4B Math & \textbf{FreeLunch} & 0.207$\pm$0.008 & 7.037$\pm$0.088 & 0.015$\pm$0.003 & \textbf{0.369}$\pm$0.006 (\textbf{$-$23.5\%}) & 0.010$\pm$0.000 & 0.333$\pm$0.042 \\
\midrule
Qwen3-4B Code & E2E & 0.397$\pm$0.011 & 3.055$\pm$0.138 & 0.345$\pm$0.092 & 0.880$\pm$0.001 & 0.010$\pm$0.000 & 0.308$\pm$0.034 \\
\rowcolor{flbg}
Qwen3-4B Code & \textbf{FreeLunch} & 0.387$\pm$0.005 & 2.972$\pm$0.013 & 0.215$\pm$0.037 & \textbf{0.678}$\pm$0.010 (\textbf{$-$23.0\%}) & 0.010$\pm$0.000 & 0.326$\pm$0.032 \\
\midrule
Llama3.1-8B Math & E2E & 0.190$\pm$0.008 & 6.330$\pm$0.940 & 0.016$\pm$0.006 & 0.819$\pm$0.016 & 0.020$\pm$0.000 & 0.439$\pm$0.043 \\
\rowcolor{flbg}
Llama3.1-8B Math & \textbf{FreeLunch} & 0.192$\pm$0.010 & 6.355$\pm$0.603 & 0.018$\pm$0.001 & \textbf{0.588}$\pm$0.008 (\textbf{$-$28.2\%}) & 0.020$\pm$0.000 & 0.477$\pm$0.025 \\
\midrule
Llama3.1-8B Code & E2E & 0.415$\pm$0.012 & 6.918$\pm$0.323 & 0.871$\pm$0.194 & 1.665$\pm$0.019 & 0.020$\pm$0.000 & 0.477$\pm$0.052 \\
\rowcolor{flbg}
Llama3.1-8B Code & \textbf{FreeLunch} & 0.410$\pm$0.007 & 7.103$\pm$0.250 & 0.702$\pm$0.190 & \textbf{1.196}$\pm$0.006 (\textbf{$-$28.2\%}) & 0.020$\pm$0.000 & 0.483$\pm$0.026 \\
\bottomrule
\end{tabular*}
\end{table}

\begin{table}[htbp]
\centering
\begin{minipage}[t]{0.47\textwidth}
\captionof{table}{\textbf{Single-seed A800 general capability evaluation on Qwen3-4B} after OC-20K SFT (\texttt{FL-Max}; MMLU 5-shot~\cite{hendrycks2021mmlu}, IFEval 0-shot~\cite{zhou2023ifeval}, ARC-Challenge 25-shot~\cite{clark2018arc}, HellaSwag 10-shot~\cite{zellers2019hellaswag}).}
\label{tab:general-capability}
\centering
\scriptsize
\renewcommand{\arraystretch}{1.15}
\setlength{\tabcolsep}{3pt}
\begin{tabular*}{\linewidth}{@{\extracolsep{\fill}}lcccc@{}}
\toprule
Method & MMLU & IFEval & ARC & HellaSwag \\
\midrule
Base & 70.08 & 23.84 & 57.84 & 65.62 \\
E2E & 70.23 & 25.51 & \textbf{62.46} & \textbf{70.30} \\
\rowcolor{flbg}
\textbf{FreeLunch} & \textbf{70.30} & \textbf{25.69} & 62.29 & 70.26 \\
\bottomrule
\end{tabular*}
\end{minipage}\hfill
\begin{minipage}[t]{0.50\textwidth}
\captionof{table}{\textbf{Unified $8\times$H800 mixed-eval SFT robustness} (Qwen3-4B, non-block frozen, \texttt{FL-Max}, $3$-seed mean $\pm$ SD; distinct from single-seed A800 Table~\ref{tab:sft-code}): Magicoder-20K (LR $10^{-5}$, step time $2.855\!\to\!2.319\text{s}$, $-18.8\%$) and halved-LR OC-20K ($5\times 10^{-6}$).}
\label{tab:robustness}
\centering
\scriptsize
\renewcommand{\arraystretch}{1.14}
\setlength{\tabcolsep}{1.8pt}
\begin{tabular*}{\linewidth}{@{\extracolsep{\fill}}lcccc@{}}
\toprule
Setting & HE & HE+ & MBPP & LCB \\
\midrule
Magic-E2E & 68.70$\pm$0.35 & 63.41$\pm$0.00 & \textbf{39.73}$\pm$0.23 & 26.33$\pm$0.52 \\
\rowcolor{flbg}
\textbf{Magic-FL} & \textbf{68.90}$\pm$0.61 & \textbf{63.62}$\pm$1.27 & 38.67$\pm$1.97 & \textbf{27.25}$\pm$3.03 \\
\midrule
OC ($5\text{e-}6$)-E2E & \textbf{72.56}$\pm$3.66 & \textbf{67.28}$\pm$4.06 & \textbf{41.80}$\pm$0.35 & \textbf{39.50}$\pm$4.87 \\
\rowcolor{flbg}
\textbf{OC ($5\text{e-}6$)-FL} & 72.36$\pm$\textbf{0.35} & \textbf{67.28}$\pm$\textbf{0.35} & 41.67$\pm$0.70 & 30.67$\pm$1.89 \\
\bottomrule
\end{tabular*}
\end{minipage}
\end{table}

\begin{table}[htbp]
\caption{\textbf{Extended $200$-step unified DDP + CPU offload SFT memory profile} (Qwen3-4B, $8\times$H800, 3-seed mean, GiB; \texttt{Full Alloc} reports whole-run peak across init/probe/selective phases so LISA [$2\text{L}$, no full probe] matches \texttt{Sel.\ Alloc} $24.74\text{ GiB}$, whereas GRASS [$2\text{L}$, $150$-st $36$-block gradient-only probe] peaks at $26.63\text{ GiB}$; original paper-width $2$-layer LISA [$T_s{=}20$] and GRASS [$T_s{=}T_u{=}25$] with NB-trainable non-block vs.\ $22$-layer FreeLunch with NB-frozen (probe-only) non-block; separated from Table~\ref{tab:resource}'s $22$/$24$-layer adaptations in Table~\ref{tab:baseline-suite-matrix}).}
\label{tab:sft-memory-200}
\centering
\scriptsize
\renewcommand{\arraystretch}{1.14}
\setlength{\tabcolsep}{5pt}
\begin{tabular*}{0.78\textwidth}{@{\extracolsep{\fill}}lccccc@{}}
\toprule
Method & Full Alloc & Full Res & NVML Card & \textbf{Sel.\ Alloc} & CPU RSS \\
\midrule
E2E & 31.18 & 46.73 & 48.95 & --- & 48.64 \\
\rowcolor{flbg}
\textbf{FreeLunch} & 31.17 & 46.61 & 48.83 & \textbf{23.19} & 48.67 \\
GRASS (2L) & 26.63 & 38.65 & 40.82 & 24.74 & 21.08 \\
LISA (2L) & 24.74 & 31.71 & 33.88 & 24.74 & 23.74 \\
\bottomrule
\end{tabular*}
\end{table}

\FloatBarrier
\section{Layer-Mask Stability, Stratified 11-Seed Mechanism Statistics (H800 6 + H200 5), $c$-Sensitivity, and Transfer Scope}
\label{app:layer-analysis}

\subsection{Stratified 11-Seed Paired GRPO Matrix, Offline Pre-EMA Counterfactual, 5-Utility Audit, $c$-Sensitivity, and Llama3.1-8B Scope}

Tables~\ref{tab:app-6seed-full}--\ref{tab:app-llama-transfer} provide the complete per-seed outcomes and exact paired inference for both hardware strata of our $11$-seed ($44$-run) paired Code GRPO study (step-$30$ forks except $3$ regenerated H800 \texttt{SF} seeds; H800 $n{=}6$ in Table~\ref{tab:app-6seed-full}; H200 $4\text{B}$ GRPO $n{=}5$ strictly forked, pooled $n{=}11$, and the $5$-seed spike/pre-EMA L1 replay in Table~\ref{tab:app-h200-b4-full}), the archived $200$-step $5$-utility AdamW shadow audit (Table~\ref{tab:app-5utility}), the $6$-point Auto-hysteresis $c$-sensitivity curve, and the Llama3.1-8B near-stationary scope boundary. Restricting the exploratory \texttt{FL-Auto} vs.\ \texttt{Static-Fisher} comparison to the eight seeds sharing an identical step-$30$ checkpoint (\texttt{7/99/777} on H800; \texttt{3409--3413} on H200) gives a mean T1228 difference of $-0.34\text{ pp}$ (paired $95\%$ $t$-CI $[-1.02, +0.35]$, $1$ win / $7$ losses, exact two-sided sign-flip $p{=}0.289$), versus $+0.02\text{ pp}$ ($[-0.61, +0.65]$, $p{=}0.953$) across all $11$ seeds; because excluding \texttt{42/123/2026} also changes seed and hardware composition, this subset shift is descriptive only (neither attributable to checkpoint regeneration nor a significant deficit).

\begin{table}[!htbp]
\caption{
    \textbf{Complete exploratory $6$-seed paired Code GRPO matrix ($24$ runs; step-$30$ forks except regenerated \texttt{SF} on \texttt{42/123/2026}) and exact statistical inference} (Qwen3-4B, seeds \texttt{42, 123, 2026, 7, 99, 777}, $\alpha_{\mathrm{ema}}{=}0.25$, round-half-up from exact counts; Panels (a) per-seed trajectories and $6$-seed summary, (b) exact integer pass counts, (c) paired contrasts and multi-arm permutation column).
}
\label{tab:app-6seed-full}
\centering
\fontsize{7.0pt}{7.9pt}\selectfont
\renewcommand{\arraystretch}{1.04}
\setlength{\tabcolsep}{1.5pt}
\begin{tabular*}{\textwidth}{@{\extracolsep{\fill}}lcccccccc@{}}
\toprule
\multicolumn{9}{l}{\textbf{(a) Per-Seed Trajectories (T1228 / LCB) and $6$-Seed Summary ($n{=}6$)}} \\
Arm & s42 & s123 & s2026 & s7 & s99 & s777 & \textbf{T1228 / T1064} & \textbf{M4 / LCB} \\
\midrule
Static-Fisher & 46.58/52.75 & 46.82/52.75 & 47.15/53.00 & 46.50/52.25 & 47.07/53.00 & 46.09/51.00 & 46.70$\pm$0.39 / 46.71$\pm$0.55 & 46.41$\pm$0.53 / 52.46$\pm$0.77 \\
SMP & 43.57/50.00 & 47.07/52.75 & 46.09/51.50 & 47.07/53.50 & \textbf{48.86/56.75} & 46.34/52.50 & 46.50$\pm$1.73 / 46.66$\pm$1.71 & 45.93$\pm$1.86 / 52.83$\pm$2.27 \\
Dyn-TopK & 46.50/55.00 & \textbf{47.80}/52.50 & 44.38/51.75 & 46.74/\textbf{54.00} & 46.58/53.00 & \textbf{47.15/55.50} & 46.53$\pm$1.15 / 46.73$\pm$0.93 & 45.78$\pm$1.74 / 53.63$\pm$1.46 \\
\rowcolor{flbg}
\textbf{FL-Auto} & \textbf{48.05/55.00} & 47.56/\textbf{55.25} & \textbf{47.88/57.00} & 45.68/53.75 & 48.53/54.75 & 45.85/51.00 & \textbf{47.26}$\pm$1.20 / \textbf{47.38}$\pm$1.15 & \textbf{46.71}$\pm$1.57 / \textbf{54.46}$\pm$2.00 \\
\midrule
\multicolumn{9}{l}{\textbf{(b) Exact Per-Seed Integer Task Counts (\texttt{HE/HE+/MBPP/LCB} out of $164/164/500/400$; $24$ Runs)}} \\
Arm & s42 & s123 & s2026 & s7 & s99 & s777 & \multicolumn{2}{c}{6-Seed Pooled Counts (\texttt{HE/HE+/MBPP/LCB})} \\
\midrule
Static-Fisher & 73/67/221/211 & 75/70/219/211 & 75/71/221/212 & 77/71/214/209 & 80/73/213/212 & 79/74/209/204 & \multicolumn{2}{c}{459 / 426 / 1297 / 1259} \\
SMP & 68/63/204/200 & 76/71/220/211 & 74/68/218/206 & 74/69/221/214 & 78/73/222/227 & 77/72/210/210 & \multicolumn{2}{c}{447 / 416 / 1295 / 1268} \\
Dyn-TopK & 71/65/215/220 & 82/76/219/210 & 67/60/211/207 & 75/69/214/216 & 75/68/217/212 & 75/68/214/222 & \multicolumn{2}{c}{445 / 406 / 1290 / 1287} \\
\rowcolor{flbg}
\textbf{FL-Auto} & 79/73/218/220 & 72/69/222/221 & 77/68/215/228 & 70/63/213/215 & 82/77/218/219 & 77/70/212/204 & \multicolumn{2}{c}{\textbf{457 / 420 / 1298 / 1307}} \\
\bottomrule
\end{tabular*}

\vspace{2pt}
\begin{tabular*}{\textwidth}{@{\extracolsep{\fill}}llcccccc@{}}
\toprule
\multicolumn{8}{l}{\textbf{(c) Exploratory Paired Inference ($n{=}6$; Unadjusted $p_t$, Sign-Flip $p_{\text{1s}}/p_{\text{2s}}$) \& Multi-Arm Permutation Contrast Column}} \\
Comparison & Metric & $\Delta$ (pp) & $95\%$ $t$-CI & Wins & $t$ ($p_t$) & Sign-flip ($p_{\text{1s}}$/$p_{\text{2s}}$) & Multi-Arm Perm.\ Contrast \\
\midrule
\rowcolor{flbg}
\textbf{FL-Auto vs.\ SF} & \textbf{LCB (400)} & \textbf{$+$2.00} & \textbf{$[+$0.62,$+$3.38$]$} & \textbf{5/6 (1t)} & \textbf{3.73 (.014)} & \textbf{.0313}/.0625 & $3^6$\{SF,SMP\}: \textbf{.0274}/.0576 \\
FL-Auto vs.\ SF & T1064 & $+$0.67 & $[-$0.08,$+$1.43$]$ & 4/6 & 2.29 (.071) & .0625/.1250 & $4^6$ 4-arm: .096/.207 \\
FL-Auto vs.\ SF & T1228 & $+$0.56 & $[-$0.41,$+$1.52$]$ & 4/6 & 1.48 (.199) & .1250/.2500 & $4^6$ 4-arm: .103/.218 \\
FL-Auto vs.\ SMP & LCB (400) & $+$1.63 & $[-$1.76,$+$5.01$]$ & 4/6 & 1.23 (.272) & .1406/.2813 & $3^6$\{SMP,Dyn\}: .141/.276 \\
FL-Auto vs.\ SMP & T1064/T1228 & $+$.72/$+$.76 & $[-$1.40,$+$2.84$]$/$[-$1.46,$+$2.98$]$ & 3/6 & 0.87/0.88 & .250/.500 (both) & --- \\
FL-Auto vs.\ Dyn & LCB (400) & $+$0.83 & $[-$2.63,$+$4.29$]$ & 3/6 (1t) & 0.62 (.563) & .3125/.6250 & $4^6$ 4-arm LCB: .061/.106 \\
FL-Auto vs.\ Dyn & T1064/T1228 & $+$.66/$+$.73 & $[-$1.13,$+$2.45$]$/$[-$1.27,$+$2.73$]$ & 4/6; 3/6 & 0.95/0.94 & .219/.438; .203/.406 & --- \\
\bottomrule
\end{tabular*}
\par\vspace{3pt}\noindent\begin{minipage}{\textwidth}\footnotesize \emph{Inference \& subgroup notes:} Permutation $p$-values are exact enumerations under an assumed within-seed exchangeability / difference-symmetry null (physically shared step-$30$ forks on all $6$ seeds for \texttt{SMP}/\texttt{Dyn-TopK}/\texttt{FL-Auto} and on \texttt{7,99,777} for \texttt{SF}; \texttt{SF} on \texttt{42,123,2026} uses same-seed regenerated step-$30$ checkpoints, Sec.~\ref{app:impl}). Multiplicity sensitivity for FL vs.\ SF LCB: $4$-outcome Bonferroni $p{=}0.0543$, $12$-contrast $p{=}0.163$; the Multi-Arm Perm.\ Contrast column ($3^6{=}729$ or $4^6{=}4{,}096$) tests a distinct within-seed relabeling null. \emph{Subgroup check (orig.\ \texttt{42/123/2026} vs.\ added \texttt{7/99/777}):} FL vs.\ SF LCB stays positive ($+2.92$ vs.\ $+1.08\text{ pp}$), whereas FL vs.\ SMP reverses across all $4$ metrics ($+2.25/+2.29/+2.21/+4.33$ vs.\ $-0.73/-0.85/-0.64/-1.08\text{ pp}$) and vs.\ Dyn LCB reverses ($+2.67$ vs.\ $-1.00\text{ pp}$).\end{minipage}
\end{table}

\begin{table}[htbp]
\caption{
    \textbf{Complete $5$-seed $8{\times}$H200 forked Code GRPO stratum ($4\text{B}$ H200 GRPO, $20$ runs, seeds \texttt{3409--3413}), exploratory pooled $n{=}11$ inference, and offline spike / pre-EMA L1 counterfactual} ($K{=}22/36$, hardened Alg.~\ref{alg:guard}, $19{,}400$ guarded steps, $0$ skips/fatals/drift; counts \texttt{HE/HE+/MBPP/LCB} out of $164/164/500/400$).
}
\label{tab:app-h200-b4-full}
\centering
\fontsize{6.9pt}{7.9pt}\selectfont
\renewcommand{\arraystretch}{1.12}
\setlength{\tabcolsep}{1.0pt}
\begin{tabular*}{\textwidth}{@{\extracolsep{\fill}}lcccccccc@{}}
\toprule
\multicolumn{9}{l}{\textbf{(a) H200 $4\text{B}$ GRPO Per-Seed Counts, Swaps, Zero-Reward-Std Fraction, and $n{=}5$ Summary}} \\
Arm & s3409 (sw) & s3410 (sw) & s3411 (sw) & s3412 (sw) & s3413 (sw) & \textbf{T1228} & \textbf{LCB} & Zero-Std \\
\midrule
Static-Fisher & 78/71/218/212 (0) & 76/70/216/213 (0) & 79/74/217/227 (0) & 74/71/222/221 (0) & 79/74/216/213 (0) & \textbf{47.57}$\pm$0.70 & \textbf{54.30}$\pm$1.64 & 96.23\% \\
SMP & 76/69/212/210 (0) & 83/74/219/207 (0) & 78/72/217/213 (0) & 77/71/217/213 (0) & 82/74/218/221 (0) & 47.28$\pm$0.82 & 53.20$\pm$1.30 & 95.93\% \\
Dyn-TopK & 78/74/215/221 (23) & 79/74/217/210 (11) & 83/78/216/217 (6) & 68/64/220/207 (26) & 65/60/213/210 (20) & 46.73$\pm$1.59 & 53.25$\pm$1.45 & 96.47\% \\
\rowcolor{flbg}
\textbf{FL-Auto} & 75/72/214/212 (5) & 74/66/217/213 (17) & 85/79/216/207 (13) & 79/72/214/207 (19) & 75/68/217/221 (12) & 46.95$\pm$\textbf{0.58} & 53.00$\pm$1.44 & 96.25\% \\
\bottomrule
\end{tabular*}

\vspace{4pt}
\begin{tabular*}{\textwidth}{@{\extracolsep{\fill}}llccccc|lcccc@{}}
\toprule
\multicolumn{7}{c|}{\textbf{(b) Paired Contrasts: H200 ($n{=}5$) \& Exploratory Pooled ($n{=}11$)}} & \multicolumn{5}{c}{\textbf{(c) 5-Seed Peak Spikes \& Offline Pre-EMA Replay}} \\
\cmidrule(lr){1-7}\cmidrule(lr){8-12}
Stratum / Contrast & Met. & $\Delta$ (pp) & $95\%$ $t$-CI & $p_t$ & $p_{\text{flip}}$ & Holm $t$ & Seed / Policy & Peak St & Med.\ $\times$ & $E_t/S_{t-1}$ & $w_t$ / $\Delta\Gamma$ \\
\midrule
H200: FL$-$SF & T1228 & $-$0.62 & $[-$1.19,$-$0.04$]$ & .040 & .063 & .202 & \texttt{s3409} peak & 203 & 623.4$\times$ & 65.51 & 95.62\% \\
H200: FL$-$SF & LCB & $-$1.30 & $[-$4.86,$+$2.26$]$ & .367 & .500 & 1.00 & \texttt{s3410} peak & 707 & 525.7$\times$ & 9.35 & 75.71\% \\
H200: FL$-$SMP & T1228 & $-$0.33 & $[-$1.34,$+$0.69$]$ & .425 & .500 & 1.00 & \texttt{s3411} peak & 404 & 690.9$\times$ & 150.25 & 98.04\% \\
H200: FL$-$Dyn & T1228 & $+$0.23 & $[-$1.79,$+$2.25$]$ & .769 & .813 & 1.00 & \texttt{s3412} peak$^\ddagger$ & 306 & 790.2$\times$ & 4.81 & 61.57\% \\
\cmidrule(lr){1-7}
Pool ($11$): FL$-$SF & T1228 & $+$0.02 & $[-$0.61,$+$0.65$]$ & .939 & .953 & 1.00 & \texttt{s3413} peak & 301 & 693.9$\times$ & 11.92 & 79.90\% \\
Pool ($11$): FL$-$SF & LCB & $+$0.50 & $[-$1.29,$+$2.29$]$ & .548 & .563 & 1.00 & \multicolumn{5}{l}{\textbf{Offline Counterfactual (fixed logged grads):}} \\
Pool ($11$): FL$-$SMP & T1228/LCB & $+$.27/$+$.80 & $[-$.86,$+$1.39$]$/$[-$.95,$+$2.55$]$ & .61/.34 & .70/.36 & 1/1 & Post-L1 ($66$ sw) & \multicolumn{4}{l}{Step $\Delta\Gamma$: $-$0.653 pp; EW: $-$0.340 pp} \\
Pool ($11$): FL$-$Dyn & T1228/LCB & $+$.50/$+$.34 & $[-$.65,$+$1.66$]$/$[-$1.52,$+$2.20$]$ & .35/.69 & .36/.68 & 1/1 & \textbf{Pre-L1$^*$ ($36$ sw)} & \multicolumn{4}{l}{\textbf{Step: $+$0.427 pp; EW: $+$0.167 pp ($-$45.5\% sw)}} \\
\bottomrule
\end{tabular*}
\par\vspace{3pt}\noindent\begin{minipage}{\textwidth}\footnotesize \emph{Reproducibility \& offline counterfactual conventions:} Pairings are strictly within GPU stratum and seed; Holm-$t$ adjusts across the $5$ contrasts per endpoint within each panel (\texttt{Auto$-$SF}, \texttt{Auto$-$SMP}, \texttt{Auto$-$Dyn}, \texttt{Dyn$-$SMP}, and \texttt{Dyn$-$SF}); pooled $n{=}11$ is exploratory. Median ratios in Panel~(c) use the $89$ post-initialization probe observations ($526$--$790\times$; all-$90$ ratios: $565.5, 504.8, 732.8, 806.2, 683.5\times$). $^\ddagger$Across all post-fork probe steps, the maximum single-step post-EMA weight is $w_t{=}98.79\%$ at \texttt{s3412} step $609$; in single-spike deletion on recorded scores, \texttt{s3409} st~$203$ ($91.39\%$ mass at st~$210$, vs.\ $3.34\%$ unit-mass pre-EMA) causes $0$ swaps, whereas \texttt{s3410} st~$707$ ($72.49\%$ at st~$710$) changes $4$ replacements ($5\!\to\!1$ swaps; $8$ membership diffs) and \texttt{s3412} st~$306$ changes $3$ replacements ($5\!\to\!2$; $6$ membership diffs). $^*$Primary offline pre-EMA replay operates across the nine post-fork $10$-step probe windows (steps $101$--$110, \ldots, 901$--$910$; selection boundaries at $110, \ldots, 910$, with window~$k$ evaluating mask $\mathcal{A}^{(k-1)}$ out-of-sample and the terminal step-$910$ selection counted in swaps only; Sec.~\ref{app:theoretical-analysis}), initializing from the normalized logged EMA at step~$101$ ($36$ swaps, $+0.4271\text{ pp}$ step-mean / $+0.1670\text{ pp}$ equally weighted mean of $9$ within-window energy-weighted $\Delta\Gamma$ differences per seed); as a sensitivity analysis, we processed all $90$ post-fork probe observations using either zero initialization or the normalized logged step-$100$ EMA; both initializations produced identical masks at all $45$ selection boundaries, with $34$ swaps and retention differences of $+0.4389\text{ pp}$ step-mean and $+0.2252\text{ pp}$ energy-weighted. These fixed-trajectory comparisons do not establish online training gains. We average unit-mass layer-energy vectors within each window before computing adjacent-window Spearman correlations. Their mean is $0.9673$ with the step-$101$ EMA substituted for the first vector and $0.9676$ using all observed vectors.\end{minipage}
\end{table}

\begin{table}[htbp]
\caption{
    \textbf{Archived $200$-step $5$-utility AdamW shadow audit on Qwen3-4B ($8{\times}$H800 ZeRO-2, SFT / Code GRPO, $B{=}8$)} (\texttt{AdamWUtilityAuditor}; timing scopes are unmatched: Fisher/GSNR time CPU scalar aggregation only, whereas AdamW $g^\top d$ and $\|d\|^2$ time Python-level ZeRO-2 hook capture + sharded state reconstruction, Sec.~\ref{app:impl}).
}
\label{tab:app-5utility}
\centering
\fontsize{7.5pt}{8.5pt}\selectfont
\renewcommand{\arraystretch}{1.14}
\setlength{\tabcolsep}{4pt}
\begin{tabular*}{0.86\textwidth}{@{\extracolsep{\fill}}lcccc@{}}
\toprule
Estimator & Overhead (SFT / GRPO) & $\rho_s$ vs.\ RMS & $\rho_s$ vs.\ $g^\top d$ & Retained $g^\top d$ (SFT / GRPO) \\
\midrule
\rowcolor{flbg}
\textbf{Fisher (RMS, deployed)} & \textbf{0.008 / 0.010 ms} & 1.000 / 1.000 & 0.816 / 0.687 & 80.4\% / 78.9\% \\
Fisher (agg.\ exact $\bar{\bm{g}}$) & sync grad & \textbf{0.986 / 0.982} & 0.830 / 0.710 & 81.0\% / 79.2\% \\
AdamW $g^\top d$ & 3125 / 2394 ms & 0.816 / 0.687 & 1.000 / 1.000 & \textbf{82.9\% / 84.7\%} \\
AdamW $\|d\|^2$ & 3125 / 2394 ms & 0.550 / 0.137 & 0.821 / 0.199 & 81.1\% / 68.5\% \\
GSNR & 0.015 / 0.018 ms & 0.995 / 0.914 & 0.813 / 0.575 & 80.4\% / 75.9\% \\
\bottomrule
\end{tabular*}
\end{table}

\begin{table}[htbp]
\centering
\begin{minipage}[t]{0.465\textwidth}
\captionof{table}{\textbf{Exploratory 2-seed Auto-Hysteresis $c$-sensitivity check} on forked Code GRPO (Qwen3-4B, reused seeds \texttt{42} and \texttt{123}): fixed-cap interior $c{\in}\{0.05,0.25,0.50\}$ ($M{=}6$) forked from regenerated same-seed step-$30$ checkpoints, vs.\ archived $c{=}0.125$, \texttt{Dyn-TopK} ($c{=}0, M{=}36$), and \texttt{SMP} ($M{=}0$) forked from original archived step-$30$ checkpoints (Sec.~\ref{app:impl}). Because default $c{=}0.125$ comes from original archived step-$30$ forks while $c{\in}\{0.05,0.25,0.50\}$ use regenerated step-$30$ forks, the apparent $c{=}0.125$ peak is confounded with checkpoint generation and $n{=}2$ rather than a same-checkpoint $4$-way interior sweep.}
\label{tab:app-csweep}
\centering
\scriptsize
\renewcommand{\arraystretch}{1.16}
\setlength{\tabcolsep}{1.1pt}
\begin{tabular*}{\linewidth}{@{\extracolsep{\fill}}lccccc@{}}
\toprule
Coeff.\ $c$ & Swaps & T1228$\pm$SD & T1064$\pm$SD & M4 & LCB \\
\midrule
$0.00$ (Dyn) & 13/22 & 47.15$\pm$0.92 & 47.23$\pm$0.33 & 46.70 & 53.75 \\
$0.05$ & 8/14 & 47.35$\pm$0.98 & 47.27$\pm$0.93 & 47.08 & 54.75 \\
\rowcolor{flbg}
\textbf{$0.125$ (Auto)} & \textbf{11/14} & \textbf{47.80}$\pm$\textbf{0.35} & \textbf{48.07}$\pm$\textbf{0.07} & \textbf{47.11} & \textbf{55.13} \\
$0.25$ & 13/7 & 45.89$\pm$0.98 & 46.29$\pm$0.86 & 44.96 & 53.00 \\
$0.50$ & 6/6 & 46.82$\pm$0.81 & 46.95$\pm$0.73 & 46.30 & 54.00 \\
$\infty$ (SMP) & 0/0 & 45.32$\pm$2.48 & 45.54$\pm$2.33 & 44.63 & 51.38 \\
\bottomrule
\end{tabular*}
\end{minipage}\hfill
\begin{minipage}[t]{0.510\textwidth}
\captionof{table}{\textbf{Llama3.1-8B near-stationary transfer boundary} ($500$-step unforked Code GRPO+vLLM, $7{+}1$ server, plain-code prompt, default GPU-snapshot guard, $K{=}20/32$, $3$ seeds). Initial Fisher sits within $0.23\text{ pp}$ of Oracle (Table~\ref{tab:gamma-diagnostics}); SMP leads all $3$ seeds on T1228 (FL-Auto leads seed \texttt{123} on T1064: $25.09\%$ vs.\ $25.00\%$).}
\label{tab:app-llama-transfer}
\centering
\scriptsize
\renewcommand{\arraystretch}{1.12}
\setlength{\tabcolsep}{1.2pt}
\begin{tabular*}{\linewidth}{@{\extracolsep{\fill}}lccccc@{}}
\toprule
Method (Seed) & Sw. & HE / HE+ & MBPP / LCB & T1228 & T1064 \\
\midrule
FL-Auto (42) & 3 & 40.85/35.98 & 32.00/10.25 & 26.63 & 24.44 \\
FL-Auto (123) & 2 & 34.15/29.27 & 29.00/18.50 & 26.30 & 25.09 \\
FL-Auto (2026) & 1 & 27.44/23.78 & 33.00/11.25 & 23.94 & 23.40 \\
\rowcolor{flsub}
\textbf{FL-Auto Mean} & 1--3 & 34.15/29.67 & 31.33/13.33 & 25.62$\pm$1.47 & 24.31$\pm$0.85 \\
\midrule
SMP (42) & 0 & 35.98/31.71 & 33.80/15.75 & 27.93 & 26.69 \\
SMP (123) & 0 & 35.98/31.10 & 33.20/12.25 & 26.47 & 25.00 \\
SMP (2026) & 0 & 36.59/32.32 & 32.40/15.50 & 27.44 & 26.03 \\
\textbf{SMP Mean} & 0 & 36.18/31.71 & 33.13/14.50 & \textbf{27.28}$\pm$0.75 & \textbf{25.91}$\pm$0.85 \\
\bottomrule
\end{tabular*}
\end{minipage}
\end{table}

\FloatBarrier
\subsection{Layer-Mask Stability, Full-Layer $\Gamma_t(\mathcal{A})$ Diagnostics, and Extended Shift Controls}
\label{app:mask-stability}

\begin{figure}[htbp]
    \centering
    \includegraphics[width=0.98\textwidth]{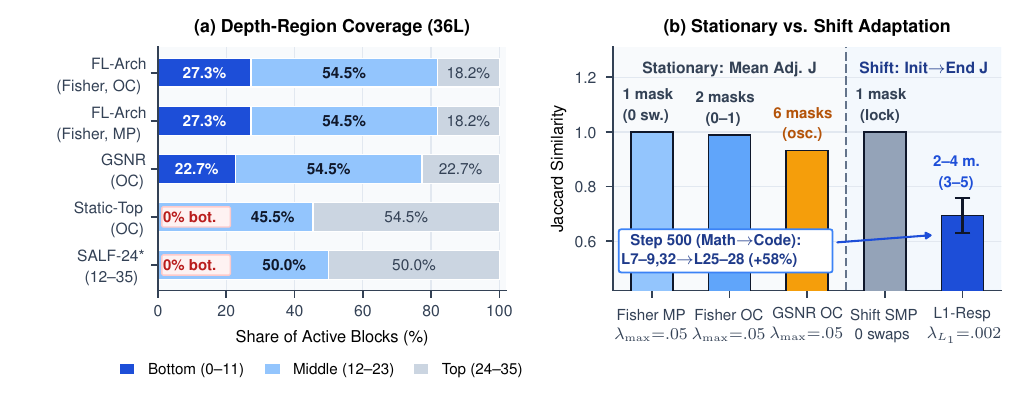}
    \caption{
        \textbf{Depth-region block coverage and two-regime mask adaptation dynamics on Qwen3-4B.}
        \textbf{(a)} Fisher selects $27.3\%$ ($6/22$) of its active blocks from bottom layers ($0$--$11$) and $54.5\%$ ($12/22$) from middle layers ($12$--$23$), whereas \texttt{Static-Top} and \texttt{SALF-24}$^*$ ($K{=}24/36$ fixed-prefix baseline over blocks $12$--$35$, vs.\ $K{=}22/36$ in the upper four rows) select $0\%$ from bottom layers.
        \textbf{(b)} Left of divider (mean adjacent-window $J$): archived stationary SFT under max-norm $\lambda_{\max}{=}0.05, \alpha_{\mathrm{ema}}{=}0.05$ shows $1$--$2$ unique masks for Fisher ($J\ge 0.99$), whereas GSNR under the same $\lambda_{\max}{=}0.05$ oscillates across $6$ masks ($J{=}0.933$). Right of divider (initial-to-final $J_{\text{init}\to\text{end}}$): \texttt{FL-L1-Resp} ($\lambda_{\mathrm{L1}}{=}0.002, \alpha_{\mathrm{ema}}{=}0.25$) executes $3$--$5$ swaps across $2$--$4$ masks ($J_{\text{init}\to\text{end}}\in[0.630,0.760]$, bar drawn at range midpoint $0.695$ with error bar spanning the full range) upon transitioning from MetaMath to OC at step $500$ (where blocks $25$--$28$'s L1 gradient-energy share increases $+57.7\%$ [rounded $+58\%$] relative to early stage-1 Math, $5.94\%\!\to\!9.37\%$).
    }
    \label{fig:depth-shift}
\end{figure}

Table~\ref{tab:mask-stability} and Figure~\ref{fig:depth-shift}b report logged active-set stability and post-initialization mask swaps across stationary SFT, on-policy Math/Code GRPO, and Math$\to$Code shifts. Under the archived stationary lock (max-normalized scores, $\lambda_{\max}=0.05, \alpha_{\mathrm{ema}}=0.05$), post-init swaps remain rare ($0$--$1$ per $1{,}000$-step run across Qwen3-4B and Llama3.1-8B), whereas GSNR oscillates across $6$ masks. By contrast, L1-normalized \textbf{FreeLunch-Auto} ($\lambda_t=0.125\,\bar{s}_{(K),t}, \alpha_{\mathrm{ema}}=0.25$) automatically executes $5$--$15$ disciplined swaps on forked Code GRPO ($11$--$15$ on seeds \texttt{42/123/2026}), an exact $3/3/3$ swaps on Math$\to$Code SFT shift (vs.\ $8/18/7$ churn for unguarded \texttt{Dynamic-TopK}), and $4$ swaps on cross-domain Math$\to$Code GRPO shift.

\begin{figure}[htbp]
    \centering
    \includegraphics[width=0.98\textwidth]{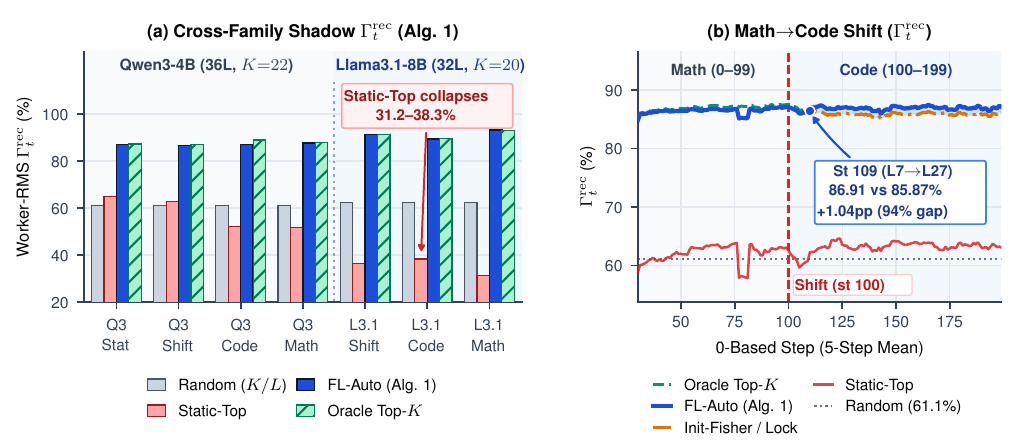}
    \caption{
        \textbf{Shadow worker-RMS gradient-energy retention $\Gamma_t^{\mathrm{rec}}(\mathcal{A})$ ($E_{l,t}^{\mathrm{rec}} = d_l(g_l^{(t)})^2$, Rem.~\ref{rem:worker-rms}) across two LLM families under unified Algorithm~\ref{alg:freelunch} defaults ($30$-step warmup, $T{=}100$, $10$-step probe; Table~\ref{tab:gamma-diagnostics}).}
        \textbf{(a)} Across $7$ full-layer $200$-step shadow-policy diagnostics (Qwen3-4B $L=36, K=22$, realized $61.11\%$; Llama3.1-8B $L=32, K=20$, $62.50\%$; multi-rank worker-RMS proxy $E_{l,t}^{\mathrm{rec}}$, distinct from synchronized gradient-energy retention $\Gamma_t^{\mathrm{sync}}$), \texttt{Static-Top} drops below random on Q3-4B GRPO ($51.8\%$--$52.2\%$ vs.\ $61.1\%$) and collapses to $31.2\%$--$38.3\%$ on Llama3.1-8B ($24.2$--$31.3\text{ pp}$ below random), whereas \textbf{FL-Auto} retains $86.7\%$--$93.2\%$ (within $<0.01$--$1.85\text{ pp}$ of per-step Oracle; exact Llama shift gap $0.002\text{ pp}$; note on Q3 Code GRPO, \textbf{FL-Auto} sits $0.15\text{ pp}$ below fixed \texttt{Init-Fisher}).
        \textbf{(b)} Real-time worker-RMS $\Gamma_t^{\mathrm{rec}}(\mathcal{A})$ trace (causal $5$-step trailing mean; \emph{0-based step indexing}, so step $100$ is the $101$st update and step $109$ is the $110$th) on Qwen3-4B Math$\to$Code SFT shift: \textbf{FL-Auto} matches \texttt{Init-Fisher}/\texttt{FL-L1-Lock} identically across steps $30$--$109$ ($0$ pre-shift swaps), then executes $1$ guarded post-shift swap ($\text{L7}\!\to\!\text{L27}$) at probe-end step $109$ (taking effect at step $110$, highlighted circular marker); across $t\ge 110$, fixed \texttt{Init-Fisher} drops to $85.87\%$ while \textbf{FL-Auto} holds $86.91\%$ vs.\ Oracle $86.98\%$ ($+1.04\text{ pp}$, closing $94.0\%$ of the post-shift Oracle gap).
    }
    \label{fig:gamma-retention}
\end{figure}

\textbf{Protocol Distinction for $\Gamma_t(\mathcal{A})$ Measurement.}
We distinguish four measurement protocols cleanly:
(i)~\emph{200-step $8\times$H800 ZeRO-2 shadows} (Table~\ref{tab:gamma-diagnostics}, Fig.~\ref{fig:gamma-retention}, and $4\text{B}$ in Table~\ref{tab:scale-anatomy} left; \texttt{GammaTraceRecorder} worker-RMS proxy $E_{l,t}^{\mathrm{rec}} = d_l (g_l^{(t)})^2$): all $L$ blocks update under unified Algorithm~\ref{alg:freelunch} defaults ($30$-step warmup, $T{=}100$, $10$-step probe, logging active-mask retention on each step prior to probe-end swap application).
(ii)~\emph{Single-process $8\times$H800 cross-scale long shadows} ($14\text{B}/32\text{B}/\text{MoE}$ in Table~\ref{tab:scale-anatomy} left; exact accumulated pre-clip $E_{l,t}^{\mathrm{sync}} = \|\bar{\bm{g}}_{l,t}\|_2^2$): $120/80/80$ steps ($20$-step warmup, $T{=}60$, $9$-step probe, \texttt{bs=1, accum=8}, seq $1024$; each crosses $1$ periodic probe boundary at $0$-based steps $60$--$68$ and accepts $0$ swaps, so averaging strictly over post-warmup steps $t \ge 20$ evaluates the warmup-selected mask strictly out-of-sample on every logged step; note its shadow selector computes $s_{l,t}^{\mathrm{diag}} = [\operatorname{EMA}(\mathrm{RMS}_{l,t})]^2$ with first-observation initialization on every step, distinct from deployed zero-initialized $\operatorname{EMA}(\mathrm{RMS}_{l,t}^2)$ on probe steps, Sec.~\ref{app:impl}).
(iii)~\emph{Single-process $5$--$8$-step submodule/$g^\top d$ audit} (Table~\ref{tab:scale-anatomy} right; exact accumulated post-clip $E_{l,t}^{\mathrm{clip}} = \|\bar{\bm{g}}_{l,t}^{\mathrm{clip}}\|_2^2$): $8/8/6/5$ steps (post-global-clip $1.0$), selecting fixed $\mathcal{A}_{\mathrm{all}}$ and $\mathcal{A}_{\mathrm{mat}}$ on \emph{step~$0$} and evaluating out-of-sample over steps $1\ldots T{-}1$ (distinct from $20$--$30$-step warmup shadows; Sec.~\ref{app:impl}).
(iv)~\emph{Online probe-step tracking} (Tables~\ref{tab:app-p3a-14b}, \ref{tab:mechanism-shift}, and \ref{tab:rl-shift}; \texttt{GammaTraceRecorder} worker-RMS proxy $E_{l,t}^{\mathrm{rec}} = d_l (g_l^{(t)})^2$): Mean $\Gamma_t^{\mathrm{rec}}(\mathcal{A})$ is computed strictly within each independent policy trajectory and seed subset during each cycle's productive probe steps after warmup ($10/100=10\%$ per cycle in Table~\ref{tab:mechanism-shift} [$90$ post-warmup probe steps]; $10/100=10\%$ in Math and $10/50=20\%$ in Code in Table~\ref{tab:rl-shift}; logging pre-swap incumbent retention on steps $1$--$9$ and post-swap active mask on probe-end step $10$, so swap-triggering probe-end steps evaluate the newly updated mask in-sample while zero-swap probe-end steps such as $14\text{B}$ SFT step $509$ evaluate the incumbent mask on that same trajectory without an independent static counterfactual), requiring no extra backward passes.

\begin{table}[htbp]
\caption{
    \textbf{Two-stage Math$\to$Code SFT shift on Qwen3-4B} ($500$ MetaMath~\cite{yu2024metamath} $\to$ $500$ OC~\cite{ahmad2025opencodeinstruct} in $1$ continuous $1{,}000$-step linear-LR run, seeds \texttt{42, 123, 2026}, $\alpha_{\mathrm{ema}}{=}0.25$, $120$p/$880$sel; $\Delta\Gamma_t = \Gamma_t(\mathcal{A}) - \Gamma_t(\mathcal{A}_0)$ in pp; Code Total = $1{,}228$-task micro-avg., Math Total = $3{,}638$-task micro-avg., $\text{Combined} \triangleq \tfrac{1}{2}(\text{Code Total} + \text{Math Total})$; extended $5$-seed audit in Table~\ref{tab:shift-5seed}). \textbf{FL-Auto} ($3/3/3$ swaps, $+2.24\text{ pp}$ within-trajectory online $\Gamma_t^{\mathrm{rec}}$ vs.\ evaluating $\mathcal{A}_0$ on its own trajectory) avoids \texttt{Dynamic-TopK}'s $7$--$18$ churn and achieves the tightest observed $3$-seed Code SD ($0.43$, vs.\ $1.08$/$1.08$). Note: online $\Gamma_t^{\mathrm{rec}}$ values reflect each arm's own trajectory (with in-sample evaluation on swap-triggering probe-end steps) and were logged on seeds \texttt{42,123,2026} for Dyn-TopK/FL-Auto and separately on added seeds \texttt{3407--3408}$^*$ for SMP/\texttt{FL-L1-Resp} (not cross-seed or cross-trajectory comparable); $3$-seed SMP raw per-seed JSONs were not retained locally (archived $2$-decimal summary printed $1.07$/$47.53$; integer-count equivalents $1.08$/$47.54$ reconcile $1{,}742/3{,}684$ Code and $7{,}819/10{,}914$ Math passes cleanly with retained seeds \texttt{3407--3408} in Table~\ref{tab:shift-5seed}a).
}
\label{tab:mechanism-shift}
\centering
\scriptsize
\renewcommand{\arraystretch}{1.12}
\setlength{\tabcolsep}{3pt}
\begin{tabular*}{\textwidth}{@{\extracolsep{\fill}}lccccc@{}}
\toprule
Method & Swaps ($J_{\text{init}\to\text{end}}$) & Online $\Gamma_t(\mathcal{A})$ / $\Delta\Gamma_t$ & Code Total (HE+ / LCB) & Math Total (Hard / SVAMP) & Combined \\
\midrule
E2E (36L) & --- & 100\% & 46.39$\pm$0.53 (63.82 / 34.67) & 71.21$\pm$0.74 (46.60 / 86.90) & 58.80$\pm$0.62 \\
Static-Fisher (30p, unm.) & 0 (1.00) & --- & \textbf{48.34}$\pm$0.50 (63.21 / \textbf{39.75}) & 71.54$\pm$1.18 (47.33 / 86.97) & \textbf{59.94}$\pm$0.81 \\
Static-Matched-Probe & 0 (1.00) & 83.75$^*$ (0.00) & 47.29$\pm$1.08$^\ddagger$ (63.41 / 37.42) & 71.64$\pm$0.83 (47.54$^\ddagger$ / 87.63) & 59.46$\pm$0.58 \\
Dynamic-TopK ($\lambda=0, M=36$) & 8/18/7 (.63--.76) & 86.01 (+2.02) & 47.12$\pm$1.08 (\textbf{63.82} / 37.00) & \textbf{71.90}$\pm$0.68 (\textbf{48.14} / 87.27) & 59.51$\pm$\textbf{0.20} \\
\texttt{FL-L1-Resp} ($\lambda_{\mathrm{L1}}=0.002$) & 3--5 (.63--.76) & 85.86$^*$ (+2.03) & 47.39$\pm$0.78 (63.62 / 38.08) & 71.55$\pm$\textbf{0.19} (47.74 / \textbf{87.73}) & 59.47$\pm$0.36 \\
\rowcolor{flbg}
\textbf{FL-Auto ($0.125\,\bar{s}_{(K),t}$)} & \textbf{3/3/3} (.76) & \textbf{86.15} (\textbf{+2.24}) & 47.23$\pm$\textbf{0.43} (\textbf{63.82} / 36.92) & 71.71$\pm$0.29 (47.33 / 87.67) & 59.47$\pm$0.26 \\
\bottomrule
\end{tabular*}
\vspace{2pt}
{\scriptsize $^*$Online $\Gamma_t$ for SMP and \texttt{FL-L1-Resp} comes from seeds \texttt{3407}--\texttt{3408} (Table~\ref{tab:shift-5seed}a) and is shown separately for reference. $^\ddagger$Exact integer-count equivalents ($1.08$ / $47.54$); archived per-seed $2$-decimal run summaries printed $1.07$ / $47.53$.}
\end{table}

\begin{table}[htbp]
\caption{
    \textbf{Full-layer shadow-policy $200$-step gradient energy retention $\Gamma_t(\mathcal{A})$ diagnostics across two LLM families under unified Algorithm~\ref{alg:freelunch} defaults} (all $L$ blocks updated; $30$-step warmup, $T{=}100$, $10$-step probe, $\alpha_{\mathrm{ema}}{=}0.25$, $t\ge 30$; Qwen3-4B $L=36, K=22$, realized $61.11\%$; Llama3.1-8B $L=32, K=20$, $62.50\%$). Shadow policies replay identical full-layer gradient streams under \texttt{FL-L1-Lock} ($\lambda_{\mathrm{L1}}=0.05$), \texttt{FL-L1-Resp} ($\lambda_{\mathrm{L1}}=0.002$), \textbf{FL-Auto} ($\lambda_t=0.125\,\bar{s}_{(K),t}$), and unguarded Dynamic-TopK ($\lambda=0$).
}
\label{tab:gamma-diagnostics}
\centering
\scriptsize
\renewcommand{\arraystretch}{1.12}
\setlength{\tabcolsep}{2.2pt}
\begin{tabular*}{\textwidth}{@{\extracolsep{\fill}}lccccccccc@{}}
\toprule
Diagnostic Regime & Rand. & Static-Top & Init-Fisher & L1-Lock (.05) & L1-Resp (.002) & \textbf{FL-Auto} & Dyn-TopK & Oracle & Swaps (.05/.002/Auto/0) \\
\midrule
Q3-4B Stationary SFT & 61.11\% & 64.84\% & 87.05\% & 87.05\% & 87.05\% & \textbf{87.05\%} & 87.15\% & 87.31\% & 0 / 0 / 0 / 2 \\
Q3-4B Math$\to$Code Shift & 61.11\% & 62.73\% & 86.15\% & 86.15\% & 86.70\% & \textbf{86.70\%}$^\dagger$ & 86.70\% & 86.99\% & 0 / 1 / 1 / 1 \\
Q3-4B Code GRPO & 61.11\% & 52.23\% & 87.27\% & 87.27\% & 87.12\% & \textbf{87.12\%} & 87.04\% & 88.97\% & 0 / 1 / 1 / 2 \\
Q3-4B Math GRPO & 61.11\% & 51.80\% & 87.72\% & 87.72\% & 87.72\% & \textbf{87.72\%} & 87.72\% & 88.05\% & 0 / 0 / 0 / 0 \\
\midrule
L3.1-8B Math$\to$Code Shift & 62.50\% & 36.50\% & 91.22\% & 91.22\% & 91.22\% & \textbf{91.22\%} & 91.22\% & 91.23\% & 0 / 0 / 0 / 0 \\
L3.1-8B Code GRPO & 62.50\% & 38.34\% & 89.41\% & 89.41\% & 89.41\% & \textbf{89.41\%} & 89.41\% & 89.63\% & 0 / 0 / 0 / 0 \\
L3.1-8B Math GRPO & 62.50\% & 31.21\% & 93.15\% & 93.15\% & 93.15\% & \textbf{93.15\%} & 93.15\% & 93.18\% & 0 / 0 / 0 / 0 \\
\bottomrule
\end{tabular*}
\vspace{2pt}
{\scriptsize $^\dagger$Unified Alg.~\ref{alg:freelunch} post-shift ($t\ge 110$, $1$ swap $\text{L7}\!\to\!\text{L27}$ at step $109$): \texttt{Init-Fisher}/\texttt{L1-Lock} drop to $85.87\%$, whereas \textbf{FL-Auto}/\texttt{L1-Resp} hold $86.91\%$ vs.\ Oracle $86.98\%$ ($+1.04\text{ pp}$, closing $94.0\%$ of the post-shift Oracle gap; Fig.~\ref{fig:gamma-retention}b).}
\end{table}

\begin{table}[htbp]
\caption{\textbf{Logged active-set stability and post-init swaps across SFT, GRPO, and Math$\to$Code shifts} (Qwen3-4B unless noted; $62.5\%$ nominal active; L3.1 = Llama3.1-8B). Top block (\texttt{FL-Max}, $\lambda_{\max}{=}0.05, \alpha_{\mathrm{ema}}{=}0.05$; $J$ = mean adjacent-window Jaccard across $10$ probes): SFT rows 1--2 (incl.\ MP-GSNR $J{=}0.942$) derive from the single-seed $8\times$A800 SFT survey (companion to Tables~\ref{tab:sft-code} \& \ref{tab:signal-ablation}, excl.\ from $297$ H800 runs), and GRPO rows 3--4 derive from archived H800 Tables~\ref{tab:code-grpo}, \ref{tab:matched-grpo}, \ref{tab:grpo-6stage}. Bottom block (L1-norm, $\alpha_{\mathrm{ema}}{=}0.25$): Forked Code GRPO \texttt{L1-Resp} ($9$--$20$ sw.) derives from the $3$ \texttt{L1-Resp} runs in the archived $15$-run $5$-arm batch (Table~\ref{tab:full-specs-b}), \texttt{Dyn}/\texttt{FL-Auto} from Table~\ref{tab:app-6seed-full}, and shifts from Tables~\ref{tab:mechanism-shift} \& \ref{tab:rl-shift}.}
\label{tab:mask-stability}
\centering
\scriptsize
\renewcommand{\arraystretch}{1.14}
\setlength{\tabcolsep}{5pt}
\begin{tabular*}{0.80\textwidth}{@{\extracolsep{\fill}}lccc@{}}
\toprule
Setting (Preset, $\lambda$) & Method & Unique Masks & Swaps / Adj.\ $J$ \\
\midrule
OC SFT (\texttt{FL-Max}, $0.05$, 50/62.5/75\%) & Fisher & 2 / 2 / 1 & $J$: 0.99--1.00 \\
OC / MP SFT (\texttt{FL-Max}, $0.05$) & GSNR & 6 / 6 & $J$: 0.933 / 0.942 \\
Q3 Math / Code GRPO (\texttt{FL-Max}, $0.05$) & Fisher & 1--2 & 0--1 \\
L3.1 Math / Code GRPO (\texttt{FL-Max}, $0.05$) & Fisher & 1 / 1 / 1 & 0 / 0 / 0 \\
\midrule
Forked Code GRPO (L1, $0.002$ / $0$) & L1-Resp / Dyn & 5--8 & 9--20 / 13--22 \\
\rowcolor{flbg}
\textbf{Forked Code GRPO (L1, Auto)} & \textbf{FL-Auto} & \textbf{6--8} & \textbf{5--15 (orig.\ 11/14/15)} \\
SFT Shift (L1, $0.002$ / $0$) & L1-Resp / Dyn & 2--5 & 3--5 / 8, 18, 7 \\
\rowcolor{flbg}
\textbf{SFT / RL Shift (L1, Auto)} & \textbf{FL-Auto} & \textbf{3} & \textbf{3, 3, 3 / 4} \\
\bottomrule
\end{tabular*}
\end{table}

\begin{table}[htbp]
\caption{
    \textbf{Exploratory $5$-seed Math$\to$Code SFT shift audit and archived stationary / unforked controls} (Qwen3-4B, mean $\pm$ SD; $\text{Combined} \triangleq \tfrac{1}{2}(\text{Code Total} + \text{Math Total})$). \textbf{(a)} Combines archived $3$-seed summaries for seeds \texttt{42, 123, 2026} (SMP Comb $59.46\pm 0.58$ / LCB $37.42$, $1{,}742/3{,}684$ Code [$47.29\%$], $7{,}819/10{,}914$ Math [$71.64\%$]; \texttt{FL-L1-Resp} $59.47\pm 0.36$ / $38.08$) with two retained per-seed evaluations on seeds \texttt{3407, 3408} (unified direct-completion eval: \textbf{SMP} s3407 $605/1228$ Code [$49.27\%$] \& $2{,}583/3{,}638$ Math [$71.00\%$] $\to 60.1338\%$, s3408 $583/1228$ [$47.48\%$] \& $2{,}561/3{,}638$ [$70.40\%$] $\to 58.9357\%$, giving exact unrounded $2$-seed mean $\pm$ SD $59.5348\pm 0.8472 \to \mathbf{59.53\pm 0.85}$, pooled $5$-seed Math $(7{,}819{+}5{,}144)/18{,}190 = 12{,}963/18{,}190 = 71.2644\% \to 71.26\%$, Code $(1{,}742{+}1{,}188)/6{,}140 = 47.72\%$; \textbf{\texttt{FL-L1-Resp}} s3407 $598/1228$ \& $2{,}524/3{,}638 \to 59.0379\%$, s3408 $582/1228$ \& $2{,}586/3{,}638 \to 59.2386\%$, giving exact $59.14\pm 0.14$ / LCB $39.25$). Both available job manifests request direct-completion evaluation (non-block trainable), while original $3$-seed SMP outputs are unavailable for independent execution-level verification; we therefore treat Panel~(a) as an exploratory audit rather than independent $5$-seed verification (strict single-batch $3$-seed SD comparisons come from Table~\ref{tab:mechanism-shift}), reporting only the pooled $5$-seed LCB mean difference ($38.55$ vs.\ $37.85$, $+0.70\text{ pp}$) at matched Combined mean ($59.34$ vs.\ $59.49$) and omitting unverified $5$-seed paired win counts.
}
\label{tab:shift-5seed}
\centering
\scriptsize
\renewcommand{\arraystretch}{1.12}
\setlength{\tabcolsep}{3pt}
\begin{tabular*}{\textwidth}{@{\extracolsep{\fill}}llccccc@{}}
\toprule
\multicolumn{7}{l}{\textbf{(a) Exploratory $5$-Seed SFT Shift Audit} (\texttt{42/123/2026} archived summaries; \texttt{3407/3408} unified direct-eval logs; $120$p/$880$sel, $\alpha_{\mathrm{ema}}{=}.25$)} \\
Method & Swaps ($n=5$) & Code Total & HE+ & LCB (Pooled) & Math Total & \textbf{Combined} \\
\midrule
Static-Matched-Probe & 0/0/0/0/0 & \textbf{47.72}$\pm$1.15 & \textbf{64.51}$\pm$2.26 & 37.85$\pm$1.83 & \textbf{71.26}$\pm$0.81 & \textbf{59.49}$\pm$0.59 \\
\rowcolor{flbg}
\textbf{\texttt{FL-L1-Resp} ($\lambda_{\mathrm{L1}}=0.002$)} & \textbf{3--5} & 47.65$\pm$0.80 & 63.66$\pm$2.22 & \textbf{38.55}$\pm$1.16 & 71.02$\pm$0.95 & 59.34$\pm$0.32 \\
\midrule
\multicolumn{7}{l}{\textbf{(b) Stationary SFT (non-block frozen, $n{=}3$) \& Unforked \texttt{FL-Max} Code GRPO (\texttt{3407--3409}, mean-only; SDs unretained; $\lambda_{\max}{=}.05$, $0$ sw.)}} \\
Setting & Method & Budget & HE & HE+ & MBPP & LCB \\
\midrule
Stationary SFT (OC-20K) & Static-Matched-Probe & 120p + 880sel & 72.15$\pm$0.93 & 67.68$\pm$0.61 & 41.20$\pm$0.40 & 37.50$\pm$2.70 \\
Stationary SFT (OC-20K) & \texttt{FL-Max} & 120p + 880sel & 71.95$\pm$0.61 & 66.67$\pm$0.70 & 40.80$\pm$0.80 & 37.58$\pm$2.32 \\
Unforked Code GRPO & E2E / Static-Fisher (30p) & 1000 / 30p+970 & 46.34 / 46.14 & 42.89 / 41.87 & 41.80 / \textbf{44.00} & \textbf{55.33} / 53.00 \\
Unforked Code GRPO & SMP / \texttt{FL-Max} & 120p + 880sel & 46.75 / \textbf{48.58} & 43.90 / \textbf{45.73} & 42.13 / 43.60 & 52.00 / 52.17 \\
\bottomrule
\end{tabular*}
\end{table}

\begin{table}[htbp]
\caption{
    \textbf{Preliminary cross-domain on-policy RL shift: $200$ steps Math GRPO ($T{=}100,\alpha{=}0.1$) $\to$ $200$ steps Code GRPO ($T{=}50,\alpha{=}0.2$)} (Qwen3-4B, exact step-$200$ model weights and Math-mask fork with fresh Stage-2 optimizer/LR $10^{-6}$, $\alpha_{\mathrm{ema}}{=}0.25$, unified chat eval; $\Gamma_t$ logged via our gradient-trace recorder worker-RMS proxy $E_{l,t}^{\mathrm{rec}} = d_l (g_l^{(t)})^2$; Math Total is $3{,}638$-task micro-average, $\text{Combined} \triangleq \tfrac{1}{2}(\text{Code Total} + \text{Math Total})$; single full $3$-arm paired seed \texttt{42} plus extra \texttt{SMP} seed \texttt{123}). \textbf{\texttt{FL-Auto}} ($4$ guarded swaps) ranks first on seed-\texttt{42} Code micro-average ($+0.41\text{ pp}$ vs.\ SMP, $+2.44\text{ pp}$ HE+) and Combined ($62.62\%$) while matching SMP on Math Total ($78.50$ vs.\ $78.53$), whereas unguarded \texttt{Dynamic-TopK} ($7$ swaps) degrades $\Gamma_t$ ($-1.60\text{ pp}$) and LCB ($50.25\%$).
}
\label{tab:rl-shift}
\centering
\scriptsize
\renewcommand{\arraystretch}{1.12}
\setlength{\tabcolsep}{2.5pt}
\begin{tabular*}{\textwidth}{@{\extracolsep{\fill}}lccccccccc@{}}
\toprule
Method (Seed) & Swaps ($J_{\mathrm{math}}$) & $\Gamma_t(\mathcal{A})$ / $\Gamma_t(\mathcal{A}_{\mathrm{math}})$ & HE & HE+ & MBPP & LCB & \textbf{Code} & Math (GSM8K / SVAMP) & \textbf{Comb.} \\
\midrule
Static-Matched-Probe (42) & 0 (1.000) & 87.92 / 87.92 & 47.56 & 42.68 & 42.00 & \textbf{52.75} & 46.34 & \textbf{78.53} (89.92 / 93.80) & 62.43 \\
Dynamic-TopK (42) & 7 (0.760) & 85.47 / 87.07 & \textbf{49.39} & \textbf{45.12} & \textbf{43.00} & 50.25 & 46.50 & 78.48 (90.22 / \textbf{94.00}) & 62.49 \\
\rowcolor{flbg}
\textbf{\texttt{FL-Auto} (42)} & \textbf{4 (0.913)} & \textbf{87.73} / 87.62 & 48.17 & \textbf{45.12} & 42.80 & 51.75 & \textbf{46.74} & 78.50 (\textbf{90.45} / \textbf{94.00}) & \textbf{62.62} \\
\midrule
Static-Matched-Probe (123)$^\dagger$ & 0 (1.000) & 87.64 / 87.64 & 48.17 & 45.12 & 42.40 & 52.25 & 46.74 & 78.31 (90.14 / 93.10) & 62.53 \\
\bottomrule
\end{tabular*}
\vspace{2pt}
{\scriptsize $^\dagger$Additional SMP anchor ($2$-seed SMP mean: Code $46.54\pm 0.29$, Math $78.42\pm 0.16$, Combined $62.48\pm 0.07$).}
\end{table}

\FloatBarrier
\subsection{Depth Coverage Distribution and Regime-Shift Boundary Margins}
\label{app:layer-coverage}

Dividing Qwen3-4B's $36$ blocks into bottom ($0$--$11$), middle ($12$--$23$), and top ($24$--$35$) regions, Table~\ref{tab:layer-coverage} and Figure~\ref{fig:depth-shift}a show that Fisher selects \textbf{27.27\%} ($6/22$) of its active blocks from bottom layers and \textbf{54.55\%} ($12/22$) from middle layers (consistent with SALF's contiguous $0$--$11$ prefix freezing trailing on SFT HE [$-2.44$] and Math GSM-Hard [$-0.71$], though isolated prefix-vs-budget attribution is future work).

To provide heuristic scale-calibration evidence alongside Corollary~\ref{cor:active-set-margin} (rather than a formal true-margin certificate, which requires unnormalized raw margins scaled by $S_\tau$ and bounds on $\epsilon,\delta$), Table~\ref{tab:boundary-margin} logs the L1-normalized rank-$22$ vs.\ rank-$23$ Fisher shares and local boundary margin $\Delta_\tau = \bar{s}_{(22)} - \bar{s}_{(23)}$ across a $100$-step Math ($1$--$50$) $\to$ Code ($51$--$100$) L1 diagnostic probe on Qwen3-4B. The stationary local margin sits at $\Delta_\tau \in [0.0011, 0.0022]$, compresses to $0.0004$ immediately after the domain transition (step $55$) as blocks $25$--$28$ overtake $7$--$9, 32$, and widens back to $0.0022$ once Code utility stabilizes---illustrating the scale mismatch of L1 hysteresis $\lambda_{\mathrm{L1}} = 0.05$ ($23$--$45\times$ larger than $\Delta_\tau$ and larger than typical outsider--incumbent gaps across the full spectrum, locking \texttt{FL-L1-Lock} in Table~\ref{tab:gamma-diagnostics}), whereas $\lambda_{\mathrm{L1}} = 0.002 \approx \Delta_\tau$ permits responsive reallocation. (In the archived stationary runs of Tables~\ref{tab:component-ablation} and \ref{tab:mask-stability}, \texttt{FL-Max}'s $\lambda_{\max}=0.05$ corresponds on the simplex to $\lambda_{\mathrm{L1}} = \lambda_{\max}\cdot\max_j s_j / \sum_j s_j$, which remains above typical outsider--incumbent gaps under peaked bottleneck scores.) Across the $3$-seed MetaMath $\to$ OpenCodeInstruct shift (Table~\ref{tab:mechanism-shift}; manifest requests direct-completion eval), \texttt{FL-L1-Resp} ($\lambda_{\mathrm{L1}}=0.002$) executes $3$--$5$ bounded swaps ($J\in[0.630,0.760]$), matching \texttt{SMP} on mean Combined score ($59.47$ vs.\ $59.46$) with $4.4\times$ smaller observed Math SD ($0.19$ vs.\ $0.83$). \textbf{FL-Auto} ($\lambda_t=0.125\,\bar{s}_{(K),t}$) executes $3/3/3$ swaps ($+2.24\text{ pp}$ online $\Gamma_t$) and shows the tightest observed $3$-seed Code SD ($0.43$, vs.\ $1.08$/$1.08$), $2.9\times$ smaller Math SD than \texttt{SMP} ($0.29$ vs.\ $0.83$), and $2.2\times$ smaller Combined SD than \texttt{SMP} ($0.26$ vs.\ $0.58$; behind \texttt{DynTopK} $0.20$).

\begin{table}[htbp]
\centering
\begin{minipage}[t]{0.485\textwidth}
\captionof{table}{\textbf{Depth-region block coverage} (derived from the single-seed $8\times$A800 SFT survey companion to Tables~\ref{tab:sft-code} \& \ref{tab:signal-ablation}, excl.\ from the $297$ H800 ledger: time-averaged active-block share across $10$ probes on Qwen3-4B's $36$ layers; non-integer multiples of $1/22$ for GSNR-MP reflect averaging across $6$ distinct masks).}
\label{tab:layer-coverage}
\centering
\scriptsize
\renewcommand{\arraystretch}{1.15}
\setlength{\tabcolsep}{2.5pt}
\begin{tabular*}{\linewidth}{@{\extracolsep{\fill}}lcccc@{}}
\toprule
Data & Method & Bottom (0--11) & Middle (12--23) & Top (24--35) \\
\midrule
OC & \textbf{Fisher} & \textbf{27.27\%} & 54.55\% & 18.18\% \\
OC & GSNR & 22.73\% & 54.55\% & 22.73\% \\
OC & Static-Top & 0.00\% & 45.45\% & 54.55\% \\
MP & \textbf{Fisher} & \textbf{27.27\%} & 54.55\% & 18.18\% \\
MP & GSNR & 30.45\% & 54.55\% & 15.00\% \\
MP & Static-Top & 0.00\% & 45.45\% & 54.55\% \\
\bottomrule
\end{tabular*}
\end{minipage}\hfill
\begin{minipage}[t]{0.485\textwidth}
\captionof{table}{\textbf{Heuristic scale-calibration evidence: empirical L1-normalized rank-$22$ boundary shares and margins} $\Delta_\tau = \bar{s}_{(22)} - \bar{s}_{(23)}$ on Qwen3-4B during a $100$-step Math ($1$--$50$) $\to$ Code ($51$--$100$) L1 probe ($\lambda_{\mathrm{L1}}=0.002$; empirical scale diagnostic, not a Corollary~\ref{cor:active-set-margin} certificate).}
\label{tab:boundary-margin}
\centering
\scriptsize
\renewcommand{\arraystretch}{1.20}
\setlength{\tabcolsep}{2.5pt}
\begin{tabular*}{\linewidth}{@{\extracolsep{\fill}}lcccc@{}}
\toprule
Step (Phase) & Rank-22 ($\bar{s}_{(22)}$) & Rank-23 ($\bar{s}_{(23)}$) & $\Delta_\tau$ & $\lambda/\Delta_\tau$ \\
\midrule
10 (Math) & L32: 0.0161 & L25: 0.0141 & 0.0020 & 1.0$\times$ \\
30 (Math) & L25: 0.0159 & L32: 0.0148 & 0.0011 & 1.8$\times$ \\
55 (Shift) & L26: 0.0161 & L27: 0.0157 & \textbf{0.0004} & 5.0$\times$ \\
80 (Code) & L11: 0.0171 & L7: 0.0149 & 0.0022 & 0.9$\times$ \\
\bottomrule
\end{tabular*}
\end{minipage}
\end{table}

\clearpage
\section{Local Selection Guarantees and Systems Cost Analysis}
\label{app:theoretical-analysis}

We analyze FreeLunch as a block-update scheduler.
The mathematical guarantees concern local objective
decrease, gradient fidelity, score tracking, selection
regret, mask transitions and runtime accounting.
We distinguish properties of exact gradients, properties
of the deployed score proxy, and properties of the
realized optimizer update. The analysis imposes no global
convergence assumption on non-convex post-training.

\subsection{Notation and Local Assumptions}

Let $\Theta_{\rm blk}=(\theta_1,\ldots,\theta_L)$ denote
disjoint Transformer parameter blocks with
$d_l=|\theta_l|>0$. Unless otherwise specified,
$1\le K\le L$ and $|\mathcal A|=K$.
We use one-based indices for utility analysis and
zero-based indices for decoder placement.

At update $t$, let
\[
F_t(\Theta)=
\mathbb E_{\xi\sim\mathcal D_t}[\ell_t(\Theta;\xi)]
\]
denote the current objective with its sampling law fixed.
In policy-dependent training, this means conditioning
on the current data-generating policy and holding the
local surrogate objective fixed during the comparison.
Non-block parameters are held fixed in the local
block-update analysis.

Write
\[
\bm g_{l,t}=\nabla_{\theta_l}F_t(\Theta_t),\qquad
\bm g_t=(\bm g_{1,t},\ldots,\bm g_{L,t}),\qquad
\bm g_{\mathcal A,t}
=(\mathbf1(l\in\mathcal A)\bm g_{l,t})_{l=1}^L.
\]
Define total block energy and energy per parameter by
\[
v_{l,t}=\|\bm g_{l,t}\|_2^2,\qquad
\nu_{l,t}=v_{l,t}/d_l.
\]
For any vector $\bm v$, $v_{(j)}$ denotes its $j$-th
largest coordinate. We write $(x)_+=\max(x,0)$.
Empty sums are zero.

\begin{assumption}[Local smoothness]
\label{assump:local-smoothness}
At update $t$, there exists a common constant
$\mathsf L>0$ such that, for every update segment
under comparison,
\begin{equation}
F_t(\Theta_t+\Delta)
\le F_t(\Theta_t)
+\langle\bm g_t,\Delta\rangle
+\frac{\mathsf L}{2}\|\Delta\|_2^2.
\label{eq:local-smoothness}
\end{equation}
It suffices that the block gradient be
$\mathsf L$-Lipschitz on a neighborhood containing
these segments.
\end{assumption}

\subsection{Squared Gradients as Local Layer Utility}

\begin{proposition}[Local descent of a masked update]
\label{prop:local-masked-descent}
Under Assumption~\ref{assump:local-smoothness},
consider the exact masked gradient update
$\Theta_{t+1}=\Theta_t-\eta\bm g_{\mathcal A,t}$.
For $0<\eta<2/\mathsf L$,
\begin{equation}
\label{eq:local-masked-descent}
F_t(\Theta_{t+1})
\le F_t(\Theta_t)
-\eta\left(1-\frac{\mathsf L\eta}{2}\right)
\sum_{l\in\mathcal A}v_{l,t}.
\end{equation}
The certified decrease is strictly positive whenever
the selected gradient energy is positive.
\end{proposition}

\begin{proof}
The coordinate projection defining the mask satisfies
\[
\langle\bm g_t,\bm g_{\mathcal A,t}\rangle
=\|\bm g_{\mathcal A,t}\|_2^2
=\sum_{l\in\mathcal A}v_{l,t}.
\]
Substituting $\Delta=-\eta\bm g_{\mathcal A,t}$
into~\eqref{eq:local-smoothness} gives the result.
The coefficient is positive on the stated interval.
\end{proof}

\begin{corollary}[Oracle optimality at fixed cardinality]
\label{cor:topk-local-optimality}
Among all size-$K$ masks, selecting the $K$ largest
$v_{l,t}$ maximizes the guaranteed decrease
in~\eqref{eq:local-masked-descent}.
For equal parameter counts $d_l=d$, the same masks
maximize the sum of $\nu_{l,t}$.
If every block has equal additive update cost and
there are no placement-dependent costs, fixed
cardinality also fixes the block-update cost.
\end{corollary}

\begin{proof}
The coefficient of the selected energy is positive
and common to all masks. Exchanging a selected block
for an unselected block with larger energy increases
the bound. Under equal $d_l$, the two utility rankings
differ only by the common factor $d$.
\end{proof}

\begin{remark}[Realized directions and heterogeneous costs]
\label{rem:heterogeneous-opt}
For any realized direction $\bm d_{\mathcal A,t}$
supported on the active coordinates, smoothness gives
\begin{equation}
\label{eq:realized-direction}
\begin{aligned}
&F_t(\Theta_t)-F_t(\Theta_t-\eta\bm d_{\mathcal A,t})\\
&\quad\ge
\eta\langle\bm g_t,\bm d_{\mathcal A,t}\rangle
-\frac{\mathsf L\eta^2}{2}
 \|\bm d_{\mathcal A,t}\|_2^2.
\end{aligned}
\end{equation}
For $\bm d_{l,t}=P_{l,t}\bm g_{l,t}$ with
$P_{l,t}\succeq0$, the first-order contribution
$\bm g_{l,t}^{\top}P_{l,t}\bm g_{l,t}$ is nonnegative.
Momentum, stochastic gradients, clipping and decoupled
weight decay can change the realized direction.
In particular, the AdamW~\cite{loshchilov2019decoupled}
inner product can be negative.

The online squared-gradient proxy, the offline
positive-part first-order retention audit
(Table~\ref{tab:app-5utility}), the signed
out-of-sample first-order audit
(Table~\ref{tab:scale-anatomy}), and the online
diagonal preconditioned surrogate
(Table~\ref{tab:app-p2-sft}) therefore have distinct
interpretations. The diagonal surrogate omits first
moments and uses an L1 fallback for unavailable state
fragments (Sec.~\ref{app:impl}).

With heterogeneous additive costs $c_l>0$, a
compute-constrained utility problem is generally a
discrete knapsack problem. Ranking by $v_{l,t}/c_l$
is a heuristic. Decoder placement can introduce
additional dependence on the entire mask, as shown
in Proposition~\ref{prop:prefix-backward-cost}.
\end{remark}

\subsection{Fidelity to the Full-Layer Gradient}

For any block vector $\bm g\ne\bm0$, define
\[
\Gamma(\mathcal A;\bm g)=
\frac{\sum_{l\in\mathcal A}\|\bm g_l\|_2^2}
     {\sum_{l=1}^L\|\bm g_l\|_2^2}.
\]
We use $\Gamma_t$ for the population-gradient vector
and $\Gamma_t^{\rm sync}$ for the synchronized
accumulated gradient. Recorded worker-RMS retention
is distinguished below.

\begin{proposition}[Masked-gradient fidelity]
\label{prop:masked-gradient-fidelity}
Let $\bm g_{\mathcal A}$ be the coordinate projection
of $\bm g\ne\bm0$ onto the selected blocks.
Then
\begin{equation}
\frac{\|\bm g-\bm g_{\mathcal A}\|_2}{\|\bm g\|_2}
=\sqrt{1-\Gamma(\mathcal A;\bm g)}.
\label{eq:masked-gradient-error}
\end{equation}
If $\|\bm g_{\mathcal A}\|_2>0$, then
\begin{equation}
\cos(\bm g,\bm g_{\mathcal A})
=\sqrt{\Gamma(\mathcal A;\bm g)}.
\label{eq:masked-gradient-cosine}
\end{equation}
\end{proposition}

\begin{proof}
The vectors $\bm g_{\mathcal A}$ and
$\bm g-\bm g_{\mathcal A}$ occupy disjoint
coordinates. Orthogonality gives
\[
\|\bm g-\bm g_{\mathcal A}\|_2^2
=\|\bm g\|_2^2-\|\bm g_{\mathcal A}\|_2^2,
\qquad
\langle\bm g,\bm g_{\mathcal A}\rangle
=\|\bm g_{\mathcal A}\|_2^2.
\]
Dividing by the appropriate nonzero norms proves
both identities.
\end{proof}

If $\bm g_{\mathcal A}=\bm0$ and $\bm g\ne\bm0$,
retention is zero and the cosine is undefined.
If $\bm g=\bm0$, the retention ratio itself is
undefined. Empirical conventions assigning a
numerical value in such cases must be specified
separately. Across valid observations,
$\sqrt{\mathbb E[\Gamma]}$ is the root-mean-square
cosine, whereas the mean cosine is
$\mathbb E[\sqrt{\Gamma}]$.

\begin{proposition}[Oracle top-$K$ versus uniform selection]
\label{prop:topk-versus-random}
Let $\sum_l v_l>0$, with $v_l=\|\bm g_l\|_2^2$.
Let $\mathcal A^\star$ contain the $K$ largest
energies and let $\mathcal A_{\rm rand}$ be a
uniformly random size-$K$ subset conditional on
$\bm g$. Then
\begin{equation}
\Gamma(\mathcal A^\star;\bm g)
\ge \frac KL
=\mathbb E[\Gamma(\mathcal A_{\rm rand};\bm g)
           \mid\bm g].
\label{eq:oracle-random}
\end{equation}
The inequality is strict for nonconstant energies
and $1\le K<L$. For equal block sizes, ranking by
$\nu_l=v_l/d_l$ gives the same oracle.
\end{proposition}

\begin{proof}
The average of the $K$ largest energies is at least
the overall average. When $K<L$, equality requires
that the selected and unselected averages coincide.
Since every selected energy is at least every
unselected energy, equality requires all energies
to coincide. Finally, each block has inclusion
probability $K/L$ under uniform sampling, so
linearity of conditional expectation gives the
random-selection identity.
\end{proof}

For $L=36$ and $\rho=0.625$, the default integer
budget is $K=22$, yielding a uniform baseline of
$22/36\approx61.11\%$. At $K=L$, retention is one
whenever the total energy is positive.

\subsection{Intermittent Probe Observations and EMA Tracking}

For a single unbiased gradient estimator
$\widehat{\bm g}_{l,t}=\bm g_{l,t}+\bm\zeta_{l,t}$
with zero-mean noise and covariance $\Sigma_{l,t}$,
\[
\mathbb E\!\left[
\frac{\|\widehat{\bm g}_{l,t}\|_2^2}{d_l}\right]
=\nu_{l,t}+\frac{\operatorname{tr}\Sigma_{l,t}}{d_l}.
\]
Thus even an unbiased gradient estimator can produce
a biased squared-energy estimate.

For the deployed score, let
$x_{l,t}=(g_l^{(t)})^2$ denote the squared
rank-averaged worker RMS in~\eqref{eq:worker-rms}.
Write $a=\alpha_{\rm ema}\in(0,1)$ and $\beta=1-a$.
Let $p_1<p_2<\cdots$ be the committed updates supplying
accepted probe observations. Scores remain unchanged
between observations. Set $s_{l,0}=0$ and
\[
s_{l,k}=\beta s_{l,k-1}+a x_{l,p_k}.
\]
The subscript $k$ counts accepted score observations.
A committed probe with unusable statistics advances the
training clock while leaving this observation clock
unchanged.

\begin{lemma}[EMA variance, tracking and normalization]
\label{lem:ema-variance-tracking}
Fix a block $l$ and a deterministic observation schedule,
or condition on a schedule under which the following
moment assumptions hold.
Write $\mu_{l,t}=\mathbb E[x_{l,t}]$ for the
corresponding mean score process.

If the centered observations are temporally
uncorrelated with common variance $\sigma_l^2$, then
\begin{equation}
\operatorname{Var}(s_{l,k})
=\frac{1-\beta}{1+\beta}
 (1-\beta^{2k})\sigma_l^2.
\label{eq:ema-variance}
\end{equation}
For an initial reference step $p_0\le p_1$, define
$D_i=p_i-p_{i-1}$,
$b_0=-\mu_{l,p_0}$, and
$b_k=\mathbb E[s_{l,k}]-\mu_{l,p_k}$.
If $|\mu_{l,t}-\mu_{l,t-1}|\le d_{\mu,l}$, then
\begin{equation}
|b_k|
\le\beta^k|b_0|
+\beta d_{\mu,l}
 \sum_{i=1}^k\beta^{k-i}D_i.
\label{eq:ema-tracking}
\end{equation}
After holding the score for $h$ further updates,
the tracking bound increases by at most $h d_{\mu,l}$.
If every inter-observation mean change is bounded by
$\widetilde\delta_l$, then
\[
\limsup_{k\to\infty}|b_k|
\le\frac{\beta}{1-\beta}\widetilde\delta_l.
\]

Finally, for $k\ge1$ and $S_k=\sum_l s_{l,k}>0$,
the common zero-initialization correction
$s^{\rm bc}_{l,k}=s_{l,k}/(1-\beta^k)$ satisfies
\begin{equation}
\frac{s^{\rm bc}_{l,k}}{\sum_i s^{\rm bc}_{i,k}}
=\frac{s_{l,k}}{S_k}.
\label{eq:ema-bias-cancellation}
\end{equation}
\end{lemma}

\begin{proof}
Unrolling the recurrence gives
\[
s_{l,k}=a\sum_{j=1}^k\beta^{k-j}x_{l,p_j}.
\]
Temporal uncorrelatedness eliminates the covariance
terms, yielding
\[
\operatorname{Var}(s_{l,k})
=a^2\sigma_l^2\sum_{j=0}^{k-1}\beta^{2j}
=\frac{1-\beta}{1+\beta}
 (1-\beta^{2k})\sigma_l^2.
\]
Taking expectations and subtracting the current mean
gives the exact bias recurrence
\[
b_k=\beta b_{k-1}
+\beta(\mu_{l,p_{k-1}}-\mu_{l,p_k}).
\]
Iteration and
$|\mu_{l,p_i}-\mu_{l,p_{i-1}}|
\le d_{\mu,l}D_i$
give~\eqref{eq:ema-tracking}.
The holding bound follows by telescoping the subsequent
mean drift. Replacing $d_{\mu,l}D_i$ with
$\widetilde\delta_l$ and summing the geometric series
gives the limiting bound.
Equation~\eqref{eq:ema-bias-cancellation} follows by
canceling the common positive scalar $1/(1-\beta^k)$.
\end{proof}

For uninterrupted probing, $D_i=1$ within a probe
window and $D_i=T_f+1$ when successive observations
are separated by $T_f$ frozen updates.
Cooldown or omitted observations can increase this gap.
At $a=0.25$, the limiting variance coefficient in
\eqref{eq:ema-variance} is $1/7$.

The correction in~\eqref{eq:ema-bias-cancellation}
removes a common multiplicative initialization factor
under stationary means. It does not remove tracking
bias, proxy mismatch or observation noise.
The equality applies directly to the implemented
selector whenever normalization remains on the same
branch of~\eqref{eq:l1-norm}.

Initializing an EMA from its first observation changes
the relative temporal weights. For example, with
$a=1/4$, $\bm x_1=(1,0)$ and $\bm x_2=(0,1)$,
zero initialization yields normalized scores
$(3/7,4/7)$ after two observations, whereas
first-observation initialization yields $(3/4,1/4)$.
The two top-one selections differ.

\begin{remark}[Worker RMS and synchronized gradient energy]
\label{rem:worker-rms}
Fix a block and update, suppressing their indices
where convenient. Let $R,B\ge1$ be the worker and
micro-batch counts. Let
$\widetilde{\bm g}_{r,b}\in\mathbb R^{d_l}$
denote the pre-reduction gradient contribution with
the accumulation and loss scaling used for a common
synchronized gradient. Define
\[
\bar{\bm g}
=\frac1R\sum_{r=1}^R\sum_{b=1}^B
  \widetilde{\bm g}_{r,b},\qquad
e^{\rm agg}=\frac{\|\bar{\bm g}\|_2^2}{d_l},
\qquad
g_r=\sqrt{\frac1{d_l}\sum_{b=1}^B
                   \|\widetilde{\bm g}_{r,b}\|_2^2},
\qquad
g=\frac1R\sum_{r=1}^R g_r.
\]
Here $\bar{\bm g}$ is the corresponding accumulated
gradient before nonlinear clipping. Any additional
global loss-scaling factor must be treated consistently
on the two sides of the comparison.

Let
\[
D=\frac1{Rd_l}\sum_{r=1}^R\sum_{b=1}^B
\left\|\widetilde{\bm g}_{r,b}
             -\frac{\bar{\bm g}}B\right\|_2^2,
\qquad
\operatorname{Var}_r(g_r)=
\frac1R\sum_{r=1}^R(g_r-g)^2.
\]
Then
\begin{equation}
\label{eq:worker-rms-bound}
\boxed{
\frac{e^{\rm agg}}B
\le g^2
=\frac{e^{\rm agg}}B+D-\operatorname{Var}_r(g_r)
\le\frac1{Rd_l}\sum_{r,b}
 \|\widetilde{\bm g}_{r,b}\|_2^2
=\frac{e^{\rm agg}}B+D.
}
\end{equation}
Indeed, the triangle inequality and Cauchy--Schwarz
give
\[
\|\bar{\bm g}\|_2
\le\frac1R\sum_r\sum_b
 \|\widetilde{\bm g}_{r,b}\|_2
\le\frac1R\sum_r
 \sqrt{B\sum_b\|\widetilde{\bm g}_{r,b}\|_2^2}
=\sqrt{Bd_l}\,g.
\]
Expanding the squared deviations defining $D$ gives
\[
\frac1R\sum_r g_r^2
=\frac{e^{\rm agg}}B+D.
\]
Subtracting the worker variance proves the identity
and upper bound.

For $B=1$, the lower bound becomes $e^{\rm agg}$.
For $R=B=1$, both bounds coincide.
For $B>1$, equal aligned contributions on one worker
attain the factor $1/B$. In contrast, scalar
contributions $(1,-1)$ on one worker give
$e^{\rm agg}=0$ and $g^2=2$.
Consequently there is no finite universal
multiplicative upper bound on $g^2/e^{\rm agg}$
as synchronized energy approaches zero.

With $2B$ consistently participating sub-chunks,
the lower-bound factor becomes $1/(2B)$.
For example, splitting $(1,-1)$ into
$(1/2,1/2,-1/2,-1/2)$ leaves the accumulated
gradient unchanged and halves the sum of squared
contributions. Exact accumulated-gradient equivalence
requires the subdivision and normalization conditions
in Sec.~\ref{app:impl}.

The recorded retention proxy uses
$E_l^{\rm rec}=d_l(g_l^{(t)})^2$.
The synchronized retention identity in
Proposition~\ref{prop:masked-gradient-fidelity}
applies to $E_l^{\rm sync}=\|\bar{\bm g}_{l,t}\|_2^2$.
The archived $B=8$ comparison reports Spearman
correlations $0.986$ and $0.982$ for SFT and Code GRPO
(Table~\ref{tab:app-5utility}).
These correlations are empirical ranking diagnostics.
\end{remark}

\subsection{Utility Staleness During Frozen Windows}

Let $\tau$ be the first frozen update of a window
of integer length $H\ge1$.
Let $s_{l,\tau}$ denote the raw score carried into
that window and define
\[
U_t(\mathcal A)=\sum_{l\in\mathcal A}\nu_{l,t},
\qquad
\widehat U_\tau(\mathcal A)
=\sum_{l\in\mathcal A}s_{l,\tau}.
\]
Let $\widehat{\mathcal A}_\tau$ maximize
$\widehat U_\tau$ over size-$K$ masks, with ascending
index resolving ties. Let $\mathcal A_t^\star$ maximize
$U_t$ over the same family.
For a fixed mask $\mathcal A$, define
\[
\mathcal R_H(\mathcal A)
=\sum_{h=0}^{H-1}
\left[
U_{\tau+h}(\mathcal A_{\tau+h}^\star)
-U_{\tau+h}(\mathcal A)
\right],
\qquad
D_K=\min(K,L-K).
\]
All utilities are evaluated on the same realized
training trajectory.

\begin{assumption}[Bounded realized score error and drift]
\label{assump:score-error-drift}
For some $\epsilon,\delta\ge0$,
\[
\max_l|s_{l,\tau}-\nu_{l,\tau}|\le\epsilon,
\qquad
\max_l|\nu_{l,\tau+h+1}-\nu_{l,\tau+h}|
\le\delta
\quad(0\le h<H-1).
\]
\end{assumption}

This is a pathwise calibration assumption in common
raw utility units. Lemma~\ref{lem:ema-variance-tracking}
controls moments of the observed proxy under additional
stochastic assumptions. Such moment bounds and empirical
rank correlations alone do not imply
Assumption~\ref{assump:score-error-drift}.

\begin{theorem}[Frozen-window utility regret]
\label{thm:frozen-window-regret}
Under Assumption~\ref{assump:score-error-drift},
for every $0\le h<H$,
\begin{equation}
\begin{aligned}
&U_{\tau+h}(\mathcal A_{\tau+h}^\star)
-U_{\tau+h}(\widehat{\mathcal A}_\tau)\\
&\quad\le
2|\mathcal A_{\tau+h}^\star
      \setminus\widehat{\mathcal A}_\tau|
 (\epsilon+h\delta)
\le2D_K(\epsilon+h\delta).
\end{aligned}
\label{eq:frozen-instantaneous-regret}
\end{equation}
Consequently,
\begin{equation}
\mathcal R_H(\widehat{\mathcal A}_\tau)
\le2D_K\left[
H\epsilon+\frac{\delta H(H-1)}2
\right].
\label{eq:frozen-window-regret}
\end{equation}
\end{theorem}

\begin{proof}
At offset $h$, telescoping the drift yields
\[
|\nu_{l,\tau+h}-s_{l,\tau}|\le\epsilon+h\delta.
\]
Set $O=\mathcal A_{\tau+h}^\star$ and
$G=\widehat{\mathcal A}_\tau$.
Since $|O|=|G|=K$,
\[
|O\setminus G|=|G\setminus O|
\le\min(K,L-K)=D_K.
\]
Canceling the common coordinates gives
\[
\begin{aligned}
U_{\tau+h}(O)-U_{\tau+h}(G)
&\le \widehat U_\tau(O)-\widehat U_\tau(G)
 +2|O\setminus G|(\epsilon+h\delta)\\
&\le2|O\setminus G|(\epsilon+h\delta),
\end{aligned}
\]
where the last inequality follows from the estimated
optimality of $G$. Summing the arithmetic progression
over $h=0,\ldots,H-1$ gives the cumulative result.
\end{proof}

The factor $2D_K$ is worst-case sharp. For $K<L$,
choose two size-$K$ masks $G,O$ with
$|O\setminus G|=D_K$. Set all raw scores equal to a
constant $s>\epsilon+(H-1)\delta$, ordering indices
so that $G$ wins the tie. At offset $h$, assign
utility $s+\epsilon+h\delta$ on $O\setminus G$,
$s-\epsilon-h\delta$ on $G\setminus O$, and $s$
elsewhere. Then $O$ is optimal, the assumption holds,
and the upper bound is attained at every offset.
For $K=L$, the unique feasible mask has zero regret.

If calibration is instead anchored at the last probe
update immediately before $\tau$, the drift offsets
are $1,\ldots,H$, replacing $H(H-1)/2$ by
$H(H+1)/2$ in the cumulative bound.

\begin{corollary}[Boundary-margin stability]
\label{cor:active-set-margin}
Suppose $1\le K<L$ and
Assumption~\ref{assump:score-error-drift} holds.
Define the true and estimated raw boundary margins
\[
\Delta_\tau^\nu
=\nu_{(K),\tau}-\nu_{(K+1),\tau},
\qquad
\Delta_\tau^s
=s_{(K),\tau}-s_{(K+1),\tau}.
\]
Either of the following conditions guarantees that
the greedy mask is the unique true top-$K$ set
throughout the window:
\begin{align}
\Delta_\tau^\nu
&>2\max\{\epsilon,(H-1)\delta\},
\label{eq:true-margin}\\
\Delta_\tau^s
&>2\epsilon+2(H-1)\delta.
\label{eq:observed-margin}
\end{align}
\end{corollary}

\begin{proof}
For a true top-$K$ block $i$ at $\tau$ and an
outsider $j$,
\[
s_{i,\tau}-s_{j,\tau}
\ge\Delta_\tau^\nu-2\epsilon,
\qquad
\nu_{i,\tau+h}-\nu_{j,\tau+h}
\ge\Delta_\tau^\nu-2h\delta.
\]
Both right-hand sides are positive under
\eqref{eq:true-margin}. Alternatively, for a selected
block $i$ and unselected block $j$ under the
estimated ranking,
\[
\nu_{i,\tau+h}-\nu_{j,\tau+h}
\ge\Delta_\tau^s-2\epsilon-2h\delta,
\]
which is positive under~\eqref{eq:observed-margin}.
\end{proof}

The strict inequalities exclude boundary ties.
The factors of two arise because the two sides
of the boundary can move in opposite directions.
Equality can produce a tie even for two blocks.
Under ordinary L1 normalization, an observed simplex
margin must be multiplied by $S_\tau=\sum_l s_{l,\tau}$
before applying~\eqref{eq:observed-margin}.
Table~\ref{tab:boundary-margin} therefore provides
scale-calibration evidence rather than a pathwise
margin certificate.

\subsection{Guarded Selection as Switching-Cost Regularization}

Fix a selection event and suppress its time index.
For nonnegative scores with sum $S$, define the
implemented normalization
\[
\bar{\bm s}=\mathcal N_\xi(\bm s)=
\begin{cases}
\bm s/S,&S>\xi,\\
\mathbf1/L,&0\le S\le\xi,
\end{cases}
\qquad \xi=10^{-30}.
\]
Let $\bar U(A)=\sum_{l\in A}\bar s_l$.
The previous initialized mask $P$ has size $K$.
Let $\lambda\ge0$ be fixed during this transition,
including the choice $\lambda=c\bar s_{(K)}$,
and let $M\in\mathbb Z_{\ge0}$.
Define $u_l=\bar s_l+\lambda\mathbf1(l\in P)$.

The constrained selection objective is
\begin{equation}
\label{eq:guarded-selection-objective}
\begin{aligned}
&\underset{\substack{|A|=K\\|A\setminus P|\le M}}
 {\operatorname{argmax}}
 \left\{\bar U(A)+\lambda|A\cap P|\right\}\\
&\qquad =
\underset{\substack{|A|=K\\|A\setminus P|\le M}}
 {\operatorname{argmax}}
 \left\{\bar U(A)-\lambda|A\setminus P|\right\}.
\end{aligned}
\end{equation}
The objectives differ by the constant $\lambda K$.

Let $C$ be the first $K$ indices in increasing
lexicographic order $(-u_l,l)$.
Order $I=C\setminus P$ by $(-u_l,l)$ and
$O=P\setminus C$ by $(u_l,l)$.
Write
\[
r=|I|=|O|,\qquad
q_{\rm sw}=\min(M,r),\qquad
G=(P\setminus O_{1:q_{\rm sw}})
  \cup I_{1:q_{\rm sw}}.
\]
For $q_{\rm sw}=0$, both prefixes are empty.
On initialization, $P=\emptyset$ and the algorithm
directly selects $C$, without applying a swap cap.

\begin{proposition}[Optimality and stability of guarded transitions]
\label{prop:guarded-transition-stability}
The initialized-mask update $G$ attains
\eqref{eq:guarded-selection-objective}.
For every departing incumbent $i\in P\setminus G$
and entering outsider $j\in G\setminus P$,
\begin{equation}
\bar s_j-\bar s_i\ge\lambda,
\qquad
\text{with equality possible only if }j<i.
\label{eq:guarded-swap-threshold}
\end{equation}
If $\sum_l\nu_l>0$ and the normalized true utilities
$\bar\nu_l=\nu_l/\sum_j\nu_j$ satisfy
$\|\bar{\bm s}-\bar{\bm\nu}\|_\infty\le\epsilon_s$,
then $\lambda>2\epsilon_s$ excludes every such
replacement with $\bar\nu_j\le\bar\nu_i$.
Further,
\[
|G\triangle P|=2q_{\rm sw}
\le2\min(M,D_K).
\]
\end{proposition}

\begin{proof}
Sort outsider shares as
$b_1\ge\cdots\ge b_{L-K}$ and incumbent shares as
$a_1\le\cdots\le a_K$. For this proof write
$d_j=b_j-a_j$ for $1\le j\le D_K$.
These marginal gains are nonincreasing.

For each feasible replacement count $h$, an optimal
mask with exactly $h$ entrants adds the $h$ largest
outsider values and removes the $h$ smallest incumbent
values. Therefore
\begin{equation}
\max_{\substack{|A|=K\\|A\setminus P|=h}}
\bigl[\bar U(A)-\lambda|A\setminus P|\bigr]
=\bar U(P)+\sum_{j=1}^h(d_j-\lambda).
\label{eq:fixed-swap-value}
\end{equation}
The unconstrained adjusted top-$K$ candidate $C$
maximizes this expression over $0\le h\le D_K$.
Consequently its replacement count $r$ satisfies
\begin{equation}
\#\{j:d_j>\lambda\}
\le r\le
\#\{j:d_j\ge\lambda\}.
\label{eq:adjusted-swap-count}
\end{equation}
Within either population the adjusted bonus is
constant. Hence $C\setminus P$ contains the $r$
largest outsider values, and $P\setminus C$
contains the $r$ smallest incumbent values,
with multiplicities.

Ordering the two candidate lists and retaining the
first $q_{\rm sw}=\min(M,r)$ entries therefore captures
the first $q_{\rm sw}$ marginal gains in
\eqref{eq:fixed-swap-value}. Since these gains are
nonincreasing and all gains before $r$ are
nonnegative after regularization, the resulting
mask is optimal under the cap. Ties can change the
identities of equal-valued departing blocks without
changing this objective value.

Every actual entrant belongs to $C$ and every actual
departure lies outside $C$. Consequently $u_j\ge u_i$,
with equality requiring $j<i$ by the candidate order.
This proves~\eqref{eq:guarded-swap-threshold}.
For a weakly inferior entrant,
\[
\bar s_j-\bar s_i
\le\bar\nu_j-\bar\nu_i+2\epsilon_s
\le2\epsilon_s.
\]
This contradicts~\eqref{eq:guarded-swap-threshold}
when $\lambda>2\epsilon_s$.
Equal cardinalities give the symmetric-difference
identity.
\end{proof}

The strict threshold $\lambda>2\epsilon_s$ cannot
generally be relaxed to equality under ascending-index
ties. For example, take $K=M=1$, $P=\{2\}$,
$\bar{\bm s}=(8,7,1)/16$, and $c=1/8$.
Then $\lambda=1/16$ and $u_1=u_2=8/16$, so block
1 replaces block 2. With
$\bar{\bm\nu}=(15,15,2)/32$, both true utilities
are equal and $\epsilon_s=1/32$.

\begin{theorem}[Guarded frozen-window utility regret]
\label{thm:guarded-regret}
Let $G=\mathcal A_\tau^{\rm guard}$ be the mask held
over a frozen window. Define the raw estimated
selection gap
\[
\Delta_{\rm guard}
=\widehat U_\tau(\widehat{\mathcal A}_\tau)
 -\widehat U_\tau(G)\ge0.
\]
Under Assumption~\ref{assump:score-error-drift},
\begin{equation}
\label{eq:guarded-regret}
\mathcal R_H(G)
\le
2D_K\left[
H\epsilon+\frac{\delta H(H-1)}2
\right]+H\Delta_{\rm guard}.
\end{equation}

For an initialized previous mask and $S_\tau>\xi$,
use the ordered outsider and incumbent shares
$b_j,a_j$ from the preceding proof and define
$d_j=b_j-a_j$. The selection gap is exactly
\begin{equation}
\boxed{
\Delta_{\rm guard}
=S_\tau\sum_{j=q_{\rm sw}+1}^{D_K}(d_j)_+.
}
\label{eq:exact-guard-gap}
\end{equation}
In particular,
\begin{equation}
\label{eq:binding-cap-gap}
\Delta_{\rm guard}
\le S_\tau\left[
(D_K-q_{\rm sw})\lambda+
\sum_{j=M+1}^{D_K}(d_j-\lambda)_+
\right].
\end{equation}
When $M\ge r$, the cap is non-binding and
\[
\Delta_{\rm guard}
\le S_\tau(D_K-r)\lambda
\le S_\tau D_K\lambda.
\]
At initialization the gap is zero when $S_\tau>\xi$.
On the numerical fallback branch, for any previous
mask,
\[
0\le\Delta_{\rm guard}\le S_\tau\le\xi.
\]
\end{theorem}

\begin{proof}
For any size-$K$ mask $G$ and
$O=\mathcal A_{\tau+h}^\star$, common-coordinate
cancellation gives
\[
\begin{aligned}
U_{\tau+h}(O)-U_{\tau+h}(G)
&\le2|O\setminus G|(\epsilon+h\delta)
 +\widehat U_\tau(O)-\widehat U_\tau(G)\\
&\le2D_K(\epsilon+h\delta)+\Delta_{\rm guard}.
\end{aligned}
\]
Summing over $h$ proves~\eqref{eq:guarded-regret}.

For $S_\tau>\xi$, maximizing raw scores is equivalent
to maximizing normalized shares. Setting $\lambda=0$
in~\eqref{eq:fixed-swap-value} and maximizing over
$h$ gives
\[
\bar U(\widehat{\mathcal A}_\tau)-\bar U(P)
=\max_{0\le h\le D_K}\sum_{j=1}^h d_j
=\sum_{j=1}^{D_K}(d_j)_+.
\]
The implemented guarded update satisfies
\[
\bar U(G)-\bar U(P)
=\sum_{j=1}^{q_{\rm sw}}d_j.
\]
By~\eqref{eq:adjusted-swap-count},
$d_j\ge\lambda\ge0$ for $j\le q_{\rm sw}$.
Subtracting these identities and multiplying by
$S_\tau$ proves~\eqref{eq:exact-guard-gap}.

For $\lambda\ge0$,
$(d_j)_+\le\lambda+(d_j-\lambda)_+$.
If $q_{\rm sw}=M$, summing this inequality gives
\eqref{eq:binding-cap-gap} directly.
If $q_{\rm sw}=r<M$, then $d_j\le\lambda$ for
every $j>r$, so all remaining positive excesses
vanish. This proves the bound in both cases.

At initialization the selected mask maximizes
normalized shares and therefore raw utility whenever
$S_\tau>\xi$. Under fallback, nonnegativity implies
$0\le\widehat U_\tau(A)\le S_\tau$ for every mask,
yielding the final bound.
\end{proof}

\begin{remark}[Interpretation and boundary cases]
\label{rem:hysteresis-regret}
The average regret bound is
\[
\frac{\mathcal R_H(G)}H
\le2D_K\epsilon+D_K(H-1)\delta+\Delta_{\rm guard}.
\]
The term $\Delta_{\rm guard}$ measures estimated
utility forgone by the selected mask.
For $S_\tau>\xi$, the raw utility loss from imposing
the cap on the adjusted candidate is
$S_\tau\sum_{j=q_{\rm sw}+1}^r d_j$.
The corresponding loss in the regularized objective,
expressed in raw units, is
$S_\tau\sum_{j=M+1}^{D_K}(d_j-\lambda)_+$.
A regularized-objective tie can therefore have
positive raw-utility value.

For $K=L$, $D_K=0$ and every initialized mask is
the full mask. For $K=1$, at most one exchange is
possible. For $M=0$, an initialized mask is
unchanged. For $M\ge D_K$, the cap never binds.
When $\lambda=0$ and the cap is non-binding, the
selection gap vanishes under ordinary normalization.
When $S_\tau=0$, every mask has zero raw estimated
utility, even if index-based ties cause a transition.

The regret comparison is against instantaneous
utilities evaluated on the realized trajectory.
It does not compare the learned parameters arising
from different training histories.
\end{remark}

\paragraph{Uniform block replication.}
In exact arithmetic, replicate each block into $r$
consecutive copies ordered by $(l,b)$ for
$b=1,\ldots,r$, copying its raw score and previous
membership. Let $K'=rK$, $M'=rM$ and retain the
same relative-hysteresis coefficient $c$.
If the normalization branch is unchanged, then
\[
\bar s'_{l,b}=\bar s_l/r,\qquad
\bar s'_{(rK)}=\bar s_{(K)}/r,\qquad
\lambda'=\lambda/r,\qquad
u'_{l,b}=u_l/r.
\]
The candidate ordering and the two restricted
exchange orderings expand each original entry
into $r$ consecutive copies. Consequently
$|I'|=r|I|$, $|O'|=r|O|$, and
$q'_{\rm sw}=rq_{\rm sw}$.
Every truncation occurs at a copy-group boundary.
Thus the selected mask consists of precisely the
replicated original selections, including when
$c=0$, the swap cap binds, or boundary scores tie.
The initialization case follows from the same
candidate ordering.

This equivariance can fail under arbitrary replica
indexing, a normalization-floor crossing, or
recomputation of $K'$ by integer rounding.
For example, $\rho=.625$ and $L=36$ give $K=22$,
but $\lfloor .625(72)\rfloor=45\ne44$.

\subsection{Normalization Order and Single-Observation Influence}

We now index the score recurrences by probe observation,
with no decay during intervening frozen updates.
Let $\bm x_t\ge\bm0$ be an instantaneous score vector,
$E_t=\|\bm x_t\|_1$, and
$\bm p_t=\bm x_t/E_t$ when $E_t>0$.
The following identities concern mathematical L1
normalization at positive mass. They describe the
implemented normalized score on the ordinary branch
of~\eqref{eq:l1-norm}.

\begin{proposition}[Single-observation influence under normalization order]
\label{prop:normalization-influence}
Let $a\in(0,1)$ and $\beta=1-a$.
For post-EMA normalization, write
\[
\bm s_t=\beta\bm s_{t-1}+a\bm x_t,
\qquad
S_t=\|\bm s_t\|_1,\qquad
\bar{\bm s}_t=\bm s_t/S_t.
\]
For $E_t>0$ and $S_{t-1}>0$, define
$R_t=E_t/S_{t-1}$. Then
\begin{align}
\bar{\bm s}_t
&=(1-w_t)\bar{\bm s}_{t-1}+w_t\bm p_t,
\label{eq:post-ema-mixture}\\
w_t
&=\frac{aE_t}{\beta S_{t-1}+aE_t}
 =\frac{aR_t}{\beta+aR_t},
\label{eq:post-ema-weight}\\
\|\bar{\bm s}_t-\bar{\bm s}_{t-1}\|_1
&=w_t\|\bm p_t-\bar{\bm s}_{t-1}\|_1
\le2w_t.
\label{eq:post-ema-displacement}
\end{align}
In particular, $w_t\to1$ as $R_t\to\infty$.

For pre-EMA normalization of positive observations,
define
\[
\bm z_0=\bm0,\qquad
\bm z_t=\beta\bm z_{t-1}+a\bm p_t,\qquad
\bar{\bm z}_t=\bm z_t/\|\bm z_t\|_1.
\]
For $t\ge2$,
\begin{align}
\bar{\bm z}_t
&=(1-\omega_t)\bar{\bm z}_{t-1}
  +\omega_t\bm p_t,
\qquad
\omega_t=\frac{a}{1-\beta^t},
\label{eq:pre-ema-mixture}\\
\|\bar{\bm z}_t-\bar{\bm z}_{t-1}\|_1
&=\omega_t\|\bm p_t-\bar{\bm z}_{t-1}\|_1
\le\frac{2a}{1-\beta^t}.
\label{eq:pre-ema-displacement}
\end{align}
The upper bound converges to $2a$ and is independent
of the observation energy. Under unit-mass
initialization, the corresponding bound is $2a$
at every subsequent update.

For an observation $j$ and a later selection boundary
$k\ge j$, with positive observations on the common
index sequence, its normalized coefficients are
\begin{equation}
\boxed{
w_{j\to k}^{\rm post}
=\frac{a\beta^{k-j}E_j}{S_k},
\qquad
w_{j\to k}^{\rm pre}
=\frac{a\beta^{k-j}}{1-\beta^k}.
}
\label{eq:normalization-persistence}
\end{equation}
Under unit-mass pre-EMA initialization, the latter
coefficient becomes $a\beta^{k-j}$ for subsequent
observations.
\end{proposition}

\begin{proof}
Nonnegativity gives the scalar mass recurrence
$S_t=\beta S_{t-1}+aE_t$.
Dividing the vector recurrence by $S_t$ yields
\eqref{eq:post-ema-mixture} and
\eqref{eq:post-ema-weight}.
Subtracting the previous normalized score gives
the exact displacement.

For pre-EMA normalization, let $Z_t=\|\bm z_t\|_1$.
Since every $\bm p_t$ has unit mass,
$Z_t=\beta Z_{t-1}+a$.
Thus $Z_t=1-\beta^t$ from zero initialization
and $Z_t=1$ from unit-mass initialization.
Dividing by $Z_t$ gives the corresponding mixture.
The L1 distance between probability vectors is at
most two, proving both displacement bounds.
For $L\ge2$ these bounds are attained when the
previous distribution and the incoming direction
have disjoint supports.

Finally, unrolling either recurrence shows that the
unnormalized contribution of observation $j$ is
$a\beta^{k-j}E_j\bm p_j$ for post-EMA normalization
and $a\beta^{k-j}\bm p_j$ for pre-EMA normalization.
Dividing by the respective boundary masses proves
\eqref{eq:normalization-persistence}.
\end{proof}

\paragraph{Zero masses and initialization.}
If $S_{t-1}=0$ and $E_t>0$, mathematical post-EMA
normalization gives $\bar{\bm s}_t=\bm p_t$ with
incoming weight one. If $E_t=0$ and $S_{t-1}>0$,
then $\bm s_t=\beta\bm s_{t-1}$, so its normalized
direction is unchanged unless the numerical fallback
is triggered. If both masses are zero, the
implementation uses uniform shares.
For pre-EMA normalization we omit zero-energy
observations from both the recurrence and its
observation clock. Equivalently, such observations
leave the pre-EMA state unchanged.
Other zero-energy conventions require their own
mass recurrence.

At $a=.25$, equation~\eqref{eq:post-ema-weight}
reduces to $w_t=R_t/(R_t+3)$.
At observation $30$, the zero-initialized pre-EMA
bound is $0.5/(1-.75^{30})\approx0.500089$.
Large incoming mass alone does not imply a large
simplex displacement or a mask change.

\paragraph{A sharp boundary-flip condition.}
Fix an initialized mask $P$ with $K<L$ and
$M\ge1$. For a particular incumbent $i\in P$
and outsider $j\notin P$, let
\[
g=\bar s_{i,t-1}-\bar s_{j,t-1},
\qquad d=p_{j,t}-p_{i,t}.
\]
With a fixed bonus $\lambda$, the outsider wins the
adjusted pairwise comparison precisely when
\[
w_td-(1-w_t)g>\lambda,
\]
or at equality when $j<i$.
Equivalently, the strict crossing condition is
\begin{equation}
aR_t(d-\lambda)>\beta(g+\lambda).
\label{eq:fixed-bonus-flip}
\end{equation}
For $g\ge0$ and $d>\lambda$, the critical ratio is
\[
R_\star=\frac{\beta(g+\lambda)}{a(d-\lambda)}.
\]
For $g\ge0$ and $d\le\lambda$, a strictly losing
comparison cannot become a strict win at finite
positive $R_t$.

For the boundary-adaptive bonus, define
\[
y_l(R)=\beta\bar s_{l,t-1}+aRp_{l,t}.
\]
Since $\bar s_{l,t}=y_l(R_t)/(\beta+aR_t)$,
the exact strict comparison is
\begin{equation}
y_j(R_t)-y_i(R_t)>c\,y_{(K)}(R_t),
\label{eq:adaptive-bonus-flip}
\end{equation}
again accepting equality when $j<i$.
On any interval where block $h$ occupies raw rank $K$,
this reduces to the linear inequality
\[
aR_t(p_{j,t}-p_{i,t}-cp_{h,t})
>
\beta(\bar s_{i,t-1}-\bar s_{j,t-1}
       +c\bar s_{h,t-1}).
\]
This form accounts for changes in the hysteresis
threshold as the observation magnitude changes.

For an exact test of any mask transition, choose
$j$ as the best outsider under $(-y_l,l)$ and
$i$ as the worst incumbent under $(y_l,-l)$.
The adjusted candidate differs from $P$ if and only
if this outsider outranks this incumbent.
Since $M\ge1$, this is also equivalent to $G\ne P$.
For specified individual replacements, candidate
membership and the capped list positions must
additionally be checked.

\paragraph{Fixed-trajectory illustration.}
Across the five H200 Code GRPO trajectories in
Table~\ref{tab:app-h200-b4-full}, peak probe energies
reach $526$--$790$ times the median of the $89$
post-initialization observations in each trace.
These median-relative ratios differ from $R_t$.
Incoming post-EMA weights at the five peak-energy
events range from $61.57\%$ to $98.04\%$.
The maximum incoming weight over the logged probes
is $98.79\%$ at seed $3412$, update $609$.

At seed $3409$, the update-$203$ observation retains
$91.39\%$ of post-EMA mass at the update-$210$
selection boundary. The corresponding unit-mass
pre-EMA coefficient is
$0.25(0.75)^7\approx3.34\%$.
The logged mask makes no exchange at this boundary,
illustrating the distinction between influence
and actual selection changes.

The primary offline pre-EMA replay operates on the nine post-fork $10$-step probe windows (steps $101$--$110, 201$--$210, \ldots, 901$--$910$, with selection boundaries at steps $110, 210, \ldots, 910$). Window $k\in\{1,\ldots,9\}$ evaluates the active mask $\mathcal{A}^{(k-1)}$ selected prior to that window strictly out-of-sample (so window~$1$ evaluates the shared step-$30$ initial mask $\mathcal{A}^{(0)}$ and windows $2$--$9$ evaluate $\mathcal{A}^{(1)},\ldots,\mathcal{A}^{(8)}$); the terminal selection event at step $910$ ($\mathcal{A}^{(8)}\!\to\!\mathcal{A}^{(9)}$) is included in total swap counts ($66$ post-EMA / $36$ pre-EMA) but has no subsequent full-layer probe window before step $1{,}000$ and is therefore excluded from the $9$-window out-of-sample $\Delta\Gamma$ average. By convention, the primary replay initializes its state from the normalized logged EMA at step~$101$ and applies unit-mass updates to the remaining $89$ observations, reducing total swaps from $66$ to $36$ and changing the next-window step-mean retention difference relative to initialization from $-0.6531$ to $+0.4271$ percentage points.
The corresponding equally weighted mean of nine
within-window energy-weighted differences per seed
changes from $-0.3396$ to $+0.1670$ percentage points.
As a sensitivity analysis, we processed all $90$
post-fork probe observations using either zero
initialization or the normalized logged step-$100$
EMA. Both initializations produced identical masks
at all $45$ selection boundaries, with $34$ swaps
and retention differences of $+0.4389$ percentage
points step-mean and $+0.2252$ percentage points
energy-weighted. These fixed-trajectory comparisons
do not establish online training gains.

\subsection{Prefix-Truncated Backward Computation}

Index decoder blocks by $0,\ldots,L-1$.
Consider a chain
$\bm h_{l+1}=f_l(\bm h_l;\theta_l)$ followed by a
differentiable output head and loss.
Write $dY_l$ for the block-output cotangent,
$dX_l$ for the block-input cotangent, and $dW_l$
for parameter gradients.
These symbols describe structural reverse-mode
gradient requirements at block interfaces.
Numerical gradients may vanish.

\begin{proposition}[Prefix-truncated backward cost]
\label{prop:prefix-backward-cost}
Let $\mathcal A$ be a nonempty set of $K$ active
decoder blocks and $m=\min\mathcal A$.
Assume a sequential differentiable decoder with
connected input and active-parameter paths, no
additional upstream gradient requests, and
reverse-mode execution that prunes unrequested
block-input gradients.
Let
\[
b=
\begin{cases}
-1,&\text{if the decoder input requires a gradient},\\
m,&\text{otherwise}.
\end{cases}
\]
The required gradient support sets are
\begin{align}
\mathcal D_W&=\mathcal A,
&
N_W&=K,
\label{eq:prefix-dw}\\
\mathcal D_Y&=\{l:0\le l<L,\ l\ge\max(0,b)\},
&
N_Y&=L-\max(0,b),
\label{eq:prefix-dy}\\
\mathcal D_X&=\{l:0\le l<L,\ l>b\},
&
N_X&=L-1-b.
\label{eq:prefix-dx}
\end{align}
With independent block-level checkpoint regions,
a frozen prefix strictly before $m$ requires no
backward-triggered replay when $b=m$.
The first active block can still require replay
to obtain discarded intermediates for $dW_m$.

Under additive, non-overlapping cost accounting,
a backward-time model including activation replay is
\begin{equation}
\label{eq:prefix-backward-cost}
\begin{aligned}
T_{\rm bwd}(\mathcal A,b)
={}&C_{\rm fixed}
+\sum_{l\in\mathcal A}C_l^{dW}
+\sum_{l=b+1}^{L-1}C_l^{dX}\\
&+\sum_{l=\max(0,b)}^{L-1}C_l^{\rm rec}
+\varepsilon_{\rm sys}(\mathcal A,b).
\end{aligned}
\end{equation}
Here $C_l^{\rm rec}$ is the backward-triggered
forward recomputation cost attributed to block $l$.
The residual accommodates non-additive execution,
including communication overlap, fusion and
mask-dependent efficiency.

For homogeneous costs, zero residual and $b=m$,
\begin{equation}
\label{eq:homogeneous-prefix-cost}
\begin{aligned}
T_{\rm bwd}(\mathcal A)
&=C_{\rm fixed}+KC^{dW}
 +(L-1-m)C^{dX}+(L-m)C^{\rm rec}\\
&=\widetilde C_{\rm fixed}+KC^{dW}
 +(L-1-m)C^{dX}_{\rm eff},
\end{aligned}
\end{equation}
where $\widetilde C_{\rm fixed}
=C_{\rm fixed}+C^{\rm rec}$ and
$C^{dX}_{\rm eff}=C^{dX}+C^{\rm rec}$.
\end{proposition}

\begin{proof}
A parameter gradient is requested precisely for an
active block. To reach those parameters, reverse-mode
differentiation propagates the loss cotangent from
block $L-1$ through the earliest active block $m$.

If the decoder input requires no gradient, a block
with $l>m$ must transmit an input cotangent because
an earlier active block requires it. At $l=m$,
the output cotangent and forward intermediates
suffice to compute the parameter gradients.
No block-input cotangent at $m$ or earlier backward
traversal is required. If the decoder input requires
a gradient, the chain continues through block zero.
This gives~\eqref{eq:prefix-dw}--\eqref{eq:prefix-dx}.

For independent checkpoint regions, the frozen
prefix has no backward consumers of its discarded
intermediates. Its original forward still executes.
At block $m$, the parameter Jacobian can depend on
discarded forward intermediates, so computing $dW_m$
can trigger recomputation even though $dX_m$ is
unrequested. The same reasoning applies to discarded
intermediates used by the input or parameter Jacobians
of later blocks.

Summing the assumed additive contributions over the
support sets gives~\eqref{eq:prefix-backward-cost}.
Under homogeneous costs and $b=m$, the cardinalities
are $K$, $L-1-m$ and $L-m$, respectively.
Collecting the replay terms gives
\eqref{eq:homogeneous-prefix-cost}.
\end{proof}

\paragraph{Checkpointing and interpretation.}
Non-reentrant activation checkpointing in
PyTorch~\cite{ansel2024pytorch2} supports
backward-triggered recomputation with early stopping.
The replay term can depend on the intermediates
actually required and can be zero for a block that
needs no discarded tensor. Checkpoint regions spanning
multiple blocks require accounting at the region level.
The gradient-support equalities do not by themselves
determine a count of complete forward replays.

For a full-input-gradient reference and a selective
mask with $b=m$, the number of avoided block-input
gradients is $m+1$, whereas the number of avoided
reached blocks is $m$. Thus the homogeneous
backward-cost contrast, holding fixed costs equal,
is
\begin{equation}
T_{\rm bwd}^{E}-T_{\rm bwd}^{F}
=(L-K)C^{dW}+(m+1)C^{dX}+mC^{\rm rec}.
\label{eq:prefix-e2e-contrast}
\end{equation}
With forced decoder-input gradients in both
conditions, the latter two contributions vanish
under the same homogeneous replay model.

For $K=1$ and $m=L-1$ without decoder-input
gradients, exactly one block receives an output
gradient and no block needs an input gradient.
For $K=L$, $m=0$; the block-zero input-gradient
requirement still depends on whether the decoder
input requires a gradient.

\paragraph{Empirical support and timing.}
All $13$ configurations in the H200 $14\text{B}$
placement replay (Table~\ref{tab:app-s1-s2-full})
satisfy the predicted gradient support.
At $L=40$, $K=25$ and disabled input gradients,
the measured $(N_X,N_Y,N_W)$ are
$(39,40,25)$, $(33,34,25)$ and $(24,25,25)$
at $m=0,6,15$, respectively.
Forcing decoder-input gradients gives $(40,40,25)$.

The contiguous-mask backward-time fit over
$m\in\{0,6,12,15\}$ is
\[
\widehat T_{\rm bwd}(m)
=3.273413-0.042921m\quad\text{seconds},
\qquad R^2=0.999316.
\]
The slope estimates the effective marginal backward
cost of an additional pruned prefix block.
The predicted nine-block gap is $386.29$ ms,
compared with the measured Auto--SALF gap of
$403.12$ ms. The corresponding forced-input-gradient
gap is $24.04$ ms. The input-gradient conditions
use distinct replay anchors, so the cross-condition
contrast is descriptive. The gradient diagnostics
measure block-interface support without separately
timing checkpoint recomputation.

\subsection{Cycle-Level Runtime and Finite-Horizon Budgets}

Consider $N\ge1$ committed updates, of which $N_p$
are probes. Let $q=N_p/N$.
Let $T_E>0$ denote mean E2E cost, $T_P$ mean probe
cost, $T_F$ mean frozen cost over the realized masks,
and $T_S$ mean cost of a fixed SALF-prefix comparator.
Costs use matched timing scopes and a common unit.
Any skipped-attempt cost and between-step overhead
included in the endpoint must be assigned consistently
to the phase means or accounted for separately.

\begin{proposition}[Cycle-level update-side relative time saving]
\label{prop:cycle-update-saving}
With all measured costs assigned to the corresponding
phases, the mean FreeLunch cost and relative saving
satisfy
\begin{align}
T_{\rm FL}
&=qT_P+(1-q)T_F,
\label{eq:phase-mixture}\\
T_E-T_{\rm FL}
&=(1-q)(T_E-T_F)-q(T_P-T_E),
\label{eq:probe-amortization}\\
\mathcal S
&=\frac{T_E-T_{\rm FL}}{T_E}.
\label{eq:relative-time-saving}
\end{align}
An unused phase contributes zero cost to the weighted
sum. For $T_{\rm FL}>0$, the speedup factor is
$T_E/T_{\rm FL}=1/(1-\mathcal S)$.
The fixed-mask comparison decomposes as
\begin{equation}
T_{\rm FL}-T_S=(T_F-T_S)+q(T_P-T_F).
\label{eq:salf-decomposition}
\end{equation}

If $T_P>T_F$, positive saving occurs precisely when
\begin{equation}
q<\frac{T_E-T_F}{T_P-T_F}.
\label{eq:probe-break-even}
\end{equation}
For $T_P<T_F$ the inequality reverses.
For $T_P=T_F$, positive saving is equivalent to
$T_F<T_E$. In particular, $T_P>T_E>T_F$
gives a break-even fraction strictly between zero
and one.

Suppose additionally that the probe cost equals
the E2E cost and that, for $C_0,c\ge0$ with
$C_0+Lc>0$,
\[
T_P=T_E=C_0+Lc,\qquad T_F=C_0+Kc.
\]
Then, with $\kappa=Lc/(C_0+Lc)$,
\begin{equation}
\label{eq:equal-block-saving}
\mathcal S=(1-q)(1-K/L)\kappa
\le(1-q)(1-K/L).
\end{equation}
\end{proposition}

\begin{proof}
The realized total cost is
$N_pT_P+(N-N_p)T_F$.
Dividing by $N$ proves~\eqref{eq:phase-mixture}.
Subtracting from $T_E$ or subtracting $T_S$
gives~\eqref{eq:probe-amortization} and
\eqref{eq:salf-decomposition}.
The break-even result follows by solving
$q(T_P-T_F)<T_E-T_F$, with the sign cases
determined by $T_P-T_F$.
Under the equal-removable-cost assumptions,
$T_E-T_F=(L-K)c$ and $T_P-T_E=0$.
Substitution yields~\eqref{eq:equal-block-saving}
because $0\le\kappa\le1$.
\end{proof}

The mixture identity uses phase means over the
realized schedule. Treating those means as constant
while varying $q$ gives a predictive model that
additionally assumes the phase costs remain stable.
At $q=0$ the entire schedule uses its specified
frozen-mask cost. At $q=1$ the entire schedule uses
the probe cost. Either endpoint can be evaluated
without estimating the absent phase.

\paragraph{Placement-aware specialization.}
Suppose the E2E reference requires decoder-input
gradients, selective execution uses $b=m$, and
the homogeneous backward accounting in
\eqref{eq:prefix-e2e-contrast} applies.
Let $D_{\rm nb}$ denote other removable non-block
costs, $\Delta_{\rm eng}$ the incremental selective
engine cost, and $\Delta_P=T_P-T_E$.
Assuming these contributions are disjoint and all
other costs agree,
\begin{equation}
\label{eq:placement-aware-saving}
\begin{aligned}
\mathcal S
=\frac1{T_E}\Big[
&(1-q)\big\{(L-K)C^{dW}
 +(m+1)C^{dX}+mC^{\rm rec}\\
&\hspace{38mm}+D_{\rm nb}-\Delta_{\rm eng}\big\}
-q\Delta_P\Big].
\end{aligned}
\end{equation}
For varying selective masks, average the corresponding
frozen-phase bracket over those masks.
Measured phase totals already include their observed
overheads, so these terms are not added again.
The $33.75\%$ ceiling at $q=.10$, $K/L=.625$
and $\kappa=1$ is specific to
\eqref{eq:equal-block-saving}.
The integer $K/L=22/36$ ceiling is $35.0\%$.
Extra removable activation, transfer or non-block
work can change the overall saving.

\paragraph{Placement-suite replay and equal-wall production comparison.}
For H200 $14\text{B}$ replay,
the measured total-step costs in seconds are
\[
T_E=4.716406,\quad
T_P=5.174085,\quad
T_F=3.755439,\quad
T_S=3.308596.
\]
The fitted break-even probe fraction is $0.6774$.
The full-model score hooks increase backward time
by $457.815$ ms and total step time by $457.678$ ms.
The Auto and SALF selective engine times exceed
the replay E2E engine time by $33.605$ and
$34.552$ ms, respectively. The compared replay
conditions use the guard, and engine time includes
the guard timer.

Under the periodic $500$-step schedule, the first $500$ updates contain
$N_p=30+4(10)=70$ probes, giving $q=.14$ (whereas one-shot Static-Fisher uses $N_p=30$ probes, giving $q=.06$).
Equation~\eqref{eq:phase-mixture} predicts
$T_{\rm FL}=3.954049$ seconds and a $16.16\%$
saving. The SALF-prefix projection is $29.85\%$.
The matched-update production comparison reports
$14.05\%$ and $28.21\%$ mean paired wall savings,
respectively
(Table~\ref{tab:app-h200-b3-b5-full}).
Replay and production have different timing
conditions, so these are cross-experiment projections.

\begin{corollary}[Finite-horizon block-update budget]
\label{cor:default-update-budget}
For $N$ committed updates with $N_p$ full probes
and $K$ updated blocks on every remaining step,
the exact block-update count and ratio are
\begin{equation}
B_N=N_pL+(N-N_p)K,
\qquad
\frac{B_N}{NL}
=\frac{N_p}{N}+
 \left(1-\frac{N_p}{N}\right)\frac KL.
\label{eq:finite-block-budget}
\end{equation}
The corresponding fraction of avoided block updates
is $(1-N_p/N)(1-K/L)$.
\end{corollary}

\begin{proof}
Each committed probe updates $L$ blocks and each
committed frozen step updates $K$ blocks.
Summing these contributions and dividing by the
full-update count $NL$ proves the identities.
\end{proof}

For a schedule with cycle length $T$, initial
probe length $p_1$, regular probe length $p$ and
a set $\mathcal C$ of suppressed cycle indices,
number cycles from zero and put
$p^{(0)}=p_1$, $p^{(k)}=p$ for $k\ge1$.
For a fixed successful-update horizon,
\[
N_p=
\sum_{k=0}^{\lceil N/T\rceil-1}
\mathbf1(k\notin\mathcal C)
\min\{p^{(k)},N-kT\}.
\]
This expression includes truncated final probes.
Suppression retains the previous mask and leaves
the cycle length unchanged.

For $T=100$, $p_1=30$ and $p=10$,
the illustrative counts are
\begin{center}
\small
\begin{tabular}{lrrr}
\toprule
Configuration & $N_p$ & Block updates & Avoided \\
\midrule
$L=36,K=22,N=1000$, default
 &120&$23{,}680/36{,}000$&$34.22\%$\\
Same, cooldown threshold $101$
 &110&$23{,}540/36{,}000$&$34.61\%$\\
$L=40,K=25,N=318$, cooldown off
 &60&$8{,}850/12{,}720$&$30.42\%$\\
Same, cooldown threshold $90$
 &50&$8{,}700/12{,}720$&$31.60\%$\\
\bottomrule
\end{tabular}
\end{center}
At update $900$ of the $1000$-update example,
$100$ updates remain, so the strict default
$100<90$ test is false and the $100<101$ override
is true. At update $300$ of the $318$-update
example, $18<90$ suppresses the final probe.
These are block-update counts and do not directly
measure elapsed time.

\paragraph{Estimating removable cost.}
For $K<L$, a short full-versus-frozen pilot can
estimate the equal-cost-model coefficient through
\[
\widehat\kappa=
\frac{\overline T_E-\overline T_F}
     {\overline T_E(1-K/L)}.
\]
Under~\eqref{eq:equal-block-saving} this estimates
the removable block-cost fraction.
With prefix pruning, heterogeneous kernels, non-block
changes, offload or measurement noise, the ratio can
fall outside $[0,1]$. In those settings we report it
as a diagnostic and use directly measured phase costs
for~\eqref{eq:probe-amortization}.
The estimator is undefined at $K=L$.

\subsection{The Prefix--Utility Frontier}

\begin{corollary}[Prefix-constrained utility frontier]
\label{cor:prefix-utility-frontier}
For fixed nonnegative block utilities
$v_0,\ldots,v_{L-1}$ and integer
$0\le m\le L-K$, define
\begin{equation}
V_K(m)=
\max_{\substack{|\mathcal A|=K\\
                \min\mathcal A\ge m}}
\sum_{l\in\mathcal A}v_l.
\label{eq:prefix-utility-frontier}
\end{equation}
Then $V_K(m)$ is the sum of the $K$ largest utilities
among indices $m,\ldots,L-1$ and is nonincreasing
in $m$.
For $0\le m<L-K$, let $v_{(K)}^{>m}$ denote the
$K$-th largest utility among $m+1,\ldots,L-1$.
The exact marginal utility loss is
\begin{equation}
\boxed{
V_K(m)-V_K(m+1)
=(v_m-v_{(K)}^{>m})_+.
}
\label{eq:prefix-marginal-loss}
\end{equation}
Under~\eqref{eq:homogeneous-prefix-cost}, with
$C^{dX}_{\rm eff}\ge0$, every such mask saves at
least $mC^{dX}_{\rm eff}$ in modeled backward cost
relative to a size-$K$ mask beginning at zero.
\end{corollary}

\begin{proof}
For fixed $m$, an exchange argument selects the
$K$ largest eligible utilities.
Increasing $m$ shrinks the feasible family and
therefore cannot increase the optimum.

For $m<L-K$, the eligible suffix after removing
block $m$ still contains at least $K$ blocks.
Inserting $v_m$ into its top-$K$ list either leaves
the sum unchanged or displaces its smallest selected
utility $v_{(K)}^{>m}$.
This proves~\eqref{eq:prefix-marginal-loss},
including ties.
Finally,~\eqref{eq:homogeneous-prefix-cost} reduces
modeled backward time by
$(\min\mathcal A)C^{dX}_{\rm eff}$ at fixed $K$
relative to a mask beginning at zero.
\end{proof}

At $m=L-K$, the only feasible mask is the final
$K$-block suffix. For $K=L$, the frontier consists
of the single point $m=0$.

\paragraph{Fixed versus instantaneous empirical frontiers.}
For a probe trajectory with positive recorded energies,
let
\[
p_{l,t}^{\rm rec}
=\frac{E_{l,t}^{\rm rec}}{\sum_j E_{j,t}^{\rm rec}},
\qquad
v_l=\frac1{|\mathcal T|}
     \sum_{t\in\mathcal T}p_{l,t}^{\rm rec}.
\]
The frontier computed from $v_l$ optimizes average
retention with a fixed mask. The average of
instantaneous constrained oracle retentions instead
allows the mask to change at every observation.
In general,
\[
\max_{\substack{|A|=K\\\min A\ge m}}
 \frac1{|\mathcal T|}\sum_{t\in\mathcal T}
 \sum_{l\in A}p_{l,t}^{\rm rec}
\le
\frac1{|\mathcal T|}\sum_{t\in\mathcal T}
 \max_{\substack{|A|=K\\\min A\ge m}}
 \sum_{l\in A}p_{l,t}^{\rm rec}.
\]

On the three $14\text{B}$ equal-wall SFT trajectories ($L=40,K=25$,
$80$ probe observations per seed), block $6$
accounts for $39.0015\%$ of mean recorded energy.
The common Auto mask begins at block $6$, retains
$92.3057\%$, and coincides with the best fixed mask
for the observed mean utilities. The unrestricted
instantaneous oracle retains $92.3870\%$.

Imposing $\min A\ge7$ gives $54.2703\%$ for the
best fixed mask and $54.3352\%$ for the instantaneous
constrained oracle. The best fixed replacement for
block $6$ is block $34$, with mean share $0.9661\%$.
Consequently~\eqref{eq:prefix-marginal-loss} gives
\[
V_{25}(6)-V_{25}(7)
=39.0015\%-0.9661\%
=38.0354\ \text{percentage points}.
\]
The constrained fixed optimum begins at block $13$,
so the measured fixed frontier is constant from
$m=7$ through $m=13$. The final $25$-block suffix
at $m=15$ retains $53.6920\%$.
These results describe recorded gradient-energy
retention. They do not establish a quantitative
relationship between proxy retention and downstream
accuracy or across-seed variance.

\subsection{AdamW State Preservation and Reactivation Clocks}

\paragraph{Exact-arithmetic moment recovery.}
Consider standard AdamW with decoupled weight decay,
no AMSGrad correction and
$0<\beta_1,\beta_2<1$.
On an owned frozen slice receiving zero optimizer
gradient, the first and second moments satisfy
\[
\bm m^+=\beta_1\bm m,\qquad
\bm v^+=\beta_2\bm v.
\]
Restoring a saved master slice and dividing the
updated moments by the respective coefficients
recovers the original state in exact arithmetic.
Floating-point multiplication and division can
introduce moment roundoff. The shared scalar
optimizer clock still advances on a committed update.
The hardened guard validates the zero-gradient
condition and the group-step transition before
accepting the restored state (Alg.~\ref{alg:guard}).

\paragraph{Same-state guard and clock contrasts.}
Let $z=(w,\bm m,\bm v)$ denote an AdamW state,
let $\bm g$ be the actual optimizer input, and
write $\Phi_n(z,\bm g)$ for the parameter increment
at post-update bias-correction clock $n$.
With learning rate $\eta$, decay coefficient
$\gamma$ and denominator constant $\epsilon_A>0$,
define, elementwise,
\begin{align}
\bm m^+&=\beta_1\bm m+(1-\beta_1)\bm g,\\
\bm v^+&=\beta_2\bm v+(1-\beta_2)\bm g^{\odot2},\\
\Phi_n(z,\bm g)
&=-\eta\gamma w
-\eta\,
\frac{\bm m^+/(1-\beta_1^n)}
     {\sqrt{\bm v^+/(1-\beta_2^n)}+\epsilon_A}.
\label{eq:adamw-increment}
\end{align}
The empirical replay uses the corresponding FP32
operation order and rounded weight difference.

Let $z_f$ denote the snapshot immediately before
the most recent frozen interval, $t_f$ the shared
clock at that snapshot, and $t$ the reactivation
update. On the reactivated elements, define
\begin{align}
\bm r_{\rm guard}
&=\Delta w_t^{\rm actual}-\Phi_t(z_f,\bm g_t),
&
e_{\rm guard}&=\|\bm r_{\rm guard}\|_\infty,
\label{eq:s2-guard-error}\\
\bm r_{\rm clock}
&=\Phi_t(z_f,\bm g_t)-\Phi_{t_f+1}(z_f,\bm g_t),
&
e_{\rm clock}&=\|\bm r_{\rm clock}\|_\infty.
\label{eq:s2-clock-error}
\end{align}
Using the same state, optimizer input and
hyperparameters gives the exact vector decomposition
\begin{equation}
\Delta w_t^{\rm actual}-\Phi_{t_f+1}(z_f,\bm g_t)
=\bm r_{\rm guard}+\bm r_{\rm clock}.
\label{eq:s2-decomposition}
\end{equation}
Therefore
\[
|e_{\rm clock}-e_{\rm guard}|
\le
\|\Delta w_t^{\rm actual}-\Phi_{t_f+1}(z_f,\bm g_t)\|_\infty
\le e_{\rm guard}+e_{\rm clock}.
\]
These inequalities follow from the triangle and
reverse triangle inequalities. Equality of the
scalar maxima is not required.

The guard contrast measures same-clock recovery
including possible replay rounding discrepancies.
The clock contrast isolates the effect of advancing
the bias-correction clock during the most recent
frozen interval. After multiple frozen intervals,
$t_f+1$ can differ from the cumulative local active
count. Comparisons to an independently trained model
add changes in gradient and optimizer history.

In the $501$-update, eight-rank reactivation audit with five
reactivation boundaries, the hardened shared-clock
guard errors are $2.3842\times10^{-7}$ for the decay
group $g_0$ and $1.1921\times10^{-7}$ for the
no-decay group $g_1$.
Legacy $g_1$ reaches $2.2511\times10^{-3}$,
an $18{,}884$-fold difference from the unrounded
hardened value. The corresponding clock contrasts
are $6.4929\times10^{-4}$ and $5.4777\times10^{-4}$
for $g_0$ and $g_1$, respectively.
Both hardened groups have zero measured frozen
master and BF16 drift
(Table~\ref{tab:app-s1-s2-full}).

\paragraph{Global versus cumulative local clock.}
Consider identical incoming moments and optimizer
input at fixed learning rate.
For the adaptive part of the update, neglecting
$\epsilon_A$ and excluding decoupled decay, the
bias-correction multiplier is
\[
A(n)=\frac{\sqrt{1-\beta_2^n}}{1-\beta_1^n},
\qquad
\rho_{\rm eff}(t,n)=\frac{A(t)}{A(n)}.
\]
Here $n$ counts all active updates of the block,
including the current update, and $t\ge n$ is the
shared post-update clock.
With $\epsilon_A>0$, the coordinatewise adaptive
ratio for a nonzero adaptive increment is
\[
\rho_{\rm eff}(t,n)
\frac{\sqrt{v^+}+\epsilon_A\sqrt{1-\beta_2^n}}
     {\sqrt{v^+}+\epsilon_A\sqrt{1-\beta_2^t}}
\le\rho_{\rm eff}(t,n).
\]
This follows by multiplying the numerator and
denominator in~\eqref{eq:adamw-increment} by the
square root of the appropriate second-moment
bias correction. It does not give a multiplicative
bound on full updates when adaptive and decay
contributions can cancel.

\paragraph{Discrete monotonicity.}
For $(\beta_1,\beta_2)=(0.9,0.999)$, the sequence
$A(n)$ decreases strictly through the integer
$n=12$ and increases strictly thereafter.
To prove this, put $p=\beta_1$, $q_2=\beta_2$ and
\[
u_n=\frac{(1-q_2)q_2^n}{1-q_2^n},
\qquad
v_n=\frac{(1-p)p^n}{1-p^n}.
\]
Then
\[
\frac{A(n+1)^2}{A(n)^2}
=\frac{1+u_n}{(1+v_n)^2}.
\]
An increase is equivalent to $u_n/v_n>2+v_n$.
Now
\[
\frac{u_n}{v_n}
=\frac{\sum_{i=1}^n p^{-i}}
       {\sum_{i=1}^n q_2^{-i}}.
\]
This ratio is a weighted mean of the strictly
increasing sequence $(q_2/p)^i$ with positive
weights $q_2^{-i}$, so it increases strictly with
$n$. Meanwhile $2+v_n$ decreases strictly.
Direct rational comparison gives
$u_{11}/v_{11}<2+v_{11}$ and
$u_{12}/v_{12}>2+v_{12}$.
The claimed discrete minimum follows.

For example,
$\rho_{\rm eff}(121,31)=1.85852$.
Without the periodic-probe restriction,
$\rho_{\rm eff}(1000,n)$ attains its maximum
$5.22313$ at $n=12$.

\paragraph{Uniform bound under the standard probe schedule.}
Assume an uninterrupted $30$-update initial probe
followed by full probes at updates
$100j+i$ for integers $j\ge1$ and $1\le i\le10$.
At each such probe update, even a block selected
only on probes has cumulative active count
\[
n_{\min}(100j+i)=30+10(j-1)+i=20+10j+i.
\]
Any additional active updates increase this count.
Since $n_{\min}\ge31$ after the initial probe,
discrete monotonicity gives
\[
\rho_{\rm eff}(100j+i,n)
\le
\frac{A(100j+i)}{A(20+10j+i)}.
\]

For completeness, an exact finite certificate
can be obtained from
\[
B(n)=A(n)^2
=\frac{1000^n-999^n}
       {10^n(10^n-9^n)^2}.
\]
All numerators and denominators are positive
integers. Comparing rational values by integer
cross-multiplication gives
\[
\max_{\substack{1\le j\le19\\1\le i\le10}}
\frac{B(100j+i)}{B(20+10j+i)}
=\frac{B(601)}{B(81)}
<\left(\frac{2409}{1000}\right)^2.
\]
The $30$ initial probe updates have identical
local and global clocks.
For $t\ge2000$ on the probe schedule,
$n_{\min}(t)\ge200$.
As $A(n)$ increases to one for $n\ge12$,
\[
\rho_{\rm eff}(t,n)
\le\frac1{A(200)}
=2.34823\ldots<2.349.
\]
Combining the finite and tail comparisons proves
\begin{equation}
\boxed{
\sup_{\text{standard probe-only updates}}
\rho_{\rm eff}(t,n)
=\rho_{\rm eff}(601,81)
=2.4089341\ldots<2.409.
}
\label{eq:adamw-clock-bound}
\end{equation}

The same upper bound holds for an active frozen-window
update under this uninterrupted schedule.
Indeed, let $t'>t$ be the next probe opening.
A block active at $t$ has accumulated at least
as many active updates at $t$ as a probe-only block
has at $t'$. Since both clocks lie in the increasing
region, $A(t)\le A(t')$ and
$A(n)\ge A(n_{\min}(t'))$.
The probe-only bound therefore applies.

Arbitrary suppression of intermediate probe windows
followed by later reactivation requires a new
schedule-specific clock bound. The result concerns
identical moment states and does not bound the
divergence of independently optimized parameter
trajectories.

\section{Conclusion}
\label{sec:conclusion}

Effective selective post-training requires guarding sharded optimizer state and accounting for which layers remain on the active backward path. On DeepSpeed ZeRO-2, frozen weights can hide silent multi-group moment drift until reactivation, defining a clear safety--memory frontier between view repair and fail-closed flat-partition inversion. On Qwen3-14B, the earliest active block largely governs backward latency at fixed width, while periodic full updates and scoring hooks cause nearly all of adaptive selection's runtime tax before any mask changes. Consequently, a one-shot step-$30$ mask stays nearly unchanged in stationary SFT and competitive under sparse-reward RL, bounded hysteresis earns its cost under distribution shift, and terminal cooldown trims unamortized tail probes: guard frozen state, profile the backward prefix, and revisit masks only when dynamics justify the overhead.

Open directions include preconditioned selectors for the layer-$6$ tax, online pre-EMA L1 validation in RL, and prefix-aware schedules for MoE and hybrid backbones.

\section*{Impact Statement}

This paper deconstructs selective full-parameter post-training (SFT and verifiable-reward RL) and introduces the \textsc{FreeLunch} runtime harness and schedule suite to improve computational and memory efficiency without altering model architectures, reward functions, or inference behavior. By reducing unnecessary backward propagation on $4\text{B}$--$14\text{B}$ dense models and steady-state active GPU memory under CPU offload on profiled $4\text{B}$--$32\text{B}$ dense models (with $30\text{B}$-A3B MoE evaluated only via shadow gradient-retention diagnostics), this work can lower energy consumption, GPU-hour cost, and environmental footprint when adapting open-weight language models. As a general-purpose training efficiency study and systems substrate, it inherits the dual-use considerations common to LLM post-training, and we do not identify unique ethical risks beyond standard post-training pipelines.

\twocolumn
\balance
\bibliography{custom}
\bibliographystyle{icml2027}

\end{document}